%% file: nested_gaussian_minmax_blocks_arxiv.tex
\documentclass[11pt]{article}

\usepackage[top=1in,bottom=1in,left=1in,right=1in]{geometry}
\usepackage[utf8]{inputenc} 
\usepackage[T1]{fontenc}    
\usepackage{booktabs}       
\usepackage{amsfonts}       
\usepackage{amsmath} 
\IfFileExists{dsfont.sty}{\usepackage{dsfont}}{}
\usepackage{amssymb}
\usepackage{mathtools}
\usepackage{amsthm}
\usepackage{nicefrac}
\usepackage{mathrsfs} 
\IfFileExists{nicematrix.sty}{\usepackage{nicematrix}}{}

\usepackage{subfig}
\usepackage{xr}
\usepackage{tikz}
\usepackage{pgfplots}
\pgfplotsset{compat=1.18}

\usepackage{adjustbox}
\usepackage{bm, braket}

\usepackage{natbib}
\usepackage{doi}
\usepackage{hyperref}

\IfFileExists{extarrows.sty}{\usepackage{extarrows}}{} 
\usepackage{enumitem}

\usepackage{bookmark}
\usepackage{etoolbox}

\makeatletter
\newcommand{\resultmark}[2]{\bookmark[dest=\@currentHref,level=#1]{#2}}
\makeatother
\input{symbols.tex}

\newcommand{\bK}{\mathbf{K}}
\newcommand{\bO}{\mathbf{O}}
\newcommand{\calK}{\mathcal{K}}
\newcommand{\op}{\mathrm{op}}
\newcommand{\F}{\mathrm{F}}

\DeclareMathOperator{\dist}{dist}

\newcommand{\proofaddress}[1]{%
  \leavevmode\unskip\hfill
  \mbox{\small\itshape\hyperref[#1]{Proof in Appendix~\ref*{#1}, page~\pageref*{#1}}}%
  \par\nobreak\noindent\ignorespaces}
\newenvironment{parts}{\begin{enumerate}\setlength{\itemsep}{2pt}\setlength{\parskip}{0pt}\setlength{\parsep}{0pt}}{\end{enumerate}}

\definecolor{ink}{HTML}{134F78}
\definecolor{rust}{HTML}{BC4828}
\definecolor{sea}{HTML}{1F9E89}

\usepgfplotslibrary{groupplots}                              
\providecommand{\nuc}{\mathrm{nuc}}                          
\providecommand{\tr}{}\renewcommand{\tr}{\operatorname{Tr}}  
\providecommand{\bSigma}{\boldsymbol{\Sigma}}                
\providecommand{\bzero}{\mathbf{0}}                          
\providecommand{\calB}{\mathcal{B}}\providecommand{\calE}{\mathcal{E}}\providecommand{\calL}{\mathcal{L}}
\providecommand{\bPi}{\boldsymbol{\Pi}}                      
\providecommand{\bmu}{\boldsymbol{\mu}}\providecommand{\bomega}{\boldsymbol{\omega}}
\providecommand{\bxi}{\boldsymbol{\xi}}\providecommand{\bzeta}{\boldsymbol{\zeta}}
\providecommand{\rowm}{\mathbf{m}}                          
\providecommand{\ST}{\mathsf{ST}}                           
\ifcsname assumption\endcsname\else\theoremstyle{definition}\newtheorem{assumption}{Assumption}\theoremstyle{plain}\fi
\ifcsname remark\endcsname\else\theoremstyle{definition}\newtheorem{remark}{Remark}\theoremstyle{plain}\fi
\ifcsname proposition\endcsname\else\newtheorem{proposition}{Proposition}\fi
\allowdisplaybreaks[1]

\title{A Convex Gaussian Min--Max Theorem for Matrix Variables}
\author{}
\date{}
\author{ Reza Ghane \thanks{Equal Contribution} \thanks{Department of Electrical Engineering, California Institute of Technology} \and  Vikrant Malik \footnotemark[1] \footnotemark[2] \and Babak Hassibi  \footnotemark[2] }
\begin{document}
\maketitle

\begin{abstract}
The Convex Gaussian Min--max Theorem (CGMT) has been widely used
to analyze the asymptotic performance of convex estimators. It relates
a Primary Optimization (PO) involving a Gaussian matrix to a simpler
Auxiliary Optimization (AO) involving two Gaussian vectors. In this
paper, motivated by the connection between the CGMT and Approximate
Message Passing (AMP), we extend this framework to matrix-valued
optimization variables. In the proposed AO, the vector norms are
replaced by the square roots of Gram matrices, over which an
additional min--max optimization is performed. For a fixed number
of columns and under suitable convexity and boundedness assumptions,
we show that the normalized optimal values of the PO and AO converge
to each other in $L^1$ under any coupling. A perturbation argument
further allows us to recover the expected value of functions of the PO solutions from the
AO solutions. Interestingly, for two
or more columns, a finite-dimensional Gordon-type comparison
inequality cannot hold in general for the proposed PO--AO pair.
We apply our results to the multivariate group LASSO and multiclass
classification under a Gaussian mixture model using $\ell_1$ regularizer on the classifiers.
\end{abstract}

\section{Introduction}
Let $\bA\in\bbR^{n\times d}$, $\bg\in\bbR^n$, $\bh\in\bbR^d$ and $\gamma\in\bbR$ have independent standard normal entries. For $\bu\in\bbR^d$ and $\bv\in\bbR^n$, consider the following pair of Slepian-type Gaussian processes \citep{slepian},
\[
 X_{\bu,\bv}=\bv^\top\bA\bu+\gamma\,\norm{\bu}_2\,\norm{\bv}_2,\qquad
 Y_{\bu,\bv}=\norm{\bu}_2\,\bg^\top\bv+\norm{\bv}_2\,\bh^\top\bu .
\]
\citet{gordon} proved a comparison inequality for such pairs. For all compact sets $\calC_d\subset\bbR^d$ and $\calD_d\subset\bbR^n$, every continuous function $\psi_d:\calC_d\times\calD_d\to\bbR$ and every $t\in\bbR$, it gives
\[
 \bbP\Bigl(\min_{\bu\in\calC_d}\max_{\bv\in\calD_d}\bigl\{X_{\bu,\bv}+\psi_d(\bu,\bv)\bigr\}<t\Bigr)
 \le\bbP\Bigl(\min_{\bu\in\calC_d}\max_{\bv\in\calD_d}\bigl\{Y_{\bu,\bv}+\psi_d(\bu,\bv)\bigr\}\le t\Bigr).
\]
Using a version of this inequality without the $\gamma$ term, \citet{stojniclasso} analyzed the LASSO, and \citet{toh,colt} obtained a two-sided inequality by imposing convexity. The latter is known as the convex Gaussian min--max theorem (CGMT). These results have been used to analyze various problems in high-dimensional statistics, geometry, signal processing, communication and machine learning. Section~\ref{sec:related} lists these works.

In \citet{akhtiamov}, the following pair of Gaussian processes was proposed. Split $\bv$ into $m$ blocks $\bv_\ell\in\bbR^{n_\ell}$, $\ell=1,\dots,m$, where $m$ is fixed and $\sum_{\ell=1}^{m}n_\ell=n$, and let $\bA_\ell\in\bbR^{n_\ell\times d}$ be the rows of $\bA$ in block $\ell$. For every block, let $\bg_\ell\in\bbR^{n_\ell}$, $\bh_\ell\in\bbR^d$ and $\gamma_\ell\in\bbR$ have independent standard normal entries, and let $\bSigma_\ell\in\bbR^{d\times d}$ be a deterministic positive semidefinite matrix. The pair is
\[
\begin{aligned}
 X_{\bu,\bv}&=\sum_{\ell=1}^m\Bigl\{\bv_\ell^\top\bA_\ell\bSigma_\ell^{1/2}\bu+\gamma_\ell\,\norm{\bSigma_\ell^{1/2}\bu}_2\,\norm{\bv_\ell}_2\Bigr\},\\
 Y_{\bu,\bv}&=\sum_{\ell=1}^m\Bigl\{\norm{\bSigma_\ell^{1/2}\bu}_2\,\bg_\ell^\top\bv_\ell+\norm{\bv_\ell}_2\,\bh_\ell^\top\bSigma_\ell^{1/2}\bu\Bigr\}.
\end{aligned}
\]
For one block with $\bSigma_1=\bI_d$, this is the pair above. The new pair led to another comparison inequality of the same form, and to a CGMT for designs in which every block of rows has its own covariance matrix.

In this paper, we go beyond the vector case and consider the following matrix primary optimization (PO),
\begin{equation}\label{eq:po}
 \Phi(\bA)=\frac1d\min_{\bU\in \calC_d}\max_{\bV\in \calD_d}
 \Bigl\{\sum_{\ell=1}^m\tr(\bV_\ell^\top\bA_\ell\bSigma_\ell^{1/2}\bU)+\psi_d(\bU,\bV)\Bigr\}.
\end{equation}
Here $\calC_d\subset\bbR^{d\times k}$ and $\calD_d\subset\bbR^{n\times k}$ are feasible sets, $\psi_d:\calC_d\times \calD_d\to\bbR$ is a deterministic function, and $\bV_\ell\in\bbR^{n_\ell\times k}$ are the rows of $\bV$ in block $\ell$, for $\ell=1,\dots,m$. From now on, the entries of $\bA$ are scaled to be independent $\calN(0,1/d)$ variables, so the rows of $\bA_\ell\bSigma_\ell^{1/2}$ are independent $\calN(0,\bSigma_\ell/d)$ vectors. Matrix variables appear, for example, in multivariate regression \citep{obozinski} and in multiclass
classification \citep{multiclass,loureiro,benignmulti,cornacchia,tanbellec,onebitmulti}.

To analyze the expectation of \eqref{eq:po}, \citet{boschpanahi} proposed an auxiliary optimization and claimed in their Theorem~2 that the two expectations are equal in any dimension if $\psi_d$ is strictly convex in $\bU$ and strictly concave in $\bV$. In Section~\ref{sec:boschpanahi} we show through a counterexample that this statement does not hold in general. To bridge the gap, we considered the approximate message passing (AMP) predictions of \citet{loureiro} for a class of convex functions. For the vector case, \citet{malik} observed that the vectors $\bg$ and $\bh$ in the auxiliary optimization of the CGMT play the role of the Gaussian noise in the AMP iterations. For regularized linear regression, they assume that the primary and the auxiliary optimization have the same solution. Then the first-order conditions of the auxiliary optimization give the fixed-point equations of AMP. At the fixed point, AMP applies the proximal operator of the regularizer to the true signal plus a multiple of $\bh$, and the residual in AMP is asymptotically the noise in the observations plus a multiple of $\bg$. The norms of the optimal $\bu$ and $\bv$ determine the fixed point of state evolution. In the predictions of \citet{loureiro}, Gaussian matrices and square roots of $k\times k$ matrices take the places of these vectors and norms. Now let us define the constraint sets for the proposed auxiliary optimization. Consider the positive semidefinite square roots
\[
 \bS_\ell(\bU)=\Bigl(\frac nd\,\bU^\top\bSigma_\ell\bU\Bigr)^{1/2},\qquad \bT_\ell(\bV)=(\bV_\ell^\top \bV_\ell)^{1/2},
\]
and define the maps
\[
\begin{aligned}
 \bS&:\bbR^{d\times k}\to\prod_{\ell=1}^m\bbR^{k\times k},&\qquad \bS(\bU)&=(\bS_1(\bU),\dots,\bS_m(\bU)),\\
 \bT&:\bbR^{n\times k}\to\prod_{\ell=1}^m\bbR^{k\times k},&\qquad \bT(\bV)&=(\bT_1(\bV),\dots,\bT_m(\bV)).
\end{aligned}
\]
An element $\bS=(\bS_1,\dots,\bS_m)$ of the product consists of one $k\times k$ matrix for each block, and $\bS(\bU)=\bS$ means that $\bS_\ell(\bU)=\bS_\ell$ for every $\ell$. Then
\begin{equation}\label{eq:sets}
 \begin{aligned}
 \calS_{\calC}&=\{\bS(\bU):\bU\in \calC_d\}, & \calC_{\bS}&=\{\bU\in \calC_d:\bS(\bU)=\bS\},\\
 \calT_{\calD}&=\{\bT(\bV):\bV\in \calD_d\}, & \calD_{\bT}&=\{\bV\in \calD_d:\bT(\bV)=\bT\}.
 \end{aligned}
\end{equation}

We claim that, in order to analyze the expectation of \eqref{eq:po} asymptotically, it suffices to consider the nested auxiliary optimization (AO)
\begin{equation}\label{eq:ao}
 \phi(\bG,\bH)=\frac1d\min_{\bS\in\calS_{\calC}}\max_{\bT\in\calT_{\calD}}
              \min_{\bU\in \calC_{\bS}}\max_{\bV\in \calD_{\bT}}
 \Bigl\{\sum_{\ell=1}^m\bigl[\tr(\bS_\ell\bG_\ell^\top\bV_\ell)-\tr(\bT_\ell\bH_\ell^\top\bSigma_\ell^{1/2}\bU)\bigr]+\psi_d(\bU,\bV)\Bigr\}.
\end{equation}
Here $\bG\in\bbR^{n\times k}$ has independent $\calN(0,1/n)$ entries, and $\bG_\ell\in\bbR^{n_\ell\times k}$ are its rows in block $\ell$. The tuple $\bH=(\bH_1,\dots,\bH_m)$ is independent of $\bG$ and has one matrix $\bH_\ell\in\bbR^{d\times k}$ with independent $\calN(0,1/d)$ entries for each block. 
For fixed $k$ and $m$, we show that the expected values of \eqref{eq:po} and \eqref{eq:ao} differ by $o(1)$, and that the two values converge to each other in $L^1$ (Theorem~\ref{th:main}).

On top of tackling the case $k>1$, this provides a new insight into the case $k=1$. For $k=1$ the roots are the norms $\sqrt{n/d}\,\norm{\bSigma_\ell^{1/2}\bu}_2$ and $\norm{\bv_\ell}_2$, and the objective function in \eqref{eq:ao} has the same law as $Y_{\bu,\bv}/\sqrt d+\psi_d(\bu,\bv)$, with $Y_{\bu,\bv}$ from \citet{akhtiamov}. Only the order of the optimization is different, because the norms are now optimized first. This suggests that the nested problem is the correct formulation, since it is this formulation that generalizes to $k>1$.

\paragraph{Contributions.}
The main contributions of this paper are the following.
\begin{itemize}[itemsep=2pt,parsep=0pt,topsep=3pt,leftmargin=1.5em]
\item For convex sets and a convex--concave function $\psi_d$, the values of \eqref{eq:po} and \eqref{eq:ao} are asymptotically equal (Theorem~\ref{th:main}). 
\item  We obtain the expected values of functions of the solutions of \eqref{eq:po} asymptotically from the solutions of \eqref{eq:ao} (Theorem~\ref{th:statistics}).
\item Counterexamples show that the equality of expectations in \citet{boschpanahi} does not hold in general, and for $k\ge2$ not even in the limit $n,d\to\infty$ (Section~\ref{sec:boschpanahi}). 
\item  For $k\ge2$ and all $n,d$, no constant $C$ satisfies ${\bbP(\Phi(\bA)<t)\le C\,\bbP(\phi(\bG,\bH)\le t)}$ for all convex sets and all $t$ (Proposition~\ref{prop:finite}).
\item  We compute the limits of the optimal value and of the mean squared error of least squares with the multivariate group LASSO (Corollaries~\ref{cor:limit} and~\ref{cor:mse}), and the asymptotic classification error of $\ell_1$-regularized least squares for a Gaussian mixture model with $k$ classes (Corollary~\ref{cor:gmm}). The numerical experiments in Section~\ref{sec:num} agree with these limits.
\item  Theorems~\ref{th:main} and~\ref{th:statistics} and Corollary~\ref{cor:probability} are formalized in Lean~4,\footnote{The code is available at \url{https://github.com/ReGhane/Matrix-CGMT/tree/main/arxiv_version_Lean}.} including the results cited in their proofs.
\end{itemize}

\subsection{Related works}\label{sec:related}
The inequality of \citet{gordon}, the CGMT \citep{toh,colt} and its extension by \citet{akhtiamov} have been used to analyze various problems in the following fields.
\begin{itemize}[itemsep=2pt,parsep=0pt,topsep=3pt,leftmargin=1.5em]
\item \emph{High-dimensional statistics.} The LASSO \citep{raskutti,genlasso,stojniclasso,simplebounds,l2lasso,l22lasso,nonlinear,isotropic,lassometrics,lassouncertain,lasso,lassodesign}, other regularized least squares problems and $M$-estimators \citep{sparsenoise,colt,mest,thrampthesis,boxelastic,slope,wdro,slopebridge,hanconvex,hanshen,hanxu}, logistic regression, Cox regression and generalized linear models \citep{logistic,onebitinfo,binarymodels,ridgeerm,abbasithesis,cox,moreau}, and iterative methods for nonconvex problems \citep{nonconvex}.
\item \emph{Geometry.} Random subspaces and random projections \citep{mesh,convexgeometry,stojnicmesh,troppconvex,oymaktropp}.
\item \emph{Signal processing.} Recovery of sparse, low-rank and other structured signals \citep{rudver,stojnicthresholds,nullspace,corrupted,analysisl1,simstruct}, phase retrieval \citep{phaselp,phasemax,regphasemax}, the randomized singular value decomposition \citep{rsvd} and linear denoisers \citep{denoisers}.
\item \emph{Communication.} Data detection \citep{bpsk,boxrelax,mapdecoder,boxlasso,rlsbpsk,convexmimo,discrete,alrashdicsi,mpam,gssk,alrashdisifaou} and precoding \citep{precoder,precoderpower} in massive MIMO systems.
\item \emph{Machine learning.} Binary and multiclass classification \citep{perceptrons,kini,mignacco,margin,lsoptimal,multiclass,imbalanced,doubledescent,regbinary,maxmargin,robustbinary}, support vector machines \citep{svm,svr}, interpolation \citep{koehler,fastrates,boosting,l1margin,l1interp}, adversarial training \citep{advreg,advbinary,advclass,curse}, random features models \citep{rflu,noiseinj,featuremaps,rfconvex,deeprf}, transfer learning \citep{transfer}, one-bit quantization \citep{onebitmulti,onebitrf}, pruning \citep{pruning}, and training with surrogate data \citep{surrogate}.
\end{itemize}
Universality results extend many of these predictions to designs that are not Gaussian \citep{panahi,oymaktropp,univlinear,erm,hanshen,hulu,lahirysur,transfer,diffusion}.

While we were finalizing this manuscript,\footnote{An earlier version of this manuscript is available at \href{https://github.com/ReGhane/Matrix-CGMT/tree/5a6e50f4f84607b5521bc39b4bb41f7cecc88f5d}{\nolinkurl{https://github.com/ReGhane/Matrix-CGMT/tree/5a6e50f}}.} two papers by \citet{boschfrozen,boschgordon} appeared that propose extensions to matrix variables. They do not take the viewpoint of a min--max--min--max problem as in \eqref{eq:ao}. For convex problems, Theorem~5.4 of \citet{boschfrozen} requires the regularizer, which corresponds to $\psi_d$, to be strongly convex in the minimization variables and strongly concave in the maximization variables. Without this assumption, that paper only treats the trajectories of gradient flow and gradient descent. Our Assumption~\ref{as:main} only asks for convexity in $\bU$ and concavity in $\bV$.

\subsection{The comparison of Bosch and Panahi}\label{sec:boschpanahi}
In this subsection, $\bA\in\bbR^{n\times d}$, $\bG\in\bbR^{n\times k}$, $\bH\in\bbR^{d\times k}$ and $\boldsymbol{\gamma}\in\bbR^{k\times k}$ are independent and have independent standard normal entries. For matrix variables, Theorem~1 of \citet{boschpanahi} states the nonasymptotic equality
\[
\begin{aligned}
 &\bbE\min_{\bU\in\calC_d}\max_{\bV\in\calD_d}\Bigl\{\tr(\bV^\top\bA\bU)+\tr\bigl((\bU^\top\bU)^{1/2}\boldsymbol{\gamma}(\bV^\top\bV)^{1/2}\bigr)+\psi_d(\bU,\bV)\Bigr\}\\
 &\qquad=\bbE\min_{\bU\in\calC_d}\max_{\bV\in\calD_d}\Bigl\{\tr\bigl((\bU^\top\bU)^{1/2}\bG^\top\bV\bigr)+\tr\bigl((\bV^\top\bV)^{1/2}\bH^\top\bU\bigr)+\psi_d(\bU,\bV)\Bigr\}
\end{aligned}
\]
for all $n,d,k$, all compact sets $\calC_d$ and $\calD_d$, and every continuous $\psi_d$ that is strictly convex in $\bU$ and strictly concave in $\bV$. Theorem~2 in the same paper states this equality without the term that contains $\boldsymbol{\gamma}$, as in \eqref{eq:po}. The following examples show that neither equality holds in general.

Let $n=d=k=1$, $\calC_1=\calD_1=[-1,1]$, $0<\varepsilon\le1/20$ and $\psi_1(u,v)=\varepsilon(u^2/2+v-v^2/2)$. This function is strongly convex in $u$ and strongly concave in $v$. Let $A,G,H,\gamma$ be independent standard normal variables. Then
\[
\begin{aligned}
 &\bbE\min_{|u|\le1}\max_{|v|\le1}\bigl\{Auv+\gamma|u||v|+\psi_1(u,v)\bigr\}\ge\frac{\varepsilon}{2\pi}\\
 &\qquad>\varepsilon\Bigl(\frac18+\frac{\varepsilon}{\sqrt\pi}\Bigr)\ge\bbE\min_{|u|\le1}\max_{|v|\le1}\bigl\{|u|Gv+|v|Hu+\psi_1(u,v)\bigr\}.
\end{aligned}
\]
For $\varepsilon=1/20$, the two expectations are approximately $0.0081$ and $0.0068$. Without the term $\gamma|u||v|$, the first expectation is at most $\sqrt{2/\pi}\,\varepsilon^2<\varepsilon/8$, and the second one is at least $\varepsilon/8$. So the equality does not hold in this case either.

For $k\ge2$, the equality also fails in the limit $n,d\to\infty$. We take the same sets and the same function in higher dimensions. Let $n=d/2$, let $\calC_d$ and $\calD_d$ be the unit balls $\{\bU:\norm{\bU}_{\F}\le1\}$ and $\{\bV:\norm{\bV}_{\F}\le1\}$, and let $\psi_d(\bU,\bV)=\sqrt d\,\varepsilon(\frac12\norm{\bU}_{\F}^2+V_{11}-\frac12\norm{\bV}_{\F}^2)$. For $n=d=k=1$ these are the sets and the function above. With and without the term that contains $\boldsymbol{\gamma}$, the left side of the equality is at most $(\varepsilon^3+o(1))\sqrt d$, and the right side is at least $(1.04\,\varepsilon^3-o(1))\sqrt d$. For $\varepsilon=1/20$ and $k=2$, the two sides divided by $\sqrt d$ converge to approximately $1.24\cdot10^{-4}$ and $1.60\cdot10^{-4}$. For $k=1$ the two limits are equal by the CGMT. The AO \eqref{eq:ao} has the limit of the left side for every $k$ by Theorem~\ref{th:main}. Up to scaling, it differs from the right side only in the order of the optimizations. Appendix~\ref{app:example} contains the proofs and extends the first example to all $n,d,k$.
\section{Main results}\label{sec:main}
\begin{assumption}\label{as:main}
\resultmark{2}{Assumption \theassumption}
\begin{enumerate}[label=(\alph*),itemsep=2pt,parsep=0pt,topsep=3pt]
\item $k\ge1$ and the number $m\ge1$ of blocks are fixed, the block sizes $n_1,\dots,n_m\ge1$ satisfy $\sum_{\ell=1}^{m}n_\ell=n$, $d\ge k$, and $n/d\le\bar{\alpha}$ as $d\to\infty$.
\item $\norm{\bSigma_\ell}_{\op}\le1$ for every $\ell$.
\item $\calC_d$ and $\calD_d$ are deterministic, nonempty, compact and convex, and
\[
 \norm{\bU}_{\F}\le c_U\sqrt d\quad\text{for all }\bU\in\calC_d,\qquad
 \norm{\bV}_{\F}\le c_V\sqrt d\quad\text{for all }\bV\in\calD_d .
\]
\item $\psi_d$ is continuous, convex in $\bU$ and concave in $\bV$.
\end{enumerate}
The constants $\bar{\alpha},c_U,c_V>0$ do not depend on $d$.
\end{assumption}
\noindent
If the norms in (b) are only bounded, a rescaling of $\bU$ reduces to this case. The block sizes $n_\ell$ and the matrices $\bSigma_\ell$ may depend on $d$. A block may have fewer than $k$ rows, and the matrices $\bSigma_\ell$ may be singular. The continuity in (d) need not be uniform in $d$. For example, $\psi_d(\bU,\bV)=d\,\norm{\bU}_{\F}$ is allowed.
The roots in \eqref{eq:ao} may be singular. All extrema in \eqref{eq:po} and \eqref{eq:ao} are attained (for \eqref{eq:ao} see Lemma~\ref{lem:nested}(a)), and we retain the displayed order of optimization.

\begin{theorem}[Nested Gaussian comparison]\label{th:main}
\resultmark{2}{Theorem \thetheorem. Nested Gaussian comparison}
Under Assumption~\ref{as:main}, as $d\to\infty$,
\begin{equation}\label{eq:main}
 \bbE \Phi(\bA)-\bbE \phi(\bG,\bH)\longrightarrow 0,\qquad
 \var\bigl(\Phi(\bA)\bigr)\le\frac{c_U^2c_V^2}{d},\qquad
 \var\bigl(\phi(\bG,\bH)\bigr)\le\frac{2c_U^2c_V^2}{d}.
\end{equation}
For any coupling of the $(\bA, \bG, \bH)$ such as independent $\bA, \bG, \bH$,
\begin{equation}\label{eq:coupling}
 \bbE|\Phi(\bA)-\phi(\bG,\bH)|\le|\bbE \Phi(\bA)-\bbE \phi(\bG,\bH)|+
 \frac{(1+\sqrt2)c_Uc_V}{\sqrt d}\longrightarrow0 .
\end{equation}
\end{theorem}

\noindent
The $d^{-1/2}$ term in \eqref{eq:coupling} controls fluctuations. The comparison of means gives no rate. The proof is in Section~\ref{sec:outline} and Appendix~\ref{app:angles}. Section~\ref{sec:finite} shows that for $k\ge2$ there is no comparison inequality at finite $n$.

\begin{corollary}[Convergence in probability]\label{cor:probability}
\resultmark{3}{Corollary \thecorollary. Convergence in probability}
Let Assumption~\ref{as:main} hold. If $\phi(\bG,\bH)\to c$ in probability for a constant $c$, then $\Phi(\bA)\to c$ in probability, and vice versa.
\end{corollary}
\begin{proof}
For every $\varepsilon>0$ and any coupling,
\[
 \bbP\bigl(|\Phi(\bA)-c|\ge\varepsilon\bigr)
 \le\bbP\Bigl(|\phi(\bG,\bH)-c|\ge\frac\varepsilon2\Bigr)+\frac2\varepsilon\,\bbE|\Phi(\bA)-\phi(\bG,\bH)| .
\]
The last term tends to zero by \eqref{eq:coupling}. The converse follows similarly.
\end{proof}

\begin{remark}[Uniform convergence]\label{rem:uniform}
\resultmark{2}{Remark \theremark. Uniform convergence}
The first limit in \eqref{eq:main} is uniform. For every $\varepsilon>0$ there is a $d_0$, which depends only on $\varepsilon,k,m,\bar\alpha,c_U$ and $c_V$, such that
\[
 |\bbE\Phi(\bA)-\bbE\phi(\bG,\bH)|\le\varepsilon
\]
for all $d\ge d_0$ and all $n_1,\dots,n_m$, $\bSigma_1,\dots,\bSigma_m$, $\calC_d$, $\calD_d$ and $\psi_d$ that satisfy (a)--(d) of Assumption~\ref{as:main}. Otherwise there would be an $\varepsilon>0$ and infinitely many $d$ for which such a choice satisfies ${|\bbE\Phi(\bA)-\bbE\phi(\bG,\bH)|}>\varepsilon$. For all other $d\ge\max\{k,m/\bar\alpha\}$ take $n_1=\dots=n_m=1$, $\bSigma_\ell=0$, $\calC_d=\{0\}$, $\calD_d=\{0\}$ and $\psi_d=0$. Together these choices satisfy Assumption~\ref{as:main}, which contradicts \eqref{eq:main}. The convergence in \eqref{eq:coupling} is uniform as well, because the last term depends only on $c_U,c_V$ and $d$.
\end{remark}

\subsection{Expected test functions of the solutions}\label{sec:statistics}
Let $g_d$ be a real-valued deterministic test function of $(\bU,\bV)$. We write the normalized objectives of the PO \eqref{eq:po} and of the AO \eqref{eq:ao} as
\[
\begin{aligned}
 L_d(\bU,\bV)&:=\frac1d\Bigl\{\sum_{\ell=1}^m\tr(\bV_\ell^\top\bA_\ell\bSigma_\ell^{1/2}\bU)+\psi_d(\bU,\bV)\Bigr\},\\
 \widetilde L_d(\bU,\bV)&:=\frac1d\Bigl\{\sum_{\ell=1}^m\bigl[\tr(\bS_\ell(\bU)\bG_\ell^\top\bV_\ell)-\tr(\bT_\ell(\bV)\bH_\ell^\top\bSigma_\ell^{1/2}\bU)\bigr]+\psi_d(\bU,\bV)\Bigr\}.
\end{aligned}
\]
Let $(\widetilde{\bU},\widetilde{\bV})\in\calC_d\times\calD_d$, $\widetilde{\bS}=\bS(\widetilde{\bU})$ and $\widetilde{\bT}=\bT(\widetilde{\bV})$. For $\varepsilon\ge0$ we say that $(\widetilde{\bU},\widetilde{\bV})$ \emph{solves \eqref{eq:ao} up to $\varepsilon$} if each of the four numbers
\[
 \max_{\bT\in\calT_{\calD}}\min_{\bU\in\calC_{\widetilde{\bS}}}\max_{\bV\in\calD_{\bT}}\widetilde L_d(\bU,\bV),\qquad
 \min_{\bU\in\calC_{\widetilde{\bS}}}\max_{\bV\in\calD_{\widetilde{\bT}}}\widetilde L_d(\bU,\bV),\qquad
 \max_{\bV\in\calD_{\widetilde{\bT}}}\widetilde L_d(\widetilde{\bU},\bV),\qquad
 \widetilde L_d(\widetilde{\bU},\widetilde{\bV})
\]
differs from $\phi(\bG,\bH)$ by at most $\varepsilon$. For $\varepsilon=0$ the four extrema in \eqref{eq:ao} are attained at $\widetilde{\bS}$, $\widetilde{\bT}$, $\widetilde{\bU}$ and $\widetilde{\bV}$, and $(\widetilde{\bU},\widetilde{\bV})$ is a solution of the AO.

\begin{theorem}[Expected solution statistics]\label{th:statistics}
\resultmark{3}{Theorem \thetheorem. Expected solution statistics}
Suppose Assumption~\ref{as:main} holds with $\psi_d+t\,d\,g_d$ in place of $\psi_d$ for each fixed $|t|<t_0$, and $|g_d|\le c_g$ on $\calC_d\times\calD_d$, where $t_0,c_g>0$ do not depend on $d$. Let $\widehat{\bU}_d$ be any primal minimizer and $\widehat{\bV}_d$ any dual maximizer of \eqref{eq:po}, so almost surely
\[
 L_d(\widehat{\bU}_d,\bV)\le \Phi(\bA)\le L_d(\bU,\widehat{\bV}_d)
 \qquad (\bU\in \calC_d,\ \bV\in \calD_d).
\]
Let $(\widetilde{\bU}_d,\widetilde{\bV}_d)$ be any solution of the AO \eqref{eq:ao}, and assume that
\begin{equation}\label{eq:aostable}
 \lim_{\varepsilon\downarrow0}\,\limsup_{d\to\infty}\,\bbE\sup\bigl\{|g_d(\bU,\bV)-g_d(\widetilde{\bU}_d,\widetilde{\bV}_d)|:(\bU,\bV)\text{ solves \eqref{eq:ao} up to }\varepsilon\bigr\}=0 .
\end{equation}
\begin{enumerate}[label=(\alph*),itemsep=3pt,parsep=0pt,topsep=3pt]
\item \emph{A function of $\bU$ or of $\bV$.} If $g_d$ depends only on $\bU$ or only on $\bV$, then
\begin{equation}\label{eq:statistic}
 \lim_{d\to\infty}\bigl\{\bbE\,g_d(\widehat{\bU}_d,\widehat{\bV}_d)-\bbE\,g_d(\widetilde{\bU}_d,\widetilde{\bV}_d)\bigr\}=0.
\end{equation}
\item \emph{A function of $\bS(\bU)$.} If $g_d(\bU,\bV)=b_d(\bS(\bU))$ and $\widehat{\bS}_d$ is any optimal outer root of \eqref{eq:ao}, then
\begin{equation}\label{eq:gram-statistic}
 \lim_{d\to\infty}\bigl\{\bbE\,b_d(\bS(\widehat{\bU}_d))-\bbE\,b_d(\widehat{\bS}_d)\bigr\}=0.
\end{equation}
\item \emph{A function of $\bU$ and $\bV$.} If $g_d$ depends on both $\bU$ and $\bV$, then \eqref{eq:statistic} holds if there are constants $\gamma>0$ and $M\ge0$ independent of $d$ such that, almost surely for every $\bV\in \calD_d$, with $r=\norm{\bV-\widehat{\bV}_d}_{\F}/\sqrt d$,
\begin{equation}\label{eq:joint-condition}
 \begin{aligned}
 L_d(\widehat{\bU}_d,\bV)&\le \Phi(\bA)-\tfrac{\gamma}{2}r^2,\\
 |g_d(\widehat{\bU}_d,\bV)-g_d(\widehat{\bU}_d,\widehat{\bV}_d)|&\le Mr .
 \end{aligned}
\end{equation}
\end{enumerate}
\end{theorem}
\noindent
If $g_d$ depends only on $\bU$, then only $\widehat{\bU}_d$ and $\widetilde{\bU}_d$ are needed, and similarly for $\bV$. The solutions need not be unique. The assumption \eqref{eq:aostable} says that $g_d$ has nearly the same value at all approximate solutions of the AO. For a function of $\bS(\bU)$, only the first of the four numbers matters here. The assumption is needed because the AO chooses $\bU$ after $\bT$. For example, if the maximum over $\bT$ is attained at $\bT=0$, then $\bH$ does not enter the minimization over $\bU$, and the AO can have solutions $\widetilde{\bU}_d$ that are far from all solutions $\widehat{\bU}_d$ of the PO. Appendix~\ref{app:statistics} proves Theorem~\ref{th:statistics}.

\begin{remark}[The limit from the optimal values]\label{rem:tzero}
Let $\phi(\bG,\bH;t)$ be the AO \eqref{eq:ao} with $\psi_d+t\,d\,g_d$ in place of $\psi_d$. Suppose that $f(t):=\lim_{d\to\infty}\bbE\,\phi(\bG,\bH;t)$ exists for $|t|<t_0$ and is differentiable at zero. Then \eqref{eq:aostable} is not needed, and $\bbE\,g_d(\widehat{\bU}_d,\widehat{\bV}_d)\to f'(0)$ in (a), (b) and (c). In (b) also $\bbE\,b_d(\widehat{\bS}_d)\to f'(0)$ (Appendix~\ref{app:statistics}). To compute $f'(0)$, it is enough to solve the limiting AO at $t=0$. Suppose that $f(t)$ is the value of a min--max problem over compact sets, and that its objective and the derivative of the objective with respect to $t$ are continuous. If this problem has a unique solution at $t=0$, then, as in Danskin's theorem \citep{danskin}, $f$ is differentiable at zero, and $f'(0)$ is the derivative of the objective with respect to $t$ at this solution. This is the value of the test function at the solution of the limiting AO. The term $t\,d\,g_d$ is still needed in the proof, because Theorem~\ref{th:main} compares only the optimal values.
\end{remark}

\section{Applications}\label{sec:examples}
We work through two examples to demonstrate the utility of the min--max--min--max formulation of the AO. In the first example, the regularizer couples the columns of $\bU$. In the second example, the regularizer splits over the columns, and a test function couples them.

\subsection{Least squares with the multivariate group LASSO}\label{sec:group}
Let $\bW_*\in\bbR^{d\times k}$ be an unknown matrix. We observe
\[
 \bY=\bX\bW_*+\bZ ,
\]
where $\bX\in\bbR^{n\times d}$ has independent $\calN(0,1/d)$ entries, and the noise $\bZ\in\bbR^{n\times k}$ is independent of $\bX$ and has independent $\calN(0,\sigma^2)$ entries with $\sigma>0$. We estimate $\bW_*$ by least squares with the multivariate group LASSO \citep{obozinski},
\begin{equation}\label{eq:grouplasso}
 \min_{\bW\in\bbR^{d\times k}}\Bigl\{\tfrac12\norm{\bY-\bX\bW}_{\F}^2+\tau\sum_{j=1}^d\norm{\bw_j}_2\Bigr\},\qquad\tau>0,
\end{equation}
where $\bw_1^\top,\dots,\bw_d^\top$ are the rows of $\bW$. The regularizer sets entire rows of $\bW$ to zero. We compute the limits of the minimum in \eqref{eq:grouplasso} and of the mean squared error $\frac1d\norm{\widehat{\bW}-\bW_*}_{\F}^2$ of a minimizer $\widehat{\bW}$.

This problem is not directly analyzable using the vector CGMT. The square is a sum over the columns of $\bW$, but the regularizer couples the columns in every row of $\bW$. So the regularizer prevents us from splitting the optimization into $k$ vector problems. Theorem~\ref{th:main} does not need such a splitting.

\paragraph{The PO.}
We put $\bA=\bX$ and $\bU=\bW-\bW_*$. Then $\bY-\bX\bW=\bZ-\bA\bU$, and \eqref{eq:grouplasso} becomes
\[
 \min_{\bU\in\bbR^{d\times k}}\Bigl\{\tfrac12\norm{\bA\bU-\bZ}_{\F}^2+\tau\sum_{j=1}^d\norm{\bw_{*j}+\bu_j}_2\Bigr\},
\]
where $\bw_{*1}^\top,\dots,\bw_{*d}^\top$ and $\bu_1^\top,\dots,\bu_d^\top$ are the rows of $\bW_*$ and $\bU$. The square is a maximum over $\bV\in\bbR^{n\times k}$,
\[
 \tfrac12\norm{\bA\bU-\bZ}_{\F}^2=\max_{\bV}\bigl\{\tr(\bV^\top\bA\bU)-\tr(\bV^\top\bZ)-\tfrac12\norm{\bV}_{\F}^2\bigr\},
\]
which is attained at $\bV=\bA\bU-\bZ$. This leads to the PO
\begin{equation}\label{eq:mix}
 \Phi(\bA)=\frac1d\min_{\bU\in\calC_d}\max_{\bV\in\calD_d}
 \Bigl\{\tr(\bV^\top\bA\bU)-\tr(\bV^\top\bZ)-\tfrac12\norm{\bV}_{\F}^2+\tau\sum_{j=1}^d\norm{\bw_{*j}+\bu_j}_2\Bigr\}.
\end{equation}
It is \eqref{eq:po} for one block with $\bSigma_1=\bI_d$, and we omit the block index. Since $\bZ$ is independent of $\bA$, we can apply Theorem~\ref{th:main} for fixed $\bZ$. We take $\calC_d$ and $\calD_d$ to be the balls
\begin{equation}\label{eq:design}
 \calC_d=\bigl\{\bU\in\bbR^{d\times k}:\norm{\bU}_{\F}\le c_U\sqrt d\bigr\},\qquad
 \calD_d=\bigl\{\bV\in\bbR^{n\times k}:\norm{\bV}_{\F}\le c_V\sqrt d\bigr\}.
\end{equation}
Then Assumption~\ref{as:main} holds. We assume that $n/d\to\alpha\in(0,\infty)$, and that there is a random vector $\bw_*\in\bbR^k$ with $\frac1d\sum_{j=1}^df(\bw_{*j})\to\bbE f(\bw_*)$ for every continuous $f:\bbR^k\to\bbR$ of at most quadratic growth. The numbers $c_U$ and $c_V$ do not depend on $d$ and are large enough. Then the constraints play no role. With probability tending to one, $\widehat{\bW}-\bW_*\in\calC_d$ for every minimizer $\widehat{\bW}$ of \eqref{eq:grouplasso}, and $d\,\Phi(\bA)$ is the minimum in \eqref{eq:grouplasso} (Appendix~\ref{app:mse}).

\subsubsection{Reduction of the auxiliary optimization}\label{sec:reduction}
For the PO \eqref{eq:mix}, the AO \eqref{eq:ao} is
\begin{equation}\label{eq:aomix}
\begin{aligned}
 \phi(\bG,\bH)=\frac1d\min_{\bS\in\calS_{\calC}}\max_{\bT\in\calT_{\calD}}
  \min_{\bU\in \calC_{\bS}}\max_{\bV\in \calD_{\bT}}
 \Bigl\{&\tr(\bS\bG^\top\bV)-\tr(\bT\bH^\top\bU)-\tr(\bV^\top\bZ)\\
 &-\tfrac12\norm{\bV}_{\F}^2+\tau\sum_{j=1}^d\norm{\bw_{*j}+\bu_j}_2\Bigr\},
\end{aligned}
\end{equation}
where $\bS(\bU)=(\frac nd\bU^\top\bU)^{1/2}$ and $\bT(\bV)=(\bV^\top\bV)^{1/2}$. We first write out the constraint sets. Then we solve the maximization over $\bV$ and simplify the minimization over $\bU$.

\paragraph{The constraint sets.}
We have $\norm{\bS(\bU)}_{\F}=\sqrt{n/d}\,\norm{\bU}_{\F}$ and $\norm{\bT(\bV)}_{\F}=\norm{\bV}_{\F}$. So for the balls \eqref{eq:design} the sets in \eqref{eq:sets} are
\[
\begin{aligned}
 \calS_{\calC}&=\{\bS\in\bbR^{k\times k}:\bS\succeq0,\ \norm{\bS}_{\F}\le c_U\sqrt n\},&\qquad
 \calC_{\bS}&=\{\bU\in\bbR^{d\times k}:\bU^\top\bU=\tfrac dn\bS^2\},\\
 \calT_{\calD}&=\{\bT\in\bbR^{k\times k}:\bT\succeq0,\ \norm{\bT}_{\F}\le c_V\sqrt d\},&
 \calD_{\bT}&=\{\bV\in\bbR^{n\times k}:\bV^\top\bV=\bT^2\}.
\end{aligned}
\]

\paragraph{Maximization over $\bV$.}
The terms with $\bV$ in \eqref{eq:aomix} are $\tr(\bV^\top(\bG\bS-\bZ))-\frac12\norm{\bV}_{\F}^2$. Every $\bV\in\calD_{\bT}$ satisfies $\norm{\bV}_{\F}=\norm{\bT}_{\F}$ and has the form $\bV=\bE\bT$ with $\bE\in\bbR^{n\times k}$ and $\bE^\top\bE=\bI_k$. The maximum of $\tr(\bE^\top(\bG\bS-\bZ)\bT)$ over these $\bE$ is $\norm{(\bG\bS-\bZ)\bT}_{\nuc}$. Hence
\begin{equation}\label{eq:afterV}
\begin{aligned}
 \phi(\bG,\bH)=\frac1d\min_{\bS\in\calS_{\calC}}\max_{\bT\in\calT_{\calD}}
 \Bigl\{&\norm{(\bG\bS-\bZ)\bT}_{\nuc}-\tfrac12\norm{\bT}_{\F}^2\\
 &+\min_{\bU^\top\bU=\frac dn\bS^2}\Bigl[\tau\sum_{j=1}^d\norm{\bw_{*j}+\bu_j}_2-\tr(\bT\bH^\top\bU)\Bigr]\Bigr\}.
\end{aligned}
\end{equation}

\paragraph{Minimization over $\bU$.}
Let $\bh_1^\top,\ldots,\bh_d^\top$ be the rows of $\bH\bT$. The objective of the inner minimum is a sum over the rows of $\bU$,
\[
 \tau\sum_{j=1}^d\norm{\bw_{*j}+\bu_j}_2-\tr(\bT\bH^\top\bU)=\sum_{j=1}^d\bigl(\tau\norm{\bw_{*j}+\bu_j}_2-\bh_j^\top\bu_j\bigr),
\]
and only the constraint $\bU^\top\bU=\frac dn\bS^2$ couples the rows. We replace it by the convex constraint $\bU^\top\bU\preceq\frac dn\bS^2$. By Lemma~\ref{lem:relax}(a) in Appendix~\ref{app:checks}, this changes $\phi(\bG,\bH)$ by at most the right side of \eqref{eq:relax}, which is $O(d^{-1/2})$ in mean. The reason is that we can restore the equality by changing $k$ rows of $\bU$. Then we move the relaxed constraint into the objective with the multiplier $\frac12\bGamma$, where $\bGamma\in\bbR^{k\times k}$ and $\bGamma\succeq0$. The Lagrangian is a sum over the rows of $\bU$. By Lemma~\ref{lem:relax}(b),
\begin{equation}\label{eq:innerU}
\begin{aligned}
 &\min_{\bU^\top\bU\preceq\frac dn\bS^2}\Bigl[\tau\sum_{j=1}^d\norm{\bw_{*j}+\bu_j}_2-\tr(\bT\bH^\top\bU)\Bigr]\\
 &\qquad=\sup_{\bGamma\succeq0}\Bigl\{-\frac d{2n}\tr(\bGamma\bS^2)
 +\sum_{j=1}^d\min_{\bu\in\bbR^k}\bigl[\tfrac12\bu^\top\bGamma\bu-\bh_j^\top\bu+\tau\norm{\bw_{*j}+\bu}_2\bigr]\Bigr\}.
\end{aligned}
\end{equation}

\paragraph{The reduced problem.}
Inserting \eqref{eq:innerU} into \eqref{eq:afterV} gives an optimization over three $k\times k$ matrices,
\begin{equation}\label{eq:reduced}
\begin{aligned}
 \phi(\bG,\bH)=\frac1d\min_{\bS\in\calS_{\calC}}\max_{\bT\in\calT_{\calD}}\sup_{\bGamma\succeq0}
 \Bigl\{&\norm{(\bG\bS-\bZ)\bT}_{\nuc}-\tfrac12\norm{\bT}_{\F}^2-\frac d{2n}\tr(\bGamma\bS^2)\\
 &+\sum_{j=1}^d\min_{\bu\in\bbR^k}\bigl[\tfrac12\bu^\top\bGamma\bu-\bh_j^\top\bu+\tau\norm{\bw_{*j}+\bu}_2\bigr]\Bigr\}+O(d^{-1/2}).
\end{aligned}
\end{equation}
Here $O(d^{-1/2})$ is the error of the relaxation. Its mean absolute value is at most $2c_U(\sqrt k\,\tau+kc_V)/\sqrt d$ by \eqref{eq:relax}.

\subsubsection{Deterministic limit}\label{sec:grouplimit}
We write $\bS=\sqrt n\,\bQ^{1/2}$ and $\bT=\sqrt d\,\bR^{1/2}$. Then the rows of $\bH\bT$ are independent $\calN(0,\bR)$ vectors, and $\frac1d(\bG\bS-\bZ)^\top(\bG\bS-\bZ)$ converges to $\alpha(\bQ+\sigma^2\bI_k)$. This gives the limit of \eqref{eq:reduced}.

\begin{corollary}[Optimal value]\label{cor:limit}
\resultmark{3}{Corollary \thecorollary. Optimal value}
As $d\to\infty$, both $\Phi(\bA)$ and $\phi(\bG,\bH)$ converge in $L^1$ to
\begin{equation}\label{eq:limit}
\begin{aligned}
 \min_{\bQ}\max_{\bR}\sup_{\bGamma}
 \Bigl\{&\sqrt\alpha\,\norm{(\bQ+\sigma^2\bI_k)^{1/2}\bR^{1/2}}_{\nuc}-\tfrac12\tr(\bR)-\tfrac12\tr(\bGamma\bQ)\\
 &+\bbE\min_{\bu\in\bbR^k}\bigl[\tfrac12\bu^\top\bGamma\bu-\bh^\top\bu+\tau\norm{\bw_*+\bu}_2\bigr]\Bigr\},
\end{aligned}
\end{equation}
where $\bh\sim\calN(0,\bR)$ is independent of $\bw_*$, and $\bQ,\bR,\bGamma$ range over the positive semidefinite $k\times k$ matrices with $\tr(\bQ)\le c_U^2$ and $\tr(\bR)\le c_V^2$.
\end{corollary}
\noindent
Appendix~\ref{app:checks} gives the proof. The inner minimum in \eqref{eq:limit} is a weighted Moreau envelope of the $\ell_2$ norm. For $\bGamma\succ0$ we can complete the square,
\[
\begin{aligned}
 &\min_{\bu\in\bbR^k}\bigl[\tfrac12\bu^\top\bGamma\bu-\bh^\top\bu+\tau\norm{\bw_*+\bu}_2\bigr]\\
 &\qquad=\min_{\bw\in\bbR^k}\bigl[\tfrac12(\bw-\bw_*-\bGamma^{-1}\bh)^\top\bGamma(\bw-\bw_*-\bGamma^{-1}\bh)+\tau\norm{\bw}_2\bigr]-\tfrac12\bh^\top\bGamma^{-1}\bh .
\end{aligned}
\]

\subsubsection{Mean squared error}\label{sec:mse}
For $\bU=\widehat{\bW}-\bW_*$ we have $\frac1d\norm{\widehat{\bW}-\bW_*}_{\F}^2=\frac1n\norm{\bS(\bU)}_{\F}^2$. This is a function of $\bS(\bU)$ as in Theorem~\ref{th:statistics}(b), and its value at the solution of \eqref{eq:limit} is $\tr(\bQ)$. To compute $\bQ$, we write out the first-order conditions of \eqref{eq:limit}. Let $\bu$ be the minimizer in \eqref{eq:limit}, and put $\widehat{\bw}=\bw_*+\bu$ and $\bxi=\bGamma^{-1}\bh$. The conditions give $\bR=\frac1\alpha\bGamma(\bQ+\sigma^2\bI_k)\bGamma$ and
\begin{equation}\label{eq:groupsystem}
\begin{gathered}
 \widehat{\bw}=\operatorname*{arg\,min}_{\bw\in\bbR^k}\Bigl\{\tfrac12(\bw-\bw_*-\bxi)^\top\bGamma(\bw-\bw_*-\bxi)+\tau\norm{\bw}_2\Bigr\},\\
 \bxi\sim\calN\Bigl(0,\frac1\alpha(\bQ+\sigma^2\bI_k)\Bigr),\qquad
 \bQ=\bbE\bigl[(\widehat{\bw}-\bw_*)(\widehat{\bw}-\bw_*)^\top\bigr],\qquad
 \bGamma=\alpha\bI_k-\bbE\Bigl[\frac{\partial\widehat{\bw}}{\partial\bxi}\Bigr],
\end{gathered}
\end{equation}
where $\bxi$ is independent of $\bw_*$. The numbers $\tau,\alpha,\sigma^2$ and the law of $\bw_*$ are known. The unknowns are the matrices $\bQ,\bGamma\in\bbR^{k\times k}$. They determine the law of $\bxi$ and the function $\widehat{\bw}$ of $(\bw_*,\bxi)$, so \eqref{eq:groupsystem} is a system of equations for $\bQ$ and $\bGamma$.

\begin{corollary}[Mean squared error]\label{cor:mse}
\resultmark{3}{Corollary \thecorollary. Mean squared error}
Let $n/d\to\alpha\in(0,\infty)$, and let the rows of $\bW_*$ satisfy the assumption above.
\begin{enumerate}[label=(\alph*),itemsep=3pt,parsep=0pt,topsep=3pt]
\item The system \eqref{eq:groupsystem} has exactly one solution $(\bQ,\bGamma)$ with $\bGamma\succ0$. This $\bQ$ is the only minimizer in \eqref{eq:limit}, and \eqref{eq:limit} is equal to $\frac12\tr(\bR)+\tau\,\bbE\norm{\widehat{\bw}}_2$ with $\bR=\frac1\alpha\bGamma(\bQ+\sigma^2\bI_k)\bGamma$.
\item For every minimizer $\widehat{\bW}$ of \eqref{eq:grouplasso}, $\frac1d(\widehat{\bW}-\bW_*)^\top(\widehat{\bW}-\bW_*)$ converges to $\bQ$ in probability. In particular
\[
 \frac1d\norm{\widehat{\bW}-\bW_*}_{\F}^2\longrightarrow\tr(\bQ)=\bbE\norm{\widehat{\bw}-\bw_*}_2^2\qquad\text{in probability}.
\]
\end{enumerate}
\end{corollary}
\noindent
So the mean squared error is that of the estimator $\widehat{\bw}$ of one row $\bw_*$ from the observation $\bw_*+\bxi$ with Gaussian noise $\bxi$. The minimization over $\bw$ reduces to a scalar equation. Let $\bx=\bGamma(\bw_*+\bxi)$. If $\norm{\bx}_2\le\tau$, then $\widehat{\bw}=0$. Otherwise $\widehat{\bw}=r(r\bGamma+\tau\bI_k)^{-1}\bx$, where $r>0$ is the only solution of $\norm{(r\bGamma+\tau\bI_k)^{-1}\bx}_2=1$. If $\bGamma=\gamma\bI_k$, then $\widehat{\bw}=\max\{1-\tau/(\gamma\norm{\bw_*+\bxi}_2),0\}(\bw_*+\bxi)$. This is the case if the law of $\bw_*$ does not change under permutations of its entries and under sign changes of single entries, because then $\bQ$ and $\bGamma$ are multiples of $\bI_k$ by the uniqueness in (a). For $k=1$, \eqref{eq:groupsystem} is the system of \citet{lassorisk} for the LASSO, up to scaling.

Appendix~\ref{app:checks} proves Corollary~\ref{cor:mse}. For part (b), Theorem~\ref{th:statistics}(b) does not apply directly. The test function is $\frac1d\norm{\bU}_{\F}^2$, and $\psi_d(\bU,\bV)+t\norm{\bU}_{\F}^2$ is not convex in $\bU$ for $t<0$. We first add $\frac\lambda2\norm{\bU}_{\F}^2$ with $\lambda>0$ to the objective. Then Theorem~\ref{th:statistics}(b) applies, and we show that the minimizers change little if $\lambda$ is small.

For the regularizer we use Remark~\ref{rem:tzero}. Let the test function $g_d$ be $\frac1d$ times the sum of the norms in \eqref{eq:mix}. Then $\psi_d+t\,d\,g_d$ is $\psi_d$ with $\tau+t$ in place of $\tau$. So $f(t)$ is \eqref{eq:limit} with $\tau+t$ in place of $\tau$, and $f'(0)$ is the derivative of \eqref{eq:limit} with respect to $\tau$, which is $\bbE\norm{\widehat{\bw}}_2$. Hence the rows $\widehat{\bu}_1^\top,\dots,\widehat{\bu}_d^\top$ of a minimizer $\widehat{\bU}_d$ in \eqref{eq:mix} satisfy
\[
 \lim_{d\to\infty}\bbE\,\frac1d\sum_{j=1}^d\norm{\bw_{*j}+\widehat{\bu}_j}_2=\bbE\norm{\widehat{\bw}}_2 .
\]

\subsection{Multiclass classification for a Gaussian mixture model}\label{sec:gmm}
We consider a setting similar to that of \citet{multiclass} and \citet{onebitmulti}. There are $k$ classes with the means $\bmu_1,\dots,\bmu_k\in\bbR^d$, and a sample of class $\ell$ has the law $\calN(\bmu_\ell,\bI_d)$. The rows of $\bX\in\bbR^{n\times d}$ are $n$ independent training samples. The first $n_1$ of them belong to class $1$, the next $n_2$ to class $2$, and so on, with $\sum_{\ell=1}^kn_\ell=n$. The matrix $\bY\in\{0,1\}^{n\times k}$ contains the one-hot labels, so $\bY_{i\ell}=1$ if and only if the $i$-th sample belongs to class $\ell$. With $\bM=[\bmu_1\ \cdots\ \bmu_k]\in\bbR^{d\times k}$ we have
\[
 \bX=\bY\bM^\top+\sqrt d\,\bA ,
\]
where the entries of $\bA$ are independent $\calN(0,1/d)$ variables. We train a linear classifier $\bW=[\bw_1\ \cdots\ \bw_k]$ by least squares, and the regularizer is the sum of the $\ell_1$ norms of the columns,
\begin{equation}\label{eq:gmmtrain}
 \min_{\bW\in\bbR^{d\times k}}\Bigl\{\tfrac12\bigl\|\tfrac1{\sqrt d}\bX\bW-\bY\bigr\|_{\F}^2+\tau\sum_{\ell=1}^k\norm{\bw_\ell}_1\Bigr\},\qquad\tau>0 .
\end{equation}
A new sample $\bx\in\bbR^d$ is assigned to the class $\ell$ with the largest value of $\bw_\ell^\top\bx$.

\paragraph{The classification error.}
A new sample $\bx$ of class $\ell$ is assigned to class $\ell$ if $\bx^\top(\bw_\ell-\bw_j)>0$ for all $j\ne\ell$. These $k-1$ variables are jointly Gaussian with the means $\bmu_\ell^\top(\bw_\ell-\bw_j)$ and the covariances $(\bw_\ell-\bw_i)^\top(\bw_\ell-\bw_j)$. So the probability that $\bx$ is assigned to a wrong class is \citep{multiclass}
\begin{equation}\label{eq:gmmerror}
 1-\bbP\bigl(\bD_\ell^{1/2}\bg>\mathbf{a}_\ell\bigr),\qquad\bg\sim\calN(0,\bI_{k-1}),
\end{equation}
where the inequality holds for all entries, and $\bD_\ell\in\bbR^{(k-1)\times(k-1)}$ and $\mathbf{a}_\ell\in\bbR^{k-1}$ have the entries
\[
 (\bD_\ell)_{ij}=(\bw_\ell-\bw_i)^\top(\bw_\ell-\bw_j),\qquad(\mathbf{a}_\ell)_j=\bmu_\ell^\top(\bw_j-\bw_\ell),\qquad i,j\in\{1,\dots,k\}\setminus\{\ell\}.
\]
Let $\widehat{\bW}=[\widehat{\bw}_1\ \cdots\ \widehat{\bw}_k]$ be a minimizer of \eqref{eq:gmmtrain}. The probability \eqref{eq:gmmerror} does not change if we replace $\bD_\ell$ and $\mathbf{a}_\ell$ by $\frac1d\bD_\ell$ and $\frac1{\sqrt d}\mathbf{a}_\ell$. We can compute the limits of these two separately. If the diagonal entries of the limit of $\frac1d\bD_\ell$ are positive, then \eqref{eq:gmmerror} converges by continuity. Hence we need the limits of $\frac1{\sqrt d}\bmu_\ell^\top\widehat{\bw}_j$ and $\frac1d\widehat{\bw}_i^\top\widehat{\bw}_j$ for all $i,j,\ell$.

\paragraph{The test functions.}
The problem \eqref{eq:gmmtrain} splits into $k$ problems, one for each column of $\bW$. The vector CGMT applies to each of them and gives the limits of $\frac1{\sqrt d}\bmu_\ell^\top\widehat{\bw}_j$ and $\frac1d\norm{\widehat{\bw}_j}_2^2$. It does not give the limit of $\frac1d\widehat{\bw}_i^\top\widehat{\bw}_j$ for $i\ne j$, because both columns depend on the same matrix $\bA$. For least squares without a regularizer, \citet{multiclass} use that $\widehat{\bw}_i+\widehat{\bw}_j$ solves the problem for the sum of the $i$-th and the $j$-th column of $\bY$. This does not hold with the $\ell_1$ norm. \citet{onebitmulti} analyze the $\ell_1$ norm in the limit $\tau\to\infty$. For a class of convex losses and regularizers, \citet{loureiro} obtained the asymptotic error with AMP, under the assumption that their fixed-point equations have a unique solution. We use Theorem~\ref{th:main}, and obtain the limits of all products from the optimal value. For this, we add two functions of $\bW\in\bbR^{d\times k}$ to the objective, a linear one with the parameter $t_1\in\bbR$ and a quadratic one with the parameter $t_2\ge0$,
\[
 \frac1{\sqrt d}\bmu_\ell^\top\bw_j\qquad\text{and}\qquad\frac1{2d}\norm{\bw_i\pm\bw_j}_2^2,\qquad\text{where }i\ne j\text{ and the sign is fixed}.
\]
The quadratic function couples the columns $i$ and $j$, so the problem does not split for $t_2>0$.

\paragraph{The PO.}
We have $\frac1{\sqrt d}\bX\bW-\bY=\bA\bW-\bY(\bI_k-\frac1{\sqrt d}\bM^\top\bW)$. As in Section~\ref{sec:group}, we write the square in \eqref{eq:gmmtrain} as a maximum over $\bV$. With the two test functions and the balls $\calC_d$ and $\calD_d$ in \eqref{eq:design}, the PO is
\begin{equation}\label{eq:gmmpo}
\begin{aligned}
 \Phi(\bA;t_1,t_2)=\frac1d\min_{\bW\in\calC_d}\max_{\bV\in\calD_d}
 \Bigl\{&\tr(\bV^\top\bA\bW)-\tr\bigl(\bV^\top\bY(\bI_k-\tfrac1{\sqrt d}\bM^\top\bW)\bigr)-\tfrac12\norm{\bV}_{\F}^2\\
 &+\tau\sum_{r=1}^k\norm{\bw_r}_1+t_1\sqrt d\,\bmu_\ell^\top\bw_j+\frac{t_2}2\norm{\bw_i\pm\bw_j}_2^2\Bigr\}.
\end{aligned}
\end{equation}
This is \eqref{eq:po} with $\bW$ in place of $\bU$, for one block with $\bSigma_1=\bI_d$. The second trace and the linear test function are linear in $\bW$, and the quadratic test function is convex. So Assumption~\ref{as:main} holds for all $t_1\in\bbR$ and $t_2\ge0$. If $c_U$ is large enough, then with probability tending to one all minimizers of \eqref{eq:gmmtrain} belong to $\calC_d$ (Appendix~\ref{app:gmm}). If the samples of class $\ell$ have the covariance matrix $\bSigma_\ell$, then the classes are the blocks in \eqref{eq:po}.

\paragraph{The AO.}
The AO \eqref{eq:ao} for this PO is
\[
\begin{aligned}
 &\phi(\bG,\bH;t_1,t_2)=\frac1d\min_{\bS\in\calS_{\calC}}\max_{\bT\in\calT_{\calD}}\min_{\bW\in\calC_{\bS}}\max_{\bV\in\calD_{\bT}}
 \Bigl\{\tr(\bS\bG^\top\bV)-\tr(\bT\bH^\top\bW)-\tr\bigl(\bV^\top\bY(\bI_k-\tfrac1{\sqrt d}\bM^\top\bW)\bigr)\\
 &\hspace{9.5em}-\tfrac12\norm{\bV}_{\F}^2+\tau\sum_{r=1}^k\norm{\bw_r}_1+t_1\sqrt d\,\bmu_\ell^\top\bw_j+\frac{t_2}2\norm{\bw_i\pm\bw_j}_2^2\Bigr\}.
\end{aligned}
\]
The maximum over $\bV$ is computed as in \eqref{eq:afterV}, with $\bY(\bI_k-\frac1{\sqrt d}\bM^\top\bW)$ in place of $\bZ$. Every $\bW\in\calC_{\bS}$ satisfies $\bW^\top\bW=\frac dn\bS^2$. So the quadratic test function depends only on $\bS$, and the linear one stays in the minimization over $\bW$. Hence
\begin{equation}\label{eq:gmmao}
\begin{aligned}
 \phi(\bG,\bH;t_1,t_2)={}&\frac1d\min_{\bS\in\calS_{\calC}}\max_{\bT\in\calT_{\calD}}
 \Bigl\{\frac{dt_2}{2n}\norm{\bS(\be_i\pm\be_j)}_2^2-\tfrac12\norm{\bT}_{\F}^2\\
 &+\min_{\bW^\top\bW=\frac dn\bS^2}\Bigl[\tau\sum_{r=1}^k\norm{\bw_r}_1+t_1\sqrt d\,\bmu_\ell^\top\bw_j-\tr(\bT\bH^\top\bW)\\
 &\hspace{7.2em}+\bigl\|\bigl(\bG\bS-\bY(\bI_k-\tfrac1{\sqrt d}\bM^\top\bW)\bigr)\bT\bigr\|_{\nuc}\Bigr]\Bigr\}.
\end{aligned}
\end{equation}

\paragraph{The limit.}
Let $\rowm_1^\top,\dots,\rowm_d^\top$ be the rows of $\sqrt d\,\bM$ and let $\bomega_1^\top,\dots,\bomega_d^\top$ be the rows of $\bW$. Then
\[
 \frac1{\sqrt d}\bM^\top\bW=\frac1d\sum_{i=1}^d\rowm_i\bomega_i^\top,\qquad\frac1d\bW^\top\bW=\frac1d\sum_{i=1}^d\bomega_i\bomega_i^\top .
\]
Let the empirical distribution of $\rowm_1,\dots,\rowm_d$ converge to the law of a random vector $\rowm\in\bbR^k$. We replace the averages over the rows by expectations. So for a random vector $\bomega\in\bbR^k$, the matrices $\bbE[\rowm\bomega^\top]$ and $\bbE[\bomega\bomega^\top]$ take the places of $\frac1{\sqrt d}\bM^\top\bW$ and $\frac1d\bW^\top\bW$. As in Section~\ref{sec:grouplimit} we write $\bS=\sqrt n\,\bQ^{1/2}$ and $\bT=\sqrt d\,\bR^{1/2}$, and the rows of $\bH\bT$ are independent $\calN(0,\bR)$ vectors. Let $n/d\to\alpha$ and $n_\ell/n\to\pi_\ell$, and let $\bPi=\diag(\pi_1,\dots,\pi_k)$. We have $\bG^\top\bG\to\bI_k$, $\frac{\sqrt n}d\bG^\top\bY\to0$ and $\frac1d\bY^\top\bY\to\alpha\bPi$. Then the AO \eqref{eq:gmmao} becomes
\begin{equation}\label{eq:gmmlimit}
\begin{gathered}
\begin{aligned}
 \min_{\bQ}\max_{\bR}\min_{\bbE[\bomega\bomega^\top]=\bQ}
 \Bigl\{&\norm{\bC^{1/2}\bR^{1/2}}_{\nuc}-\tfrac12\tr(\bR)+\bbE\bigl[\tau\norm{\bomega}_1-\bh^\top\bomega\bigr]\\
 &+t_1\,\bbE[m_\ell\omega_j]+\frac{t_2}2\,\bbE(\omega_i\pm\omega_j)^2\Bigr\},
\end{aligned}\\
 \text{where}\quad\bC=\alpha\bigl(\bbE[\bomega\bomega^\top]+(\bI_k-\bbE[\rowm\bomega^\top])^\top\bPi(\bI_k-\bbE[\rowm\bomega^\top])\bigr).
\end{gathered}
\end{equation}
Here $\bh\sim\calN(0,\bR)$ is independent of $\rowm=(m_1,\dots,m_k)^\top$, and the inner minimum is over all random vectors $\bomega=\bomega(\bh,\rowm)\in\bbR^k$ with $\bbE[\bomega\bomega^\top]=\bQ$. At $t_1=t_2=0$, the derivatives of this value with respect to $t_1$ and $t_2$ are $\bbE[m_\ell\omega_j]$ and $\frac12\bbE(\omega_i\pm\omega_j)^2$ for the optimal $\bomega$. So we need the optimal $\bomega$ at $t_1=t_2=0$.

The first-order conditions of \eqref{eq:gmmlimit} at $t_1=t_2=0$ have a solution with $\bR=\bK\bC\bK$, where $\bK=\diag(\kappa_1,\dots,\kappa_k)$ is positive definite. For such an $\bR$, the derivatives of $\norm{\bC^{1/2}\bR^{1/2}}_{\nuc}$ with respect to $\bC$ and $\bR$ are $\frac12\bK$ and $\frac12\bK^{-1}$. The condition in $\bQ$ gives the multiplier $\frac12\alpha\bK$ for the constraint $\bbE[\bomega\bomega^\top]=\bQ$. The conditions in $\bomega$ and $\bR$ are then
\[
 \bh+\alpha\bK(\bI_k-\bbE[\rowm\bomega^\top])^\top\bPi\,\rowm-\alpha\bK\bomega\in\tau\,\partial\norm{\bomega}_1,\qquad
 \bbE\Bigl[\frac{\partial\omega_j}{\partial h_j}\Bigr]=\frac1{\kappa_j}-1,\quad j=1,\dots,k .
\]
Since $\bK$ is diagonal, the first condition holds for each entry of $\bomega$ separately, and it is solved by the soft-thresholding function $\ST_x(y)=\operatorname{sign}(y)\max\{|y|-x,0\}$. The derivative $\partial\omega_j/\partial h_j$ is $1/(\alpha\kappa_j)$ if $\omega_j\ne0$ and zero otherwise. With $\bxi=\frac1\alpha\bK^{-1}\bh$ we obtain the system
\begin{equation}\label{eq:gmmsystem}
\begin{aligned}
 \omega_j&=\ST_{\tau/(\alpha\kappa_j)}\Bigl(\xi_j+(\be_j-\bbE[\rowm\omega_j])^\top\bPi\,\rowm\Bigr),\qquad
 \kappa_j=1-\frac1\alpha\,\bbP(\omega_j\ne0),\\
 \bbE[\xi_i\xi_j]&=\frac1\alpha\Bigl(\bbE[\omega_i\omega_j]+(\be_i-\bbE[\rowm\omega_i])^\top\bPi(\be_j-\bbE[\rowm\omega_j])\Bigr),\qquad i,j=1,\dots,k,
\end{aligned}
\end{equation}
where $\bxi=(\xi_1,\dots,\xi_k)^\top$ is Gaussian with mean zero and independent of $\rowm$. The numbers $\tau$ and $\alpha$, the matrix $\bPi$ and the law of $\rowm$ are known. The unknowns are
\[
 \kappa_1,\dots,\kappa_k\in\bbR,\qquad \bbE[\bxi\bxi^\top]\in\bbR^{k\times k},\qquad \bbE[\rowm\bomega^\top]=\bigl[\bbE[\rowm\omega_1]\ \cdots\ \bbE[\rowm\omega_k]\bigr]\in\bbR^{k\times k}.
\]
They determine the law of $(\bxi,\rowm)$, and by the first equation they determine $\bomega=(\omega_1,\dots,\omega_k)^\top$ as a function of $(\bxi,\rowm)$. So the first equation gives $k^2$ equations for $\bbE[\rowm\bomega^\top]$, the second one gives $k$ equations for $\kappa_1,\dots,\kappa_k$, and the third one gives $k(k+1)/2$ equations for the symmetric matrix $\bbE[\bxi\bxi^\top]$.

\begin{corollary}[Multiclass classification]\label{cor:gmm}
\resultmark{3}{Corollary \thecorollary. Multiclass classification}
Let $n/d\to\alpha\in(0,\infty)$ and $n_\ell/n\to\pi_\ell>0$ for $\ell=1,\dots,k$. Assume that $\frac1d\sum_{i=1}^df(\rowm_i)\to\bbE f(\rowm)$ for every continuous $f:\bbR^k\to\bbR$ of at most quadratic growth.
\begin{enumerate}[label=(\alph*),itemsep=3pt,parsep=0pt,topsep=3pt]
\item The system \eqref{eq:gmmsystem} has a solution with $\kappa_1,\dots,\kappa_k>0$. The numbers $\kappa_j$, $\bbE[m_\ell\omega_j]$ and $\bbE[\omega_i\omega_j]$ are the same for all such solutions.
\item For every minimizer $\widehat{\bW}$ of \eqref{eq:gmmtrain} and all $i,j,\ell\in\{1,\dots,k\}$,
\[
 \tfrac1{\sqrt d}\bmu_\ell^\top\widehat{\bw}_j\longrightarrow\bbE[m_\ell\omega_j],\qquad\tfrac1d\widehat{\bw}_i^\top\widehat{\bw}_j\longrightarrow\bbE[\omega_i\omega_j]\qquad\text{in probability}.
\]
The probability \eqref{eq:gmmerror} for $\widehat{\bW}$ converges in probability to $1-\bbP(\bD_\ell^{1/2}\bg>\mathbf{a}_\ell)$ with
\[
 (\bD_\ell)_{ij}=\bbE\bigl[(\omega_\ell-\omega_i)(\omega_\ell-\omega_j)\bigr],\qquad(\mathbf{a}_\ell)_j=\bbE\bigl[m_\ell(\omega_j-\omega_\ell)\bigr],\qquad i,j\in\{1,\dots,k\}\setminus\{\ell\}.
\]
\end{enumerate}
\end{corollary}
\noindent
Appendix~\ref{app:gmm} gives the proof. So one AO determines the limits of all products $\bmu_\ell^\top\widehat{\bw}_j$ and $\widehat{\bw}_i^\top\widehat{\bw}_j$, and with them the classification error. In \eqref{eq:gmmsystem}, the equations for $\omega_j$, $\kappa_j$ and $\bbE[\xi_j^2]$ do not contain the other columns, and they are the equations that the vector CGMT gives for the $j$-th column. For $i\ne j$, the number $\bbE[\omega_i\omega_j]$ solves one scalar equation, because $\omega_i$ and $\omega_j$ depend on $\bbE[\omega_i\omega_j]$ only through $\bbE[\xi_i\xi_j]$.

The test functions enter the proof as in Theorem~\ref{th:statistics}. If $\widehat{\bW}\in\calC_d$, then for all $t_1$ and $t_2$
\[
 \Phi(\bA;t_1,t_2)\le\Phi(\bA;0,0)+\frac{t_1}{\sqrt d}\bmu_\ell^\top\widehat{\bw}_j+\frac{t_2}{2d}\norm{\widehat{\bw}_i\pm\widehat{\bw}_j}_2^2 .
\]
For $t_2=0$ both signs of $t_1$ are allowed. This bounds $\frac1{\sqrt d}\bmu_\ell^\top\widehat{\bw}_j$ from above and from below, as in Theorem~\ref{th:statistics}(a). For $t_1=0$ and $t_2>0$ we get a lower bound for $\frac1d\norm{\widehat{\bw}_i\pm\widehat{\bw}_j}_2^2$. For $t_2<0$ the objective of \eqref{eq:gmmpo} is not convex in $\bW$. So we obtain the limits of $\frac1d\norm{\widehat{\bw}_i}_2^2$ and $\frac1d\norm{\widehat{\bw}_j}_2^2$ from the problems for one column with the test function $\frac1{2d}\norm{\bw_j}_2^2$. For one column \eqref{eq:kone} holds without convexity, and $t_2$ can have both signs. The lower bounds for $\widehat{\bw}_i+\widehat{\bw}_j$ and $\widehat{\bw}_i-\widehat{\bw}_j$ then determine the limit of $\frac1d\widehat{\bw}_i^\top\widehat{\bw}_j$.

If all classes have the same size and the law of $\rowm$ does not change under permutations of the entries of $\rowm$, then by the uniqueness in (a) the numbers $\bbE[m_\ell\omega_\ell]$, $\bbE[m_\ell\omega_j]$, $\bbE[\omega_\ell^2]$ and $\bbE[\omega_\ell\omega_j]$ with $j\ne\ell$ do not depend on $\ell$ and $j$. In this case the limit of the classification error is the same for all classes. With the Gaussian tail function $\mathcal Q(x)=\bbP(\calN(0,1)>x)$ it is
\begin{equation}\label{eq:gmmsym}
 1-\bbE\Bigl[\bigl(1-\mathcal Q(z+\Delta)\bigr)^{k-1}\Bigr],\qquad
 \Delta=\frac{\sqrt2\,\bbE[m_1(\omega_1-\omega_2)]}{(\bbE(\omega_1-\omega_2)^2)^{1/2}},\qquad z\sim\calN(0,1).
\end{equation}

\section{No comparison inequality at finite \texorpdfstring{$n$ for $k\ge2$}{n for k >= 2}}\label{sec:finite}
In this section we consider the PO
\[
 \Phi(\bA)=\frac1d\min_{\bU\in\calC_d}\max_{\bV\in\calD_d}\bigl\{\tr(\bV^\top\bA\bU)+\psi_d(\bU,\bV)\bigr\}
\]
and its AO \eqref{eq:ao}. Let first $k=1$, let $\calC_d$ and $\calD_d$ be compact, and let $\psi_d$ be continuous. With $\bS=\bS(\bu)$ and $\bT=\bT(\bv)$, the objective of the AO is then
\[
 L(\bu,\bv)=\sqrt{n/d}\,\norm{\bu}_2\,\bG^\top\bv-\norm{\bv}_2\,\bH^\top\bu+\psi_d(\bu,\bv).
\]
The inequality of \citet{gordon} in the introduction is for the order $\min_{\bu}\max_{\bv}$. Its term $\gamma\norm{\bu}_2\norm{\bv}_2$ is at most zero with probability $1/2$, so it gives \citep{toh,colt}
\[
 \bbP\bigl(\Phi(\bA)<t\bigr)\le2\,\bbP\Bigl(\frac1d\min_{\bu\in\calC_d}\max_{\bv\in\calD_d}L(\bu,\bv)\le t\Bigr)\qquad\text{for all }n,d\ge1\text{ and }t\in\bbR.
\]
The order in \eqref{eq:ao} is different. The value there is at most the value for the order $\min_{\bu}\max_{\bv}$, because
\[
 d\,\phi(\bG,\bH)=\min_{\bS\in\calS_{\calC}}\max_{\bT\in\calT_{\calD}}\min_{\bu\in\calC_{\bS}}\max_{\bv\in\calD_{\bT}}L(\bu,\bv)
 \le\min_{\bS\in\calS_{\calC}}\min_{\bu\in\calC_{\bS}}\max_{\bT\in\calT_{\calD}}\max_{\bv\in\calD_{\bT}}L(\bu,\bv)
 =\min_{\bu\in\calC_d}\max_{\bv\in\calD_d}L(\bu,\bv).
\]
Hence, for $k=1$,
\begin{equation}\label{eq:kone}
 \bbP\bigl(\Phi(\bA)<t\bigr)\le2\,\bbP\bigl(\phi(\bG,\bH)\le t\bigr)\qquad\text{for all }n,d\ge1\text{ and }t\in\bbR.
\end{equation}
For $k\ge2$ no such inequality holds, with any constant in place of $2$.

\begin{proposition}\label{prop:finite}
\resultmark{2}{Proposition \theproposition. No comparison inequality at finite n}
Let $k\ge2$ and $n,d\ge1$. For every $C>0$ there are nonempty, compact and convex sets $\calC_d\subset\bbR^{d\times k}$ and $\calD_d\subset\bbR^{n\times k}$ with $\norm{\bU}_{\F}\le\sqrt d$ on $\calC_d$ and $\norm{\bV}_{\F}\le\sqrt{2d}$ on $\calD_d$, and a $t>0$, such that the PO
\[
 \Phi(\bA)=\frac1d\min_{\bU\in\calC_d}\max_{\bV\in\calD_d}\tr(\bV^\top\bA\bU)
\]
and its AO $\phi(\bG,\bH)$ in \eqref{eq:ao} satisfy
\[
 \bbP\bigl(\Phi(\bA)<t\bigr)>C\,\bbP\bigl(\phi(\bG,\bH)\le t\bigr).
\]
\end{proposition}
\begin{proof}
It is enough to consider $k=2$. For $k>2$ we add $k-2$ zero columns to all matrices in the two sets. Fix $\bu\in\bbR^d$ with $\norm{\bu}_2=\sqrt d$. For $0<\rho\le1$ let
\[
 \calC_d=\bigl\{[\bu\ \,\bzero]\bigr\},\qquad
 \calD_d=\bigl\{[\bv_1\ \,\bv_2]\in\bbR^{n\times2}:\norm{\bv_1}_2\le\rho\sqrt d,\ \norm{\bv_2}_2\le\sqrt d\bigr\}.
\]
The objective of the PO does not depend on $\bv_2$, and
\[
 \Phi(\bA)=\frac1d\max_{\norm{\bv_1}_2\le\rho\sqrt d}\bv_1^\top\bA\bu=\frac\rho{\sqrt d}\,\norm{\bA\bu}_2 .
\]
Let $\bg_1$ be the first column of $\bG$, and let $\bh_1,\bh_2$ be the columns of $\bH$. For $\bU=[\bu\ \,\bzero]$ the only nonzero entry of $\bS(\bU)$ is $\bS(\bU)_{11}=\sqrt n$. Since $\calC_d$ has one element, only the two maxima remain in the AO. The constraint $\bV\in\calD_{\bT}$ means that $\bV\in\calD_d$ and $\bT=\bT(\bV)=(\bV^\top\bV)^{1/2}$. So
\[
\begin{aligned}
 \phi(\bG,\bH)
 &=\frac1d\max_{\bT\in\calT_{\calD}}\max_{\bV\in\calD_{\bT}}
 \bigl\{\sqrt n\,\bg_1^\top\bv_1-\bT_{11}\,\bh_1^\top\bu-\bT_{12}\,\bh_2^\top\bu\bigr\}\\
 &=\frac1d\max_{\bV\in\calD_d}
 \bigl\{\sqrt n\,\bg_1^\top\bv_1-\bT(\bV)_{11}\,\bh_1^\top\bu-\bT(\bV)_{12}\,\bh_2^\top\bu\bigr\}.
\end{aligned}
\]
Choose $\bv_1=\rho\sqrt d\,\bg_1/\norm{\bg_1}_2$ and $\bv_2=\pm\bv_1/\rho$. Then
\[
 \bV^\top\bV=d\begin{pmatrix}\rho^2&\pm\rho\\ \pm\rho&1\end{pmatrix},\qquad
 \bT(\bV)=(\bV^\top\bV)^{1/2}=\sqrt{\frac d{1+\rho^2}}\begin{pmatrix}\rho^2&\pm\rho\\ \pm\rho&1\end{pmatrix}.
\]
For one of the two signs, $-\bT(\bV)_{12}\,\bh_2^\top\bu=|\bT(\bV)_{12}|\,|\bh_2^\top\bu|$. Hence
\[
 \phi(\bG,\bH)\ge\frac\rho{\sqrt d}\Bigl\{\sqrt n\,\norm{\bg_1}_2+\frac{|\bh_2^\top\bu|-\rho\,\bh_1^\top\bu}{\sqrt{1+\rho^2}}\Bigr\}.
\]
Let $\varepsilon=1/C$ and $t=\rho\varepsilon/\sqrt d$. The vectors $\bA\bu$ and $\sqrt n\,\bg_1$ have the law $\calN(0,\bI_n)$, and $\bh_2^\top\bu$ has the law $\calN(0,1)$ and is independent of $\bg_1$. So $\bbP(\Phi(\bA)<t)=\bbP(\norm{\bA\bu}_2<\varepsilon)$ is positive and does not depend on $\rho$, and
\[
\begin{aligned}
 \limsup_{\rho\downarrow0}\bbP\bigl(\phi(\bG,\bH)\le t\bigr)
 &\le\bbP\bigl(\sqrt n\,\norm{\bg_1}_2+|\bh_2^\top\bu|\le\varepsilon\bigr)
 \le\bbP\bigl(\sqrt n\,\norm{\bg_1}_2\le\varepsilon\bigr)\,\bbP\bigl(|\bh_2^\top\bu|\le\varepsilon\bigr)\\
 &\le\sqrt{\frac2\pi}\,\varepsilon\,\bbP\bigl(\Phi(\bA)<t\bigr)<\frac1C\,\bbP\bigl(\Phi(\bA)<t\bigr).
\end{aligned}
\]
The claim holds for all sufficiently small $\rho$.
\end{proof}

\noindent
The vector $\bv_2$ does not enter the PO, but it changes $\bT(\bV)$. For $k=1$ and one vector $\bu$, the term with $\bH$ is $-\norm{\bv}_2\,\bH^\top\bu$. With probability $1/2$ it is at most zero for all $\bv$, which explains the constant $2$. For $k\ge2$ and almost every $\bH$, a choice of $\bv_2$ makes the term with $\bH$ positive if $\rho$ is small enough. Since $\calC_d$ has one element, the order of the optimization plays no role here, and the example also applies to the order $\min_{\bU}\max_{\bV}$. The inequality in Proposition~\ref{prop:finite} remains true if $\calC_d$ is a sufficiently small ball around $[\bu\ \,\bzero]$, because both values depend continuously on the radius. Exchanging the roles of $\bU$ and $\bV$ gives examples with $\bbP(\Phi(\bA)>t)>C\,\bbP(\phi(\bG,\bH)\ge t)$.

With $C=d$ and $n/d\le\bar\alpha$ we obtain problems that satisfy Assumption~\ref{as:main} and for which the ratio of the two probabilities tends to infinity. So no such inequality holds for large $d$ either. What remains is an inequality with error terms. By \eqref{eq:coupling}, for every $\varepsilon>0$,
\[
 \bbP\bigl(\Phi(\bA)<t\bigr)\le\bbP\bigl(\phi(\bG,\bH)\le t+\varepsilon\bigr)+o(1)\qquad\text{uniformly in }t\in\bbR.
\]
For $k\ge2$, \citet[Proposition~6.4]{boschgordon} gives an example with nonconvex sets in which $\bbE\Phi(\bA)<\bbE\phi(\bG,\bH)$ at finite $n$.

\section{Outline of the proof}\label{sec:outline}
We return to the general problems \eqref{eq:po} and \eqref{eq:ao} under Assumption~\ref{as:main}. Section~\ref{sec:oneblock} proves Theorem~\ref{th:main} for one block with $\bSigma_1=\bI_d$ from two lemmas. Section~\ref{sec:severalblocks} deduces the general case from this case. Section~\ref{sec:lemmaoutline} outlines the proof of the first lemma, Lemma~\ref{lem:angles}. The full proof of this lemma is in Appendix~\ref{app:angles}.

\subsection{Proof of Theorem~\ref{th:main} for one block}\label{sec:oneblock}
In this subsection there is one block with $\bSigma_1=\bI_d$, and $n\ge k$. We omit the index $\ell=1$, so that
\[
 \bS(\bU)=\Bigl(\frac nd\,\bU^\top\bU\Bigr)^{1/2},\qquad \bT(\bV)=(\bV^\top\bV)^{1/2}.
\]
Only the laws of $\Phi(\bA)$ and $\phi(\bG,\bH)$ matter, so we may take $\bA$ independent of $(\bG,\bH)$. Fix $\lambda>0$ and add a quadratic term to the objective, $\psi_\lambda(\bU,\bV)=\psi_d(\bU,\bV)+\frac\lambda2(\norm{\bU}_{\F}^2-\norm{\bV}_{\F}^2)$. For $0\le\theta\le\pi/2$ let
\begin{equation}\label{eq:path}
 L_\theta(\bU,\bV)=\sin\theta\,\tr(\bV^\top\bA\bU)+\cos\theta\,\bigl\{\tr\bigl(\bS(\bU)\bG^\top\bV\bigr)-\tr\bigl(\bT(\bV)\bH^\top\bU\bigr)\bigr\}+\psi_\lambda(\bU,\bV),
\end{equation}
and let $\Phi_\theta$ be the nested value with this objective, where we omit $\lambda$ from the notation,
\begin{equation}\label{eq:pathvalue}
 \Phi_\theta=\frac1d\min_{\bS\in\calS_{\calC}}\max_{\bT\in\calT_{\calD}}
              \min_{\bU\in \calC_{\bS}}\max_{\bV\in \calD_{\bT}}L_\theta(\bU,\bV).
\end{equation}
With $\psi_\lambda$ in place of $\psi_d$, this is $\phi(\bG,\bH)$ at $\theta=0$ and $\Phi(\bA)$ at $\theta=\pi/2$. At $\theta=\pi/2$ the objective does not contain the roots, so it is convex--concave and has a saddle point on $\calC_d\times\calD_d$ \citep{sion}. By Lemma~\ref{lem:nested}(d), its value there is also the nested value.

We show that the mean of $\Phi_\theta$ hardly changes with $\theta$. For this we compare the values of $\Phi_\theta$ at neighboring points.

\begin{lemma}[Neighboring points]\label{lem:angles}
\resultmark{3}{Lemma \thelemma. Neighboring points}
Let there be one block with $\bSigma_1=\bI_d$, and let $n\ge k$. For every $\lambda>0$ there are a constant $C_\lambda$, deterministic numbers $\mu_d(\theta)$ and a sequence $\varepsilon_d\to0$ such that, for all sufficiently large $d$, all $\theta\in(0,\pi/2)$ and all $\theta'\in[0,\pi/2]$,
\begin{equation}\label{eq:angles}
 \bbE\bigl|\Phi_{\theta'}-\mu_d(\theta)\bigr|\le C_\lambda(\theta'-\theta)^2+\varepsilon_d .
\end{equation}
\end{lemma}
\noindent
The error is quadratic in the step, so $J$ equal steps from $\theta=0$ to $\theta=\pi/2$ cost only $O(1/J)$ in total.

\begin{lemma}[Gaussian fluctuations]\label{lem:fluct}
\resultmark{3}{Lemma \thelemma. Gaussian fluctuations}
Under Assumption~\ref{as:main}, for every $d$,
\[
 \var\bigl(\Phi(\bA)\bigr)\le\frac{c_U^2c_V^2}{d},\qquad
 \var\bigl(\phi(\bG,\bH)\bigr)\le\frac{2c_U^2c_V^2}{d}.
\]
For one block with $\bSigma_1=\bI_d$, also $\var(\Phi_\theta)\le3c_U^2c_V^2/d$ for every $\theta\in[0,\pi/2]$.
\end{lemma}
\begin{proof}
Change the standard Gaussian matrices $\sqrt d\,\bA,\sqrt n\,\bG,\sqrt d\,\bH$ by $\bDelta_A,\bDelta_G,\bDelta_H$. We have $\norm{\bS_\ell(\bU)}_{\F}=\sqrt{n/d}\,\norm{\bSigma_\ell^{1/2}\bU}_{\F}\le\sqrt{n/d}\,\norm{\bU}_{\F}$ and $\norm{\bT(\bV)}_{\F}=\norm{\bV}_{\F}$. So, by Cauchy--Schwarz in the sum over $\ell$, the objectives of \eqref{eq:po}, \eqref{eq:ao} and \eqref{eq:pathvalue} change on the feasible sets by at most
\[
 c_Uc_V\sqrt d\,\norm{\bDelta_A}_{\F},\qquad c_Uc_V\sqrt d\,\bigl(\norm{\bDelta_G}_{\F}+\norm{\bDelta_H}_{\F}\bigr),\qquad c_Uc_V\sqrt d\,\bigl(\norm{\bDelta_A}_{\F}+\norm{\bDelta_G}_{\F}+\norm{\bDelta_H}_{\F}\bigr).
\]
Minima and maxima preserve these bounds, and the values are divided by $d$. So $\Phi(\bA)$, $\phi(\bG,\bH)$ and $\Phi_\theta$ are Lipschitz functions of the standard Gaussian matrices with the constants $c_Uc_V/\sqrt d$, $\sqrt2\,c_Uc_V/\sqrt d$ and $\sqrt3\,c_Uc_V/\sqrt d$. By the Gaussian Poincar\'e inequality \citep[Corollary~2.27]{gaussian}, their variances are at most the squares of these constants.
\end{proof}

\begin{proof}[Proof of Theorem~\ref{th:main} for one block with $\bSigma_1=\bI_d$ and $n\ge k$]
Split $[0,\pi/2]$ into $J$ equal steps with the endpoints $\theta_j=j\pi/(2J)$. In each step use Lemma~\ref{lem:angles} twice, with $\theta=\frac12(\theta_j+\theta_{j+1})\in(0,\pi/2)$ and $\theta'\in\{\theta_j,\theta_{j+1}\}$. Since $|\theta'-\theta|=\pi/(4J)$,
\[
 \bigl|\bbE \Phi_{\pi/2}-\bbE \Phi_0\bigr|
 \le\sum_{j=0}^{J-1}\bigl|\bbE \Phi_{\theta_{j+1}}-\bbE \Phi_{\theta_j}\bigr|
 \le\sum_{j=0}^{J-1}2\Bigl\{C_\lambda\Bigl(\frac{\pi}{4J}\Bigr)^2+\varepsilon_d\Bigr\}
 =\frac{\pi^2C_\lambda}{8J}+2J\varepsilon_d .
\]
Let $d\to\infty$ and then $J\to\infty$. The left side tends to zero for every fixed $\lambda$. The endpoints $\Phi_{\pi/2}$ and $\Phi_0$ differ from $\Phi(\bA)$ and $\phi(\bG,\bH)$ by at most $\frac\lambda2(c_U^2+c_V^2)$, so $\limsup_{d\to\infty}|\bbE \Phi(\bA)-\bbE \phi(\bG,\bH)|\le\lambda(c_U^2+c_V^2)$. Since $\lambda>0$ is arbitrary, the means converge to each other. Lemma~\ref{lem:fluct} gives the variance bounds in \eqref{eq:main}. Finally, for every coupling,
\[
 \bbE|\Phi(\bA)-\phi(\bG,\bH)|\le |\bbE \Phi(\bA)-\bbE \phi(\bG,\bH)|+\sqrt{\var\bigl(\Phi(\bA)\bigr)}+\sqrt{\var\bigl(\phi(\bG,\bH)\bigr)}
\]
by the triangle inequality and Cauchy--Schwarz, which yields \eqref{eq:coupling}.
\end{proof}

\subsection{Proof of Theorem~\ref{th:main} for several blocks}\label{sec:severalblocks}
Lemma~\ref{lem:fluct} gives the variance bounds in \eqref{eq:main}, and \eqref{eq:coupling} follows from these bounds and from the comparison of the means as in Section~\ref{sec:oneblock}. So we only have to compare the means. For this we write the problem with several blocks as a problem with one block and an identity covariance matrix.

\emph{The matrices.} Recall that $m$ is the number of blocks. For $\bU\in\calC_d$ and $\bV\in\calD_d$ define the block-diagonal matrices
\begin{align*}
 \overline{\bU}&=\diag\bigl(\bSigma_1^{1/2}\bU,\ldots,\bSigma_m^{1/2}\bU,\,\bU\bigr)\in\bbR^{(m+1)d\times(m+1)k},\\
 \overline{\bV}&=\diag\bigl(\bV_1,\ldots,\bV_m,\,\mathbf{0}\bigr)\in\bbR^{(n+(m+1)d)\times(m+1)k},
\end{align*}
where $\mathbf{0}$ is the zero matrix in $\bbR^{(m+1)d\times k}$. Because of the last block $\bU$, the matrix $\overline{\bU}$ determines $\bU$ also if the matrices $\bSigma_\ell$ are singular. Both maps are linear, and since $\norm{\bSigma_\ell}_{\op}\le1$,
\[
 \norm{\bU}_{\F}\le\norm{\overline{\bU}}_{\F}\le\sqrt{m+1}\,\norm{\bU}_{\F},\qquad \norm{\overline{\bV}}_{\F}=\norm{\bV}_{\F}.
\]

\emph{The PO.} Let $\overline{\bA}\in\bbR^{(n+(m+1)d)\times(m+1)d}$ have independent $\calN(0,1/d)$ entries. Only its diagonal blocks contribute to the trace,
\[
 \tr(\overline{\bV}^\top\overline{\bA}\,\overline{\bU})=\sum_{\ell=1}^m\tr(\bV_\ell^\top\overline{\bA}_\ell\bSigma_\ell^{1/2}\bU),
\]
where the matrices $\overline{\bA}_\ell\in\bbR^{n_\ell\times d}$ are disjoint submatrices of $\overline{\bA}$. Hence
\begin{align*}
 \bbE\Phi(\bA)&=\frac1d\,\bbE\min_{\bU\in\calC_d}\max_{\bV\in\calD_d}\bigl\{\tr(\overline{\bV}^\top\overline{\bA}\,\overline{\bU})+\psi_d(\bU,\bV)\bigr\}\\
 &=\frac{(m+1)^{3/2}}{(m+1)d}\,\bbE\min_{\bU\in\calC_d}\max_{\bV\in\calD_d}\Bigl\{\tr\Bigl(\overline{\bV}^\top\frac{\overline{\bA}}{\sqrt{m+1}}\,\overline{\bU}\Bigr)+\frac{\psi_d(\bU,\bV)}{\sqrt{m+1}}\Bigr\}.
\end{align*}
The entries of $\overline{\bA}/\sqrt{m+1}$ are independent $\calN(0,1/((m+1)d))$ variables. So the last line is $(m+1)^{3/2}$ times the expectation of \eqref{eq:po} for one block with the covariance matrix $\bI_{(m+1)d}$, the sets $\{\overline{\bU}:\bU\in\calC_d\}$ and $\{\overline{\bV}:\bV\in\calD_d\}$, and the function $(\overline{\bU},\overline{\bV})\mapsto\psi_d(\bU,\bV)/\sqrt{m+1}$. This problem satisfies Assumption~\ref{as:main} with constants that do not depend on $d$. Indeed, the sets are nonempty, compact and convex, with $\norm{\overline{\bU}}_{\F}\le c_U\sqrt{(m+1)d}$ and $\norm{\overline{\bV}}_{\F}\le c_V\sqrt{(m+1)d}$. The function is continuous, convex in $\overline{\bU}$ and concave in $\overline{\bV}$, because the maps $\bU\mapsto\overline{\bU}$ and $\bV\mapsto\overline{\bV}$ are linear and injective. Finally, $\overline{\bU}$ and $\overline{\bV}$ have at least $(m+1)k$ rows, and the ratio of their numbers of rows is at most $\bar\alpha+1$.

\emph{Uniform convergence.} We apply Theorem~\ref{th:main} for one block to this problem. The dimension is $(m+1)d$ here and $n+(m+1)d$ below, and not the index $d$ of the sequence. This does not matter, because for one block the difference of the means tends to zero uniformly over all problems with the same $k,\bar\alpha,c_U$ and $c_V$. Otherwise there would be an $\varepsilon>0$ and such problems in dimensions that tend to infinity whose means differ by at least $\varepsilon$. They would form a sequence that contradicts the theorem.

\emph{Upper bound for $\bbE\phi(\bG,\bH)$.} Let $L:\calC_d\times\calD_d\to\bbR$ be the objective of \eqref{eq:ao} with $\bS=\bS(\bU)$ and $\bT=\bT(\bV)$,
\[
 L(\bU,\bV)=\sum_{\ell=1}^m\bigl\{\tr(\bS_\ell(\bU)\bG_\ell^\top\bV_\ell)-\tr(\bT_\ell(\bV)\bH_\ell^\top\bSigma_\ell^{1/2}\bU)\bigr\}+\psi_d(\bU,\bV).
\]
In the AO of the new problem, the roots of $\overline{\bU}$ and $\overline{\bV}$ are the block-diagonal matrices
\[
 \Bigl(\frac{n+(m+1)d}{(m+1)n}\Bigr)^{1/2}\,\overline{\bS}(\bU)\qquad\text{and}\qquad \diag\bigl(\bT_1(\bV),\ldots,\bT_m(\bV),\,\mathbf{0}\bigr),
\]
where $\overline{\bS}(\bU)=\diag\bigl(\bS_1(\bU),\ldots,\bS_m(\bU),\,(\frac nd\bU^\top\bU)^{1/2}\bigr)$. So only the diagonal blocks of its two Gaussian matrices enter the objective. Let $\overline{\bG}_\ell\in\bbR^{n_\ell\times k}$ and $\overline{\bH}_\ell\in\bbR^{d\times k}$, $\ell=1,\dots,m$, be these blocks. Their entries are independent $\calN(0,1/(n+(m+1)d))$ and $\calN(0,1/((m+1)d))$ variables, and the objective is
\[
 \sum_{\ell=1}^m\Bigl\{\Bigl(\frac{n+(m+1)d}{(m+1)n}\Bigr)^{1/2}\tr\bigl(\bS_\ell(\bU)\overline{\bG}_\ell^\top\bV_\ell\bigr)-\tr\bigl(\bT_\ell(\bV)\overline{\bH}_\ell^\top\bSigma_\ell^{1/2}\bU\bigr)\Bigr\}+\frac{\psi_d(\bU,\bV)}{\sqrt{m+1}} .
\]
The matrices $(\frac{n+(m+1)d}{n})^{1/2}\,\overline{\bG}_\ell$ and $\sqrt{m+1}\,\overline{\bH}_\ell$ have the same joint law as the matrices $\bG_\ell$ and $\bH_\ell$. If we replace them by $\bG_\ell$ and $\bH_\ell$, the objective becomes $L(\bU,\bV)/\sqrt{m+1}$. The AO also has the factor $1/((m+1)d)$. So $(m+1)^{3/2}$ times the AO of the new problem has the same law as
\[
 \frac1d\min_{\overline{\bS}}\max_{\bT\in\calT_{\calD}}\min_{\substack{\bU\in\calC_d\\\overline{\bS}(\bU)=\overline{\bS}}}\max_{\bV\in\calD_{\bT}}L(\bU,\bV),
\]
where $\overline{\bS}$ runs over $\{\overline{\bS}(\bU):\bU\in\calC_d\}$. By Theorem~\ref{th:main} for one block, the mean of this value is $\bbE\Phi(\bA)+o(1)$. We show that this value is at least $\phi(\bG,\bH)$. Let $\bU'\in\calC_d$, $\overline{\bS}=\overline{\bS}(\bU')$ and $\bS=\bS(\bU')$. The diagonal blocks of $\overline{\bS}(\bU)$ are $\bS_1(\bU),\ldots,\bS_m(\bU)$ and $(\frac nd\bU^\top\bU)^{1/2}$, so
\[
 \{\bU\in\calC_d:\overline{\bS}(\bU)=\overline{\bS}\}=\{\bU\in\calC_{\bS}:\bU^\top\bU=\bU'^\top\bU'\}\subset\calC_{\bS}.
\]
Hence
\[
 \max_{\bT\in\calT_{\calD}}\min_{\substack{\bU\in\calC_d\\\overline{\bS}(\bU)=\overline{\bS}}}\max_{\bV\in\calD_{\bT}}L(\bU,\bV)
 \ge\max_{\bT\in\calT_{\calD}}\min_{\bU\in\calC_{\bS}}\max_{\bV\in\calD_{\bT}}L(\bU,\bV)
 \ge d\,\phi(\bG,\bH).
\]
This holds for every $\overline{\bS}$, so it also holds for the minimum over $\overline{\bS}$. Hence $\bbE\Phi(\bA)+o(1)\ge\bbE\phi(\bG,\bH)$.

\emph{Lower bound for $\bbE\phi(\bG,\bH)$.} We exchange the roles of $\bU$ and $\bV$. The objective of the PO is convex--concave, so \citep{sion}
\[
 -\bbE\Phi(\bA)=\frac1d\,\bbE\min_{\bV\in\calD_d}\max_{\bU\in\calC_d}\bigl\{-\tr(\overline{\bV}^\top\overline{\bA}\,\overline{\bU})-\psi_d(\bU,\bV)\bigr\}.
\]
As above, the right side is $(n/d+m+1)^{3/2}$ times the expectation of \eqref{eq:po} for one block with the covariance matrix $\bI_{n+(m+1)d}$. The minimization variable is now $\overline{\bV}$, and the function is $-(n/d+m+1)^{-1/2}\psi_d(\bU,\bV)$. The factor $(n/d+m+1)^{3/2}$ is bounded, because $n/d\le\bar\alpha$. Assumption~\ref{as:main} holds as before, and the ratio of the numbers of rows is at most one. In the AO of this problem the root of $\overline{\bV}$ is fixed first. As above, $-(n/d+m+1)^{3/2}$ times this AO has the same law as
\[
 \frac1d\max_{\bT\in\calT_{\calD}}\min_{\overline{\bS}}\max_{\bV\in\calD_{\bT}}\min_{\substack{\bU\in\calC_d\\\overline{\bS}(\bU)=\overline{\bS}}}L(\bU,\bV).
\]
By Theorem~\ref{th:main} for one block, the mean of this value is $\bbE\Phi(\bA)+o(1)$. We show that this value is at most $\phi(\bG,\bH)$. Let $\bS$ attain the first minimum in \eqref{eq:ao}, and for every $\bT$ let $\bU^{\bT}$ attain the minimum over $\calC_{\bS}$. For $\overline{\bS}=\overline{\bS}(\bU^{\bT})$,
\[
 \max_{\bV\in\calD_{\bT}}\min_{\substack{\bU\in\calC_d\\\overline{\bS}(\bU)=\overline{\bS}}}L(\bU,\bV)\le\max_{\bV\in\calD_{\bT}}L(\bU^{\bT},\bV)=\min_{\bU\in\calC_{\bS}}\max_{\bV\in\calD_{\bT}}L(\bU,\bV)\le d\,\phi(\bG,\bH).
\]
Hence $\bbE\Phi(\bA)+o(1)\le\bbE\phi(\bG,\bH)$. The two bounds show that $\bbE\Phi(\bA)-\bbE\phi(\bG,\bH)\to0$. This proves Theorem~\ref{th:main}.\hfill\qedsymbol

\subsection{Outline of the proof of Lemma~\ref{lem:angles}}\label{sec:lemmaoutline}
We compare $\Phi_{\theta'}$ with a deterministic number $\mu_d(\theta)$ for $\theta'$ close to $\theta$. The error has to be of order $(\theta'-\theta)^2$.

\emph{Bounds for a nested value.} We do not analyze the optimizers in \eqref{eq:pathvalue}. For a lower bound on $\Phi_{\theta'}$, it suffices to fix one matrix $\bV$ for each root $\bS$ and to bound $L_{\theta'}(\bU,\bV)$ from below for all $\bU$ with $\bS(\bU)=\bS$. For an upper bound, it suffices to fix one matrix $\bU$ for each root $\bT$ and to bound $L_{\theta'}(\bU,\bV)$ from above for all $\bV$ with $\bT(\bV)=\bT$. In the upper bound all the matrices $\bU$ must have the same root, because $\bS$ is chosen before $\bT$ in \eqref{eq:pathvalue}.

\emph{A convex--concave problem.} The objective $L_\theta$ is not convex--concave, because of the roots $\bS(\bU)$ and $\bT(\bV)$. Consider the inner problem in \eqref{eq:pathvalue} with the constraints $\bU^\top\bU=d\,\bQ$ and $\bV^\top\bV=d\,\bR$ for deterministic $k\times k$ matrices $\bQ$ and $\bR$. Under these constraints $\bS(\bU)=\sqrt n\,\bQ^{1/2}$ and $\bT(\bV)=\sqrt d\,\bR^{1/2}$ are constant. We move the constraints into the objective with the multipliers $\frac{\cos^2\theta}2\bGamma$ and $\frac{\cos^2\theta}2\bLambda$, where $\bGamma,\bLambda\succeq0$. The resulting Lagrangian is
\begin{align*}
 \widehat L_\theta(\bU,\bV)={}&\sin\theta\,\tr(\bV^\top\bA\bU)
 +\cos\theta\,\bigl\{\sqrt n\,\tr(\bQ^{1/2}\bG^\top\bV)-\sqrt d\,\tr(\bR^{1/2}\bH^\top\bU)\bigr\}\\
 &+\psi_\lambda(\bU,\bV)+\frac{\cos^2\theta}2\bigl\{\tr\bigl(\bGamma(\bU^\top\bU-d\,\bQ)\bigr)-\tr\bigl(\bLambda(\bV^\top\bV-d\,\bR)\bigr)\bigr\}.
\end{align*}
The terms with $\bA,\bG,\bH$ are linear in $\bU$ for fixed $\bV$ and linear in $\bV$ for fixed $\bU$. Since $\bGamma\succeq0$ and $\bLambda\succeq0$, the term $\tr(\bGamma\bU^\top\bU)$ is convex in $\bU$ and the term $-\tr(\bLambda\bV^\top\bV)$ is concave in $\bV$. So $\widehat L_\theta$ is convex--concave. Its saddle point $(\bU_0,\bV_0)$ is a Lipschitz function of the Gaussian matrices, so its Gram matrices and the saddle value concentrate. We set $\mu_d(\theta)=\bbE\widehat L_\theta(\bU_0,\bV_0)/d$.

\emph{Choice of $\bQ,\bR,\bGamma,\bLambda$.} We choose these matrices such that $\bU_0$ and $\bV_0$ satisfy the constraints in mean, and such that the terms of $L_\theta-\widehat L_\theta$ that are linear in $\bS(\bU)-\sqrt n\,\bQ^{1/2}$ and $\bT(\bV)-\sqrt d\,\bR^{1/2}$ cancel. The remaining terms are quadratic. After a suitable rotation of $\bG$ or $\bH$, they are controlled by the strong convexity and concavity of $\widehat L_\theta$. So the saddle points at the rotated matrices give both bounds for $L_\theta$. Gaussian integration by parts shows that the derivative of $L_\theta$ in $\theta$ has mean $O(d^{-1/2})$ at $(\bU_0,\bV_0)$. Therefore the bounds hold at $\theta'$ with an error of order $(\theta'-\theta)^2$, up to a term that vanishes as $d\to\infty$.

\emph{A common root.} The matrices $\bU$ for the upper bound come from different rotations, so their roots differ slightly. The Gaussian waist inequality \citep{waist} gives one root with the following property. For every rotation, the matrix $\bU$ has this root after a small change of $\bA,\bG,\bH$. Such a change has a small effect on $L_{\theta'}(\bU,\bV)$, uniformly in $\bU\in\calC_d$ and $\bV\in\calD_d$. Appendix~\ref{app:angles} first proves Lemma~\ref{lem:angles} from the lemmas for these steps, and then proves these lemmas in this order.

\section{Numerical experiments}\label{sec:num}
\subsection{Least squares with the multivariate group LASSO}\label{sec:numgroup}
We compare \eqref{eq:grouplasso} and \eqref{eq:reduced} for $n=d$ at $\tau\in\{0.2,0.5,1\}$, $k\in\{2,4\}$ and $d\in\{128,256,512,1024\}$. The matrix $\bW_*$ has $d/8$ rows equal to $(1,\frac12,\ldots,\frac1k)$ and $d/8$ rows in which the entries $1$ and $-1$ alternate, and all other rows are zero. The noise level is $\sigma=0.3$. We take $c_U=10$ and $c_V=2$. We use 500 independent repetitions per setting, drawing the primary and auxiliary Gaussian inputs independently within each pair. For each $d$, the six settings use the same 500 samples of $(\bX,\bZ)$ in the PO.

We solve \eqref{eq:grouplasso} by block coordinate descent over the rows of $\bW$. At an iterate $\bW$ let $\bV=\bX\bW-\bY$, and let $\vartheta\in(0,1]$ be the largest number such that all rows of $\vartheta\bX^\top\bV$ have Euclidean norm at most $\tau$. Then $\tr(\vartheta\bV^\top\bX\bW')+\tau\sum_{j=1}^d\norm{\bw_j'}_2\ge0$ for all $\bW'\in\bbR^{d\times k}$, and therefore
\[
 -\frac1d\Bigl(\vartheta\tr(\bV^\top\bY)+\frac{\vartheta^2}2\norm{\bV}_{\F}^2\Bigr)\le\Phi(\bA)\le\frac1d\Bigl(\tfrac12\norm{\bV}_{\F}^2+\tau\sum_{j=1}^d\norm{\bw_j}_2\Bigr).
\]
We stop when the two sides differ by less than $10^{-9}$. For the AO we drop the error term in \eqref{eq:reduced} and solve the first-order conditions in $(\bS,\bT,\bGamma)$ by a fixed-point iteration, until the residual is below $10^{-10}$. In two of the $12\,000$ samples of the AO, both for $d=128$, $\bGamma$ is singular at the solution, and we solve \eqref{eq:reduced} by a direct optimization. In all other samples $\bGamma$ is positive definite, so the relaxed constraint $\bU^\top\bU\preceq\frac dn\bS^2$ holds with equality. For 18 samples with $d=128$ we also checked by a random search over $\bS,\bT,\bGamma$ that the computed point solves the min--max problem in \eqref{eq:reduced}. The bounds with $c_U$ and $c_V$ are not active in any run.

For the predictions we solve the system \eqref{eq:groupsystem} by a fixed-point iteration and evaluate the expectations by quasi-Monte Carlo integration. By Corollary~\ref{cor:mse}, the predicted optimal value is $\frac12\tr(\bR)+\tau\,\bbE\norm{\widehat{\bw}}_2$ and the predicted mean squared error is $\tr(\bQ)$.

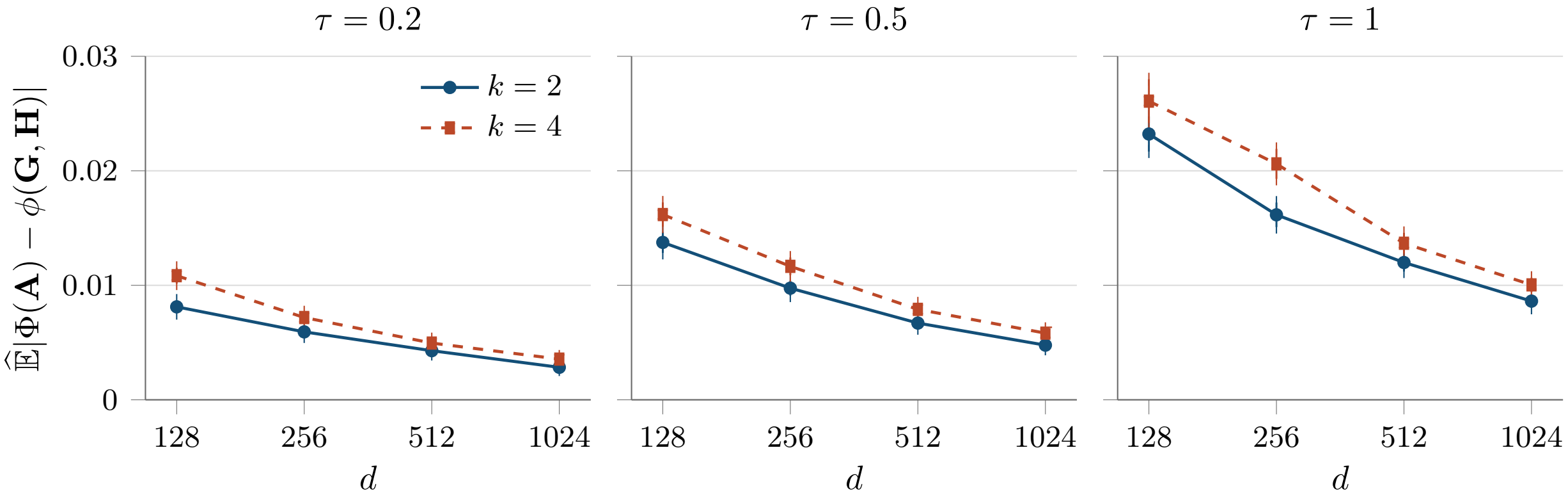
\begin{figure}[!ht]
\centering
\begin{tikzpicture}
\begin{groupplot}[
 group style={group size=3 by 1,horizontal sep=12pt,ylabels at=edge left,yticklabels at=edge left},
 width=0.279\linewidth,height=101pt,scale only axis,
 xmin=108,xmax=1215,xmode=log,log basis x=2,xtick={128,256,512,1024},
 xticklabels={128,256,512,1024},ymin=0,ymax=.03,ytick={0,.01,.02,.03},
 xlabel={$d$},ylabel={$\widehat{\bbE}|\Phi(\bA)-\phi(\bG,\bH)|$},
 axis x line*=bottom,axis y line*=left,tick align=outside,
 ymajorgrids,grid style={black!13},axis line style={black!58},
 tick style={black!58},tick label style={font=\footnotesize,/pgf/number format/fixed},scaled y ticks=false,
 title style={font=\small\bfseries,yshift=-2pt},label style={font=\small},
 xlabel style={yshift=2pt},ylabel style={yshift=-3pt},
 legend style={at={(.96,.98)},anchor=north east,draw=none,fill=white,
 font=\footnotesize,inner sep=1pt,row sep=0pt},
 every axis plot/.append style={line width=.9pt,mark size=1.5pt},
 ]
\nextgroupplot[title={$\tau=0.2$}]
\addplot[ink,mark=*,error bars/.cd,y dir=both,y explicit,error bar style={line width=.55pt,solid},error mark options={mark size=1.9pt,solid}] coordinates {
  (128,0.0081193) +- (0,0.0005522)
  (256,0.0059330) +- (0,0.0004040)
  (512,0.0042893) +- (0,0.0002938)
  (1024,0.0028373) +- (0,0.0001944)
};
\addlegendentry{$k=2$}
\addplot[rust,dashed,mark=square*,error bars/.cd,y dir=both,y explicit,error bar style={line width=.55pt,solid},error mark options={mark size=1.9pt,solid}] coordinates {
  (128,0.0108397) +- (0,0.0006907)
  (256,0.0071871) +- (0,0.0004611)
  (512,0.0049559) +- (0,0.0003472)
  (1024,0.0035549) +- (0,0.0002314)
};
\addlegendentry{$k=4$}
\nextgroupplot[title={$\tau=0.5$}]
\addplot[ink,mark=*,error bars/.cd,y dir=both,y explicit,error bar style={line width=.55pt,solid},error mark options={mark size=1.9pt,solid}] coordinates {
  (128,0.0137463) +- (0,0.0009190)
  (256,0.0097487) +- (0,0.0006502)
  (512,0.0067012) +- (0,0.0004519)
  (1024,0.0047724) +- (0,0.0003202)
};
\addplot[rust,dashed,mark=square*,error bars/.cd,y dir=both,y explicit,error bar style={line width=.55pt,solid},error mark options={mark size=1.9pt,solid}] coordinates {
  (128,0.0161804) +- (0,0.0010583)
  (256,0.0116564) +- (0,0.0007703)
  (512,0.0079011) +- (0,0.0005255)
  (1024,0.0058213) +- (0,0.0003809)
};
\nextgroupplot[title={$\tau=1$}]
\addplot[ink,mark=*,error bars/.cd,y dir=both,y explicit,error bar style={line width=.55pt,solid},error mark options={mark size=1.9pt,solid}] coordinates {
  (128,0.0232127) +- (0,0.0015298)
  (256,0.0161569) +- (0,0.0010706)
  (512,0.0119902) +- (0,0.0007907)
  (1024,0.0086189) +- (0,0.0005859)
};
\addplot[rust,dashed,mark=square*,error bars/.cd,y dir=both,y explicit,error bar style={line width=.55pt,solid},error mark options={mark size=1.9pt,solid}] coordinates {
  (128,0.0260857) +- (0,0.0019124)
  (256,0.0206067) +- (0,0.0013106)
  (512,0.0136750) +- (0,0.0009051)
  (1024,0.0100378) +- (0,0.0006278)
};
\end{groupplot}
\end{tikzpicture}
\caption{Mean absolute difference between independently sampled primary and auxiliary values. The error bars show $\pm1.96$ Monte Carlo standard errors.}\label{fig:curves}
\end{figure}

\begin{table}[!ht]
\centering
\caption{Optimal values at $d=1024$. We report the predicted value from Corollary~\ref{cor:mse}(a), the sample means $\overline{\Phi}$ and $\overline{\phi}$, their difference and its standard error (SE). The last column gives the average percentage of nonzero rows of $\widehat{\bW}$.}\label{tab:means}
\small
\renewcommand{\arraystretch}{1.12}
\begin{tabular*}{.98\linewidth}{@{\extracolsep{\fill}}lrrrrrrr@{}}
\toprule
$\tau$ & $k$ & Predicted & $\overline{\Phi}$ & $\overline{\phi}$ & $\overline{\Phi}-\overline{\phi}$ & SE & Nonzero rows (\%)\\
\midrule
$0.2$ & 2 & $0.10905$ & $0.10907$ & $0.10898$ & $0.00009$ & $0.00016$ & $69.7$ \\
 & 4 & $0.17233$ & $0.17233$ & $0.17244$ & $-0.00011$ & $0.00020$ & $89.5$ \\
\addlinespace[2pt]
$0.5$ & 2 & $0.18778$ & $0.18771$ & $0.18765$ & $0.00007$ & $0.00027$ & $41.5$ \\
 & 4 & $0.29759$ & $0.29755$ & $0.29686$ & $0.00069$ & $0.00032$ & $58.2$ \\
\addlinespace[2pt]
$1$ & 2 & $0.25499$ & $0.25484$ & $0.25503$ & $-0.00020$ & $0.00049$ & $20.4$ \\
 & 4 & $0.41325$ & $0.41318$ & $0.41336$ & $-0.00019$ & $0.00056$ & $27.9$ \\
\bottomrule
\end{tabular*}
\end{table}

The mean absolute difference of the PO and the AO decreases with $d$ in every setting (Figure~\ref{fig:curves}). For $k=2$ and $\tau=0.2$, it falls from $0.0081$ at $d=128$ to $0.0028$ at $d=1024$. At $d=1024$ the sample mean of the PO differs from the predicted value by less than $0.0002$ in all six settings (Table~\ref{tab:means}). The sample means of the PO and the AO differ by at most $0.0007$. The sample mean of $\frac1d\sum_{j=1}^d\norm{\widehat{\bw}_j}_2$, where $\widehat{\bw}_j^\top$ are the rows of $\widehat{\bW}$, differs from its limit $\bbE\norm{\widehat{\bw}}_2$ by less than $0.0004$.

As $\tau$ increases from $0.2$ to $1$, the average percentage of nonzero rows falls from $69.7$ to $20.4$ for $k=2$ and from $89.5$ to $27.9$ for $k=4$. Theorem~\ref{th:main} does not describe this percentage, because it concerns optimal values.

\begin{figure}[!ht]
\centering
\begin{tikzpicture}
\begin{groupplot}[
 group style={group size=2 by 1,horizontal sep=44pt,ylabels at=edge left},
 width=0.385\linewidth,height=118pt,scale only axis,
 xmin=.06,xmax=1.16,xmode=log,xtick={.07,.15,.3,.6,1},xticklabels={0.07,0.15,0.3,0.6,1},ymin=0,
 xlabel={$\tau$},ylabel={mean squared error},
 axis x line*=bottom,axis y line*=left,tick align=outside,minor tick style={draw=none},
 ymajorgrids,grid style={black!13},axis line style={black!58},
 tick style={black!58},tick label style={font=\footnotesize,/pgf/number format/fixed},
 title style={font=\small\bfseries,yshift=-2pt},label style={font=\small},
 xlabel style={yshift=2pt},ylabel style={yshift=-3pt},
 legend style={at={(1.0,1.0)},anchor=north east,draw=none,fill=white,
 font=\footnotesize,inner sep=1pt,row sep=0pt},
 every axis plot/.append style={line width=.9pt,mark size=1.7pt},
 ]
\nextgroupplot[title={$k=2$},ymax=.62,ytick={0,.2,.4,.6}]
\addplot[ink,solid,forget plot] coordinates {(0.0630,0.3521) (0.0682,0.3469) (0.0739,0.3417) (0.0801,0.3365) (0.0867,0.3315) (0.0940,0.3265) (0.1018,0.3217) (0.1102,0.3171) (0.1194,0.3128) (0.1294,0.3087) (0.1401,0.3049) (0.1518,0.3015) (0.1644,0.2985) (0.1781,0.2959) (0.1929,0.2938) (0.2090,0.2921) (0.2264,0.2910) (0.2452,0.2905) (0.2656,0.2906) (0.2877,0.2913) (0.3117,0.2926) (0.3376,0.2945) (0.3657,0.2971) (0.3962,0.3004) (0.4291,0.3044) (0.4648,0.3089) (0.5035,0.3142) (0.5454,0.3200) (0.5908,0.3264) (0.6400,0.3333) (0.6933,0.3406) (0.7510,0.3483) (0.8135,0.3562) (0.8812,0.3641) (0.9545,0.3719) (1.0339,0.3794) (1.1200,0.3862)};
\addplot[ink,only marks,forget plot,mark=*,mark options={solid},error bars/.cd,y dir=both,y explicit,error bar style={line width=.5pt,solid},error mark options={mark size=1.5pt,solid}] coordinates {(1,0.3764) +- (0,0.0009) (0.8,0.3549) +- (0,0.0011) (0.6,0.3282) +- (0,0.0014) (0.4,0.3011) +- (0,0.0016) (0.3,0.2918) +- (0,0.0017) (0.2,0.2923) +- (0,0.0018) (0.15,0.3010) +- (0,0.0019) (0.1,0.3216) +- (0,0.0021) (0.07,0.3438) +- (0,0.0023)};
\addlegendimage{ink,solid,mark=*,mark options={solid}}\addlegendentry{$\alpha=0.5$}
\addplot[rust,dashed,forget plot] coordinates {(0.0630,0.2665) (0.0682,0.2527) (0.0739,0.2398) (0.0801,0.2278) (0.0867,0.2166) (0.0940,0.2061) (0.1018,0.1965) (0.1102,0.1875) (0.1194,0.1794) (0.1294,0.1719) (0.1401,0.1652) (0.1518,0.1592) (0.1644,0.1538) (0.1781,0.1492) (0.1929,0.1454) (0.2090,0.1422) (0.2264,0.1398) (0.2452,0.1382) (0.2656,0.1374) (0.2877,0.1374) (0.3117,0.1383) (0.3376,0.1401) (0.3657,0.1428) (0.3962,0.1466) (0.4291,0.1514) (0.4648,0.1574) (0.5035,0.1645) (0.5454,0.1728) (0.5908,0.1822) (0.6400,0.1929) (0.6933,0.2046) (0.7510,0.2175) (0.8135,0.2313) (0.8812,0.2459) (0.9545,0.2612) (1.0339,0.2770) (1.1200,0.2931)};
\addplot[rust,only marks,forget plot,mark=square*,mark options={solid},error bars/.cd,y dir=both,y explicit,error bar style={line width=.5pt,solid},error mark options={mark size=1.5pt,solid}] coordinates {(1,0.2709) +- (0,0.0014) (0.8,0.2289) +- (0,0.0015) (0.6,0.1849) +- (0,0.0014) (0.4,0.1479) +- (0,0.0013) (0.3,0.1385) +- (0,0.0012) (0.2,0.1445) +- (0,0.0013) (0.15,0.1605) +- (0,0.0013) (0.1,0.1990) +- (0,0.0016) (0.07,0.2491) +- (0,0.0019)};
\addlegendimage{rust,dashed,mark=square*,mark options={solid}}\addlegendentry{$\alpha=1$}
\addplot[sea,dotted,forget plot] coordinates {(0.0630,0.1238) (0.0682,0.1204) (0.0739,0.1170) (0.0801,0.1135) (0.0867,0.1100) (0.0940,0.1063) (0.1018,0.1027) (0.1102,0.0990) (0.1194,0.0953) (0.1294,0.0916) (0.1401,0.0880) (0.1518,0.0844) (0.1644,0.0809) (0.1781,0.0775) (0.1929,0.0743) (0.2090,0.0712) (0.2264,0.0684) (0.2452,0.0657) (0.2656,0.0633) (0.2877,0.0612) (0.3117,0.0595) (0.3376,0.0580) (0.3657,0.0570) (0.3962,0.0564) (0.4291,0.0562) (0.4648,0.0566) (0.5035,0.0575) (0.5454,0.0591) (0.5908,0.0613) (0.6400,0.0644) (0.6933,0.0683) (0.7510,0.0732) (0.8135,0.0792) (0.8812,0.0865) (0.9545,0.0953) (1.0339,0.1056) (1.1200,0.1177)};
\addplot[sea,only marks,forget plot,mark=triangle*,mark options={solid},error bars/.cd,y dir=both,y explicit,error bar style={line width=.5pt,solid},error mark options={mark size=1.5pt,solid}] coordinates {(1,0.1015) +- (0,0.0008) (0.8,0.0782) +- (0,0.0007) (0.6,0.0620) +- (0,0.0005) (0.4,0.0564) +- (0,0.0005) (0.3,0.0602) +- (0,0.0005) (0.2,0.0728) +- (0,0.0005) (0.15,0.0848) +- (0,0.0006) (0.1,0.1035) +- (0,0.0007) (0.07,0.1194) +- (0,0.0007)};
\addlegendimage{sea,dotted,mark=triangle*,mark options={solid}}\addlegendentry{$\alpha=2$}
\nextgroupplot[title={$k=4$},ymax=.75,ytick={0,.2,.4,.6}]
\addplot[ink,solid,forget plot] coordinates {(0.0630,0.5820) (0.0682,0.5727) (0.0739,0.5632) (0.0801,0.5537) (0.0867,0.5441) (0.0940,0.5346) (0.1018,0.5252) (0.1102,0.5160) (0.1194,0.5069) (0.1294,0.4982) (0.1401,0.4898) (0.1518,0.4819) (0.1644,0.4744) (0.1781,0.4676) (0.1929,0.4615) (0.2090,0.4561) (0.2264,0.4515) (0.2452,0.4477) (0.2656,0.4450) (0.2877,0.4433) (0.3117,0.4426) (0.3376,0.4431) (0.3657,0.4448) (0.3962,0.4478) (0.4291,0.4520) (0.4648,0.4575) (0.5035,0.4643) (0.5454,0.4725) (0.5908,0.4820) (0.6400,0.4927) (0.6933,0.5045) (0.7510,0.5175) (0.8135,0.5313) (0.8812,0.5459) (0.9545,0.5611) (1.0339,0.5765) (1.1200,0.5919)};
\addplot[ink,only marks,forget plot,mark=*,mark options={solid},error bars/.cd,y dir=both,y explicit,error bar style={line width=.5pt,solid},error mark options={mark size=1.5pt,solid}] coordinates {(1,0.5699) +- (0,0.0019) (0.8,0.5287) +- (0,0.0022) (0.6,0.4841) +- (0,0.0025) (0.4,0.4480) +- (0,0.0028) (0.3,0.4426) +- (0,0.0030) (0.2,0.4591) +- (0,0.0031) (0.15,0.4835) +- (0,0.0032) (0.1,0.5282) +- (0,0.0033) (0.07,0.5709) +- (0,0.0035)};
\addplot[rust,dashed,forget plot] coordinates {(0.0630,0.5867) (0.0682,0.5526) (0.0739,0.5204) (0.0801,0.4902) (0.0867,0.4617) (0.0940,0.4350) (0.1018,0.4101) (0.1102,0.3867) (0.1194,0.3649) (0.1294,0.3447) (0.1401,0.3259) (0.1518,0.3085) (0.1644,0.2925) (0.1781,0.2779) (0.1929,0.2647) (0.2090,0.2528) (0.2264,0.2422) (0.2452,0.2329) (0.2656,0.2249) (0.2877,0.2182) (0.3117,0.2129) (0.3376,0.2090) (0.3657,0.2065) (0.3962,0.2054) (0.4291,0.2060) (0.4648,0.2081) (0.5035,0.2120) (0.5454,0.2177) (0.5908,0.2254) (0.6400,0.2352) (0.6933,0.2472) (0.7510,0.2615) (0.8135,0.2783) (0.8812,0.2975) (0.9545,0.3192) (1.0339,0.3431) (1.1200,0.3691)};
\addplot[rust,only marks,forget plot,mark=square*,mark options={solid},error bars/.cd,y dir=both,y explicit,error bar style={line width=.5pt,solid},error mark options={mark size=1.5pt,solid}] coordinates {(1,0.3308) +- (0,0.0022) (0.8,0.2726) +- (0,0.0019) (0.6,0.2254) +- (0,0.0016) (0.4,0.2039) +- (0,0.0014) (0.3,0.2139) +- (0,0.0014) (0.2,0.2579) +- (0,0.0016) (0.15,0.3098) +- (0,0.0018) (0.1,0.4142) +- (0,0.0023) (0.07,0.5408) +- (0,0.0030)};
\addplot[sea,dotted,forget plot] coordinates {(0.0630,0.2659) (0.0682,0.2598) (0.0739,0.2535) (0.0801,0.2469) (0.0867,0.2400) (0.0940,0.2330) (0.1018,0.2257) (0.1102,0.2183) (0.1194,0.2106) (0.1294,0.2029) (0.1401,0.1950) (0.1518,0.1871) (0.1644,0.1792) (0.1781,0.1713) (0.1929,0.1634) (0.2090,0.1557) (0.2264,0.1482) (0.2452,0.1409) (0.2656,0.1338) (0.2877,0.1272) (0.3117,0.1209) (0.3376,0.1151) (0.3657,0.1098) (0.3962,0.1050) (0.4291,0.1009) (0.4648,0.0975) (0.5035,0.0949) (0.5454,0.0931) (0.5908,0.0922) (0.6400,0.0922) (0.6933,0.0933) (0.7510,0.0956) (0.8135,0.0992) (0.8812,0.1042) (0.9545,0.1108) (1.0339,0.1192) (1.1200,0.1297)};
\addplot[sea,only marks,forget plot,mark=triangle*,mark options={solid},error bars/.cd,y dir=both,y explicit,error bar style={line width=.5pt,solid},error mark options={mark size=1.5pt,solid}] coordinates {(1,0.1152) +- (0,0.0008) (0.8,0.0980) +- (0,0.0007) (0.6,0.0918) +- (0,0.0006) (0.4,0.1042) +- (0,0.0006) (0.3,0.1236) +- (0,0.0006) (0.2,0.1597) +- (0,0.0008) (0.15,0.1881) +- (0,0.0009) (0.1,0.2273) +- (0,0.0010) (0.07,0.2579) +- (0,0.0012)};
\end{groupplot}
\end{tikzpicture}
\caption{Mean squared error $\frac1d\norm{\widehat{\bW}-\bW_*}_{\F}^2$ of the multivariate group LASSO at $d=1024$ with $n=\alpha d$. The lines show the prediction $\tr(\bQ)$ from \eqref{eq:groupsystem}. The marks show the means over 200 samples, with error bars of $\pm1.96$ standard errors.}\label{fig:mse}
\end{figure}
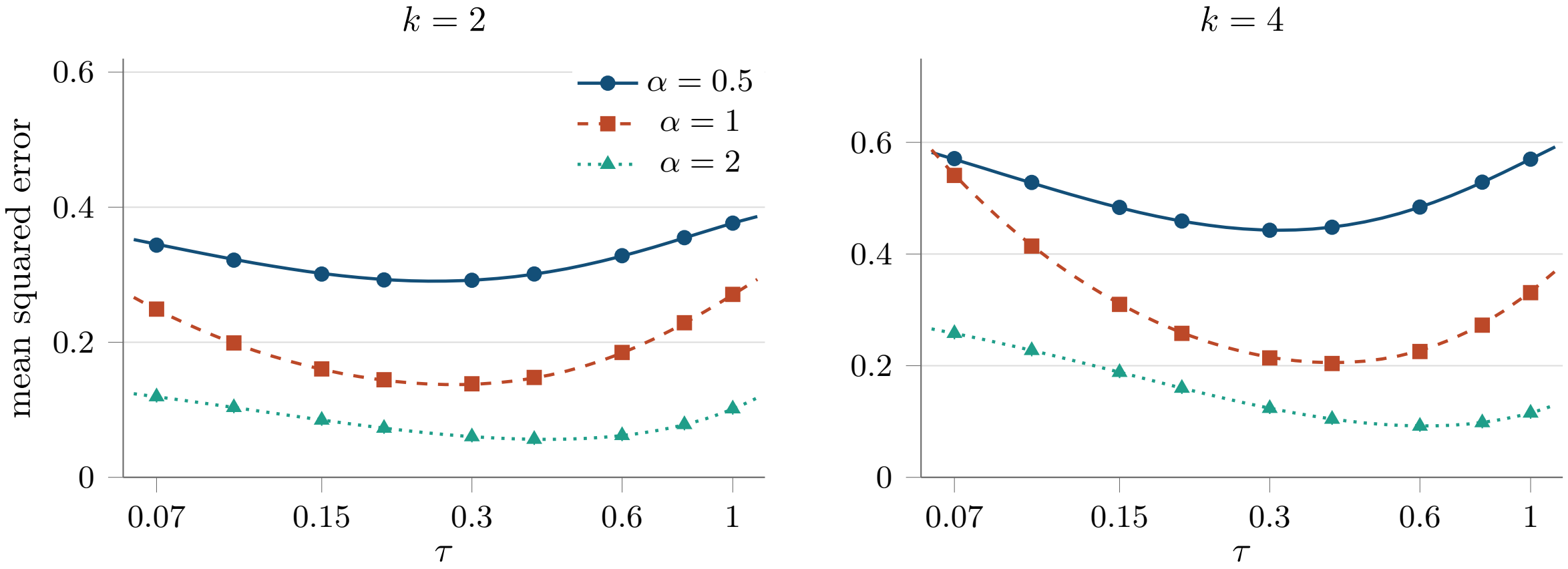

We test Corollary~\ref{cor:mse} for $d=1024$, $n/d\in\{0.5,1,2\}$ and nine values of $\tau$ between $0.07$ and $1$, with 200 independent samples per setting. In all 54 cases the mean of $\frac1d\norm{\widehat{\bW}-\bW_*}_{\F}^2$ differs from the prediction by less than $0.003$ (Figure~\ref{fig:mse}). For $n=d/2$, $k=4$ and $\tau=0.07$, about $79\%$ of the rows of $\widehat{\bW}$ are nonzero, so $\widehat{\bW}$ has more nonzero rows than there are samples. The prediction is accurate there as well.

\subsection{Multiclass classification}\label{sec:numgmm}
We test Corollary~\ref{cor:gmm} for $k\in\{2,4\}$ classes of equal size, $d=1024$ and $n/d\in\{0.5,1,2\}$. All entries of the means are $0$ or $\frac12$. There are $24$ positions at which all means have the entry $\frac12$. In addition, each mean has the entry $\frac12$ at $24$ positions at which the other means are zero. So $\norm{\bmu_\ell}_2^2=12$ and $\bmu_\ell^\top\bmu_j=6$ for $\ell\ne j$. We draw 200 independent training sets per setting and solve \eqref{eq:gmmtrain} by coordinate descent for nine values of $\tau$ between $0.05$ and $0.8$. For each solution $\widehat{\bW}$ we compute the classification error, which is the average of \eqref{eq:gmmerror} over the classes $\ell$, by Monte Carlo integration with $10^5$ samples.

For the prediction we set $\alpha=n/d$ and $\pi_\ell=1/k$, and we take the empirical distribution of the rows of $\sqrt d\,\bM$ as the law of $\rowm$. We solve \eqref{eq:gmmsystem} by a fixed-point iteration until the residual is below $10^{-10}$, and insert the solution into \eqref{eq:gmmsym}.

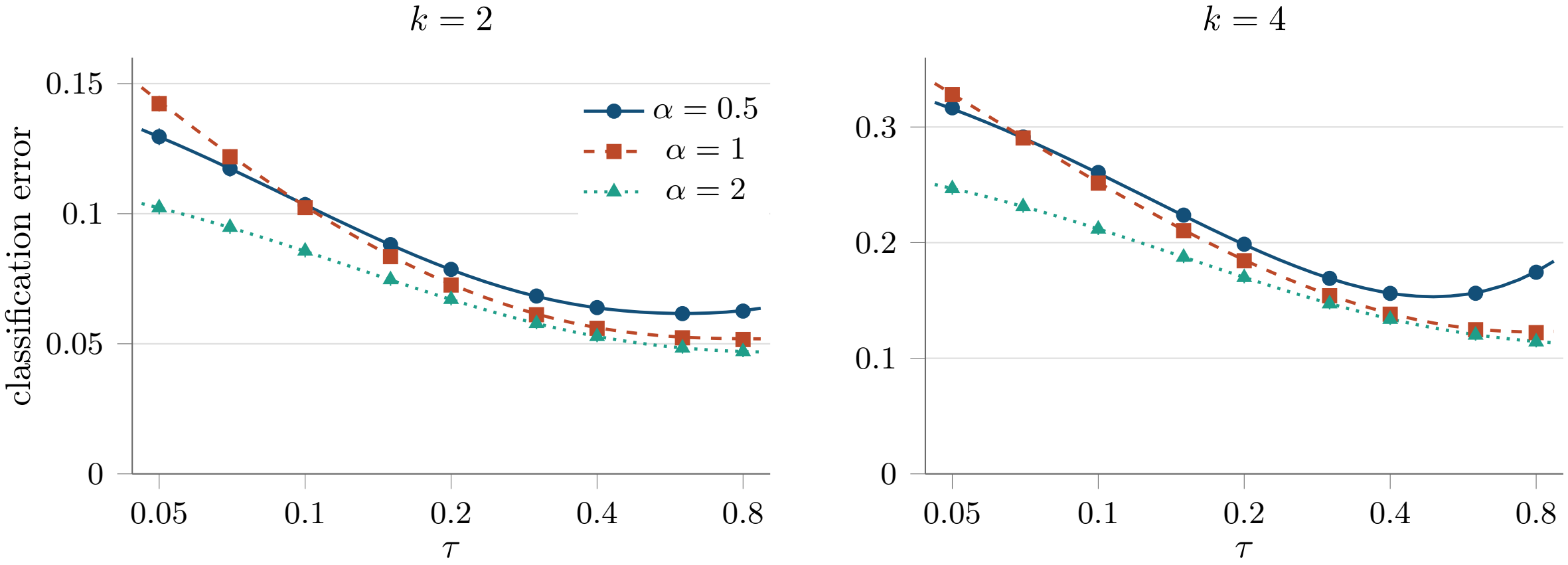
\begin{figure}[!ht]
\centering
\begin{tikzpicture}
\begin{groupplot}[
 group style={group size=2 by 1,horizontal sep=44pt,ylabels at=edge left},
 width=0.385\linewidth,height=118pt,scale only axis,
 xmin=.044,xmax=.91,xmode=log,xtick={.05,.1,.2,.4,.8},xticklabels={0.05,0.1,0.2,0.4,0.8},ymin=0,
 xlabel={$\tau$},ylabel={classification error},
 axis x line*=bottom,axis y line*=left,tick align=outside,minor tick style={draw=none},
 ymajorgrids,grid style={black!13},axis line style={black!58},
 tick style={black!58},tick label style={font=\footnotesize,/pgf/number format/fixed},scaled y ticks=false,
 title style={font=\small\bfseries,yshift=-2pt},label style={font=\small},
 xlabel style={yshift=2pt},ylabel style={yshift=-3pt},
 legend style={at={(1.0,.93)},anchor=north east,draw=none,fill=white,
 font=\footnotesize,inner sep=1pt,row sep=0pt},
 every axis plot/.append style={line width=.9pt,mark size=1.7pt},
 ]
\nextgroupplot[title={$k=2$},ymax=.16,ytick={0,.05,.1,.15}]
\addplot[ink,solid,forget plot] coordinates {(0.0460,0.13234) (0.0499,0.12959) (0.0542,0.12675) (0.0588,0.12382) (0.0638,0.12082) (0.0692,0.11775) (0.0751,0.11463) (0.0815,0.11146) (0.0884,0.10827) (0.0959,0.10507) (0.1041,0.10187) (0.1129,0.09869) (0.1226,0.09556) (0.1330,0.09247) (0.1443,0.08946) (0.1566,0.08654) (0.1699,0.08372) (0.1844,0.08103) (0.2000,0.07847) (0.2171,0.07606) (0.2355,0.07381) (0.2556,0.07174) (0.2773,0.06986) (0.3009,0.06816) (0.3265,0.06667) (0.3543,0.06537) (0.3845,0.06428) (0.4172,0.06339) (0.4527,0.06270) (0.4912,0.06218) (0.5330,0.06185) (0.5784,0.06168) (0.6276,0.06167) (0.6810,0.06183) (0.7389,0.06218) (0.8018,0.06278) (0.8700,0.06365)};
\addplot[ink,only marks,forget plot,mark=*,mark options={solid},error bars/.cd,y dir=both,y explicit,error bar style={line width=.5pt,solid},error mark options={mark size=1.5pt,solid}] coordinates {(0.8,0.06257) +- (0,0.00054) (0.6,0.06160) +- (0,0.00050) (0.4,0.06392) +- (0,0.00049) (0.3,0.06835) +- (0,0.00052) (0.2,0.07860) +- (0,0.00064) (0.15,0.08812) +- (0,0.00076) (0.1,0.10350) +- (0,0.00091) (0.07,0.11735) +- (0,0.00106) (0.05,0.12959) +- (0,0.00117)};
\addlegendimage{ink,solid,mark=*,mark options={solid}}\addlegendentry{$\alpha=0.5$}
\addplot[rust,dashed,forget plot] coordinates {(0.0460,0.14852) (0.0499,0.14330) (0.0542,0.13816) (0.0588,0.13310) (0.0638,0.12814) (0.0692,0.12329) (0.0751,0.11855) (0.0815,0.11392) (0.0884,0.10942) (0.0959,0.10506) (0.1041,0.10084) (0.1129,0.09677) (0.1226,0.09285) (0.1330,0.08909) (0.1443,0.08551) (0.1566,0.08209) (0.1699,0.07885) (0.1844,0.07579) (0.2000,0.07292) (0.2171,0.07023) (0.2355,0.06774) (0.2556,0.06543) (0.2773,0.06332) (0.3009,0.06140) (0.3265,0.05968) (0.3543,0.05814) (0.3845,0.05680) (0.4172,0.05564) (0.4527,0.05467) (0.4912,0.05387) (0.5330,0.05323) (0.5784,0.05274) (0.6276,0.05239) (0.6810,0.05216) (0.7389,0.05201) (0.8018,0.05194) (0.8700,0.05190)};
\addplot[rust,only marks,forget plot,mark=square*,mark options={solid},error bars/.cd,y dir=both,y explicit,error bar style={line width=.5pt,solid},error mark options={mark size=1.5pt,solid}] coordinates {(0.8,0.05164) +- (0,0.00024) (0.6,0.05230) +- (0,0.00024) (0.4,0.05595) +- (0,0.00027) (0.3,0.06117) +- (0,0.00031) (0.2,0.07259) +- (0,0.00041) (0.15,0.08350) +- (0,0.00051) (0.1,0.10235) +- (0,0.00068) (0.07,0.12190) +- (0,0.00083) (0.05,0.14230) +- (0,0.00096)};
\addlegendimage{rust,dashed,mark=square*,mark options={solid}}\addlegendentry{$\alpha=1$}
\addplot[sea,dotted,forget plot] coordinates {(0.0460,0.10392) (0.0499,0.10228) (0.0542,0.10055) (0.0588,0.09876) (0.0638,0.09689) (0.0692,0.09495) (0.0751,0.09296) (0.0815,0.09090) (0.0884,0.08880) (0.0959,0.08665) (0.1041,0.08447) (0.1129,0.08226) (0.1226,0.08004) (0.1330,0.07781) (0.1443,0.07559) (0.1566,0.07339) (0.1699,0.07122) (0.1844,0.06909) (0.2000,0.06701) (0.2171,0.06499) (0.2355,0.06305) (0.2556,0.06119) (0.2773,0.05943) (0.3009,0.05776) (0.3265,0.05621) (0.3543,0.05476) (0.3845,0.05344) (0.4172,0.05223) (0.4527,0.05116) (0.4912,0.05020) (0.5330,0.04938) (0.5784,0.04868) (0.6276,0.04810) (0.6810,0.04763) (0.7389,0.04728) (0.8018,0.04703) (0.8700,0.04686)};
\addplot[sea,only marks,forget plot,mark=triangle*,mark options={solid},error bars/.cd,y dir=both,y explicit,error bar style={line width=.5pt,solid},error mark options={mark size=1.5pt,solid}] coordinates {(0.8,0.04701) +- (0,0.00012) (0.6,0.04838) +- (0,0.00013) (0.4,0.05281) +- (0,0.00016) (0.3,0.05782) +- (0,0.00020) (0.2,0.06708) +- (0,0.00027) (0.15,0.07465) +- (0,0.00033) (0.1,0.08567) +- (0,0.00041) (0.07,0.09479) +- (0,0.00047) (0.05,0.10231) +- (0,0.00053)};
\addlegendimage{sea,dotted,mark=triangle*,mark options={solid}}\addlegendentry{$\alpha=2$}
\nextgroupplot[title={$k=4$},ymax=.36,ytick={0,.1,.2,.3}]
\addplot[ink,solid,forget plot] coordinates {(0.0460,0.32125) (0.0499,0.31576) (0.0542,0.31003) (0.0588,0.30404) (0.0638,0.29783) (0.0692,0.29138) (0.0751,0.28473) (0.0815,0.27789) (0.0884,0.27088) (0.0959,0.26373) (0.1041,0.25645) (0.1129,0.24909) (0.1226,0.24168) (0.1330,0.23425) (0.1443,0.22684) (0.1566,0.21950) (0.1699,0.21227) (0.1844,0.20519) (0.2000,0.19831) (0.2171,0.19169) (0.2355,0.18538) (0.2556,0.17944) (0.2773,0.17392) (0.3009,0.16889) (0.3265,0.16442) (0.3543,0.16058) (0.3845,0.15746) (0.4172,0.15513) (0.4527,0.15368) (0.4912,0.15320) (0.5330,0.15377) (0.5784,0.15547) (0.6276,0.15837) (0.6810,0.16254) (0.7389,0.16807) (0.8018,0.17513) (0.8700,0.18392)};
\addplot[ink,only marks,forget plot,mark=*,mark options={solid},error bars/.cd,y dir=both,y explicit,error bar style={line width=.5pt,solid},error mark options={mark size=1.5pt,solid}] coordinates {(0.8,0.17437) +- (0,0.00111) (0.6,0.15620) +- (0,0.00089) (0.4,0.15610) +- (0,0.00084) (0.3,0.16908) +- (0,0.00091) (0.2,0.19860) +- (0,0.00107) (0.15,0.22377) +- (0,0.00118) (0.1,0.26066) +- (0,0.00131) (0.07,0.29129) +- (0,0.00139) (0.05,0.31657) +- (0,0.00147)};
\addplot[rust,dashed,forget plot] coordinates {(0.0460,0.33769) (0.0499,0.32860) (0.0542,0.31949) (0.0588,0.31037) (0.0638,0.30127) (0.0692,0.29219) (0.0751,0.28315) (0.0815,0.27418) (0.0884,0.26529) (0.0959,0.25649) (0.1041,0.24781) (0.1129,0.23926) (0.1226,0.23088) (0.1330,0.22266) (0.1443,0.21465) (0.1566,0.20685) (0.1699,0.19928) (0.1844,0.19197) (0.2000,0.18493) (0.2171,0.17819) (0.2355,0.17176) (0.2556,0.16566) (0.2773,0.15990) (0.3009,0.15450) (0.3265,0.14948) (0.3543,0.14484) (0.3845,0.14061) (0.4172,0.13680) (0.4527,0.13342) (0.4912,0.13049) (0.5330,0.12801) (0.5784,0.12601) (0.6276,0.12449) (0.6810,0.12345) (0.7389,0.12290) (0.8018,0.12283) (0.8700,0.12322)};
\addplot[rust,only marks,forget plot,mark=square*,mark options={solid},error bars/.cd,y dir=both,y explicit,error bar style={line width=.5pt,solid},error mark options={mark size=1.5pt,solid}] coordinates {(0.8,0.12214) +- (0,0.00037) (0.6,0.12465) +- (0,0.00037) (0.4,0.13810) +- (0,0.00044) (0.3,0.15406) +- (0,0.00053) (0.2,0.18431) +- (0,0.00068) (0.15,0.21027) +- (0,0.00080) (0.1,0.25145) +- (0,0.00096) (0.07,0.29049) +- (0,0.00107) (0.05,0.32802) +- (0,0.00115)};
\addplot[sea,dotted,forget plot] coordinates {(0.0460,0.25023) (0.0499,0.24689) (0.0542,0.24337) (0.0588,0.23968) (0.0638,0.23582) (0.0692,0.23180) (0.0751,0.22762) (0.0815,0.22329) (0.0884,0.21882) (0.0959,0.21422) (0.1041,0.20950) (0.1129,0.20469) (0.1226,0.19979) (0.1330,0.19484) (0.1443,0.18985) (0.1566,0.18484) (0.1699,0.17984) (0.1844,0.17488) (0.2000,0.16997) (0.2171,0.16515) (0.2355,0.16043) (0.2556,0.15585) (0.2773,0.15142) (0.3009,0.14717) (0.3265,0.14311) (0.3543,0.13927) (0.3845,0.13565) (0.4172,0.13228) (0.4527,0.12916) (0.4912,0.12629) (0.5330,0.12368) (0.5784,0.12133) (0.6276,0.11924) (0.6810,0.11741) (0.7389,0.11581) (0.8018,0.11446) (0.8700,0.11334)};
\addplot[sea,only marks,forget plot,mark=triangle*,mark options={solid},error bars/.cd,y dir=both,y explicit,error bar style={line width=.5pt,solid},error mark options={mark size=1.5pt,solid}] coordinates {(0.8,0.11417) +- (0,0.00020) (0.6,0.12003) +- (0,0.00023) (0.4,0.13369) +- (0,0.00029) (0.3,0.14711) +- (0,0.00035) (0.2,0.16985) +- (0,0.00045) (0.15,0.18738) +- (0,0.00052) (0.1,0.21175) +- (0,0.00061) (0.07,0.23114) +- (0,0.00068) (0.05,0.24670) +- (0,0.00074)};
\end{groupplot}
\end{tikzpicture}
\caption{Classification error of the minimizer of \eqref{eq:gmmtrain} at $d=1024$ with $n=\alpha d$. The lines show the theory limit \eqref{eq:gmmsym}. The marks show the empirical means over 200 training sets, with error bars of $\pm1.96$ standard errors.}\label{fig:gmm}
\end{figure}

\begin{table}[!ht]
\centering
\caption{The products in Corollary~\ref{cor:gmm} and the classification error at $\tau=0.2$ and $d=1024$. The theory limits are computed from \eqref{eq:gmmsystem} and \eqref{eq:gmmsym}. The empirical means are taken over 200 training sets, and for the products also over all $\ell$ and all $j\ne\ell$.}\label{tab:gmm}
\small
\renewcommand{\arraystretch}{1.08}
\begin{tabular*}{.92\linewidth}{@{\extracolsep{\fill}}lllrrrrr@{}}
\toprule
$k$ & $\alpha$ & & $\tfrac1{\sqrt d}\bmu_\ell^\top\widehat{\bw}_\ell$ & $\tfrac1{\sqrt d}\bmu_\ell^\top\widehat{\bw}_j$ & $\tfrac1d\norm{\widehat{\bw}_\ell}_2^2$ & $\tfrac1d\widehat{\bw}_\ell^\top\widehat{\bw}_j$ & Error\\
\midrule
$2$ & $0.5$ & theory limit & $0.7395$ & $0.1068$ & $0.0817$ & $-0.0182$ & $0.0785$ \\
 & & empirical mean & $0.7410$ & $0.1074$ & $0.0818$ & $-0.0183$ & $0.0786$ \\
\addlinespace[2pt]
 & $1$ & theory limit & $0.7831$ & $0.0921$ & $0.0870$ & $-0.0259$ & $0.0729$ \\
 & & empirical mean & $0.7835$ & $0.0913$ & $0.0869$ & $-0.0259$ & $0.0726$ \\
\addlinespace[2pt]
 & $2$ & theory limit & $0.8066$ & $0.0828$ & $0.0871$ & $-0.0296$ & $0.0670$ \\
 & & empirical mean & $0.8069$ & $0.0828$ & $0.0872$ & $-0.0296$ & $0.0671$ \\
\addlinespace[2pt]
$4$ & $0.5$ & theory limit & $0.5433$ & $0.0828$ & $0.0555$ & $-0.0032$ & $0.1983$ \\
 & & empirical mean & $0.5440$ & $0.0830$ & $0.0555$ & $-0.0032$ & $0.1986$ \\
\addlinespace[2pt]
 & $1$ & theory limit & $0.6033$ & $0.0798$ & $0.0640$ & $-0.0071$ & $0.1850$ \\
 & & empirical mean & $0.6035$ & $0.0794$ & $0.0638$ & $-0.0071$ & $0.1843$ \\
\addlinespace[2pt]
 & $2$ & theory limit & $0.6384$ & $0.0761$ & $0.0663$ & $-0.0100$ & $0.1700$ \\
 & & empirical mean & $0.6390$ & $0.0760$ & $0.0664$ & $-0.0100$ & $0.1698$ \\
\bottomrule
\end{tabular*}
\end{table}

In all 54 cases the empirical mean of the classification error differs from the theory limit by less than $0.001$ (Figure~\ref{fig:gmm}). We average the products $\frac1{\sqrt d}\bmu_\ell^\top\widehat{\bw}_j$ and $\frac1d\widehat{\bw}_\ell^\top\widehat{\bw}_j$ over the pairs with $j=\ell$ and over the pairs with $j\ne\ell$. These averages differ from their theory limits by less than $0.002$ in all cases. Table~\ref{tab:gmm} shows them for $\tau=0.2$. The products $\widehat{\bw}_\ell^\top\widehat{\bw}_j$ with $j\ne\ell$ have a large effect on the error. For $k=2$, $\alpha=2$ and $\tau=0.2$ the theory limit and the empirical mean of the error are $0.067$. If we drop $\bbE[\omega_1\omega_2]$ and replace $\bbE(\omega_1-\omega_2)^2$ by $\bbE[\omega_1^2]+\bbE[\omega_2^2]$ in \eqref{eq:gmmsym}, then we get $0.041$. At $\tau=0.05$ the error is larger for $n=d$ than for $n=d/2$, but at the best value of $\tau$ it decreases with $n$.

\section{Conclusion}\label{sec:conclusion}
We proposed a nested AO for primary optimizations over matrices $\bU$ and $\bV$ with a fixed number $k$ of columns. For convex sets and a convex--concave function $\psi_d$, Theorem~\ref{th:main} shows that the expected values of the PO and the AO differ by $o(1)$, and that the two values converge to each other in $L^1$. The rows of the design can form a fixed number of blocks, and each block can have its own covariance matrix. Theorem~\ref{th:statistics} obtains the expected values of functions of the PO solutions asymptotically from the AO solutions. In Section~\ref{sec:examples} we applied the theorems to least squares with the multivariate group LASSO. The limit of the optimal value is an optimization over three $k\times k$ matrices, and its solution gives the mean squared error. We also computed the classification error of $\ell_1$-regularized least squares for a Gaussian mixture model with $k$ classes. One AO with a linear and a quadratic test function gives the products of the columns of the classifier with the class means and with each other.

Several questions remain open. Theorem~\ref{th:main} gives no rate for the difference of the expected values. The number $k$ of columns and the number $m$ of blocks are fixed, and it would be interesting to let them grow with $d$. The proof uses the convexity of the problem, and it would be useful to know what remains true without it. Finally, we assumed that the entries of $\bA$ are Gaussian. For the vector problem, universality results extend the predictions to other designs \citep{hanshen,hulu,lahirysur}. It is natural to ask for similar results for \eqref{eq:po}.

\section*{Declaration of AI use}
\resultmark{1}{Declaration of AI use}
In this paper, the construction of the auxiliary optimization and the overall architecture of the proof was developed by the authors. We used ChatGPT and Claude to help draft the manuscript, develop the details of the proofs, formalize results in Lean, collect references, and implement the numerical experiments.

\begingroup
\small\raggedright

\endgroup
\clearpage
\appendix
\numberwithin{equation}{section}

\section{Proof of Lemma~\ref{lem:angles} (neighboring points)}\label{app:angles}
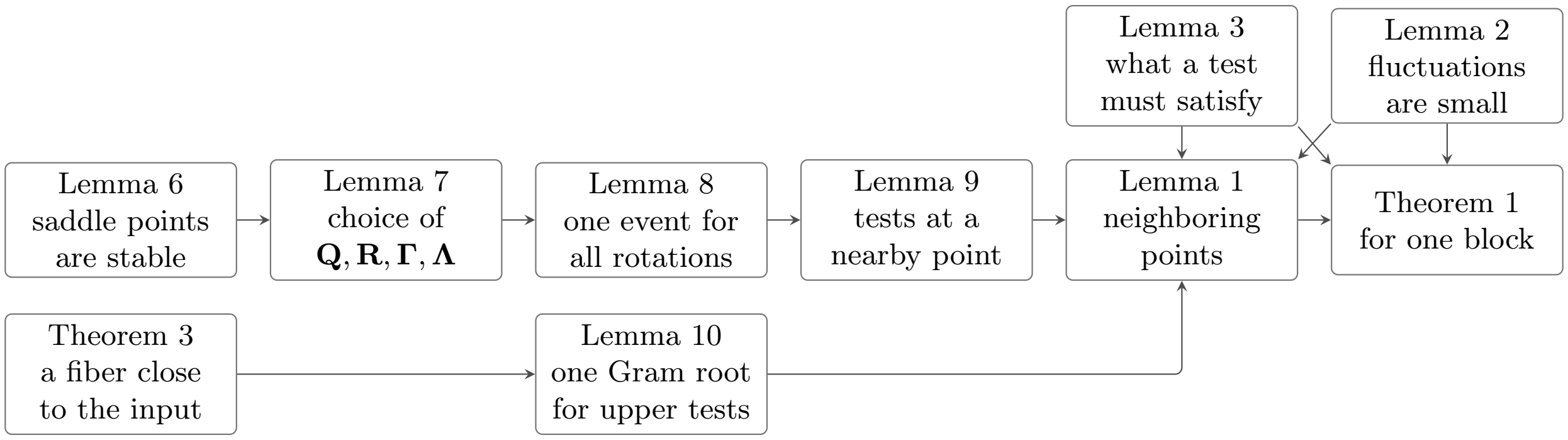
\begin{figure}[t]
\centering
\begin{tikzpicture}[x=0.975cm,y=1cm,>=stealth,
 res/.style={draw=black!55,rounded corners=2pt,align=center,font=\footnotesize,inner sep=3pt,text width=2.22cm,minimum height=1.15cm},
 dep/.style={->,black!70,rounded corners=2pt}]
\node[res] (sad) at (0,0) {\hyperref[lem:saddle]{Lemma~\ref*{lem:saddle}}\\saddle points are stable};
\node[res] (sel) at (2.86,0) {\hyperref[lem:coeff]{Lemma~\ref*{lem:coeff}}\\choice of $\bQ,\bR,\bGamma,\bLambda$};
\node[res] (con) at (5.72,0) {\hyperref[lem:conc]{Lemma~\ref*{lem:conc}}\\one event for\\all rotations};
\node[res] (one) at (8.58,0) {\hyperref[lem:onesided]{Lemma~\ref*{lem:onesided}}\\tests at a nearby point};
\node[res] (ang) at (11.44,0) {\hyperref[lem:angles]{Lemma~\ref*{lem:angles}}\\neighboring points};
\node[res] (thm) at (14.30,0) {\hyperref[th:main]{Theorem~\ref*{th:main}}\\for one block};
\node[res] (nes) at (11.44,1.62) {\hyperref[lem:nested]{Lemma~\ref*{lem:nested}}\\what a test must satisfy};
\node[res] (flu) at (14.30,1.62) {\hyperref[lem:fluct]{Lemma~\ref*{lem:fluct}}\\fluctuations are small};
\node[res] (com) at (5.72,-1.62) {\hyperref[lem:common]{Lemma~\ref*{lem:common}}\\one Gram root for upper tests};
\node[res] (fib) at (0,-1.62) {\hyperref[th:waist]{Theorem~\ref*{th:waist}}\\a fiber close to the input};
\foreach \x/\y in {sad/sel,sel/con,con/one,one/ang,ang/thm,fib/com}{\draw[dep] (\x)--(\y);}
\draw[dep] (nes)--(ang); \draw[dep] (nes.south east)--(thm.north west); \draw[dep] (flu)--(thm); \draw[dep] (flu.south west)--(ang.north east);
\draw[dep] (com.east)-|(ang.south);
\end{tikzpicture}
\caption{Order of the argument. Lemma~\ref{lem:saddle} also enters the proofs of Lemmas~\ref{lem:conc}, \ref{lem:onesided} and~\ref{lem:common} directly. Two tools, Lemma~\ref{lem:roots} on square roots and Lemma~\ref{lem:net} on finite nets of rotations, are used along the way.}\label{fig:map}
\end{figure}

\renewcommand{\theenumi}{\alph{enumi}}
\renewcommand{\labelenumi}{(\theenumi)}
In this appendix there is one block with $\bSigma_1=\bI_d$, and $n\ge k$. As in Section~\ref{sec:oneblock} we omit the index $\ell=1$. We first fix the notation. Then we prove Lemma~\ref{lem:angles} from Lemmas~\ref{lem:nested}, \ref{lem:conc}, \ref{lem:onesided} and~\ref{lem:common}. The rest of this appendix proves these lemmas. Figure~\ref{fig:map} shows how the results depend on each other.

\suppressfloats[t]

\paragraph{Conventions.}
Fix $\lambda>0$. The letter $C$ denotes a constant that depends only on $k,c_U,c_V,\bar{\alpha}$ and $\lambda$, and its value may change from line to line. In particular, $C$ does not depend on $d$, $\theta$ or $\theta'$. For matrices, $\norm{\cdot}_{\F}$, $\norm{\cdot}_{\op}$ and $\norm{\cdot}_{\nuc}$ are the Frobenius, operator and nuclear norms. For a tuple of matrices, $\norm{\cdot}_{\F}^2$ is the sum of the squared Frobenius norms, so $\norm{(\bX,\bY)}_{\F}^2=\norm{\bX}_{\F}^2+\norm{\bY}_{\F}^2$. The Euclidean norm of a vector is $\norm{\cdot}_2$. We write $\bX\succeq0$ if $\bX$ is symmetric positive semidefinite, and then $\norm{\bX}_{\F}\le\norm{\bX}_{\nuc}=\tr(\bX)$. The orthogonal group is $\mathrm{O}(k)$. By a rotation we mean a matrix $\bO\in\mathrm{O}(k)$.

We use independent standard Gaussian matrices and normalize Gram matrices by $d$,
\[
 \bZ=(\bZ_A,\bZ_G,\bZ_H)=(\sqrt d\,\bA,\sqrt n\,\bG,\sqrt d\,\bH),\qquad
 \bq(\bU)=\bU^\top\bU/d,\qquad \br(\bV)=\bV^\top\bV/d .
\]
Here $\bZ_A\in\bbR^{n\times d}$, $\bZ_G\in\bbR^{n\times k}$ and $\bZ_H\in\bbR^{d\times k}$. Then $\bS(\bU)=\sqrt n\,\bq(\bU)^{1/2}$ and $\bT(\bV)=\sqrt d\,\br(\bV)^{1/2}$. The objective \eqref{eq:path} becomes
\begin{equation}\label{eq:Ltheta}
 L_\theta(\bU,\bV)=\frac{\sin\theta}{\sqrt d}\tr(\bV^\top\bZ_A\bU)+\cos\theta\,\bigl\{\tr\bigl(\bq(\bU)^{1/2}\bZ_G^\top\bV\bigr)-\tr\bigl(\br(\bV)^{1/2}\bZ_H^\top\bU\bigr)\bigr\}+\psi_\lambda(\bU,\bV).
\end{equation}
On the feasible sets, $\norm{\bq(\bU)^{1/2}}_{\F}=\norm{\bU}_{\F}/\sqrt d\le c_U$ and $\norm{\br(\bV)^{1/2}}_{\F}=\norm{\bV}_{\F}/\sqrt d\le c_V$. We use the Gaussian Poincar\'e inequality \citep[Corollary~2.27]{gaussian} and Gaussian integration by parts \citep[Lemma~2.23]{gaussian} for Lipschitz functions. Such functions are differentiable almost everywhere by Rademacher's theorem \citep[Chapter~2, Theorem~1.4]{rademacher}.

\paragraph{Matrices in the proof.}
Let $\widehat L_\theta$ be the Lagrangian from the outline in Section~\ref{sec:lemmaoutline}, with the coefficients $\bQ,\bR,\bGamma,\bLambda$ of Lemma~\ref{lem:coeff}. In the notation above it is \eqref{eq:Lref}. Its saddle point $(\bU_0,\bV_0)\in\calC_d\times\calD_d$ is a function of $\bZ$, and $\mu_d(\theta)=\bbE\widehat L_\theta(\bU_0,\bV_0)/d$. For a rotation $\bO$ let $(\bU^G_{\bO},\bV^G_{\bO})$ and $(\bU^H_{\bO},\bV^H_{\bO})$ be the values of $(\bU_0,\bV_0)$ at the inputs $(\bZ_A,\bZ_G\bO,\bZ_H)$ and $(\bZ_A,\bZ_G,\bZ_H\bO)$. These matrices and the objective \eqref{eq:Ltheta} are functions of $\bZ$. Their values at another input $\bZ'=(\bZ_A',\bZ_G',\bZ_H')$ are denoted by $\bU^H_{\bO}(\bZ')$ and $L_\theta(\bU,\bV;\bZ')$.

\begin{proof}[Proof of Lemma~\ref{lem:angles}]
Let $\theta\in(0,\pi/2)$, $\theta'\in[0,\pi/2]$ and $0<\delta\le1$. Let $r\in(0,\delta]$ be the number in Lemma~\ref{lem:conc} for this $\delta$ and $\eta=\frac14$, and let $d$ be so large that Lemmas~\ref{lem:conc} and~\ref{lem:common} hold with these $\delta$, $r$ and $\eta$. Let $E$ be the event of Lemma~\ref{lem:conc} and $F$ the event of Lemma~\ref{lem:common}. Then
\[
 \bbP(E\cap F)\ge1-\bbP(E^c)-\bbP(F^c)\ge1-\tfrac14-\tfrac14=\tfrac12 .
\]
On $E$ the assumptions of Lemma~\ref{lem:onesided} hold at $\bZ$, and also at every input $\bZ'$ with $\norm{\bZ'-\bZ}_{\F}\le r\sqrt d$. In particular $\norm{\bZ_H}_{\F}\le C_0\sqrt d$ on $E$, with the constant $C_0$ of Lemma~\ref{lem:conc}.
Let $\beta=C\{(\theta'-\theta)^2+\sqrt\delta\}$ be the number in Lemma~\ref{lem:onesided}. By \eqref{eq:pathvalue},
\[
 d\,\Phi_{\theta'}=\min_{\bS\in\calS_{\calC}}\max_{\bT\in\calT_{\calD}}\min_{\bU\in\calC_{\bS}}\max_{\bV\in\calD_{\bT}}L_{\theta'}(\bU,\bV).
\]

\emph{Step 1. Lower bound on $E$.} For $\bS\in\calS_{\calC}$ let $\bO(\bS)$ be the rotation of Lemma~\ref{lem:onesided}(a), which is the same for all $\bU\in\calC_{\bS}$. Then
\[
 L_{\theta'}\bigl(\bU,\bV^G_{\bO(\bS)}\bigr)\ge d\,(\mu_d(\theta)-\beta)\qquad\text{for all }\bS\in\calS_{\calC}\text{ and }\bU\in\calC_{\bS} .
\]
Lemma~\ref{lem:nested}(b) with $\bV^{\bS}=\bV^G_{\bO(\bS)}$ gives
\begin{equation}\label{eq:lowerE}
 d\,\Phi_{\theta'}\ge\min_{\bS\in\calS_{\calC}}\min_{\bU\in\calC_{\bS}}L_{\theta'}\bigl(\bU,\bV^G_{\bO(\bS)}\bigr)\ge d\,(\mu_d(\theta)-\beta)\qquad\text{on }E .
\end{equation}

\emph{Step 2. Upper bound on $E\cap F$.} Lemma~\ref{lem:common} gives a root $\bS^\sharp\in\calS_{\calC}$ and, for every $\bO\in\mathrm{O}(k)$, an input $\bZ'$ with
\[
 \norm{\bZ'-\bZ}_{\F}\le r\sqrt d\qquad\text{and}\qquad\bS\bigl(\bU^H_{\bO}(\bZ')\bigr)=\bS^\sharp .
\]
For $\bT\in\calT_{\calD}$ let $\bO(\bT)$ be the rotation of Lemma~\ref{lem:onesided}(b), which is the same for all $\bV\in\calD_{\bT}$ and for all inputs. Let $\bZ'$ be the input above for $\bO=\bO(\bT)$, and let $\bU^{\bT}=\bU^H_{\bO(\bT)}(\bZ')$. Then $\bU^{\bT}\in\calC_{\bS^\sharp}$, and Lemma~\ref{lem:onesided}(b) at the input $\bZ'$ gives
\begin{equation}\label{eq:upperH}
 L_{\theta'}(\bU^{\bT},\bV;\bZ')\le d\,(\mu_d(\theta)+\beta)\qquad\text{for all }\bV\in\calD_{\bT} .
\end{equation}
If we go back from $\bZ'$ to $\bZ$, only the terms of \eqref{eq:Ltheta} with the Gaussian matrices change. For all $\bU\in\calC_d$ and $\bV\in\calD_d$,
\begin{align*}
 &\tfrac1d\bigl|L_{\theta'}(\bU,\bV;\bZ)-L_{\theta'}(\bU,\bV;\bZ')\bigr|\\
 &\quad\le\frac{\sin\theta'}{d^{3/2}}\bigl|\tr\bigl(\bV^\top(\bZ_A-\bZ_A')\bU\bigr)\bigr|+\frac{\cos\theta'}d\bigl|\tr\bigl(\bq(\bU)^{1/2}(\bZ_G-\bZ_G')^\top\bV\bigr)\bigr|\\
 &\qquad+\frac{\cos\theta'}d\bigl|\tr\bigl(\br(\bV)^{1/2}(\bZ_H-\bZ_H')^\top\bU\bigr)\bigr|\\
 &\quad\le\frac{c_Uc_V}{\sqrt d}\bigl(\norm{\bZ_A-\bZ_A'}_{\F}+\norm{\bZ_G-\bZ_G'}_{\F}+\norm{\bZ_H-\bZ_H'}_{\F}\bigr)
 \le\frac{\sqrt3\,c_Uc_V}{\sqrt d}\,\norm{\bZ-\bZ'}_{\F}\le\sqrt3\,c_Uc_V\,\delta .
\end{align*}
Since $\delta\le\sqrt\delta$, we can put $\beta'=C\{(\theta'-\theta)^2+\sqrt\delta\}$ with a sufficiently large $C$, so that $\beta'\ge\beta+\sqrt3\,c_Uc_V\,\delta$. With \eqref{eq:upperH}, for all $\bT\in\calT_{\calD}$ and $\bV\in\calD_{\bT}$,
\[
 \tfrac1dL_{\theta'}(\bU^{\bT},\bV)\le\tfrac1dL_{\theta'}(\bU^{\bT},\bV;\bZ')+\sqrt3\,c_Uc_V\,\delta\le\mu_d(\theta)+\beta' .
\]
Lemma~\ref{lem:nested}(c) gives
\[
 d\,\Phi_{\theta'}\le\max_{\bT\in\calT_{\calD}}\,\max_{\bV\in\calD_{\bT}}L_{\theta'}(\bU^{\bT},\bV)\le d\,(\mu_d(\theta)+\beta')\qquad\text{on }E\cap F .
\]
Together with \eqref{eq:lowerE},
\begin{equation}\label{eq:onEF}
 |\Phi_{\theta'}-\mu_d(\theta)|\le\beta'\qquad\text{on }E\cap F .
\end{equation}

\emph{Step 3. From the event to the mean.} By the triangle inequality and \eqref{eq:onEF},
\[
 \bone_{E\cap F}\,|\bbE\Phi_{\theta'}-\mu_d(\theta)|\le\bone_{E\cap F}\,|\Phi_{\theta'}-\bbE\Phi_{\theta'}|+\bone_{E\cap F}\,\beta' .
\]
Take expectations and divide by $\bbP(E\cap F)\ge\frac12$. By Cauchy--Schwarz and Lemma~\ref{lem:fluct},
\begin{equation}\label{eq:one-angle}
 |\bbE\Phi_{\theta'}-\mu_d(\theta)|\le\beta'+2\,\bbE|\Phi_{\theta'}-\bbE\Phi_{\theta'}|\le\beta'+2\sqrt{\var(\Phi_{\theta'})}\le\beta'+\frac{2\sqrt3\,c_Uc_V}{\sqrt d} .
\end{equation}
The left side is a deterministic number. So the bound \eqref{eq:onEF} on an event of probability at least $\frac12$ suffices, and we need no bound on the complement.

\emph{Step 4. The mean absolute error.} By Lemma~\ref{lem:fluct} and \eqref{eq:one-angle},
\begin{align*}
 \bbE|\Phi_{\theta'}-\mu_d(\theta)|&\le\bbE|\Phi_{\theta'}-\bbE\Phi_{\theta'}|+|\bbE\Phi_{\theta'}-\mu_d(\theta)|
 \le\frac{\sqrt3\,c_Uc_V}{\sqrt d}+\beta'+\frac{2\sqrt3\,c_Uc_V}{\sqrt d}\\
 &=C_\lambda(\theta'-\theta)^2+C_\lambda\sqrt\delta+\frac{3\sqrt3\,c_Uc_V}{\sqrt d} ,
\end{align*}
where $C_\lambda$ is the constant in $\beta'$. It does not depend on $d$, $\delta$, $\theta$ or $\theta'$. Let $\varepsilon>0$ and choose $\delta\in(0,1]$ with $C_\lambda\sqrt\delta\le\varepsilon/2$. Lemma~\ref{lem:conc} with this $\delta$ and $\eta=\frac14$ gives the number $r$, which does not depend on $d$ or $\theta$. So there is a $d(\varepsilon)$ such that, for all $d\ge d(\varepsilon)$, Lemma~\ref{lem:conc} holds with $\delta$, $r$ and $\eta=\frac14$, Lemma~\ref{lem:common} holds with $r$ and $\eta=\frac14$, and $3\sqrt3\,c_Uc_V/\sqrt d\le\varepsilon/2$. Hence
\[
 \bbE|\Phi_{\theta'}-\mu_d(\theta)|\le C_\lambda(\theta'-\theta)^2+\varepsilon\qquad\text{for all }d\ge d(\varepsilon),\ \theta\in(0,\pi/2)\text{ and }\theta'\in[0,\pi/2] .
\]
We may assume $d(1)\le d(\frac12)\le d(\frac13)\le\cdots$. For $d\ge d(1)$ let $\varepsilon_d=1/j_d$, where $j_d$ is the largest $j\in\{1,\ldots,d\}$ with $d(\frac1j)\le d$. Then $\varepsilon_d\to0$, and the last bound with $\varepsilon=\varepsilon_d$ is \eqref{eq:angles}.
\end{proof}

\paragraph{The remaining proofs.}
It remains to prove the lemmas used above and the two facts about nested values quoted in Sections~\ref{sec:main} and~\ref{sec:outline}, which are parts (a) and (d) of Lemma~\ref{lem:nested}. Each result below is proved where it is stated and uses only results stated before it. The one exception is the Gaussian waist inequality of Klartag, Theorem~\ref{th:waist}, which we cite. None of these proofs uses Lemma~\ref{lem:angles}.

\subsection{Tests for nested values}\label{app:tests}
We bound nested values by choosing one test matrix for each root. The order of the extrema determines what a test may depend on. The next lemma and its proof hold for several blocks as well, with the sets \eqref{eq:sets}. Sections~\ref{sec:main} and~\ref{sec:severalblocks} use part (a) in this generality.

\begin{lemma}[Nested values]\label{lem:nested}
\resultmark{3}{Lemma \thelemma. Nested values}
For a continuous function $L:\calC_d\times\calD_d\to\bbR$, let
\[
 \calV(L)=\min_{\bS\in\calS_{\calC}}\max_{\bT\in\calT_{\calD}}\min_{\bU\in\calC_{\bS}}\max_{\bV\in\calD_{\bT}}L(\bU,\bV).
\]
\begin{parts}
\item All four extrema are attained, and $|\calV(L)-\calV(L')|\le\sup_{\calC_d\times\calD_d}|L-L'|$.
\item \emph{Lower test.} If each $\bS\in\calS_{\calC}$ has a $\bV^{\bS}\in\calD_d$ with $L(\bU,\bV^{\bS})\ge x$ for all $\bU\in\calC_{\bS}$, then $\calV(L)\ge x$.
\item \emph{Upper test.} Let $\bS^\sharp\in\calS_{\calC}$. If each $\bT\in\calT_{\calD}$ has a $\bU^{\bT}\in\calC_{\bS^\sharp}$ with $L(\bU^{\bT},\bV)\le x$ for all $\bV\in\calD_{\bT}$, then $\calV(L)\le x$.
\item If $(\bU_*,\bV_*)$ is a saddle point of $L$ on $\calC_d\times\calD_d$, then $\calV(L)=L(\bU_*,\bV_*)$. The four extrema are attained at $\bS(\bU_*)$, $\bT(\bV_*)$, $\bU_*$ and $\bV_*$.
\end{parts}
\end{lemma}
\begin{proof}
(a) The sets $\calS_{\calC},\calT_{\calD}$ and all sets $\calC_{\bS},\calD_{\bT}$ are compact, and the maps $\bS(\cdot),\bT(\cdot)$ are continuous. Let $M(\bU,\bT)=\max_{\bV\in\calD_{\bT}}L(\bU,\bV)$ and $v(\bS,\bT)=\min_{\bU\in\calC_{\bS}}M(\bU,\bT)$. For fixed $\bT$ the function $M$ is lower semicontinuous in $\bU$, as a maximum of continuous functions, so the minimum over $\calC_{\bS}$ is attained. For every $a\in\bbR$,
\[
 \{\bS:v(\bS,\bT)\le a\}=\{\bS(\bU):M(\bU,\bT)\le a\},\qquad
 \{\bT:M(\bU,\bT)\ge a\}=\{\bT(\bV):L(\bU,\bV)\ge a\}.
\]
The sets on the right are continuous images of compact sets, hence closed. So $v$ is lower semicontinuous in $\bS$ and $M$ is upper semicontinuous in $\bT$. As a minimum of such functions, $v$ is also upper semicontinuous in $\bT$, and its maximum over $\bT$ is attained. This maximum is lower semicontinuous in $\bS$, so the outer minimum is attained too. For the second claim let $c=\sup_{\calC_d\times\calD_d}|L-L'|$. Then $L'-c\le L\le L'+c$ on $\calC_d\times\calD_d$, and hence $\calV(L')-c\le\calV(L)\le\calV(L')+c$.

(b) Since $\bV^{\bS}\in\calD_{\bT(\bV^{\bS})}$, we have for every $\bS\in\calS_{\calC}$
\[
 \max_{\bT\in\calT_{\calD}}v(\bS,\bT)\ge v\bigl(\bS,\bT(\bV^{\bS})\bigr)\ge\min_{\bU\in\calC_{\bS}}L(\bU,\bV^{\bS})\ge x .
\]
Take the minimum over $\bS$.

(c) Since $\bU^{\bT}\in\calC_{\bS^\sharp}$ for every $\bT$,
\[
 \calV(L)\le\max_{\bT\in\calT_{\calD}}v(\bS^\sharp,\bT)\le\max_{\bT\in\calT_{\calD}}\,\max_{\bV\in\calD_{\bT}}L(\bU^{\bT},\bV)\le x .
\]

(d) The pair $(\bU_*,\bV_*)$ lies in $\calC_{\bS}\times\calD_{\bT}$ only if $\bS=\bS(\bU_*)$ and $\bT=\bT(\bV_*)$. For other roots the inner value can differ from $L(\bU_*,\bV_*)$, but this does not change $\calV(L)$. Indeed, $L(\bU_*,\bV)\le L(\bU_*,\bV_*)\le L(\bU,\bV_*)$ for all $\bU\in\calC_d$ and $\bV\in\calD_d$, and hence on all subsets $\calC_{\bS}$ and $\calD_{\bT}$. Since $\bU_*\in\calC_{\bS(\bU_*)}$ and $\bV_*\in\calD_{\bT(\bV_*)}$,
\begin{align*}
 \min_{\bU\in\calC_{\bS(\bU_*)}}\max_{\bV\in\calD_{\bT}}L(\bU,\bV)&\le\max_{\bV\in\calD_{\bT}}L(\bU_*,\bV)\le L(\bU_*,\bV_*)&&\text{for every }\bT\in\calT_{\calD},\\
 \min_{\bU\in\calC_{\bS}}\max_{\bV\in\calD_{\bT(\bV_*)}}L(\bU,\bV)&\ge\min_{\bU\in\calC_{\bS}}L(\bU,\bV_*)\ge L(\bU_*,\bV_*)&&\text{for every }\bS\in\calS_{\calC}.
\end{align*}
In the outer minimum choose $\bS=\bS(\bU_*)$. The first line gives $\calV(L)\le L(\bU_*,\bV_*)$. For every $\bS$, choose $\bT=\bT(\bV_*)$ in the maximum over $\bT$. The second line gives $\calV(L)\ge L(\bU_*,\bV_*)$. For $\bS=\bS(\bU_*)$ and $\bT=\bT(\bV_*)$ all these inequalities are equalities, so the extrema are attained as claimed.
\end{proof}
\noindent
The matrices $\bV^{\bS}$ in (b) may have different roots. The matrices $\bU^{\bT}$ in (c) must share the root $\bS^\sharp$, because $\bS$ is chosen before $\bT$. Section~\ref{app:common} deals with this constraint.

\subsection{Two tools}\label{app:tools}
The first lemma compares square roots and aligns them by a rotation. The second turns bounds for one rotation into bounds for finitely many.

\begin{lemma}[Square roots and overlaps]\label{lem:roots}
\resultmark{3}{Lemma \thelemma. Square roots and overlaps}
Let $\bP,\bP',\bGamma,\bB$ be $k\times k$ matrices.
\begin{parts}
\item If $\bP,\bP'\succeq0$, then $\norm{\bP^{1/2}-\bP'^{1/2}}_{\F}^2\le k\norm{\bP-\bP'}_{\F}$.
\item If $\bB$ is symmetric, there is an $\bO\in\mathrm{O}(k)$ with $\tr(\bB\bO\bP\bGamma)=\norm{\bP\bGamma\bB}_{\nuc}$. For all matrices $\bX,\bY$ of the same size with $k$ columns, at least $k$ rows and $\bY^\top\bY=\bB^2$, it satisfies
\[
 \tr(\bGamma^\top\bX^\top\bY)\le\tr(\bB\bO\bP\bGamma)+\bigl\|(\bX^\top\bX)^{1/2}-\bP\bigr\|_{\F}\,\norm{\bGamma}_{\F}\,\norm{\bB}_{\F}.
\]
\end{parts}
\end{lemma}
\begin{proof}
(a) Choose an orthonormal basis in which $\bD=\bP^{1/2}-\bP'^{1/2}$ is diagonal, with entries $v_i$. Let $a_i,a_i'\ge0$ be the diagonal entries of $\bP^{1/2},\bP'^{1/2}$ in this basis, so that $v_i=a_i-a_i'$. Since $\bP-\bP'=\bD\bP^{1/2}+\bP'^{1/2}\bD$, the $i$-th diagonal entry of $\bP-\bP'$ is $v_i(a_i+a_i')$. Hence $v_i^2\le|v_i|(a_i+a_i')\le\norm{\bP-\bP'}_{\F}$. Sum over $i$.

(b) We have $\tr(\bB\bW\bP\bGamma)=\tr(\bW\bP\bGamma\bB)$ for every $k\times k$ matrix $\bW$. By the singular value decomposition of $\bP\bGamma\bB$, the maximum of this expression over all $\bW$ with $\norm{\bW}_{\op}\le1$ is $\norm{\bP\bGamma\bB}_{\nuc}$, and it is attained at some $\bO\in\mathrm{O}(k)$. Now write $\bX=\bE(\bX^\top\bX)^{1/2}$ and $\bY=\bE'\bB$ with $\bE^\top\bE=\bE'^\top\bE'=\bI_k$. This is possible because there are at least $k$ rows. Let $\bW=\bE'^\top\bE$, so that $\norm{\bW}_{\op}\le1$. Then
\begin{align*}
 \tr(\bGamma^\top\bX^\top\bY)&=\tr(\bY^\top\bX\bGamma)=\tr\bigl(\bB\bW(\bX^\top\bX)^{1/2}\bGamma\bigr)\\
 &=\tr(\bB\bW\bP\bGamma)+\tr\bigl(\bB\bW\{(\bX^\top\bX)^{1/2}-\bP\}\bGamma\bigr)\\
 &\le\tr(\bB\bO\bP\bGamma)+\norm{\bB}_{\F}\,\norm{\bW}_{\op}\,\bigl\|(\bX^\top\bX)^{1/2}-\bP\bigr\|_{\F}\,\norm{\bGamma}_{\F}.
\end{align*}
The claim follows from $\norm{\bW}_{\op}\le1$.
\end{proof}

\begin{lemma}[Finite nets of rotations]\label{lem:net}
\resultmark{3}{Lemma \thelemma. Finite nets of rotations}
Let $r>0$.
\begin{parts}
\item There is a finite set $\calM_r\subset\mathrm{O}(k)$, which depends only on $r$ and $k$, such that every $\bO\in\mathrm{O}(k)$ has an $\bO'\in\calM_r$ with $\norm{\bO-\bO'}_{\F}\le r$.
\item Let $\eta\in(0,1)$, and let $\calK\subset\bbR^{n\times d}\times\bbR^{n\times k}\times\bbR^{d\times k}$ be a Borel set with $\bbP(\bZ\in\calK)\ge1-\eta/(1+2|\calM_r|)$. Then
\[
 \bbP\Bigl(\{\bZ\in\calK\}\cap\bigcap_{\bO\in\calM_r}\{(\bZ_A,\bZ_G\bO,\bZ_H)\in\calK\}\cap\bigcap_{\bO\in\calM_r}\{(\bZ_A,\bZ_G,\bZ_H\bO)\in\calK\}\Bigr)\ge1-\eta .
\]
\end{parts}
\end{lemma}
\begin{proof}
(a) The group $\mathrm{O}(k)$ is compact, so finitely many balls of radius $r$ with centers in it cover it. Let $\calM_r$ be the set of their centers.

(b) Fix $\bO\in\calM_r$. The rows of $\bZ_G$ are independent $\calN(0,\bI_k)$ vectors, and $\bO$ is deterministic, so $\bZ_G\bO$ has the law of $\bZ_G$. Since $\bZ_G$ is independent of $(\bZ_A,\bZ_H)$, the input $(\bZ_A,\bZ_G\bO,\bZ_H)$ has the law of $\bZ$. The same argument applies to $(\bZ_A,\bZ_G,\bZ_H\bO)$. By the union bound, the complement of the intersection has probability at most
\begin{align*}
 \bbP(\bZ\notin\calK)&+\sum_{\bO\in\calM_r}\bbP\bigl((\bZ_A,\bZ_G\bO,\bZ_H)\notin\calK\bigr)+\sum_{\bO\in\calM_r}\bbP\bigl((\bZ_A,\bZ_G,\bZ_H\bO)\notin\calK\bigr)\\
 &=(1+2|\calM_r|)\,\bbP(\bZ\notin\calK)\le\eta . \qedhere
\end{align*}
\end{proof}

\subsection{The reference pair}\label{app:reference}
Our test matrices are saddle points of a convex--concave problem. We first collect four general facts about such saddle points.

\begin{lemma}[Saddle points]\label{lem:saddle}
\resultmark{3}{Lemma \thelemma. Saddle points}
Let $L:\calC_d\times\calD_d\to\bbR$ be continuous. Suppose that, for some symmetric $k\times k$ matrices $\bM_U,\bM_V$ with $\bM_U-\lambda\bI_k\succeq0$ and $\bM_V-\lambda\bI_k\succeq0$, the function $L(\bU,\bV)-\frac12\tr(\bM_U\bU^\top\bU)$ is convex in $\bU$ and $L(\bU,\bV)+\frac12\tr(\bM_V\bV^\top\bV)$ is concave in $\bV$. For $\bF\in\bbR^{d\times k}$ and $\bK\in\bbR^{n\times k}$ define $L_{\bF,\bK}:\calC_d\times\calD_d\to\bbR$ by
\[
 L_{\bF,\bK}(\bU,\bV)=L(\bU,\bV)+\tr(\bF^\top\bU)+\tr(\bK^\top\bV).
\]
\begin{parts}
\item \emph{Growth.} There is a unique saddle point of $L$, that is, a unique $(\bU_0,\bV_0)\in\calC_d\times\calD_d$ with $L(\bU_0,\bV)\le L(\bU_0,\bV_0)\le L(\bU,\bV_0)$ for all $(\bU,\bV)\in\calC_d\times\calD_d$. With $v=L(\bU_0,\bV_0)$, all such $(\bU,\bV)$ satisfy
\begin{equation}\label{eq:growth}
\begin{aligned}
 L(\bU,\bV_0)&\ge v+\tfrac12\tr\bigl(\bM_U(\bU-\bU_0)^\top(\bU-\bU_0)\bigr),\\
 L(\bU_0,\bV)&\le v-\tfrac12\tr\bigl(\bM_V(\bV-\bV_0)^\top(\bV-\bV_0)\bigr).
\end{aligned}
\end{equation}
\item \emph{Stability.} If $(\bU_0,\bV_0)$ and $(\bU_0',\bV_0')$ are the saddle points of $L_{\bF,\bK}$ and $L_{\bF',\bK'}$, then
\begin{equation}\label{eq:stab}
 \lambda\norm{(\bU_0'-\bU_0,\bV_0'-\bV_0)}_{\F}^2\le-\tr\bigl((\bF'-\bF)^\top(\bU_0'-\bU_0)\bigr)+\tr\bigl((\bK'-\bK)^\top(\bV_0'-\bV_0)\bigr).
\end{equation}
Hence $\norm{(\bU_0'-\bU_0,\bV_0'-\bV_0)}_{\F}\le\lambda^{-1}\norm{(\bF'-\bF,\bK'-\bK)}_{\F}$.
\item \emph{Continuity.} Let $\xi$ range over a metric space, and for each $\xi$ let $L_\xi:\calC_d\times\calD_d\to\bbR$ satisfy the assumptions of the lemma, with the same $\lambda$ and with matrices $\bM_U,\bM_V$ that may depend on $\xi$. If $L_\xi(\bU,\bV)$ is jointly continuous in $(\xi,\bU,\bV)$, then the saddle point of $L_\xi$ is a continuous function of $\xi$.
\item \emph{Derivative in $(\bF,\bK)$.} Consider the map from $\bbR^{d\times k}\times\bbR^{n\times k}$ to $\calC_d\times\calD_d$ that assigns to $(\bF,\bK)$ the saddle point $(\bU_0,\bV_0)$ of $L_{\bF,\bK}$. Suppose that it is differentiable at some $(\bF,\bK)$, and let $D$ be its derivative there. This is the linear map of $\bbR^{d\times k}\times\bbR^{n\times k}$ into itself such that $(\bX',\bY')=D[\bX,\bY]$ is the derivative at $s=0$ of the saddle point of $L_{\bF+s\bX,\bK+s\bY}$. Then $D$ is symmetric, that is, for all indices
\[
 \frac{\partial(\bU_0)_{ja}}{\partial\bF_{j'b}}=\frac{\partial(\bU_0)_{j'b}}{\partial\bF_{ja}},\qquad
 \frac{\partial(\bV_0)_{ia}}{\partial\bK_{i'b}}=\frac{\partial(\bV_0)_{i'b}}{\partial\bK_{ia}},\qquad
 \frac{\partial(\bU_0)_{ja}}{\partial\bK_{ib}}=\frac{\partial(\bV_0)_{ib}}{\partial\bF_{ja}} .
\]
Moreover, for all $\bX\in\bbR^{d\times k}$ and $\bY\in\bbR^{n\times k}$,
\begin{equation}\label{eq:derivative-sign}
 \lambda\norm{(\bX',\bY')}_{\F}^2\le-\tr(\bX^\top\bX')+\tr(\bY^\top\bY').
\end{equation}
In particular $\norm{D}_{\op}\le1/\lambda$, that is, $\norm{(\bX',\bY')}_{\F}\le\lambda^{-1}\norm{(\bX,\bY)}_{\F}$. If $\bY=0$, then $\tr(\bX^\top\bX')\le0$. If $\bX=0$, then $\tr(\bY^\top\bY')\ge0$.
\end{parts}
\end{lemma}
\begin{proof}
(a) \emph{Existence.} The function $L$ is convex in $\bU$ and concave in $\bV$. By Sion's theorem \citep{sion}, $\min_{\bU}\max_{\bV}L=\max_{\bV}\min_{\bU}L$. By compactness and continuity, the outer minimum on the left is attained at some $\bU_0$ and the outer maximum on the right at some $\bV_0$. Then $\max_{\bV}L(\bU_0,\bV)=\min_{\bU}L(\bU,\bV_0)$. Since $\min_{\bU}L(\bU,\bV_0)\le L(\bU_0,\bV_0)\le\max_{\bV}L(\bU_0,\bV)$, the three numbers agree, and $(\bU_0,\bV_0)$ is a saddle point.

\emph{Growth in $\bU$.} Let $\bU\in\calC_d$, $0<s<1$ and $\bU_s=\bU_0+s(\bU-\bU_0)\in\calC_d$. Since $L(\bU,\bV_0)-\frac12\tr(\bM_U\bU^\top\bU)$ is convex in $\bU$,
\[
 L(\bU_s,\bV_0)\le(1-s)v+s\,L(\bU,\bV_0)-\tfrac12s(1-s)\tr\bigl(\bM_U(\bU-\bU_0)^\top(\bU-\bU_0)\bigr).
\]
Here $L(\bU_s,\bV_0)\ge v$, because $\bU_0$ minimizes $L(\cdot,\bV_0)$. Subtract $(1-s)v$ and divide by $s$ to get
\[
 L(\bU,\bV_0)\ge v+\tfrac12(1-s)\tr\bigl(\bM_U(\bU-\bU_0)^\top(\bU-\bU_0)\bigr).
\]
For $s\downarrow0$ this is the first bound in \eqref{eq:growth}.

\emph{Growth in $\bV$.} Let $\bV\in\calD_d$, $0<s<1$ and $\bV_s=\bV_0+s(\bV-\bV_0)\in\calD_d$. Since $L(\bU_0,\bV)+\frac12\tr(\bM_V\bV^\top\bV)$ is concave in $\bV$,
\[
 L(\bU_0,\bV_s)\ge(1-s)v+s\,L(\bU_0,\bV)+\tfrac12s(1-s)\tr\bigl(\bM_V(\bV-\bV_0)^\top(\bV-\bV_0)\bigr).
\]
Here $L(\bU_0,\bV_s)\le v$, because $\bV_0$ maximizes $L(\bU_0,\cdot)$. Subtract $(1-s)v$ and divide by $s$ to get
\[
 L(\bU_0,\bV)\le v-\tfrac12(1-s)\tr\bigl(\bM_V(\bV-\bV_0)^\top(\bV-\bV_0)\bigr).
\]
For $s\downarrow0$ this is the second bound.

The proof of \eqref{eq:growth} applies to every saddle point. Uniqueness follows in (b).

(b) Let $(\bU_0,\bV_0)$ be a saddle point of $L_{\bF,\bK}$ and $(\bU_0',\bV_0')$ one of $L_{\bF',\bK'}$. Both functions satisfy the assumptions of the lemma with the same $\bM_U$ and $\bM_V$. Use \eqref{eq:growth} for $L_{\bF,\bK}$ at $(\bU_0',\bV_0')$ and for $L_{\bF',\bK'}$ at $(\bU_0,\bV_0)$. In each case, subtract the second bound from the first. The saddle values cancel, and
\begin{align*}
 L_{\bF,\bK}(\bU_0',\bV_0)-L_{\bF,\bK}(\bU_0,\bV_0')&\ge\tfrac\lambda2\norm{(\bU_0'-\bU_0,\bV_0'-\bV_0)}_{\F}^2,\\
 L_{\bF',\bK'}(\bU_0,\bV_0')-L_{\bF',\bK'}(\bU_0',\bV_0)&\ge\tfrac\lambda2\norm{(\bU_0'-\bU_0,\bV_0'-\bV_0)}_{\F}^2.
\end{align*}
By definition,
\[
 (L_{\bF,\bK}-L_{\bF',\bK'})(\bU,\bV)=-\tr\bigl((\bF'-\bF)^\top\bU\bigr)-\tr\bigl((\bK'-\bK)^\top\bV\bigr).
\]
So the sum of the two lines is
\begin{align*}
 \lambda\norm{(\bU_0'-\bU_0,\bV_0'-\bV_0)}_{\F}^2&\le(L_{\bF,\bK}-L_{\bF',\bK'})(\bU_0',\bV_0)-(L_{\bF,\bK}-L_{\bF',\bK'})(\bU_0,\bV_0')\\
 &=-\tr\bigl((\bF'-\bF)^\top(\bU_0'-\bU_0)\bigr)+\tr\bigl((\bK'-\bK)^\top(\bV_0'-\bV_0)\bigr)\\
 &\le\norm{(\bF'-\bF,\bK'-\bK)}_{\F}\,\norm{(\bU_0'-\bU_0,\bV_0'-\bV_0)}_{\F}.
\end{align*}
The first two lines are \eqref{eq:stab}. The last line is Cauchy--Schwarz. Divide by its last factor and by $\lambda$ to get the second claim. If $\bF=\bF'$ and $\bK=\bK'$, the two saddle points agree. This proves uniqueness.

(c) Let $\xi_i\to\xi$, and let $(\bU_i,\bV_i)$ be the saddle point of $L_{\xi_i}$. Since $\calC_d\times\calD_d$ is compact, every subsequence has a further subsequence along which $(\bU_i,\bV_i)$ converges to some $(\bU_*,\bV_*)\in\calC_d\times\calD_d$. For all $(\bU,\bV)\in\calC_d\times\calD_d$ we have $L_{\xi_i}(\bU_i,\bV)\le L_{\xi_i}(\bU,\bV_i)$. By joint continuity, $L_\xi(\bU_*,\bV)\le L_\xi(\bU,\bV_*)$. Taking $\bU=\bU_*$ and then $\bV=\bV_*$ shows that $(\bU_*,\bV_*)$ is a saddle point of $L_\xi$. By (a) there is only one. So every subsequence of $(\bU_i,\bV_i)$ has a further subsequence with the same limit, and the whole sequence converges to the saddle point of $L_\xi$.

(d) \emph{The saddle value.} Let $v:\bbR^{d\times k}\times\bbR^{n\times k}\to\bbR$ map $(\bF,\bK)$ to the saddle value of $L_{\bF,\bK}$. We show that $v$ is differentiable everywhere and that its gradient is the saddle point $(\bU_0,\bV_0)$ (compare Danskin's theorem, \citealp{danskin}). Let primes denote evaluation at $(\bF',\bK')$. By definition,
\[
 L_{\bF',\bK'}(\bU,\bV)=L_{\bF,\bK}(\bU,\bV)+\tr\bigl((\bF'-\bF)^\top\bU\bigr)+\tr\bigl((\bK'-\bK)^\top\bV\bigr).
\]
Since $\bU_0'$ minimizes $L_{\bF',\bK'}(\cdot,\bV_0')$ and $\bV_0$ maximizes $L_{\bF,\bK}(\bU_0,\cdot)$,
\begin{align*}
 v'\le L_{\bF',\bK'}(\bU_0,\bV_0')&=L_{\bF,\bK}(\bU_0,\bV_0')+\tr\bigl((\bF'-\bF)^\top\bU_0\bigr)+\tr\bigl((\bK'-\bK)^\top\bV_0'\bigr)\\
 &\le v+\tr\bigl((\bF'-\bF)^\top\bU_0\bigr)+\tr\bigl((\bK'-\bK)^\top\bV_0'\bigr).
\end{align*}
Since $\bV_0'$ maximizes $L_{\bF',\bK'}(\bU_0',\cdot)$ and $\bU_0$ minimizes $L_{\bF,\bK}(\cdot,\bV_0)$,
\begin{align*}
 v'\ge L_{\bF',\bK'}(\bU_0',\bV_0)&=L_{\bF,\bK}(\bU_0',\bV_0)+\tr\bigl((\bF'-\bF)^\top\bU_0'\bigr)+\tr\bigl((\bK'-\bK)^\top\bV_0\bigr)\\
 &\ge v+\tr\bigl((\bF'-\bF)^\top\bU_0'\bigr)+\tr\bigl((\bK'-\bK)^\top\bV_0\bigr).
\end{align*}
By Cauchy--Schwarz and (b),
\begin{align*}
 \bigl|\tr\bigl((\bK'-\bK)^\top(\bV_0'-\bV_0)\bigr)\bigr|&\le\norm{\bK'-\bK}_{\F}\,\norm{\bV_0'-\bV_0}_{\F}\le\lambda^{-1}\norm{(\bF'-\bF,\bK'-\bK)}_{\F}^2,\\
 \bigl|\tr\bigl((\bF'-\bF)^\top(\bU_0'-\bU_0)\bigr)\bigr|&\le\norm{\bF'-\bF}_{\F}\,\norm{\bU_0'-\bU_0}_{\F}\le\lambda^{-1}\norm{(\bF'-\bF,\bK'-\bK)}_{\F}^2.
\end{align*}
Use the first line in the upper bound for $v'$ and the second line in the lower bound. This gives
\[
 \bigl|v'-v-\tr\bigl((\bF'-\bF)^\top\bU_0\bigr)-\tr\bigl((\bK'-\bK)^\top\bV_0\bigr)\bigr|\le\lambda^{-1}\norm{(\bF'-\bF,\bK'-\bK)}_{\F}^2 ,
\]
which is the claim, that is, $\partial v/\partial\bF=\bU_0$ and $\partial v/\partial\bK=\bV_0$.

\emph{Symmetry.} The second derivative of a function is symmetric at every point where its gradient is differentiable. For $v$ this gives the three identities in (d). For example, the third one is $\partial^2v/(\partial\bK_{ib}\,\partial\bF_{ja})=\partial^2v/(\partial\bF_{ja}\,\partial\bK_{ib})$.

\emph{The bound \eqref{eq:derivative-sign}.} Take $\bF'=\bF+s\bX$ and $\bK'=\bK+s\bY$ in \eqref{eq:stab} and divide by $s^2$,
\[
 \lambda\,\Bigl\|\Bigl(\frac{\bU_0'-\bU_0}s,\frac{\bV_0'-\bV_0}s\Bigr)\Bigr\|_{\F}^2\le-\tr\Bigl(\bX^\top\,\frac{\bU_0'-\bU_0}s\Bigr)+\tr\Bigl(\bY^\top\,\frac{\bV_0'-\bV_0}s\Bigr).
\]
As $s\to0$ the two quotients converge to $\bX'$ and $\bY'$, and \eqref{eq:derivative-sign} follows.

\emph{Norm and signs.} By \eqref{eq:derivative-sign} and Cauchy--Schwarz,
\[
 0\le\lambda\norm{(\bX',\bY')}_{\F}^2\le-\tr(\bX^\top\bX')+\tr(\bY^\top\bY')\le\norm{(\bX,\bY)}_{\F}\,\norm{(\bX',\bY')}_{\F}.
\]
So $\norm{(\bX',\bY')}_{\F}\le\lambda^{-1}\norm{(\bX,\bY)}_{\F}$. For $\bY=0$ we get $\tr(\bX^\top\bX')\le0$, and for $\bX=0$ we get $\tr(\bY^\top\bY')\ge0$.
\end{proof}

\paragraph{The reference objective.}
The objective $L_\theta$ is not convex--concave, because of the roots $\bq(\bU)^{1/2}$ and $\br(\bV)^{1/2}$ in \eqref{eq:Ltheta}. We replace it by the Lagrangian of the inner problem in \eqref{eq:pathvalue}. Let $\bQ,\bR,\bGamma,\bLambda$ be $k\times k$ matrices with
\begin{equation}\label{eq:domain}
 \bQ,\bR,\bGamma,\bLambda\succeq0,\quad\tr(\bQ)\le c_U^2,\quad\tr(\bR)\le c_V^2,\quad
 \tr(\bGamma)\le\bar{\alpha}k/\lambda,\quad \tr(\bLambda)\le k/\lambda .
\end{equation}
For $\bS=\sqrt n\,\bQ^{1/2}$ and $\bT=\sqrt d\,\bR^{1/2}$, the inner problem is to minimize over all $\bU\in\calC_d$ with $\bq(\bU)=\bQ$ the maximum of $L_\theta(\bU,\bV)$ over all $\bV\in\calD_d$ with $\br(\bV)=\bR$. Under these constraints the roots in \eqref{eq:Ltheta} are $\bQ^{1/2}$ and $\bR^{1/2}$, so all Gaussian terms are linear. The constraints, however, are not convex. We move them into the objective with the multipliers $\frac{\cos^2\theta}2\bGamma$ and $\frac{\cos^2\theta}2\bLambda$ and obtain
\begin{equation}\label{eq:Lref}
\begin{aligned}
 \widehat L_\theta(\bU,\bV)={}&\frac{\sin\theta}{\sqrt d}\tr(\bV^\top\bZ_A\bU)
 +\cos\theta\,\bigl\{\tr(\bQ^{1/2}\bZ_G^\top\bV)-\tr(\bR^{1/2}\bZ_H^\top\bU)\bigr\}+\psi_\lambda(\bU,\bV)\\
 &+\frac{\cos^2\theta}2\bigl\{\tr\bigl(\bGamma(\bU^\top\bU-d\bQ)\bigr)-\tr\bigl(\bLambda(\bV^\top\bV-d\bR)\bigr)\bigr\}.
\end{aligned}
\end{equation}
If $\bq(\bU)=\bQ$ and $\br(\bV)=\bR$, then $\widehat L_\theta(\bU,\bV)=L_\theta(\bU,\bV)$. Lemma~\ref{lem:saddle} applies to $\widehat L_\theta:\calC_d\times\calD_d\to\bbR$ with $\bM_U=\lambda\bI_k+\cos^2\theta\,\bGamma$ and $\bM_V=\lambda\bI_k+\cos^2\theta\,\bLambda$. We call the saddle point $(\bU_0,\bV_0)$ of $\widehat L_\theta$ the reference pair. Let $\widehat\Phi=\widehat L_\theta(\bU_0,\bV_0)/d$ be the normalized saddle value and $\mu_d(\theta)=\bbE\widehat\Phi$. The pair is a Lipschitz function of $\bZ$,
\begin{equation}\label{eq:sens}
 \norm{(\bU_0,\bV_0)(\bZ')-(\bU_0,\bV_0)(\bZ)}_{\F}\le\lambda^{-1}(c_U^2+c_V^2)^{1/2}\,\norm{\bZ'-\bZ}_{\F}.
\end{equation}
To see this, let $\bZ'=\bZ+(\bDelta_A,\bDelta_G,\bDelta_H)$ and let $(\bU_0',\bV_0')$ be the pair at $\bZ'$. Keep $\bV_0'$ fixed in the minimization and $\bU_0'$ in the maximization. Then $(\bU_0',\bV_0')$ is also the saddle point of the objective at $\bZ$ with the linear terms $\tr(\bF^\top\bU)+\tr(\bK^\top\bV)$ added, where
\[
 \bF=\tfrac{\sin\theta}{\sqrt d}\bDelta_A^\top\bV_0'-\cos\theta\,\bDelta_H\bR^{1/2},\qquad
 \bK=\tfrac{\sin\theta}{\sqrt d}\bDelta_A\bU_0'+\cos\theta\,\bDelta_G\bQ^{1/2}.
\]
By Lemma~\ref{lem:saddle}(b), $\norm{(\bU_0'-\bU_0,\bV_0'-\bV_0)}_{\F}\le\lambda^{-1}\norm{(\bF,\bK)}_{\F}$. We have $\norm{\bQ^{1/2}}_{\F}\le c_U$ and $\norm{\bR^{1/2}}_{\F}\le c_V$. By Cauchy--Schwarz,
\begin{align*}
 \norm{\bF}_{\F}&\le\tfrac{\sin\theta}{\sqrt d}\norm{\bDelta_A}_{\F}\norm{\bV_0'}_{\F}+\cos\theta\,\norm{\bDelta_H}_{\F}\norm{\bR^{1/2}}_{\F}\le c_V\bigl(\norm{\bDelta_A}_{\F}^2+\norm{\bDelta_H}_{\F}^2\bigr)^{1/2},\\
 \norm{\bK}_{\F}&\le\tfrac{\sin\theta}{\sqrt d}\norm{\bDelta_A}_{\F}\norm{\bU_0'}_{\F}+\cos\theta\,\norm{\bDelta_G}_{\F}\norm{\bQ^{1/2}}_{\F}\le c_U\bigl(\norm{\bDelta_A}_{\F}^2+\norm{\bDelta_G}_{\F}^2\bigr)^{1/2}.
\end{align*}
Hence $\norm{(\bF,\bK)}_{\F}^2\le(c_U^2+c_V^2)\,\norm{\bZ'-\bZ}_{\F}^2$, which proves \eqref{eq:sens}.

\paragraph{Conditions on the coefficients.}
For arbitrary $\bQ,\bR,\bGamma,\bLambda$ the reference pair has no particular relation to $L_\theta$. We look for coefficients such that
\begin{gather}
 \bbE\,\bq(\bU_0)=\bQ,\qquad \bbE\,\br(\bV_0)=\bR, \label{eq:sc1}\\
 \tfrac1d\,\bbE\,\bZ_G^\top\bV_0=\cos\theta\;\bQ^{1/2}\bGamma,\qquad
 \tfrac1d\,\bbE\,\bZ_H^\top\bU_0=\cos\theta\;\bR^{1/2}\bLambda. \label{eq:sc2}
\end{gather}
These are equations for the four matrices, since $(\bU_0,\bV_0)$ depends on all of them. By \eqref{eq:sc1}, the constraints $\bq(\bU)=\bQ$ and $\br(\bV)=\bR$ hold in mean. The purpose of \eqref{eq:sc2} is the following. Let $\bU\in\calC_d$ and write $\bq=\bq(\bU)$. In $\frac1d(L_\theta-\widehat L_\theta)(\bU,\bV_0)$, replace $\frac1d\bZ_G^\top\bV_0$ and $\br(\bV_0)$ by their means. What remains is
\begin{equation*}
 \cos^2\theta\,\tr\bigl((\bq^{1/2}-\bQ^{1/2})\bQ^{1/2}\bGamma\bigr)-\frac{\cos^2\theta}2\tr\bigl(\bGamma(\bq-\bQ)\bigr)
 =-\frac{\cos^2\theta}2\tr\bigl(\bGamma(\bq^{1/2}-\bQ^{1/2})^2\bigr).
\end{equation*}
The terms that are linear in $\bq^{1/2}-\bQ^{1/2}$ cancel. The quadratic term is controlled by the growth bound \eqref{eq:growth}, after a rotation. Lemma~\ref{lem:onesided} makes this precise. For the upper bound, the same holds with $\bV$, $\bR$ and $\bLambda$.

\begin{lemma}[Choice of the coefficients]\label{lem:coeff}
\resultmark{3}{Lemma \thelemma. Choice of the coefficients}
For every $\theta\in(0,\pi/2)$ there are $\bQ,\bR,\bGamma,\bLambda$ with \eqref{eq:domain}, \eqref{eq:sc1}, \eqref{eq:sc2} and
\begin{equation}\label{eq:sc3}
 \bigl|\,d^{-3/2}\,\bbE\tr(\bV_0^\top\bZ_A\bU_0)-\sin\theta\,\bigl(\tr(\bQ\bGamma)-\tr(\bR\bLambda)\bigr)\bigr|\le C/\sqrt d .
\end{equation}
\end{lemma}
\noindent
From now on, for each $d$ and $\theta$, the matrices $\bQ,\bR,\bGamma,\bLambda$ are those of Lemma~\ref{lem:coeff}. By \eqref{eq:sc2} and \eqref{eq:sc3},
\begin{equation}\label{eq:slope}
 \bbE\Bigl[\frac{\cos\theta}{d^{3/2}}\tr(\bV_0^\top\bZ_A\bU_0)-\frac{\sin\theta}d\bigl\{\tr(\bQ^{1/2}\bZ_G^\top\bV_0)-\tr(\bR^{1/2}\bZ_H^\top\bU_0)\bigr\}\Bigr]=O(d^{-1/2}).
\end{equation}
The bracket is $\partial_\theta L_\theta(\bU_0,\bV_0)/d$ with $\bq(\bU_0)^{1/2}$ and $\br(\bV_0)^{1/2}$ replaced by $\bQ^{1/2}$ and $\bR^{1/2}$. So the derivative in $\theta$ vanishes in mean at the reference pair, up to $O(d^{-1/2})$. The conditions also give the mean value
\[
 \mu_d(\theta)=\tr(\bQ\bGamma)-\tr(\bR\bLambda)+\tfrac1d\,\bbE\,\psi_\lambda(\bU_0,\bV_0)+O(d^{-1/2}).
\]

\begin{proof}
The matrices $\bQ^{1/2}$ and $\bR^{1/2}$ may be singular. We therefore first replace them in the Gaussian terms of \eqref{eq:Lref} by invertible matrices $\bP$ and $\bP'$ with $\norm{\bP}_{\F}\le c_U$ and $\norm{\bP'}_{\F}\le c_V$, and we take a limit at the end. The bound \eqref{eq:sens} holds for the resulting saddle point as well, because its proof uses only these two norm bounds.

\emph{Step 1. Integration by parts at invertible roots.} Let $\bP,\bP'$ be symmetric positive definite with $\norm{\bP}_{\F}\le c_U$ and $\norm{\bP'}_{\F}\le c_V$, and let $\bGamma,\bLambda\succeq0$. Replace $\bQ^{1/2}$ and $\bR^{1/2}$ in the Gaussian terms of \eqref{eq:Lref} by $\bP$ and $\bP'$, and let $(\bU,\bV)$ be the saddle point. We construct bounded random $k\times k$ matrices $\bJ_U,\bJ_V$ with
\begin{gather}
 \bJ_U,\bJ_V\succeq0,\qquad \tr(\bJ_U)\le k/\lambda,\qquad \tr(\bJ_V)\le\bar{\alpha}k/\lambda, \label{eq:J}\\
 \tfrac1d\,\bbE\,\bZ_G^\top\bV=\cos\theta\;\bP\,\bbE\bJ_V,\qquad \tfrac1d\,\bbE\,\bZ_H^\top\bU=\cos\theta\;\bP'\,\bbE\bJ_U, \label{eq:ibp1}\\
 \bigl|\,d^{-3/2}\,\bbE\tr(\bV^\top\bZ_A\bU)-\sin\theta\;\bbE\bigl\{\tr(\bJ_V\bq(\bU))-\tr(\bJ_U\br(\bV))\bigr\}\bigr|\le C/d . \label{eq:ibp2}
\end{gather}
Let $L$ be the objective without the two terms that contain $\bZ_G$ and $\bZ_H$. The objective is then $L_{\bF,\bK}$ with $\bF=-\cos\theta\,\bZ_H\bP'$ and $\bK=\cos\theta\,\bZ_G\bP$. By \eqref{eq:sens} the saddle point is differentiable at almost every $\bZ$. Fix such a $\bZ$. Since $\bP,\bP'$ are invertible and $\cos\theta>0$, the map $(\bZ_G,\bZ_H)\mapsto(\bF,\bK)$ is linear and invertible. So, for fixed $\bZ_A$, the saddle point of $L_{\bF,\bK}$ is differentiable in $(\bF,\bK)$ at the given point, and Lemma~\ref{lem:saddle}(d) applies. Let
\[
 (\bJ_U)_{ab}=-\frac1d\sum_{j=1}^d\frac{\partial\bU_{ja}}{\partial\bF_{jb}},\qquad
 (\bJ_V)_{ab}=\frac1d\sum_{i=1}^n\frac{\partial\bV_{ia}}{\partial\bK_{ib}} .
\]
For fixed $j$ and $\bx\in\bbR^k$, Lemma~\ref{lem:saddle}(d) with $\bY=0$ and $\bX=\be_j\bx^\top$ gives
\[
 0\le-\tr(\bX^\top\bX')=-\sum_{a,b=1}^k\bx_a\bx_b\frac{\partial\bU_{ja}}{\partial\bF_{jb}}\le\lambda^{-1}\norm{\bX}_{\F}^2=\lambda^{-1}\norm{\bx}_2^2 .
\]
So the $k\times k$ matrix with entries $-\partial\bU_{ja}/\partial\bF_{jb}$, which is symmetric by Lemma~\ref{lem:saddle}(d), has eigenvalues in $[0,1/\lambda]$ and trace at most $k/\lambda$. The same holds for the matrices with entries $\partial\bV_{ia}/\partial\bK_{ib}$. Summing over the $d$ values of $j$ and the $n$ values of $i$ gives \eqref{eq:J}. By the chain rule and the symmetry of $\bJ_V$, integration by parts in $\bZ_G$ gives
\[
 \bbE(\bZ_G^\top\bV)_{ab}=\sum_i\bbE\frac{\partial\bV_{ib}}{\partial(\bZ_G)_{ia}}
 =\cos\theta\sum_{i,c}\bP_{ac}\,\bbE\frac{\partial\bV_{ib}}{\partial\bK_{ic}}
 =d\cos\theta\,(\bP\,\bbE\bJ_V)_{ab} .
\]
The computation for $\bZ_H$ is the same, and \eqref{eq:ibp1} follows. As in the proof of \eqref{eq:sens}, a change of $\bZ_A$ in a direction $\bW\in\bbR^{n\times d}$ acts like a change of $(\bF,\bK)$. With the derivative $D$ of Lemma~\ref{lem:saddle}(d), the derivative of $(\bU,\bV)$ in this direction is
\[
 \frac{\sin\theta}{\sqrt d}\,D\bigl[\bW^\top\bV,\ \bW\bU\bigr].
\]
Take $\bW=\be_i\be_j^\top$ and sum the derivatives of $(\bV\bU^\top)_{ij}$ over $i,j$. The product rule gives two terms with $\bJ_V,\bJ_U$ and two mixed terms, which are equal because $D$ is symmetric. Thus
\[
 \bbE\tr(\bV^\top\bZ_A\bU)=\frac{\sin\theta}{\sqrt d}\,\bbE\bigl\{d^2\tr(\bJ_V\bq(\bU))-d^2\tr(\bJ_U\br(\bV))+2\Xi\bigr\},\qquad
 \Xi=\sum_{i,j,a,b}\bV_{ia}\bU_{jb}\frac{\partial\bU_{ja}}{\partial\bK_{ib}} .
\]
Let $\bX_{:a}$ be column $a$ of $\bX$. Since $\norm{D}_{\op}\le1/\lambda$,
\[
 |\Xi|\le\sum_{a,b=1}^k\lambda^{-1}\norm{\bV_{:a}}_2\,\norm{\bU_{:b}}_2\le\frac k\lambda\,\norm{\bV}_{\F}\,\norm{\bU}_{\F}\le\frac{k\,c_Uc_V}\lambda\,d .
\]
Division by $d^{3/2}$ gives \eqref{eq:ibp2}.

\emph{Step 2. Fixed point.} For $0\le\varepsilon\le1$ let
\begin{equation}\label{eq:Peps}
 \bP_\varepsilon(\bQ)=(1-\varepsilon)\bQ^{1/2}+\frac{\varepsilon\,c_U}{1+\sqrt k}\,\bI_k,\qquad
 \bP'_\varepsilon(\bR)=(1-\varepsilon)\bR^{1/2}+\frac{\varepsilon\,c_V}{1+\sqrt k}\,\bI_k .
\end{equation}
These matrices are continuous in $(\varepsilon,\bQ,\bR)$ by Lemma~\ref{lem:roots}(a). They have Frobenius norm at most $c_U$ and $c_V$, and they are positive definite for $\varepsilon>0$. For $x=(\bQ,\bR,\bGamma,\bLambda)$ in the set \eqref{eq:domain}, let $(\bU_{\varepsilon,x},\bV_{\varepsilon,x})$ be the saddle point with the coefficients $x$ and with $\bP_\varepsilon(\bQ),\bP'_\varepsilon(\bR)$ in the Gaussian terms. For $x$ and $x'=(\bQ',\bR',\bGamma',\bLambda')$ in \eqref{eq:domain} consider the equations
\begin{equation}\label{eq:fixmap}
\begin{aligned}
 \bbE\,\bq(\bU_{\varepsilon,x})&=\bQ',&\qquad \tfrac1d\,\bbE\,\bZ_G^\top\bV_{\varepsilon,x}&=\cos\theta\;\bP_\varepsilon(\bQ)\,\bGamma',\\
 \bbE\,\br(\bV_{\varepsilon,x})&=\bR',&\qquad \tfrac1d\,\bbE\,\bZ_H^\top\bU_{\varepsilon,x}&=\cos\theta\;\bP'_\varepsilon(\bR)\,\bLambda' .
\end{aligned}
\end{equation}
By Lemma~\ref{lem:saddle}(c) with $\xi=(\varepsilon,x)$, the saddle point is a continuous function of $(\varepsilon,x)$ for every $\bZ$. By dominated convergence the four expectations in \eqref{eq:fixmap} are continuous in $(\varepsilon,x)$. So the set of all $(\varepsilon,x,x')$ that satisfy \eqref{eq:fixmap} is closed.

Let $\varepsilon>0$. For every $x$ in \eqref{eq:domain} there is exactly one $x'$ in \eqref{eq:domain} that satisfies \eqref{eq:fixmap}. Indeed, $\bP_\varepsilon(\bQ)$ and $\bP'_\varepsilon(\bR)$ are invertible and $\cos\theta>0$, so \eqref{eq:fixmap} determines $x'$. We have $\bQ',\bR'\succeq0$, $\tr(\bQ')\le c_U^2$ and $\tr(\bR')\le c_V^2$, because $\bU_{\varepsilon,x}\in\calC_d$ and $\bV_{\varepsilon,x}\in\calD_d$. By \eqref{eq:ibp1}, $\bGamma'=\bbE\bJ_V$ and $\bLambda'=\bbE\bJ_U$, so \eqref{eq:J} gives the remaining bounds. Hence \eqref{eq:fixmap} defines a map $x\mapsto x'$ of the set \eqref{eq:domain} into itself. In general $x'\ne x$. The graph of this map is closed and the set \eqref{eq:domain} is compact, so the map is continuous. The set \eqref{eq:domain} is also convex. By Brouwer's theorem there is an $x_\varepsilon$ with $x_\varepsilon'=x_\varepsilon$.

Now let $\varepsilon\downarrow0$ along a sequence for which $x_\varepsilon$ converges, and let $x=(\bQ,\bR,\bGamma,\bLambda)$ be the limit. The triples $(\varepsilon,x_\varepsilon,x_\varepsilon)$ satisfy \eqref{eq:fixmap}, and so does their limit $(0,x,x)$. Since $\bP_0(\bQ)=\bQ^{1/2}$ and $\bP'_0(\bR)=\bR^{1/2}$, the saddle point $(\bU_{0,x},\bV_{0,x})$ is the reference pair $(\bU_0,\bV_0)$ with the coefficients $x$, and \eqref{eq:fixmap} becomes \eqref{eq:sc1} and \eqref{eq:sc2}. No inverse appears in these equations, so $\bQ^{1/2}$ and $\bR^{1/2}$ may be singular.

\emph{Step 3. The bound \eqref{eq:sc3}.} Fix the coefficients $x=(\bQ,\bR,\bGamma,\bLambda)$ from Step 2. For $\varepsilon>0$ write $\bP=\bP_\varepsilon(\bQ)$, $\bP'=\bP'_\varepsilon(\bR)$ and $(\bU,\bV)=(\bU_{\varepsilon,x},\bV_{\varepsilon,x})$, and use Step 1. By \eqref{eq:ibp1},
\[
 \tfrac1d\,\bbE\tr(\bP\bZ_G^\top\bV)=\cos\theta\;\bbE\tr(\bJ_V\bP^2),\qquad
 \tfrac1d\,\bbE\tr(\bP'\bZ_H^\top\bU)=\cos\theta\;\bbE\tr(\bJ_U\bP'^2) .
\]
With \eqref{eq:J} and \eqref{eq:ibp2} this gives
\begin{multline*}
 \Bigl|\frac{\bbE\tr(\bV^\top\bZ_A\bU)}{d^{3/2}}-\frac{\sin\theta}{d\cos\theta}\,\bbE\bigl\{\tr(\bP\bZ_G^\top\bV)-\tr(\bP'\bZ_H^\top\bU)\bigr\}\Bigr|\\
 \le\frac Cd+C\,\bbE\norm{\bq(\bU)-\bP^2}_{\F}+C\,\bbE\norm{\br(\bV)-\bP'^2}_{\F}.
\end{multline*}
By \eqref{eq:sens} the entries of $\bq(\bU)$ are $C/\sqrt d$-Lipschitz functions of $\bZ$, so the Poincar\'e inequality gives
\[
 \bbE\norm{\bq(\bU)-\bP^2}_{\F}\le C/\sqrt d+\norm{\bbE\,\bq(\bU)-\bP^2}_{\F},
\]
and likewise for $\br(\bV)$. Now keep $d$ fixed and let $\varepsilon\downarrow0$. Then $(\bU,\bV)$ converges to $(\bU_0,\bV_0)$ for every $\bZ$ by Lemma~\ref{lem:saddle}(c) with $\xi=\varepsilon$, $\bP^2\to\bQ$ and $\bP'^2\to\bR$. By dominated convergence and \eqref{eq:sc1}, $\norm{\bbE\,\bq(\bU)-\bP^2}_{\F}\to0$ and $\norm{\bbE\,\br(\bV)-\bP'^2}_{\F}\to0$. The left side converges to the same expression with $\bQ^{1/2},\bR^{1/2}$ and $(\bU_0,\bV_0)$. By \eqref{eq:sc2} its second term is $\sin\theta\,(\tr(\bQ\bGamma)-\tr(\bR\bLambda))$, and \eqref{eq:sc3} follows.
\end{proof}
\noindent
If $\bQ^{1/2}$ and $\bR^{1/2}$ are invertible, then \eqref{eq:sc2} and \eqref{eq:ibp1} with $\bP=\bQ^{1/2}$ and $\bP'=\bR^{1/2}$ give $\bGamma=\bbE\bJ_V$ and $\bLambda=\bbE\bJ_U$, that is,
\[
 \bGamma_{ab}=\frac1d\sum_{i=1}^n\bbE\frac{\partial(\bV_0)_{ia}}{\partial\bK_{ib}},\quad \bK=\cos\theta\,\bZ_G\bQ^{1/2},\qquad
 \bLambda_{ab}=-\frac1d\sum_{j=1}^d\bbE\frac{\partial(\bU_0)_{ja}}{\partial\bF_{jb}},\quad \bF=-\cos\theta\,\bZ_H\bR^{1/2}.
\]

\subsection{Rotated pairs}\label{app:rotated}
For a rotation $\bO\in\mathrm{O}(k)$, the matrices $\bZ_G\bO$ and $\bZ_H\bO$ have the laws of $\bZ_G$ and $\bZ_H$. We evaluate the reference pair and its value at the rotated inputs,
\begin{equation}\label{eq:rotated}
\begin{aligned}
 (\bU^G_{\bO},\bV^G_{\bO},\widehat\Phi^G_{\bO})&=(\bU_0,\bV_0,\widehat\Phi)(\bZ_A,\bZ_G\bO,\bZ_H),\\
 (\bU^H_{\bO},\bV^H_{\bO},\widehat\Phi^H_{\bO})&=(\bU_0,\bV_0,\widehat\Phi)(\bZ_A,\bZ_G,\bZ_H\bO).
\end{aligned}
\end{equation}
The first family provides the lower tests and the second the upper tests, and the free rotation allows us to adapt a test to a given root. The next lemma gives one event on which all rotated pairs satisfy \eqref{eq:sc1}--\eqref{eq:sc3} up to a fixed tolerance, at $\bZ$ and at all inputs near $\bZ$.

\begin{lemma}[Uniform control]\label{lem:conc}
\resultmark{3}{Lemma \thelemma. Uniform control}
There is a constant $C_0$ that depends only on $k$ and $\bar{\alpha}$, and for all $\delta,\eta>0$ there are an $r\in(0,\delta]$ and a $d_0$, such that the following holds for all $d\ge d_0$ and all $\theta\in(0,\pi/2)$. With probability at least $1-\eta$, the following bounds hold at every input $\bZ'$ with $\norm{\bZ'-\bZ}_{\F}\le r\sqrt d$, in particular at $\bZ$. At $\bZ$ we have
\begin{equation}\label{eq:norms}
 \norm{\bZ_A}_{\op}\le C_0\sqrt d,\qquad \norm{\bZ_G}_{\F}\le C_0\sqrt d,\qquad \norm{\bZ_H}_{\F}\le C_0\sqrt d ,
\end{equation}
and for every $\bO\in\mathrm{O}(k)$ the triple $(\bU_{\bO},\bV_{\bO},\widehat\Phi_{\bO})=(\bU^G_{\bO},\bV^G_{\bO},\widehat\Phi^G_{\bO})$ satisfies
\begin{gather}
 |\widehat\Phi_{\bO}-\mu_d(\theta)|\le\delta,\qquad
 \norm{\bq(\bU_{\bO})-\bQ}_{\F}\le\delta,\qquad
 \norm{\br(\bV_{\bO})-\bR}_{\F}\le\delta, \label{eq:conc1}\\
 \bigl\|\tfrac1d\bZ_G^\top\bV_{\bO}-\cos\theta\,\bO\bQ^{1/2}\bGamma\bigr\|_{\F}\le\delta,\qquad
 \bigl\|\tfrac1d\bZ_H^\top\bU_{\bO}-\cos\theta\,\bR^{1/2}\bLambda\bigr\|_{\F}\le\delta, \label{eq:conc2}\\
 \bigl|d^{-3/2}\tr(\bV_{\bO}^\top\bZ_A\bU_{\bO})-\sin\theta\,\bigl(\tr(\bQ\bGamma)-\tr(\bR\bLambda)\bigr)\bigr|\le\delta. \label{eq:conc3}
\end{gather}
The triple $(\bU_{\bO},\bV_{\bO},\widehat\Phi_{\bO})=(\bU^H_{\bO},\bV^H_{\bO},\widehat\Phi^H_{\bO})$ satisfies the same bounds, with \eqref{eq:conc2} replaced by
\[
 \bigl\|\tfrac1d\bZ_G^\top\bV_{\bO}-\cos\theta\,\bQ^{1/2}\bGamma\bigr\|_{\F}\le\delta,\qquad
 \bigl\|\tfrac1d\bZ_H^\top\bU_{\bO}-\cos\theta\,\bO\bR^{1/2}\bLambda\bigr\|_{\F}\le\delta .
\]
\end{lemma}
\begin{proof}
We may assume $\delta\le1$ and $\eta<1$.

\emph{Norms.} The norms $\norm{\bZ_A}_{\op}$, $\norm{\bZ_G}_{\F}$ and $\norm{\bZ_H}_{\F}$ are $1$-Lipschitz functions of $\bZ$, so by the Poincar\'e inequality their variances are at most one. Moreover, with a numerical constant $c$ \citep[Example~5.10]{gaussian},
\[
 \bbE\norm{\bZ_A}_{\op}\le c\,(\sqrt n+\sqrt d),\qquad \bbE\norm{\bZ_G}_{\F}\le\sqrt{kn},\qquad \bbE\norm{\bZ_H}_{\F}\le\sqrt{kd} .
\]
Since $n\le\bar\alpha d$, we can choose $C_0\ge2$ such that the three means are at most $\frac14C_0\sqrt d$. By Chebyshev's inequality
\[
 \bbP\bigl(\norm{\bZ_A}_{\op}>\tfrac12C_0\sqrt d\,\bigr)\le\frac{16}{C_0^2d}\,\var\bigl(\norm{\bZ_A}_{\op}\bigr)\le\frac Cd ,
\]
and in the same way $\bbP(\norm{\bZ_G}_{\F}>\frac12C_0\sqrt d)\le C/d$ and $\bbP(\norm{\bZ_H}_{\F}>\frac12C_0\sqrt d)\le C/d$. So \eqref{eq:norms} holds with $\frac12C_0$ in place of $C_0$, with probability at least $1-C/d$.

\emph{The unrotated input.} Consider the quantities
\[
 \widehat\Phi,\quad \bq(\bU_0),\quad \br(\bV_0),\quad \tfrac1d\bZ_G^\top\bV_0,\quad \tfrac1d\bZ_H^\top\bU_0,\quad d^{-3/2}\tr(\bV_0^\top\bZ_A\bU_0)
\]
as functions of the input $\bZ$, and let $Y$ be one of them. We show that $\bbE\norm{Y-\bbE Y}_{\F}^2\le C/d$. Let $\bZ'=\bZ+(\bDelta_A,\bDelta_G,\bDelta_H)$, and let primes denote evaluation at $\bZ'$. A saddle value changes by at most the largest change of its objective. So \eqref{eq:Lref} and \eqref{eq:sens} give
\begin{align*}
 |\widehat\Phi'-\widehat\Phi|&\le\frac{c_Uc_V}{\sqrt d}\bigl(\norm{\bDelta_A}_{\F}+\norm{\bDelta_G}_{\F}+\norm{\bDelta_H}_{\F}\bigr)\le\frac{\sqrt3\,c_Uc_V}{\sqrt d}\,\norm{\bZ'-\bZ}_{\F},\\
 \norm{\bq(\bU_0')-\bq(\bU_0)}_{\F}&\le\frac1d\bigl(\norm{\bU_0'}_{\F}+\norm{\bU_0}_{\F}\bigr)\norm{\bU_0'-\bU_0}_{\F}\le\frac{2c_U}{\sqrt d}\norm{\bU_0'-\bU_0}_{\F}\le\frac C{\sqrt d}\,\norm{\bZ'-\bZ}_{\F},\\
 \norm{\br(\bV_0')-\br(\bV_0)}_{\F}&\le\frac1d\bigl(\norm{\bV_0'}_{\F}+\norm{\bV_0}_{\F}\bigr)\norm{\bV_0'-\bV_0}_{\F}\le\frac{2c_V}{\sqrt d}\norm{\bV_0'-\bV_0}_{\F}\le\frac C{\sqrt d}\,\norm{\bZ'-\bZ}_{\F}.
\end{align*}
The Poincar\'e inequality gives the claim for these three quantities. The products are not Lipschitz, and we first truncate the Gaussian factor. Let $\overline\bZ_G=\min\{1,C_0\sqrt d/\norm{\bZ_G}_{\F}\}\,\bZ_G$. Then $\norm{\overline\bZ_G}_{\F}\le C_0\sqrt d$ and $\norm{\overline\bZ_G'-\overline\bZ_G}_{\F}\le2\norm{\bZ_G'-\bZ_G}_{\F}$, and hence
\[
 \tfrac1d\norm{(\overline\bZ_G')^\top\bV_0'-\overline\bZ_G^\top\bV_0}_{\F}
 \le\tfrac1d\bigl(\norm{\overline\bZ_G'-\overline\bZ_G}_{\F}\,\norm{\bV_0'}_{\F}+\norm{\overline\bZ_G}_{\F}\,\norm{\bV_0'-\bV_0}_{\F}\bigr)
 \le\frac C{\sqrt d}\,\norm{\bZ'-\bZ}_{\F} .
\]
So the Poincar\'e inequality applies to $\frac1d\overline\bZ_G^\top\bV_0$. Since $\bbE\norm{\bZ_G}_{\F}\le C_0\sqrt d$, the error satisfies
\[
 \bbE\bigl\|\tfrac1d(\bZ_G-\overline\bZ_G)^\top\bV_0\bigr\|_{\F}^2\le\frac{c_V^2}d\,\bbE\norm{\bZ_G-\overline\bZ_G}_{\F}^2\le\frac{c_V^2}d\,\bbE\bigl(\norm{\bZ_G}_{\F}-\bbE\norm{\bZ_G}_{\F}\bigr)^2\le\frac{c_V^2}d .
\]
This proves the claim for $\frac1d\bZ_G^\top\bV_0$. The other two products are treated in the same way. For the last one, the truncation of $\bZ_A$ uses the operator norm.

The means of the first five quantities are $\mu_d(\theta)$ and the matrices in \eqref{eq:sc1} and \eqref{eq:sc2}. The mean of the last one is given by \eqref{eq:sc3} up to $C/\sqrt d$. Let $\calK$ be the set of inputs that satisfy \eqref{eq:norms} with $\frac12C_0$ in place of $C_0$ and at which the bounds in \eqref{eq:conc1}--\eqref{eq:conc3} hold for $\bO=\bI_k$ with $\delta/2$ in place of $\delta$. This set is closed, because all these quantities are continuous in the input. By Chebyshev's inequality,
\begin{equation*}
 \bbP(\bZ\notin\calK)\le\frac{C}{d\delta^2}\qquad\text{if $d$ is large, uniformly in $\theta$.}
\end{equation*}

\emph{A fixed rotation.} Let $\bO\in\mathrm{O}(k)$ be deterministic. By the proof of Lemma~\ref{lem:net}(b), the input $(\bZ_A,\bZ_G\bO,\bZ_H)$ has the law of $\bZ$. By \eqref{eq:rotated}, the triple $(\bU^G_{\bO},\bV^G_{\bO},\widehat\Phi^G_{\bO})$ is the function $(\bU_0,\bV_0,\widehat\Phi)$ evaluated at this input. So the quantities at the rotated input have the same law as at $\bZ$. The same holds for $(\bZ_A,\bZ_G,\bZ_H\bO)$. In particular
\[
 \bbP\bigl((\bZ_A,\bZ_G\bO,\bZ_H)\notin\calK\bigr)=\bbP\bigl((\bZ_A,\bZ_G,\bZ_H\bO)\notin\calK\bigr)=\bbP(\bZ\notin\calK).
\]
At the input $(\bZ_A,\bZ_G\bO,\bZ_H)$ the fourth quantity is $\frac1d(\bZ_G\bO)^\top\bV^G_{\bO}$. Multiplication by $\bO$ preserves the Frobenius norm, and $\bO(\bZ_G\bO)^\top=\bZ_G^\top$. Hence
\[
 \bigl\|\tfrac1d\bZ_G^\top\bV^G_{\bO}-\cos\theta\,\bO\bQ^{1/2}\bGamma\bigr\|_{\F}=\bigl\|\tfrac1d(\bZ_G\bO)^\top\bV^G_{\bO}-\cos\theta\,\bQ^{1/2}\bGamma\bigr\|_{\F} .
\]
This is where the factor $\bO$ in \eqref{eq:conc2} comes from. The other bounds do not involve $\bO$, and $\norm{\bZ_G\bO}_{\F}=\norm{\bZ_G}_{\F}$. So the rotated input lies in $\calK$ exactly if \eqref{eq:norms} holds with $\frac12C_0$ in place of $C_0$ and \eqref{eq:conc1}--\eqref{eq:conc3} hold for this $\bO$ with $\delta/2$ in place of $\delta$. For the rotation of $\bZ_H$, the fifth quantity gives the factor $\bO$ in the same way.

\emph{All rotations, Step 1: the net.} Let $c_1=\lambda^{-1}(c_U^2+c_V^2)^{1/2}$ and
\[
 C_1=\max\bigl\{1,\ \sqrt3\,c_Uc_V,\ 2c_Uc_1,\ 2c_Vc_1,\ c_V+C_0c_1,\ c_U+C_0c_1,\ c_Uc_V+C_0(c_U+c_V)c_1\bigr\}.
\]
Put $r=\delta/(4C_1)$ and let $\calM=\calM_{r/C_0}$ be the net of Lemma~\ref{lem:net}(a). Neither $r$ nor $\calM$ depends on $d$ or $\theta$. So there is a $d_0$, independent of $\theta$, with $\bbP(\bZ\notin\calK)\le\eta/(1+2|\calM|)$ for all $d\ge d_0$. Let $\calA_{\mathrm{net}}$ be the event that $\bZ$ and all inputs $(\bZ_A,\bZ_G\bO',\bZ_H)$ and $(\bZ_A,\bZ_G,\bZ_H\bO')$ with $\bO'\in\calM$ lie in $\calK$. This is the intersection in Lemma~\ref{lem:net}(b).

\emph{Step 2: two nearby inputs.} Let $\bZ$ satisfy \eqref{eq:norms}, and let $\norm{\bZ'-\bZ}_{\F}\le\rho\sqrt d$ for some $\rho>0$. Let primes denote evaluation at $\bZ'$. By \eqref{eq:sens}, $\norm{\bU_0'-\bU_0}_{\F}\le c_1\rho\sqrt d$ and $\norm{\bV_0'-\bV_0}_{\F}\le c_1\rho\sqrt d$. As above,
\begin{align*}
 |\widehat\Phi'-\widehat\Phi|&\le\frac{\sqrt3\,c_Uc_V}{\sqrt d}\norm{\bZ'-\bZ}_{\F}\le\sqrt3\,c_Uc_V\,\rho,\\
 \norm{\bq(\bU_0')-\bq(\bU_0)}_{\F}&\le\frac{2c_U}{\sqrt d}\norm{\bU_0'-\bU_0}_{\F}\le2c_Uc_1\,\rho,\\
 \norm{\br(\bV_0')-\br(\bV_0)}_{\F}&\le\frac{2c_V}{\sqrt d}\norm{\bV_0'-\bV_0}_{\F}\le2c_Vc_1\,\rho .
\end{align*}
For the products,
\begin{align*}
 &\tfrac1d\norm{(\bZ_G')^\top\bV_0'-\bZ_G^\top\bV_0}_{\F}
 \le\tfrac1d\bigl(\norm{\bZ_G'-\bZ_G}_{\F}\,\norm{\bV_0'}_{\F}+\norm{\bZ_G}_{\F}\,\norm{\bV_0'-\bV_0}_{\F}\bigr)\le(c_V+C_0c_1)\,\rho,\\
 &\tfrac1d\norm{(\bZ_H')^\top\bU_0'-\bZ_H^\top\bU_0}_{\F}
 \le\tfrac1d\bigl(\norm{\bZ_H'-\bZ_H}_{\F}\,\norm{\bU_0'}_{\F}+\norm{\bZ_H}_{\F}\,\norm{\bU_0'-\bU_0}_{\F}\bigr)\le(c_U+C_0c_1)\,\rho,\\
 &d^{-3/2}\bigl|\tr\bigl((\bV_0')^\top\bZ_A'\bU_0'\bigr)-\tr(\bV_0^\top\bZ_A\bU_0)\bigr|\\
 &\quad\le d^{-3/2}\bigl\{\norm{\bV_0'}_{\F}\norm{\bZ_A'-\bZ_A}_{\F}\norm{\bU_0'}_{\F}+\norm{\bZ_A}_{\op}\bigl(\norm{\bV_0'-\bV_0}_{\F}\norm{\bU_0'}_{\F}+\norm{\bV_0}_{\F}\norm{\bU_0'-\bU_0}_{\F}\bigr)\bigr\}\\
 &\quad\le\bigl(c_Uc_V+C_0(c_U+c_V)c_1\bigr)\,\rho .
\end{align*}
All these bounds are at most $C_1\rho$.

\emph{Step 3: conclusion.} Fix an outcome in $\calA_{\mathrm{net}}$, and let $\bZ'$ be any input with $\norm{\bZ'-\bZ}_{\F}\le r\sqrt d$. Since $\bZ\in\calK$ and $r\le1\le\frac12C_0$, we have
\[
 \norm{\bZ_A'}_{\op}\le\norm{\bZ_A}_{\op}+\norm{\bZ_A'-\bZ_A}_{\F}\le\tfrac12C_0\sqrt d+r\sqrt d\le C_0\sqrt d ,
\]
and in the same way $\norm{\bZ_G'}_{\F}\le C_0\sqrt d$ and $\norm{\bZ_H'}_{\F}\le C_0\sqrt d$. So \eqref{eq:norms} holds at $\bZ'$. Let $\bO\in\mathrm{O}(k)$ be arbitrary, and choose $\bO'\in\calM$ with $\norm{\bO-\bO'}_{\F}\le r/C_0$. The choice of $\bO'$ may depend on $\bO$. Multiplication by $\bO$ preserves the Frobenius norm, so
\[
 \norm{(\bZ_A',\bZ_G'\bO,\bZ_H')-(\bZ_A,\bZ_G\bO',\bZ_H)}_{\F}\le\norm{\bZ'-\bZ}_{\F}+\norm{\bZ_G}_{\F}\,\norm{\bO-\bO'}_{\F}\le2r\sqrt d .
\]
The input $(\bZ_A,\bZ_G\bO',\bZ_H)$ lies in $\calK$, so the bounds hold there with $\delta/2$. By Step 2 with $\rho=2r$, each of the six quantities changes by at most $2C_1r=\delta/2$ between the two inputs. Hence
\begin{align*}
 |\widehat\Phi_{\bO}(\bZ')-\mu_d(\theta)|&\le|\widehat\Phi_{\bO}(\bZ')-\widehat\Phi_{\bO'}(\bZ)|+|\widehat\Phi_{\bO'}(\bZ)-\mu_d(\theta)|\le\tfrac\delta2+\tfrac\delta2=\delta,\\
 \norm{\bq(\bU_{\bO}(\bZ'))-\bQ}_{\F}&\le\norm{\bq(\bU_{\bO}(\bZ'))-\bq(\bU_{\bO'}(\bZ))}_{\F}+\norm{\bq(\bU_{\bO'}(\bZ))-\bQ}_{\F}\le\tfrac\delta2+\tfrac\delta2=\delta,
\end{align*}
and the other bounds in \eqref{eq:conc1}--\eqref{eq:conc3} follow from the same triangle inequality. Since $\bO$ and $\bZ'$ were arbitrary, they hold for all $\bO\in\mathrm{O}(k)$ and all these $\bZ'$ at this one outcome, and the same argument applies to the second family. Let $\calA$ be the event that the bounds of the lemma hold for all $\bO\in\mathrm{O}(k)$, for both families and at all inputs $\bZ'$ with $\norm{\bZ'-\bZ}_{\F}\le r\sqrt d$. It is an intersection of closed sets of inputs $\bZ$ and hence measurable. We have shown that $\calA_{\mathrm{net}}\subset\calA$, so by Lemma~\ref{lem:net}(b)
\[
 \bbP(\calA)\ge\bbP(\calA_{\mathrm{net}})\ge1-(1+2|\calM|)\,\bbP(\bZ\notin\calK)\ge1-\eta .\qedhere
\]
\end{proof}

\subsection{Tests at neighboring points}\label{app:onesided}
This is the main step. The rotated pairs belong to $\theta$, and we use them as tests at $\theta'$. Two errors have to be controlled. First, $L_\theta$ contains the root of $\bU$ where $\widehat L_\theta$ contains $\bQ^{1/2}$. By \eqref{eq:sc2} and with the right rotation, this error cancels with the part of the growth in \eqref{eq:growth} that comes from $\bGamma$. Second, the change from $\theta$ to $\theta'$ gives a term of first order in $\theta'-\theta$. It vanishes at the pair by \eqref{eq:slope}, up to a small error, and the rest of the growth absorbs it away from the pair. The argument is deterministic.

\begin{lemma}[One-sided bounds]\label{lem:onesided}
\resultmark{3}{Lemma \thelemma. One-sided bounds}
Let $\theta\in(0,\pi/2)$, $\theta'\in[0,\pi/2]$ and $0<\delta\le1$. Suppose that $\bZ$ satisfies \eqref{eq:norms} and that the bounds of Lemma~\ref{lem:conc} hold for all rotations and both families. Put $\beta=C\{(\theta'-\theta)^2+\sqrt\delta\}$ with a sufficiently large $C$.
\begin{parts}
\item For every $\bU\in\calC_d$ there is an $\bO\in\mathrm{O}(k)$, which depends on $\bU$ only through $\bS(\bU)$ and does not depend on $\bZ$, with $L_{\theta'}(\bU,\bV^G_{\bO})\ge d\,(\mu_d(\theta)-\beta)$.
\item For every $\bV\in\calD_d$ there is an $\bO\in\mathrm{O}(k)$, which depends on $\bV$ only through $\bT(\bV)$ and does not depend on $\bZ$, with $L_{\theta'}(\bU^H_{\bO},\bV)\le d\,(\mu_d(\theta)+\beta)$.
\end{parts}
\end{lemma}
\begin{proof}
We prove (a). For (b) the argument follows similarly, because the function $-L_\theta$ is again of the form \eqref{eq:Ltheta}, with $(\bU,\bZ_G,\bq)$ and $(\bV,\bZ_H,\br)$ exchanged, $\bZ_A$ replaced by $-\bZ_A^\top$ and $\psi_\lambda$ by $-\psi_\lambda$. The same exchange, together with $(\bQ,\bGamma)\leftrightarrow(\bR,\bLambda)$, turns $\widehat L_\theta$ into $-\widehat L_\theta$, $\mu_d(\theta)$ into $-\mu_d(\theta)$, and the bounds of Lemma~\ref{lem:conc} for one family into those for the other. It takes (a) into (b).

Fix $\bU\in\calC_d$ and write $\bq=\bq(\bU)$. Let $\bO$ be the orthogonal matrix of Lemma~\ref{lem:roots}(b) for $\bP=\bQ^{1/2}$, $\bGamma$ and $\bB=\bq^{1/2}$. It is the same for all $\bU$ with this Gram matrix, and it does not depend on $\bZ$. Put
\begin{equation}\label{eq:nu}
 \nu=\tr\bigl(\bq^{1/2}\bO\bQ^{1/2}\bGamma\bigr)=\norm{\bQ^{1/2}\bGamma\bq^{1/2}}_{\nuc},\qquad \rho=\norm{\bU-\bU_{\bO}}_{\F}/\sqrt d ,
\end{equation}
where $(\bU_{\bO},\bV_{\bO},\widehat\Phi_{\bO})=(\bU^G_{\bO},\bV^G_{\bO},\widehat\Phi^G_{\bO})$. By \eqref{eq:conc1} and Lemma~\ref{lem:roots}(a),
\begin{equation}\label{eq:rootclose}
 \norm{\bq(\bU_{\bO})^{1/2}-\bQ^{1/2}}_{\F}\le\sqrt{k\delta},\qquad
 \norm{\br(\bV_{\bO})^{1/2}-\bR^{1/2}}_{\F}\le\sqrt{k\delta} .
\end{equation}
By \eqref{eq:domain}, $\norm{\bGamma}_{\F}\le\norm{\bGamma}_{\nuc}=\tr(\bGamma)\le\bar\alpha k/\lambda$ and $\norm{\bLambda}_{\F}\le\tr(\bLambda)\le k/\lambda$. Since $\delta\le1$, we have $\delta\le\sqrt\delta$.

\emph{Step 1. The overlap}. We show that
\begin{equation}\label{eq:overlap}
 \tfrac1d\tr(\bGamma\bU_{\bO}^\top\bU)\le\nu+C\sqrt\delta,\qquad |\nu-\tr(\bQ\bGamma)|\le C(\rho+\sqrt\delta).
\end{equation}
The first bound is Lemma~\ref{lem:roots}(b) with $\bX=\bU_{\bO}/\sqrt d$ and $\bY=\bU/\sqrt d$, since $\bY^\top\bY=\bq=\bB^2$. The error term of the lemma is
\[
 \norm{\bq(\bU_{\bO})^{1/2}-\bQ^{1/2}}_{\F}\,\norm{\bGamma}_{\F}\,\norm{\bq^{1/2}}_{\F}\le\sqrt{k\delta}\cdot\frac{\bar\alpha k}\lambda\cdot c_U=C\sqrt\delta .
\]
For the second bound, \eqref{eq:conc1} and the first bound give
\begin{align*}
 \tr(\bQ\bGamma)&\le\tr(\bGamma\bq(\bU_{\bO}))+\norm{\bGamma}_{\F}\,\norm{\bQ-\bq(\bU_{\bO})}_{\F}\le\tfrac1d\tr(\bGamma\bU_{\bO}^\top\bU_{\bO})+C\delta\\
 &=\tfrac1d\tr(\bGamma\bU_{\bO}^\top\bU)+\tfrac1d\tr\bigl(\bGamma\bU_{\bO}^\top(\bU_{\bO}-\bU)\bigr)+C\delta\\
 &\le\nu+C\sqrt\delta+\tfrac1d\norm{\bGamma}_{\F}\,\norm{\bU_{\bO}}_{\F}\,\norm{\bU_{\bO}-\bU}_{\F}+C\delta\le\nu+C(\rho+\sqrt\delta).
\end{align*}

For the other direction we write $\bU=\sqrt d\,\bE\bq^{1/2}$ with $\bE^\top\bE=\bI_k$ and put $\bW=\sqrt d\,\bE\bO\bQ^{1/2}$. Then
\[
 \bW^\top\bW=d\bQ,\qquad \tfrac1d\tr(\bGamma\bW^\top\bU)=\tr(\bGamma\bQ^{1/2}\bO^\top\bq^{1/2})=\nu .
\]
Moreover $\norm{\bW}_{\F}=\sqrt d\,\tr(\bQ)^{1/2}\le c_U\sqrt d$. By Cauchy--Schwarz,
\begin{align*}
 \tfrac1d\tr(\bGamma\bW^\top\bU_{\bO})&=\nu+\tfrac1d\tr\bigl(\bGamma\bW^\top(\bU_{\bO}-\bU)\bigr)\\
 &\ge\nu-\tfrac1d\norm{\bW}_{\F}\norm{\bGamma}_{\F}\norm{\bU_{\bO}-\bU}_{\F}\ge\nu-C\rho .
\end{align*}
Since $\bGamma\succeq0$,
\begin{align*}
 0&\le\tfrac1d\tr\bigl(\bGamma(\bU_{\bO}-\bW)^\top(\bU_{\bO}-\bW)\bigr)\\
 &=\tr(\bGamma\bq(\bU_{\bO}))+\tr(\bGamma\bQ)-\tfrac2d\tr(\bGamma\bW^\top\bU_{\bO})
 \le2\tr(\bQ\bGamma)-2\nu+C(\rho+\sqrt\delta).
\end{align*}
Hence $\nu\le\tr(\bQ\bGamma)+C(\rho+\sqrt\delta)$.

\emph{Step 2. The bound at $\theta$}. We show that
\begin{equation}\label{eq:step1}
 \tfrac1dL_\theta(\bU,\bV_{\bO})\ge\mu_d(\theta)+\tfrac\lambda2\rho^2-C\sqrt\delta .
\end{equation}
In this step, $\widehat L_\theta$ is the objective \eqref{eq:Lref} at the rotated input $(\bZ_A,\bZ_G\bO,\bZ_H)$, while $L_\theta$ is the objective \eqref{eq:Ltheta} at $\bZ$. The saddle point of $\widehat L_\theta$ is $(\bU_{\bO},\bV_{\bO})$ and its saddle value is $d\,\widehat\Phi_{\bO}$.

\emph{The growth of $\widehat L_\theta$.} The bound \eqref{eq:growth} with $\bM_U=\lambda\bI_k+\cos^2\theta\,\bGamma$ is
\begin{align*}
 \tfrac1d\widehat L_\theta(\bU,\bV_{\bO})&\ge\widehat\Phi_{\bO}+\tfrac\lambda2\rho^2+\frac{\cos^2\theta}{2d}\tr\bigl(\bGamma(\bU-\bU_{\bO})^\top(\bU-\bU_{\bO})\bigr)\\
 &=\widehat\Phi_{\bO}+\tfrac\lambda2\rho^2+\frac{\cos^2\theta}2\bigl\{\tr(\bGamma\bq)-\tfrac2d\tr(\bGamma\bU_{\bO}^\top\bU)+\tr(\bGamma\bq(\bU_{\bO}))\bigr\}.
\end{align*}
Subtract $\frac{\cos^2\theta}2\tr(\bGamma(\bq-\bQ))$ on both sides. By \eqref{eq:conc1} and the first bound in \eqref{eq:overlap},
\begin{equation}\label{eq:s1growth}
\begin{aligned}
 &\tfrac1d\widehat L_\theta(\bU,\bV_{\bO})-\frac{\cos^2\theta}2\tr\bigl(\bGamma(\bq-\bQ)\bigr)\\
 &\qquad\ge\widehat\Phi_{\bO}+\tfrac\lambda2\rho^2+\frac{\cos^2\theta}2\bigl\{\tr(\bQ\bGamma)-\tfrac2d\tr(\bGamma\bU_{\bO}^\top\bU)+\tr(\bGamma\bq(\bU_{\bO}))\bigr\}\\
 &\qquad\ge\widehat\Phi_{\bO}+\tfrac\lambda2\rho^2+\cos^2\theta\,\bigl(\tr(\bQ\bGamma)-\nu\bigr)-C\sqrt\delta .
\end{aligned}
\end{equation}

\emph{The change of the roots.} The $\bZ_A$ term and $\psi_\lambda$ are the same in $L_\theta$ and $\widehat L_\theta$, so
\begin{align*}
 \tfrac1dL_\theta(\bU,\bV_{\bO})={}&\tfrac1d\widehat L_\theta(\bU,\bV_{\bO})-\frac{\cos^2\theta}2\tr\bigl(\bGamma(\bq-\bQ)\bigr)+\frac{\cos^2\theta}2\tr\bigl(\bLambda(\br(\bV_{\bO})-\bR)\bigr)\\
 &+\tfrac{\cos\theta}d\tr\bigl((\bq^{1/2}-\bQ^{1/2}\bO^\top)\bZ_G^\top\bV_{\bO}\bigr)-\tfrac{\cos\theta}d\tr\bigl((\br(\bV_{\bO})^{1/2}-\bR^{1/2})\bZ_H^\top\bU\bigr).
\end{align*}
By \eqref{eq:conc1}, by \eqref{eq:conc2}, and by \eqref{eq:rootclose} with \eqref{eq:norms},
\begin{align*}
 \bigl|\tr\bigl(\bLambda(\br(\bV_{\bO})-\bR)\bigr)\bigr|&\le\norm{\bLambda}_{\F}\,\delta\le\tfrac k\lambda\,\delta,\\
 \bigl|\tr\bigl((\bq^{1/2}-\bQ^{1/2}\bO^\top)\bigl\{\tfrac1d\bZ_G^\top\bV_{\bO}-\cos\theta\,\bO\bQ^{1/2}\bGamma\bigr\}\bigr)\bigr|&\le\bigl(\norm{\bq^{1/2}}_{\F}+\norm{\bQ^{1/2}}_{\F}\bigr)\,\delta\le2c_U\delta,\\
 \tfrac1d\bigl|\tr\bigl((\br(\bV_{\bO})^{1/2}-\bR^{1/2})\bZ_H^\top\bU\bigr)\bigr|&\le\tfrac1d\sqrt{k\delta}\;\norm{\bZ_H}_{\F}\,\norm{\bU}_{\F}\le C_0c_U\sqrt{k\delta} .
\end{align*}
Moreover $\tr\bigl((\bq^{1/2}-\bQ^{1/2}\bO^\top)\bO\bQ^{1/2}\bGamma\bigr)=\nu-\tr(\bQ\bGamma)$. Therefore
\begin{equation}\label{eq:s1diff}
 \tfrac1dL_\theta(\bU,\bV_{\bO})\ge\tfrac1d\widehat L_\theta(\bU,\bV_{\bO})-\frac{\cos^2\theta}2\tr\bigl(\bGamma(\bq-\bQ)\bigr)+\cos^2\theta\,\bigl(\nu-\tr(\bQ\bGamma)\bigr)-C\sqrt\delta .
\end{equation}

\emph{Conclusion of Step 2.} Insert \eqref{eq:s1growth} into \eqref{eq:s1diff}. The terms $\cos^2\theta\,(\tr(\bQ\bGamma)-\nu)$ and $\cos^2\theta\,(\nu-\tr(\bQ\bGamma))$ cancel, and by \eqref{eq:conc1}
\[
 \tfrac1dL_\theta(\bU,\bV_{\bO})\ge\widehat\Phi_{\bO}+\tfrac\lambda2\rho^2-C\sqrt\delta\ge\mu_d(\theta)-\delta+\tfrac\lambda2\rho^2-C\sqrt\delta .
\]
This proves \eqref{eq:step1}.

\emph{Step 3. The derivative in $\theta$}. We show that
\begin{equation}\label{eq:step2}
 \tfrac1d\bigl|\partial_\theta L_\theta(\bU,\bV_{\bO})\bigr|\le C(\rho+\sqrt\delta).
\end{equation}
By \eqref{eq:Ltheta},
\[
 \tfrac1d\,\partial_\theta L_\theta(\bU,\bV_{\bO})
 =\tfrac{\cos\theta}{d^{3/2}}\tr(\bV_{\bO}^\top\bZ_A\bU)-\tfrac{\sin\theta}d\tr(\bq^{1/2}\bZ_G^\top\bV_{\bO})+\tfrac{\sin\theta}d\tr\bigl(\br(\bV_{\bO})^{1/2}\bZ_H^\top\bU\bigr).
\]
By \eqref{eq:norms}, \eqref{eq:conc2}, \eqref{eq:conc3} and \eqref{eq:rootclose}, the three terms satisfy
\begin{align*}
 &\bigl|d^{-3/2}\tr(\bV_{\bO}^\top\bZ_A\bU)-\sin\theta\,\bigl(\tr(\bQ\bGamma)-\tr(\bR\bLambda)\bigr)\bigr|\\
 &\qquad\le d^{-3/2}\norm{\bV_{\bO}}_{\F}\,\norm{\bZ_A}_{\op}\,\norm{\bU-\bU_{\bO}}_{\F}+\delta\le C_0c_V\rho+\delta,\\
 &\bigl|\tfrac1d\tr(\bq^{1/2}\bZ_G^\top\bV_{\bO})-\cos\theta\,\nu\bigr|\le\norm{\bq^{1/2}}_{\F}\,\delta\le c_U\delta,\\
 &\bigl|\tfrac1d\tr\bigl(\br(\bV_{\bO})^{1/2}\bZ_H^\top\bU\bigr)-\cos\theta\,\tr(\bR\bLambda)\bigr|\\
 &\qquad\le\tfrac1d\sqrt{k\delta}\,\norm{\bZ_H}_{\F}\norm{\bU}_{\F}+\tfrac1d\norm{\bR^{1/2}}_{\F}\norm{\bZ_H}_{\F}\norm{\bU-\bU_{\bO}}_{\F}+\norm{\bR^{1/2}}_{\F}\,\delta\le C(\rho+\sqrt\delta).
\end{align*}
Multiply these by $\cos\theta$, $\sin\theta$ and $\sin\theta$. The terms with $\tr(\bR\bLambda)$ cancel, and with \eqref{eq:overlap}
\[
 \tfrac1d\bigl|\partial_\theta L_\theta(\bU,\bV_{\bO})\bigr|\le\sin\theta\cos\theta\,\bigl|\tr(\bQ\bGamma)-\nu\bigr|+C(\rho+\sqrt\delta)\le C(\rho+\sqrt\delta).
\]
This is \eqref{eq:step2}.

\emph{Step 4. The bound at $\theta'$}. Put $x=\sin(\theta'-\theta)$ and $y=\cos(\theta'-\theta)\ge0$. The function $L_\theta-\psi_\lambda$ is a linear combination of $\sin\theta$ and $\cos\theta$, so the addition formulas give the exact identity
\begin{equation}\label{eq:rotate}
 L_{\theta'}=L_\theta-(1-y)(L_\theta-\psi_\lambda)+x\,\partial_\theta L_\theta .
\end{equation}
By \eqref{eq:Ltheta} and \eqref{eq:norms}, for all $(\bU,\bV)\in\calC_d\times\calD_d$,
\[
 \tfrac1d|(L_\theta-\psi_\lambda)(\bU,\bV)|\le\frac{\norm{\bV}_{\F}\norm{\bZ_A}_{\op}\norm{\bU}_{\F}}{d^{3/2}}+\frac{c_U}d\norm{\bZ_G}_{\F}\norm{\bV}_{\F}+\frac{c_V}d\norm{\bZ_H}_{\F}\norm{\bU}_{\F}\le3C_0c_Uc_V .
\]
Moreover $0\le1-y\le1-y^2=x^2\le(\theta'-\theta)^2$ and $|x|\le1$. By \eqref{eq:rotate}, \eqref{eq:step1} and \eqref{eq:step2},
\begin{align*}
 \tfrac1dL_{\theta'}(\bU,\bV_{\bO})&\ge\tfrac1dL_\theta(\bU,\bV_{\bO})-3C_0c_Uc_V\,x^2-\tfrac{|x|}d\bigl|\partial_\theta L_\theta(\bU,\bV_{\bO})\bigr|\\
 &\ge\mu_d(\theta)+\tfrac\lambda2\rho^2-C\sqrt\delta-3C_0c_Uc_V\,x^2-C|x|\rho-C|x|\sqrt\delta\\
 &\ge\mu_d(\theta)-C(\theta'-\theta)^2-C\sqrt\delta .
\end{align*}
The last step uses $\frac\lambda2\rho^2-C|x|\rho\ge-\frac{C^2}{2\lambda}x^2$.
\end{proof}

\subsection{One Gram root for all upper tests}\label{app:common}
By Lemma~\ref{lem:nested}(c), the upper tests must have a common root. The Gram matrices $\bq(\bU^H_{\bO})$ are close to $\bQ$ by \eqref{eq:conc1}, but they differ from each other, and $\bQ$ need not be the Gram matrix of a feasible matrix. For every rotation we change the input slightly, such that all matrices $\bU^H_{\bO}$ have the same root. This is possible by the Gaussian waist inequality, which goes back to Gromov and is Theorem~1.1 of \citet{waist}. Let $\dist$ denote the Euclidean distance.

\begin{theorem}[Gaussian waist inequality]\label{th:waist}
\resultmark{3}{Theorem \thetheorem. Gaussian waist inequality}
Let $1\le p'\le p$, and let $\bg$ and $\bh$ be standard Gaussian vectors in $\bbR^p$ and $\bbR^{p'}$. Every continuous $f:\bbR^p\to\bbR^{p'}$ has a nonempty fiber $\calF=f^{-1}(\by)$ such that
\[
 \bbP\bigl(\dist(\bg,\calF)\le r\bigr)\ge\bbP\bigl(\norm{\bh}_2\le r\bigr)\qquad\text{for all }r>0 .
\]
\end{theorem}
\noindent
Equality holds if $f$ is the projection onto $p'$ coordinates and $\by=0$. So every continuous map has a fiber that is at least as close to a Gaussian point as a subspace of codimension $p'$. Integrating the bound over $r$ gives
\begin{equation}\label{eq:waist}
 \bbE\dist(\bg,\calF)^2\le\bbE\norm{\bh}_2^2=p' .
\end{equation}
This bound does not depend on $f$ or on $p$. In our application $p$ is the number of entries of $\bZ$, which grows with $d$, while $p'=k^2$ is fixed.

\begin{lemma}[A common Gram root]\label{lem:common}
\resultmark{3}{Lemma \thelemma. A common Gram root}
Let $r,\eta>0$. For all sufficiently large $d$ and all $\theta\in(0,\pi/2)$, the following holds with probability at least $1-\eta$. If $\norm{\bZ_H}_{\F}\le C_0\sqrt d$, then there is a root $\bS^\sharp\in\calS_{\calC}$ such that every $\bO\in\mathrm{O}(k)$ has an input $\bZ'$ with $\norm{\bZ'-\bZ}_{\F}\le r\sqrt d$ and $\bS(\bU^H_{\bO}(\bZ'))=\bS^\sharp$.
\end{lemma}
\begin{proof}
We may assume $\eta<1$. The map $\bZ\mapsto\bq(\bU_0)$ into $\bbR^{k\times k}=\bbR^{k^2}$ is continuous by \eqref{eq:sens}, and $\bZ$ has at least $k^2$ entries. By \eqref{eq:waist} the map has a fiber $\calF$ with $\bbE\dist(\bZ,\calF)^2\le k^2$. Let $\calM=\calM_{r/(2C_0)}$ be the net of Lemma~\ref{lem:net}(a), and put $\eta'=\eta/(1+2|\calM|)$. By Markov's inequality,
\[
 \bbP\bigl(\dist(\bZ,\calF)>\tfrac12r\sqrt d\,\bigr)\le\frac{4k^2}{r^2d}\le\eta'\qquad\text{if $d$ is large}.
\]
Write $\bZ^{\bO}=(\bZ_A,\bZ_G,\bZ_H\bO)$. By Lemma~\ref{lem:net}(b), with probability at least $1-\eta$ we have $\dist(\bZ^{\bO},\calF)\le\frac12r\sqrt d$ for all $\bO\in\calM$ simultaneously. Suppose that this holds and that $\norm{\bZ_H}_{\F}\le C_0\sqrt d$. Let $\bO\in\mathrm{O}(k)$, and choose $\bO'\in\calM$ with $\norm{\bO-\bO'}_{\F}\le r/(2C_0)$. Then
\[
 \dist(\bZ^{\bO},\calF)\le\norm{\bZ^{\bO}-\bZ^{\bO'}}_{\F}+\dist(\bZ^{\bO'},\calF)\le\norm{\bZ_H}_{\F}\,\norm{\bO-\bO'}_{\F}+\tfrac12r\sqrt d\le r\sqrt d .
\]
Let $\widetilde\bZ=(\widetilde\bZ_A,\widetilde\bZ_G,\widetilde\bZ_H)$ be a point of the closed set $\calF$ nearest to $\bZ^{\bO}$, and put $\bZ'=(\widetilde\bZ_A,\widetilde\bZ_G,\widetilde\bZ_H\bO^\top)$. Multiplication by $\bO$ preserves the Frobenius norm, so
\[
 \norm{\bZ'-\bZ}_{\F}=\norm{(\bZ_A',\bZ_G',\bZ_H'\bO)-(\bZ_A,\bZ_G,\bZ_H\bO)}_{\F}=\norm{\widetilde\bZ-\bZ^{\bO}}_{\F}=\dist(\bZ^{\bO},\calF)\le r\sqrt d .
\]
Moreover $\bU^H_{\bO}(\bZ')$ is the value of $\bU_0$ at $(\bZ_A',\bZ_G',\bZ_H'\bO)=\widetilde\bZ\in\calF$. All values of $\bU_0$ on $\calF$ belong to $\calC_d$ and have the same Gram matrix, hence the same root $\bS^\sharp$.
\end{proof}

\paragraph{A weaker bound suffices.}
The proof needs much less than \eqref{eq:waist}, since a second moment of order $o(d)$ is enough. The following estimate is weaker than \eqref{eq:waist} and has an elementary proof, which we give in Appendix~\ref{app:fiber}. For all $p'\ge1$ and $\varepsilon>0$ there is a constant $C_{p',\varepsilon}$ such that, for every $p$, every continuous $f:\bbR^p\to\bbR^{p'}$ has a nonempty fiber $\calF$ with
\begin{equation}\label{eq:fiber}
 \bbE\dist(\bg,\calF)^2\le C_{p',\varepsilon}+\varepsilon p .
\end{equation}
To use it, fix $\bZ_A$ and consider $\bq(\bU_0)$ as a function of $(\bZ_G,\bZ_H)$ only. Then $p'=k^2$ and $p=(n+d)k\le(1+\bar\alpha)kd$. With $r$ and $\eta'$ as in the proof above, first choose $\varepsilon$ with $\varepsilon(1+\bar\alpha)k\le r^2\eta'/8$, and then let $d$ be so large that $C_{p',\varepsilon}\le r^2\eta'd/8$. Then
\[
 C_{p',\varepsilon}+\varepsilon p\le\tfrac18r^2\eta'd+\tfrac18r^2\eta'd=\bigl(\tfrac12r\sqrt d\,\bigr)^2\eta',
\]
and the proof of Lemma~\ref{lem:common} goes through for every fixed $\bZ_A$. The root $\bS^\sharp$ now depends on $\bZ_A$, which Lemma~\ref{lem:nested}(c) allows, and the probabilities in the proof of Lemma~\ref{lem:angles} are integrated over $\bZ_A$. So Theorem~\ref{th:main} can also be proved without Theorem~\ref{th:waist}.

\paragraph{Relation to the formal proof.}
The Lean supplement follows Section~\ref{sec:outline} and this appendix. It writes $\sqrt t$ and $\sqrt{1-t}$ for $\sin\theta$ and $\cos\theta$, uses $\bU/\sqrt d$ and $\bV/\sqrt d$ in Lemma~\ref{lem:onesided}, and tracks the constants $C$ explicitly. The facts that we cite are proved in the supplement as well, namely the Gaussian waist inequality, the Gaussian Poincar\'e inequality, integration by parts, the minimax theorem, Brouwer's theorem and the bound on the mean of $\norm{\bZ_A}_{\op}$. Rademacher's theorem and the symmetry of second derivatives come from Mathlib. The proof of Theorem~\ref{th:waist} in the supplement is the formalization by \citet{akopyan}, adapted to our version of Mathlib. For one block, the supplement also contains the variant of the proof with \eqref{eq:fiber} in place of Theorem~\ref{th:waist}.

\section{Proof of Theorem~\ref{th:statistics} (expected solution statistics)}\label{app:statistics}
The next lemma turns one-sided bounds for small $t$ of both signs into a comparison of means.

\begin{lemma}[Two-sided perturbations]\label{lem:secant}
\resultmark{3}{Lemma \thelemma. Two-sided perturbations}
Let $a_d(t)$, $x_d$ and $y_d$ be real numbers for $d\ge1$ and $|t|<t_0$ with
\begin{equation}\label{eq:quotient}
 \lim_{t\to0}\,\limsup_{d\to\infty}\,\Bigl|\frac{a_d(t)-a_d(0)}t-y_d\Bigr|=0 .
\end{equation}
If for some $c\ge0$ and a fixed $\varepsilon\in\{1,-1\}$,
\[
 \varepsilon\bigl(a_d(t)-a_d(0)-t x_d\bigr)\le c t^2\qquad (|t|<t_0),
\]
then $x_d-y_d\to0$.
\end{lemma}
\begin{proof}
For $0<h<t_0$, substitute $t=\varepsilon h$ and $t=-\varepsilon h$ to get
\[
 \frac{a_d(\varepsilon h)-a_d(0)}{\varepsilon h}-ch
 \le x_d\le
 \frac{a_d(-\varepsilon h)-a_d(0)}{-\varepsilon h}+ch.
\]
Subtract $y_d$ and take the lower and upper limits in $d$, then let $h\downarrow0$. By \eqref{eq:quotient} both bounds tend to zero.
\end{proof}

\begin{proof}[Proof of Theorem~\ref{th:statistics}]
For $|t|<t_0$ let $\Phi(\bA;t)$ and $\phi(\bG,\bH;t)$ be the PO \eqref{eq:po} and the AO \eqref{eq:ao} with $\psi_d+t\,d\,g_d$ in place of $\psi_d$. Their normalized objectives are $L_d+t\,g_d$ and $\widetilde L_d+t\,g_d$.

\emph{Step 1: the values of the AO.} We show that there are $(\bU',\bV')$ and $(\bU'',\bV'')$ in $\calC_d\times\calD_d$ that solve \eqref{eq:ao} up to $2c_g|t|$ and satisfy
\begin{equation}\label{eq:aobetween}
 t\,g_d(\bU',\bV')\le\phi(\bG,\bH;t)-\phi(\bG,\bH)\le t\,g_d(\bU'',\bV'') .
\end{equation}
By Lemma~\ref{lem:nested}(a), $|\phi(\bG,\bH;t)-\phi(\bG,\bH)|\le c_g|t|$. By the proof of this lemma, all extrema below are attained.

For the upper bound, let $\bS''$ attain the outer minimum in \eqref{eq:ao}. Let $\bT''$, $\bU''$ and $\bV''$, in this order, attain
\[
 \max_{\bT\in\calT_{\calD}}\min_{\bU\in\calC_{\bS''}}\max_{\bV\in\calD_{\bT}}(\widetilde L_d+t\,g_d)(\bU,\bV),\qquad
 \min_{\bU\in\calC_{\bS''}}\max_{\bV\in\calD_{\bT''}}\widetilde L_d(\bU,\bV),\qquad
 \max_{\bV\in\calD_{\bT''}}(\widetilde L_d+t\,g_d)(\bU'',\bV).
\]
Then
\begin{align*}
 \phi(\bG,\bH;t)&\le\min_{\bU\in\calC_{\bS''}}\max_{\bV\in\calD_{\bT''}}(\widetilde L_d+t\,g_d)(\bU,\bV)
 \le\widetilde L_d(\bU'',\bV'')+t\,g_d(\bU'',\bV''),\\
 \widetilde L_d(\bU'',\bV'')&\le\max_{\bV\in\calD_{\bT''}}\widetilde L_d(\bU'',\bV)
 =\min_{\bU\in\calC_{\bS''}}\max_{\bV\in\calD_{\bT''}}\widetilde L_d(\bU,\bV)\le\phi(\bG,\bH).
\end{align*}
This is the upper bound in \eqref{eq:aobetween}. The first line also gives $\widetilde L_d(\bU'',\bV'')\ge\phi(\bG,\bH;t)-c_g|t|\ge\phi(\bG,\bH)-2c_g|t|$. So all numbers in the second line differ from $\phi(\bG,\bH)$ by at most $2c_g|t|$, and $(\bU'',\bV'')$ solves \eqref{eq:ao} up to $2c_g|t|$.

For the lower bound, let $\bS'$ attain the outer minimum in $\phi(\bG,\bH;t)$. Let $\bT'$, $\bU'$ and $\bV'$, in this order, attain
\[
 \max_{\bT\in\calT_{\calD}}\min_{\bU\in\calC_{\bS'}}\max_{\bV\in\calD_{\bT}}\widetilde L_d(\bU,\bV),\qquad
 \min_{\bU\in\calC_{\bS'}}\max_{\bV\in\calD_{\bT'}}(\widetilde L_d+t\,g_d)(\bU,\bV),\qquad
 \max_{\bV\in\calD_{\bT'}}\widetilde L_d(\bU',\bV).
\]
Then
\begin{align*}
 \phi(\bG,\bH;t)&\ge\min_{\bU\in\calC_{\bS'}}\max_{\bV\in\calD_{\bT'}}(\widetilde L_d+t\,g_d)(\bU,\bV)
 \ge\widetilde L_d(\bU',\bV')+t\,g_d(\bU',\bV'),\\
 \widetilde L_d(\bU',\bV')&=\max_{\bV\in\calD_{\bT'}}\widetilde L_d(\bU',\bV)
 \ge\min_{\bU\in\calC_{\bS'}}\max_{\bV\in\calD_{\bT'}}\widetilde L_d(\bU,\bV)
 =\max_{\bT\in\calT_{\calD}}\min_{\bU\in\calC_{\bS'}}\max_{\bV\in\calD_{\bT}}\widetilde L_d(\bU,\bV)\ge\phi(\bG,\bH).
\end{align*}
This is the lower bound in \eqref{eq:aobetween}. The first line also gives $\widetilde L_d(\bU',\bV')\le\phi(\bG,\bH;t)+c_g|t|\le\phi(\bG,\bH)+2c_g|t|$. So $(\bU',\bV')$ solves \eqref{eq:ao} up to $2c_g|t|$.

\emph{Step 2: the difference quotients.} Let $y_d=\bbE\,g_d(\widetilde{\bU}_d,\widetilde{\bV}_d)$. By \eqref{eq:aobetween}, for $0<|t|<t_0$,
\[
 \Bigl|\frac{\bbE\,\phi(\bG,\bH;t)-\bbE\,\phi(\bG,\bH)}t-y_d\Bigr|
 \le\bbE\sup\bigl\{|g_d(\bU,\bV)-g_d(\widetilde{\bU}_d,\widetilde{\bV}_d)|:(\bU,\bV)\text{ solves \eqref{eq:ao} up to }2c_g|t|\bigr\}.
\]
So \eqref{eq:aostable} implies \eqref{eq:quotient} for $a_d(t)=\bbE\,\phi(\bG,\bH;t)$. By Theorem~\ref{th:main} with $\psi_d+t\,d\,g_d$ in place of $\psi_d$, we have $\bbE\,\Phi(\bA;t)-\bbE\,\phi(\bG,\bH;t)\to0$ for every $|t|<t_0$. So \eqref{eq:quotient} also holds for $a_d(t)=\bbE\,\Phi(\bA;t)$ with the same $y_d$.

\emph{Step 3: the solutions of the PO.} Write $X_d=g_d(\widehat{\bU}_d,\widehat{\bV}_d)$.

(a) Fix $\widehat{\bU}_d$ if $g_d$ depends only on $\bU$, and fix $\widehat{\bV}_d$ if $g_d$ depends only on $\bV$. This gives
\[
 \Phi(\bA;t)-\Phi(\bA)\le tX_d \quad\text{for a function of }\bU,\qquad
 \Phi(\bA;t)-\Phi(\bA)\ge tX_d \quad\text{for a function of }\bV.
\]
Taking expectations and applying Lemma~\ref{lem:secant} with $a_d(t)=\bbE\,\Phi(\bA;t)$, $x_d=\bbE X_d$ and $c=0$ proves \eqref{eq:statistic}.

(b) Let $\bS\in\calS_{\calC}$ satisfy
\[
 \max_{\bT\in\calT_{\calD}}\min_{\bU\in\calC_{\bS}}\max_{\bV\in\calD_{\bT}}\widetilde L_d(\bU,\bV)\le\phi(\bG,\bH)+\varepsilon ,
\]
and let $\bT$, $\bU$ and $\bV$, in this order, attain the three extrema on the left. Then $\bS(\bU)=\bS$, and the four numbers for $(\bU,\bV)$ are equal to the left side. So $(\bU,\bV)$ solves \eqref{eq:ao} up to $\varepsilon$. For $\bS=\widehat{\bS}_d$ and $\varepsilon=0$ this gives $\bbE|b_d(\widehat{\bS}_d)-g_d(\widetilde{\bU}_d,\widetilde{\bV}_d)|\to0$ by \eqref{eq:aostable}, and \eqref{eq:gram-statistic} follows from \eqref{eq:statistic}.

(c) Fix $\widehat{\bU}_d$ and use \eqref{eq:joint-condition} to obtain
\[
 \Phi(\bA;t)-\Phi(\bA)-tX_d
 \le\sup_{r\ge0}\{|t|Mr-\tfrac{\gamma}{2}r^2\}
 =\tfrac{M^2}{2\gamma}t^2.
\]
Taking expectations and applying Lemma~\ref{lem:secant} with $c=M^2/(2\gamma)$ proves \eqref{eq:statistic}.

\emph{Remark~\ref{rem:tzero}.} If $\bbE\,\phi(\bG,\bH;t)\to f(t)$ for $|t|<t_0$, and $f$ is differentiable at zero, then \eqref{eq:quotient} holds for $a_d(t)=\bbE\,\phi(\bG,\bH;t)$ and $y_d=f'(0)$. So Step~1 and \eqref{eq:aostable} are not needed, and Step~3 gives $\bbE X_d\to f'(0)$. In (b), fixing $\widehat{\bS}_d$ gives $\phi(\bG,\bH;t)-\phi(\bG,\bH)\le t\,b_d(\widehat{\bS}_d)$, and Lemma~\ref{lem:secant} with $a_d(t)=\bbE\,\phi(\bG,\bH;t)$ gives $\bbE\,b_d(\widehat{\bS}_d)\to f'(0)$.
\end{proof}
\noindent
In the Lean supplement, \eqref{eq:aostable} says that the supremum tends to zero in probability. This is equivalent, because $g_d$ is bounded.

\section{Proofs of Corollaries~\ref{cor:limit} and~\ref{cor:mse} (multivariate group LASSO)}\label{app:checks}
We use the notation of Section~\ref{sec:group}. Section~\ref{app:value} proves Corollary~\ref{cor:limit}. Sections~\ref{app:system} and~\ref{app:mse} prove parts (a) and (b) of Corollary~\ref{cor:mse}.

\subsection{The optimal value}\label{app:value}
The first lemma justifies the two steps in Section~\ref{sec:reduction} that concern the constraint on $\bU$.

\begin{lemma}[Relaxed constraint]\label{lem:relax}
\resultmark{2}{Lemma \thelemma. Relaxed constraint}
Let $\bS\in\calS_{\calC}$ and $\bT\in\calT_{\calD}$.
\begin{parts}
\item Let $\bH_1\in\bbR^{k\times k}$ consist of the first $k$ rows of $\bH$. Then
\begin{equation}\label{eq:relax}
\begin{aligned}
 0&\le\frac1d\min_{\bU^\top\bU=\frac dn\bS^2}\Bigl[\tau\sum_{j=1}^d\norm{\bw_{*j}+\bu_j}_2-\tr(\bT\bH^\top\bU)\Bigr]\\
 &\quad-\frac1d\min_{\bU^\top\bU\preceq\frac dn\bS^2}\Bigl[\tau\sum_{j=1}^d\norm{\bw_{*j}+\bu_j}_2-\tr(\bT\bH^\top\bU)\Bigr]
 \le\frac{2c_U}{\sqrt d}\bigl(\sqrt k\,\tau+c_V\sqrt d\,\norm{\bH_1}_{\F}\bigr).
\end{aligned}
\end{equation}
The entries of $\bH_1$ are independent $\calN(0,1/d)$ variables. So $\bbE\norm{\bH_1}_{\F}^2=k^2/d$, and the mean of the right side is at most $\frac{2c_U}{\sqrt d}(\sqrt k\,\tau+kc_V)$.
\item The identity \eqref{eq:innerU} holds.
\end{parts}
\end{lemma}
\begin{proof}
(a) The first inequality holds because $\bU^\top\bU=\frac dn\bS^2$ implies $\bU^\top\bU\preceq\frac dn\bS^2$. For the second one, let $\bU$ attain the second minimum, let $\bU_1\in\bbR^{k\times k}$ consist of the first $k$ rows of $\bU$, and let $\bDelta=\frac dn\bS^2-\bU^\top\bU\succeq0$. Let $\bU'$ be the matrix $\bU$ with $\bU_1$ replaced by $(\bU_1^\top\bU_1+\bDelta)^{1/2}$. Then
\[
 \bU'^\top\bU'=\bU^\top\bU-\bU_1^\top\bU_1+(\bU_1^\top\bU_1+\bDelta)=\tfrac dn\bS^2 .
\]
Since $\bU_1^\top\bU_1\preceq\frac dn\bS^2$, $\bU_1^\top\bU_1+\bDelta\preceq\frac dn\bS^2$ and $\norm{\bS}_{\F}\le c_U\sqrt n$,
\[
 \norm{\bU'-\bU}_{\F}\le\norm{(\bU_1^\top\bU_1+\bDelta)^{1/2}}_{\F}+\norm{\bU_1}_{\F}\le2\sqrt{d/n}\,\norm{\bS}_{\F}\le2c_U\sqrt d .
\]
Only the first $k$ rows of $\bU'-\bU$ can be nonzero. By Cauchy--Schwarz and $\norm{\bT}_{\F}\le c_V\sqrt d$,
\begin{align*}
 \sum_{j=1}^d\norm{\bu_j'-\bu_j}_2&\le\sqrt k\,\norm{\bU'-\bU}_{\F}\le2c_U\sqrt{kd},\\
 |\tr(\bT\bH^\top(\bU'-\bU))|&\le\norm{\bT}_{\F}\,\norm{\bH_1}_{\F}\,\norm{\bU'-\bU}_{\F}\le2c_Uc_V\,d\,\norm{\bH_1}_{\F}.
\end{align*}
Since $\bU'$ satisfies the constraint of the first minimum, this minimum is at most
\[
 \tau\sum_{j=1}^d\norm{\bw_{*j}+\bu_j'}_2-\tr(\bT\bH^\top\bU')
 \le\tau\sum_{j=1}^d\norm{\bw_{*j}+\bu_j}_2-\tr(\bT\bH^\top\bU)+2c_U\sqrt{kd}\,\tau+2c_Uc_V\,d\,\norm{\bH_1}_{\F},
\]
and division by $d$ gives \eqref{eq:relax}. Finally, $\bbE\norm{\bH_1}_{\F}\le(\bbE\norm{\bH_1}_{\F}^2)^{1/2}=k/\sqrt d$.

(b) Let $p(\bS^2)$ and $q(\bS^2)$ be the left and the right side of \eqref{eq:innerU}. If $\bU^\top\bU\preceq\frac dn\bS^2$ and $\bGamma\succeq0$, then $\tr(\bGamma(\bU^\top\bU-\frac dn\bS^2))\le0$, and hence $q(\bS^2)\le p(\bS^2)$. If $\bS$ is invertible, then $\bU=0$ satisfies the constraint strictly, and $p(\bS^2)=q(\bS^2)$ by Lagrange duality for convex problems. Let $\bS$ be singular and $\varepsilon>0$. Every $\bU$ with $\bU^\top\bU\preceq\frac dn(\bS^2+\varepsilon\bI_k)$ has the form $\bU=\sqrt{d/n}\,\bE(\bS^2+\varepsilon\bI_k)^{1/2}$ with $\bE\in\bbR^{d\times k}$ and $\bE^\top\bE\preceq\bI_k$. The matrix $\bU'=\sqrt{d/n}\,\bE\bS$ satisfies
\[
 \bU'^\top\bU'\preceq\tfrac dn\bS^2,\qquad \norm{\bU-\bU'}_{\F}\le\sqrt{d/n}\,\norm{(\bS^2+\varepsilon\bI_k)^{1/2}-\bS}_{\F}\le\sqrt{dk\varepsilon/n}.
\]
With $\sum_{j=1}^d\norm{\bu_j-\bu_j'}_2\le\sqrt d\,\norm{\bU-\bU'}_{\F}$ this gives
\[
 p(\bS^2)\le p(\bS^2+\varepsilon\bI_k)+\bigl(\tau\sqrt d+\norm{\bT}_{\F}\norm{\bH}_{\F}\bigr)\sqrt{dk\varepsilon/n}.
\]
Moreover $p(\bS^2+\varepsilon\bI_k)=q(\bS^2+\varepsilon\bI_k)\le q(\bS^2)$. Let $\varepsilon\downarrow0$ to get $p(\bS^2)\le q(\bS^2)$.
\end{proof}

From now on we write $\bS=\sqrt n\,\bQ^{1/2}$ and $\bT=\sqrt d\,\bR^{1/2}$. Let $\calD$ be the set of all pairs $(\bQ,\bR)$ of positive semidefinite $k\times k$ matrices with $\tr(\bQ)\le c_U^2$ and $\tr(\bR)\le c_V^2$. By \eqref{eq:afterV} we have $\phi(\bG,\bH)=\min_{\bQ}\max_{\bR}f_d(\bQ,\bR)$ with
\begin{align*}
 f_d(\bQ,\bR)&=\norm{\tfrac1{\sqrt d}(\sqrt n\,\bG\bQ^{1/2}-\bZ)\bR^{1/2}}_{\nuc}-\tfrac12\tr(\bR)+w_d(\bQ,\bR),\\
 w_d(\bQ,\bR)&=\frac1d\min_{\bU^\top\bU=d\bQ}\Bigl[\tau\sum_{j=1}^d\norm{\bw_{*j}+\bu_j}_2-\sqrt d\,\tr(\bR^{1/2}\bH^\top\bU)\Bigr].
\end{align*}
Similarly, \eqref{eq:limit} is $\min_{\bQ}\max_{\bR}f_\infty(\bQ,\bR)$ with
\begin{align*}
 f_\infty(\bQ,\bR)&=\sqrt\alpha\,\norm{(\bQ+\sigma^2\bI_k)^{1/2}\bR^{1/2}}_{\nuc}-\tfrac12\tr(\bR)+w_\infty(\bQ,\bR),\\
 w_\infty(\bQ,\bR)&=\sup_{\bGamma\succeq0}\bigl\{-\tfrac12\tr(\bGamma\bQ)+\bbE\,e_{\bGamma}(\bh,\bw_*)\bigr\},\quad
 e_{\bGamma}(\bh,\bw)=\min_{\bu\in\bbR^k}\bigl[\tfrac12\bu^\top\bGamma\bu-\bh^\top\bu+\tau\norm{\bw+\bu}_2\bigr],
\end{align*}
where $\bh\sim\calN(0,\bR)$ is independent of $\bw_*$. The letter $C$ denotes a constant that does not depend on $d$, $\bQ$ or $\bR$.

\begin{proof}[Proof of Corollary~\ref{cor:limit}]
The noise $\bZ$ is independent of $\bA,\bG,\bH$. By Theorem~\ref{th:main} and Remark~\ref{rem:uniform} for fixed $\bZ$, $\bbE|\Phi(\bA)-\phi(\bG,\bH)|\to0$. Moreover
\[
 \bigl|\min_{\bQ}\max_{\bR}f_d(\bQ,\bR)-\min_{\bQ}\max_{\bR}f_\infty(\bQ,\bR)\bigr|\le\sup_{\calD}|f_d-f_\infty| .
\]
So it suffices to show that $\bbE\sup_{\calD}|f_d-f_\infty|\to0$. This follows from two properties.
\begin{enumerate}[label=(\roman*),itemsep=2pt,parsep=0pt,topsep=3pt]
\item $\bbE|f_d(\bQ,\bR)-f_\infty(\bQ,\bR)|\to0$ for every $(\bQ,\bR)\in\calD$.
\item On $\calD$, $f_d$ is a Lipschitz function of $(\bQ^{1/2},\bR^{1/2})$ with a constant whose mean is bounded in $d$.
\end{enumerate}
Indeed, then $f_\infty$ is Lipschitz as well. Let $\calM$ be a finite $r$-net of $\calD$ with respect to $(\bQ^{1/2},\bR^{1/2})$. Then
\[
 \bbE\sup_{\calD}|f_d-f_\infty|\le\sum_{(\bQ,\bR)\in\calM}\bbE|f_d(\bQ,\bR)-f_\infty(\bQ,\bR)|+Cr,
\]
and we may let $d\to\infty$ and then $r\downarrow0$.

\emph{Proof of (ii).} Let $\bU^\top\bU=d\bQ$. Then $\bU=\sqrt d\,\bE\bQ^{1/2}$ for some $\bE\in\bbR^{d\times k}$ with $\bE^\top\bE=\bI_k$. For another matrix $\bQ'$ let $\bU'=\sqrt d\,\bE\bQ'^{1/2}$. Then $\bU'^\top\bU'=d\bQ'$ and
\begin{gather*}
 \norm{\bU-\bU'}_{\F}\le\sqrt d\,\norm{\bQ^{1/2}-\bQ'^{1/2}}_{\F},\\
 \sum_{j=1}^d\norm{\bu_j-\bu_j'}_2\le\sqrt d\,\norm{\bU-\bU'}_{\F},\qquad
 |\tr(\bR^{1/2}\bH^\top(\bU-\bU'))|\le c_V\norm{\bH}_{\F}\norm{\bU-\bU'}_{\F}.
\end{gather*}
With $\norm{\bU}_{\F}\le c_U\sqrt d$ for the second bound, this gives
\begin{align*}
 |w_d(\bQ,\bR)-w_d(\bQ',\bR)|&\le(\tau+c_V\norm{\bH}_{\F})\,\norm{\bQ^{1/2}-\bQ'^{1/2}}_{\F},\\
 |w_d(\bQ,\bR)-w_d(\bQ,\bR')|&\le c_U\norm{\bH}_{\F}\,\norm{\bR^{1/2}-\bR'^{1/2}}_{\F}.
\end{align*}
The first term of $f_d$ is Lipschitz because $\norm{\bM}_{\nuc}\le\sqrt k\,\norm{\bM}_{\F}$ for $\bM\in\bbR^{n\times k}$, and $\tr(\bR)=\norm{\bR^{1/2}}_{\F}^2$. Since $\bbE\norm{\bG}_{\F}^2=\bbE\norm{\bH}_{\F}^2=k$ and $\bbE\norm{\bZ}_{\F}^2=nk\sigma^2$, the constants have bounded means.

\emph{The first term of $f_d$.} We have $\bG^\top\bG\to\bI_k$, $\frac{\sqrt n}d\bG^\top\bZ\to0$ and $\frac1d\bZ^\top\bZ\to\alpha\sigma^2\bI_k$ in $L^1$. So
\[
 \tfrac1d(\sqrt n\,\bG\bQ^{1/2}-\bZ)^\top(\sqrt n\,\bG\bQ^{1/2}-\bZ)\longrightarrow\alpha(\bQ+\sigma^2\bI_k)\qquad\text{in }L^1.
\]
Since $\norm{\bM\bR^{1/2}}_{\nuc}=\norm{(\bM^\top\bM)^{1/2}\bR^{1/2}}_{\nuc}$ for every $\bM\in\bbR^{n\times k}$, Lemma~\ref{lem:roots}(a) shows that the first term of $f_d$ converges in $L^1$ to the first term of $f_\infty$.

\emph{Averages over the rows.} The rows $\bh_1,\ldots,\bh_d$ of $\sqrt d\,\bH\bR^{1/2}$ are independent $\calN(0,\bR)$ vectors. By the assumption on $\bw_{*1},\ldots,\bw_{*d}$ and the law of large numbers,
\begin{equation}\label{eq:rowlln}
 \frac1d\sum_{j=1}^dF(\bh_j,\bw_{*j})\longrightarrow\bbE F(\bh,\bw_*)\qquad\text{in }L^1
\end{equation}
for every continuous $F:\bbR^k\times\bbR^k\to\bbR$ of at most quadratic growth.

\emph{The relaxed constraint.} Define $\widetilde w_d(\bQ,\bR)$ as $w_d(\bQ,\bR)$ with $\bU^\top\bU\preceq d\bQ$ in place of $\bU^\top\bU=d\bQ$. By \eqref{eq:relax},
\begin{equation}\label{eq:relaxm}
 0\le w_d(\bQ,\bR)-\widetilde w_d(\bQ,\bR)\le\frac{2c_U}{\sqrt d}\bigl(\sqrt k\,\tau+c_V\sqrt d\,\norm{\bH_1}_{\F}\bigr).
\end{equation}

\emph{Lower bound for $\widetilde w_d$.} If $\bU^\top\bU\preceq d\bQ$ and $\bGamma\succ0$, then $\tr(\bGamma(\bU^\top\bU-d\bQ))\le0$. Hence
\[
 \widetilde w_d(\bQ,\bR)\ge-\tfrac12\tr(\bGamma\bQ)+\frac1d\sum_{j=1}^de_{\bGamma}(\bh_j,\bw_{*j})
 \longrightarrow-\tfrac12\tr(\bGamma\bQ)+\bbE\,e_{\bGamma}(\bh,\bw_*)\qquad\text{in }L^1
\]
by \eqref{eq:rowlln}, because $-\frac12\bh^\top\bGamma^{-1}\bh\le e_{\bGamma}(\bh,\bw)\le\tau\norm{\bw}_2$. For $\bGamma\succeq0$ and $\varepsilon>0$ we have $e_{\bGamma+\varepsilon\bI_k}\ge e_{\bGamma}$, and therefore
\[
 -\tfrac12\tr((\bGamma+\varepsilon\bI_k)\bQ)+\bbE\,e_{\bGamma+\varepsilon\bI_k}(\bh,\bw_*)\ge-\tfrac12\tr(\bGamma\bQ)+\bbE\,e_{\bGamma}(\bh,\bw_*)-\tfrac\varepsilon2\tr(\bQ).
\]
So the supremum in $w_\infty$ can be taken over $\bGamma\succ0$, and $\liminf_d\bbE\,\widetilde w_d(\bQ,\bR)\ge w_\infty(\bQ,\bR)$.

\emph{Upper bound for $\widetilde w_d$.} First let $\bQ\succ0$. We have
\[
 w_\infty(\bQ,\bR)=\inf_{\bu(\cdot)}\Bigl\{\bbE\bigl[\tau\norm{\bw_*+\bu(\bh,\bw_*)}_2-\bh^\top\bu(\bh,\bw_*)\bigr]:\ \bbE[\bu(\bh,\bw_*)\bu(\bh,\bw_*)^\top]\preceq\bQ\Bigr\},
\]
where $\bu(\cdot):\bbR^k\times\bbR^k\to\bbR^k$ ranges over the functions with $\bbE\norm{\bu(\bh,\bw_*)}_2^2<\infty$. This is Lagrange duality. The problem on the right is convex, $\bu(\cdot)=0$ satisfies the constraint strictly, and the Lagrangian can be minimized for each $(\bh,\bw_*)$ separately. Let $\varepsilon\in(0,1)$. By approximation there is a bounded continuous $\bu(\cdot)$ with $\bbE[\bu(\bh,\bw_*)\bu(\bh,\bw_*)^\top]\preceq(1+\varepsilon)\bQ$ and with an objective at most $w_\infty(\bQ,\bR)+\varepsilon$. Let $\bU$ have the rows $(1-\varepsilon)\bu(\bh_j,\bw_{*j})^\top$. By \eqref{eq:rowlln}
\[
 \tfrac1d\bU^\top\bU\longrightarrow(1-\varepsilon)^2\,\bbE[\bu(\bh,\bw_*)\bu(\bh,\bw_*)^\top]\preceq(1-\varepsilon)^2(1+\varepsilon)\bQ\prec\bQ\qquad\text{in }L^1 .
\]
So $\bU^\top\bU\preceq d\bQ$ holds with probability tending to one. On this event
\begin{align*}
 \widetilde w_d(\bQ,\bR)\le{}&\frac{1-\varepsilon}d\sum_{j=1}^d\bigl(\tau\norm{\bw_{*j}+\bu(\bh_j,\bw_{*j})}_2-\bh_j^\top\bu(\bh_j,\bw_{*j})\bigr)+\frac{\varepsilon\tau}d\sum_{j=1}^d\norm{\bw_{*j}}_2
\end{align*}
by the convexity of the norm. By \eqref{eq:rowlln} the limit of the right side is at most $(1-\varepsilon)(w_\infty(\bQ,\bR)+\varepsilon)+\varepsilon\tau\,\bbE\norm{\bw_*}_2$. Otherwise we use $\widetilde w_d(\bQ,\bR)\le\frac\tau d\sum_{j=1}^d\norm{\bw_{*j}}_2\le C$. We let $d\to\infty$ and then $\varepsilon\downarrow0$ to get $\limsup_d\bbE\,\widetilde w_d(\bQ,\bR)\le w_\infty(\bQ,\bR)$. Now let $\bQ$ be singular. The proof of (ii) also applies to $\widetilde w_d$, with $\bE^\top\bE\preceq\bI_k$. So for every $\varepsilon>0$
\begin{align*}
 \widetilde w_d(\bQ,\bR)&\le\widetilde w_d(\bQ+\varepsilon\bI_k,\bR)+(\tau+c_V\norm{\bH}_{\F})\,\norm{(\bQ+\varepsilon\bI_k)^{1/2}-\bQ^{1/2}}_{\F},\\
 w_\infty(\bQ+\varepsilon\bI_k,\bR)&\le w_\infty(\bQ,\bR).
\end{align*}
With $\varepsilon\downarrow0$ we get the upper bound for all $\bQ$.

\emph{Proof of (i).} We have shown $\bbE\,\widetilde w_d(\bQ,\bR)\to w_\infty(\bQ,\bR)$. Since $\widetilde w_d(\bQ,\bR)$ is a $c_Uc_V/\sqrt d$-Lipschitz function of the Gaussian matrix $\sqrt d\,\bH$, its variance is at most $c_U^2c_V^2/d$. With \eqref{eq:relaxm} this gives $w_d(\bQ,\bR)\to w_\infty(\bQ,\bR)$ in $L^1$, and (i) follows.
\end{proof}

\subsection{The system}\label{app:system}
For $\bR\succeq0$ let $\bh\sim\calN(0,\bR)$ be independent of $\bw_*$. For a random vector $\bu\in\bbR^k$ with $\bbE\norm{\bu}_2^2<\infty$ let
\[
 \calL(\bu,\bR)=\sqrt\alpha\,\norm{(\bbE[\bu\bu^\top]+\sigma^2\bI_k)^{1/2}\bR^{1/2}}_{\nuc}-\tfrac12\tr(\bR)+\bbE\bigl[\tau\norm{\bw_*+\bu}_2-\bh^\top\bu\bigr].
\]
As in Lemma~\ref{lem:relax}(b),
\begin{equation}\label{eq:wdual}
 w_\infty(\bQ,\bR)=\min\bigl\{\bbE\bigl[\tau\norm{\bw_*+\bu}_2-\bh^\top\bu\bigr]:\ \bbE[\bu\bu^\top]\preceq\bQ\bigr\},
\end{equation}
where $\bu$ ranges over the random vectors in $\bbR^k$. The minimum is attained, because the set of these $\bu$ is weakly compact in $L^2$ and the objective is convex and continuous. For $\bQ\preceq\bQ'$ we have
\[
 \norm{(\bQ+\sigma^2\bI_k)^{1/2}\bR^{1/2}}_{\nuc}\le\norm{(\bQ'+\sigma^2\bI_k)^{1/2}\bR^{1/2}}_{\nuc},
\]
and the inequality is strict if $\bQ\ne\bQ'$ and $\bR\succ0$. Hence
\begin{equation}\label{eq:fL}
 f_\infty(\bbE[\bu\bu^\top],\bR)\le\calL(\bu,\bR)\ \text{ for all }\bu,\qquad
 \calL(\bu,\bR)\le f_\infty(\bQ,\bR)\ \text{ if }\bu\text{ attains \eqref{eq:wdual}}.
\end{equation}

\begin{proof}[Proof of Corollary~\ref{cor:mse}(a)]
\emph{Every solution gives the extrema.} Let $(\bQ,\bGamma)$ solve \eqref{eq:groupsystem} with $\bGamma\succ0$. Put
\[
 \bC=\alpha(\bQ+\sigma^2\bI_k),\qquad\bK=\tfrac1\alpha\bGamma,\qquad\bR=\bK\bC\bK=\tfrac1\alpha\bGamma(\bQ+\sigma^2\bI_k)\bGamma,\qquad\bh=\bGamma\bxi,\qquad\bu=\widehat{\bw}-\bw_*.
\]
Then $\bh\sim\calN(0,\bR)$ and $\bbE[\bu\bu^\top]=\bQ$. We show that for all $\bR'\succeq0$ and all random vectors $\bu'$
\begin{equation}\label{eq:gsaddle}
 f_\infty(\bQ,\bR')\le\tfrac12\tr(\bR)+\tau\,\bbE\norm{\widehat{\bw}}_2=\calL(\bu,\bR)\le\calL(\bu',\bR).
\end{equation}

For the second inequality let $\bC'=\alpha(\bbE[\bu'\bu'^\top]+\sigma^2\bI_k)$ and $\bB=\alpha(\bbE[\bu\bu'^\top]+\sigma^2\bI_k)$. The $2k\times2k$ matrix with the blocks $\bC,\bB,\bB^\top,\bC'$ is positive semidefinite. So $\bB=\bC^{1/2}\bM\bC'^{1/2}$ with $\norm{\bM}_{\op}\le1$, and
\begin{equation}\label{eq:gtangent}
 \tr(\bK\bB)=\tr(\bM\bC'^{1/2}\bK\bC^{1/2})\le\norm{\bC'^{1/2}\bK\bC^{1/2}}_{\nuc}=\norm{\bC'^{1/2}\bR^{1/2}}_{\nuc}.
\end{equation}
The first-order condition for $\widehat{\bw}$ is $\bh-\bGamma\bu\in\tau\,\partial\norm{\widehat{\bw}}_2$, so $\tau\norm{\bw_*+\bu'}_2\ge\tau\norm{\widehat{\bw}}_2+(\bh-\bGamma\bu)^\top(\bu'-\bu)$. Since $\tr(\bK\bB)=\bbE[\bu^\top\bGamma\bu']+\alpha\sigma^2\tr(\bK)$, the terms with $\bu'$ cancel,
\begin{align*}
 \calL(\bu',\bR)&\ge\tr(\bK\bB)-\tfrac12\tr(\bR)+\bbE\bigl[\tau\norm{\widehat{\bw}}_2+(\bh-\bGamma\bu)^\top(\bu'-\bu)-\bh^\top\bu'\bigr]\\
 &=\tr(\bK\bC)-\tfrac12\tr(\bR)+\bbE\bigl[\tau\norm{\widehat{\bw}}_2-\bh^\top\bu\bigr].
\end{align*}
For $\bu'=\bu$ there is equality, so the right side is $\calL(\bu,\bR)$.

Let $\bLambda=\bbE[\partial\bu/\partial\bh]$. Since $\bxi=\bGamma^{-1}\bh$, the last equation in \eqref{eq:groupsystem} gives $\bLambda=(\alpha\bI_k-\bGamma)\bGamma^{-1}=\bK^{-1}-\bI_k$. So $\bC=\bK^{-1}\bR\bK^{-1}=(\bI_k+\bLambda)\bR(\bI_k+\bLambda)$. By Gaussian integration by parts $\bbE[\bh^\top\bu]=\tr(\bR\bLambda)$, and $\tr(\bK\bC)=\tr(\bR\bK^{-1})=\tr(\bR)+\tr(\bR\bLambda)$. This gives the equality in \eqref{eq:gsaddle}.

For the first inequality let $\bzeta\sim\calN(0,\bI_k)$ be independent of $\bw_*$, and for $\bO\in\mathrm{O}(k)$ let $\bu_{\bO}$ be the function $\bu$ of $(\bh,\bw_*)$ at $\bh=\bR^{1/2}\bO^\top\bzeta$. Then $\bbE[\bu_{\bO}\bu_{\bO}^\top]=\bQ$, $\bbE\norm{\bw_*+\bu_{\bO}}_2=\bbE\norm{\widehat{\bw}}_2$ and $\bbE[\bu_{\bO}\bzeta^\top]=\bLambda\bR^{1/2}\bO^\top$. We use $\bu_{\bO}$ in \eqref{eq:wdual} for $\bR'$ with $\bh=\bR'^{1/2}\bzeta$, and choose $\bO$ such that $\tr(\bR'^{1/2}\bLambda\bR^{1/2}\bO^\top)=\norm{\bR'^{1/2}\bLambda\bR^{1/2}}_{\nuc}$. This gives $w_\infty(\bQ,\bR')\le\tau\,\bbE\norm{\widehat{\bw}}_2-\norm{\bR'^{1/2}\bLambda\bR^{1/2}}_{\nuc}$. Moreover
\begin{align*}
 \sqrt\alpha\,\norm{(\bQ+\sigma^2\bI_k)^{1/2}\bR'^{1/2}}_{\nuc}&=\norm{\bR'^{1/2}(\bI_k+\bLambda)\bR^{1/2}}_{\nuc}\\
 &\le\norm{\bR'^{1/2}\bR^{1/2}}_{\nuc}+\norm{\bR'^{1/2}\bLambda\bR^{1/2}}_{\nuc}.
\end{align*}
Hence
\begin{equation}\label{eq:gupper}
\begin{aligned}
 f_\infty(\bQ,\bR')&\le\norm{\bR'^{1/2}\bR^{1/2}}_{\nuc}-\tfrac12\tr(\bR')+\tau\,\bbE\norm{\widehat{\bw}}_2\\
 &=\tfrac12\tr(\bR)+\tau\,\bbE\norm{\widehat{\bw}}_2-\tfrac12\min_{\bO\in\mathrm{O}(k)}\norm{\bR'^{1/2}-\bR^{1/2}\bO}_{\F}^2 .
\end{aligned}
\end{equation}

\emph{Uniqueness.} Let $c_U$ and $c_V$ be so large that $(\bQ,\bR)\in\calD$. By \eqref{eq:fL} and \eqref{eq:gsaddle}, $f_\infty(\bQ,\bR')\le\calL(\bu,\bR)=f_\infty(\bQ,\bR)\le f_\infty(\bQ',\bR)$ for all $\bQ'$ and $\bR'$. So $\bQ$ is a minimizer in \eqref{eq:limit}, the value of \eqref{eq:limit} is $\calL(\bu,\bR)$, and by \eqref{eq:gupper} the only maximizer of $f_\infty(\bQ,\cdot)$ is $\bR$. Let $\bQ'$ be another minimizer in \eqref{eq:limit}, and let $\bu'$ attain \eqref{eq:wdual} at $(\bQ',\bR)$. Then $\calL(\bu',\bR)\le f_\infty(\bQ',\bR)\le\calL(\bu,\bR)$, so there is equality everywhere, also in \eqref{eq:gtangent}. Since $\bC'^{1/2}\bK\bC^{1/2}$ is invertible, $\bM$ is orthogonal. With $\bD=\bC^{-1}\bB$ this gives
\[
 0=\bC'-\bB^\top\bC^{-1}\bB=\alpha\Bigl(\bbE\bigl[(\bu'-\bD^\top\bu)(\bu'-\bD^\top\bu)^\top\bigr]+\sigma^2(\bI_k-\bD)^\top(\bI_k-\bD)\Bigr).
\]
So $\bD=\bI_k$ and $\bu'=\bu$ almost surely. The equality $\calL(\bu',\bR)=f_\infty(\bQ',\bR)$ then gives $\bQ'=\bbE[\bu'\bu'^\top]=\bQ$. Thus \eqref{eq:limit} determines $\bQ$ and $\bR$, and $\bGamma=\alpha\bK$ is determined by $\bK\bC\bK=\bR$ and $\bK\succ0$.

\emph{Existence.} The PO \eqref{eq:mix} is convex--concave. So Theorem~\ref{th:main} also applies with the roles of $\bU$ and $\bV$ exchanged, as in the lower bound in Section~\ref{sec:severalblocks}. The AO then has the order $\max_{\bT}\min_{\bS}$, and the proof of Corollary~\ref{cor:limit} gives the limit $\max_{\bR}\min_{\bQ}f_\infty(\bQ,\bR)$. So the two orders have the same value, and there is a pair $(\bQ,\bR)\in\calD$ with
\begin{equation}\label{eq:gpair}
 f_\infty(\bQ,\bR')\le f_\infty(\bQ,\bR)\le f_\infty(\bQ',\bR)\qquad\text{for all }(\bQ',\bR')\in\calD .
\end{equation}

We first bound this pair. Since $f_\infty(\bQ,0)\ge0$ and $w_\infty(0,\bR)\le\tau\,\bbE\norm{\bw_*}_2$,
\[
 0\le f_\infty(\bQ,\bR)\le f_\infty(0,\bR)\le\sqrt\alpha\,\sigma\tr(\bR^{1/2})-\tfrac12\tr(\bR)+\tau\,\bbE\norm{\bw_*}_2\le\alpha k\sigma^2-\tfrac14\tr(\bR)+\tau\,\bbE\norm{\bw_*}_2 .
\]
Choose $a>0$ with $\bbE[\norm{\bzeta}_2^2\bone_{\{\norm{\bzeta}_2>a\}}]\le\alpha/4$, and let $\bR'=(\tau/a)^2\bI_k$. For every $\bu'$ with $\bbE[\bu'\bu'^\top]\preceq\bQ$ we have $\bbE[\frac\tau a\bzeta^\top\bu']\le\tau\,\bbE\norm{\bu'}_2+\frac{\tau\sqrt\alpha}{2a}\tr(\bQ)^{1/2}$. Since $\tr((\bQ+\sigma^2\bI_k)^{1/2})\ge\tr(\bQ)^{1/2}$, this gives
\[
 f_\infty(\bQ,\bR)\ge f_\infty(\bQ,\bR')\ge\frac{\tau\sqrt\alpha}{2a}\tr(\bQ)^{1/2}-\frac{k\tau^2}{2a^2}-\tau\,\bbE\norm{\bw_*}_2 .
\]
So $\tr(\bQ)$ and $\tr(\bR)$ are bounded by numbers that do not depend on $c_U$ and $c_V$. For large $c_U$ and $c_V$ we have $\tr(\bQ)<c_U^2$ and $\tr(\bR)<c_V^2$. Let $\bu$ attain \eqref{eq:wdual} at $(\bQ,\bR)$. By \eqref{eq:fL} and \eqref{eq:gpair},
\begin{equation}\label{eq:gmin}
 \calL(\bu,\bR)\le f_\infty(\bQ,\bR)\le\calL(\bu',\bR)\qquad\text{for all }\bu'\text{ with }\bbE\norm{\bu'}_2^2\le c_U^2 .
\end{equation}

Next we show that $\bR\succ0$. Suppose that $\bR\be=0$ for some $\be\in\bbR^k$ with $\norm{\be}_2=1$. Let $\zeta\sim\calN(0,1)$ be independent of $(\bh,\bw_*)$, let $\varepsilon>0$ be small, and put $\bR_\varepsilon=\bR+\varepsilon^2\be\be^\top$. Then $\bh+\varepsilon\zeta\be\sim\calN(0,\bR_\varepsilon)$. Let $\bC=\alpha(\bQ+\sigma^2\bI_k)$. We have $\bC^{1/2}\bR_\varepsilon^{1/2}=\bC^{1/2}\bR^{1/2}+\varepsilon\,\bC^{1/2}\be\be^\top$. For $\bx\in\bbR^k$ with $\bx^\top\be=0$ we have $\norm{\bC^{1/2}(\be-\bx)}_2\ge\sqrt\alpha\,\sigma$. So the part of $\bC^{1/2}\be$ that is orthogonal to the range of $\bC^{1/2}\bR^{1/2}$ has a norm of at least $\sqrt\alpha\,\sigma$. Hence $\norm{\bC^{1/2}\bR_\varepsilon^{1/2}}_{\nuc}\ge\norm{\bC^{1/2}\bR^{1/2}}_{\nuc}+\varepsilon\sqrt\alpha\,\sigma$. Let $\bu_\varepsilon$ attain \eqref{eq:wdual} at $(\bQ,\bR_\varepsilon)$. Then $w_\infty(\bQ,\bR_\varepsilon)\ge w_\infty(\bQ,\bR)-\varepsilon\,\bbE[\zeta\be^\top\bu_\varepsilon]$, and \eqref{eq:gpair} gives
\[
 0\ge f_\infty(\bQ,\bR_\varepsilon)-f_\infty(\bQ,\bR)\ge\varepsilon\bigl(\sqrt\alpha\,\sigma-\tfrac\varepsilon2-\bbE[\zeta\be^\top\bu_\varepsilon]\bigr).
\]
We let $\varepsilon\to0$ along a sequence for which $\bu_\varepsilon$ converges weakly in $L^2$ to some $\bu_0$. Then $\bbE[\zeta\be^\top\bu_0]\ge\sqrt\alpha\,\sigma$, and $\bu_0$ attains \eqref{eq:wdual} at $(\bQ,\bR)$ by lower semicontinuity. So \eqref{eq:gmin} holds for $\bu=\bu_0$. For small $s>0$ let $\bu'=\bu_0-s\,\be\be^\top(\bw_*+\bu_0)$. Since $\bR\be=0$, only the term with the norm in $\calL(\cdot,\bR)$ changes. It gets smaller unless $\be^\top(\bw_*+\bu_0)=0$ almost surely. So $\be^\top\bu_0=-\be^\top\bw_*$, which is independent of $\zeta$. This contradicts $\bbE[\zeta\be^\top\bu_0]>0$.

It remains to derive \eqref{eq:groupsystem}. Let $\bu$ attain \eqref{eq:wdual} at $(\bQ,\bR)$. If $\bbE[\bu\bu^\top]\ne\bQ$, then the first inequality in \eqref{eq:gmin} is strict, because $\bR\succ0$. This contradicts the second one for $\bu'=\bu$. So $\bbE[\bu\bu^\top]=\bQ$. Let $\bK\succ0$ be the solution of $\bK\bC\bK=\bR$ and $\bGamma=\alpha\bK$. The derivative of $\norm{\bC^{1/2}\bR^{1/2}}_{\nuc}$ is $\frac12\bK$ with respect to $\bC$ and $\frac12\bK^{-1}$ with respect to $\bR$. We use \eqref{eq:gmin} for $\bu+s(\bu'-\bu)$ and let $s\downarrow0$. By the convexity of the norm,
\[
 \bbE\bigl[(\bGamma\bu-\bh)^\top(\bu'-\bu)\bigr]+\tau\,\bbE\bigl[\norm{\bw_*+\bu'}_2-\norm{\bw_*+\bu}_2\bigr]\ge0\qquad\text{for all }\bu' .
\]
So $\bh-\bGamma\bu\in\tau\,\partial\norm{\bw_*+\bu}_2$ almost surely. This is the first line of \eqref{eq:groupsystem} for $\widehat{\bw}=\bw_*+\bu$ and $\bxi=\bGamma^{-1}\bh$, because $\bGamma^{-1}\bR\bGamma^{-1}=\frac1{\alpha^2}\bC$. For the last equation, let $\bR'$ be close to $\bR$ and $\bh'\sim\calN(0,\bR')$. By the definition of $w_\infty$,
\[
 f_\infty(\bQ,\bR')\ge\sqrt\alpha\,\norm{(\bQ+\sigma^2\bI_k)^{1/2}\bR'^{1/2}}_{\nuc}-\tfrac12\tr(\bR')-\tfrac12\tr(\bGamma\bQ)+\bbE\,e_{\bGamma}(\bh',\bw_*),
\]
with equality for $\bR'=\bR$. By \eqref{eq:gpair} the right side is maximal at $\bR'=\bR$. Its derivative at this point is $\frac12\bK^{-1}-\frac12\bI_k-\frac12\bbE[\partial\bu/\partial\bh]$. So $\bbE[\partial\bu/\partial\bh]=\alpha\bGamma^{-1}-\bI_k$, and this is the last equation in \eqref{eq:groupsystem}, because $\partial\bu/\partial\bh=(\partial\widehat{\bw}/\partial\bxi)\,\bGamma^{-1}$.
\end{proof}

\subsection{The mean squared error}\label{app:mse}
For $\bU\in\bbR^{d\times k}$ let
\[
 F(\bU)=\tfrac12\norm{\bA\bU-\bZ}_{\F}^2+\tau\sum_{j=1}^d\norm{\bw_{*j}+\bu_j}_2 .
\]
For $0\le\lambda\le1$ let $\bU_\lambda$ be a minimizer of $F(\bU)+\frac\lambda2\norm{\bU}_{\F}^2$ over $\bbR^{d\times k}$, and let $\bV_\lambda=\bA\bU_\lambda-\bZ$. For $\lambda=0$ we may take any minimizer, so $\bW_*+\bU_0$ can be any minimizer of \eqref{eq:grouplasso}. The letter $C$ denotes a constant that does not depend on $d$ and $\lambda$. We write $o(1)$ for random variables that tend to zero in probability as $d\to\infty$, and all bounds with a constant $C$ hold with probability tending to one.

\begin{proof}[Proof of Corollary~\ref{cor:mse}(b)]
\emph{Step 1: size of the minimizers.} There are numbers $\kappa,c>0$ that depend only on $\alpha$ such that, with probability tending to one,
\begin{equation}\label{eq:sparse}
 \norm{\bA\bU}_{\F}\ge c\,\norm{\bU}_{\F}\qquad\text{for all }\bU\text{ with at most }\kappa d\text{ nonzero rows}.
\end{equation}
Indeed, the smallest singular value of a submatrix of $\bA$ with $q=\lfloor\kappa d\rfloor$ columns is a Lipschitz function of $\sqrt d\,\bA$ with the constant $d^{-1/2}$, and by Gordon's inequality its mean is at least $\sqrt{n/d}-\sqrt{q/d}$. By Gaussian concentration it is less than $\frac12\sqrt\alpha$ with probability at most $e^{-\alpha d/32}$ if $\kappa$ is small and $d$ is large. There are at most $e^{\kappa d\log(e/\kappa)}$ such submatrices, and $\kappa\log(e/\kappa)<\alpha/32$ for small $\kappa$.

Let $\bU=\bU_\lambda$. Since $F(\bU)+\frac\lambda2\norm{\bU}_{\F}^2\le F(0)\le Cd$, we have $\norm{\bA\bU}_{\F}\le C\sqrt d$ and $\sum_{j=1}^d\norm{\bu_j}_2\le Cd$. We reorder the rows such that $\norm{\bu_1}_2\ge\dots\ge\norm{\bu_d}_2$. Let $\bU^{(i)}$ have the rows $\bu_j^\top$ with $(i-1)q<j\le iq$, and let its other rows be zero. Then
\[
 \norm{\bU^{(i+1)}}_{\F}\le\sqrt q\,\norm{\bu_{iq}}_2\le\frac1{\sqrt q}\sum_{j=(i-1)q+1}^{iq}\norm{\bu_j}_2,\qquad
 \sum_{i\ge2}\norm{\bU^{(i)}}_{\F}\le\frac1{\sqrt q}\sum_{j=1}^d\norm{\bu_j}_2\le C\sqrt d .
\]
With \eqref{eq:sparse}
\[
 c\,\norm{\bU^{(1)}}_{\F}\le\norm{\bA\bU^{(1)}}_{\F}\le\norm{\bA\bU}_{\F}+\norm{\bA}_{\op}\sum_{i\ge2}\norm{\bU^{(i)}}_{\F}\le C\sqrt d .
\]
Hence
\begin{equation}\label{eq:msesize}
 \norm{\bU_\lambda}_{\F}\le C\sqrt d,\qquad\norm{\bV_\lambda}_{\F}\le C\sqrt d\qquad\text{for all }0\le\lambda\le1 .
\end{equation}
So $\bU_\lambda\in\calC_d$ and $\bV_\lambda\in\calD_d$ if $c_U$ and $c_V$ are large. The matrix $\bV_0$ maximizes the objective in \eqref{eq:mix} for $\bU=\bU_0$, and by the first-order conditions $\bU_0$ minimizes it for $\bV=\bV_0$. Therefore
\begin{equation}\label{eq:msesaddle}
 d\,\Phi(\bA)=F(\bU_0)=\min_{\bU\in\bbR^{d\times k}}F(\bU).
\end{equation}

\emph{Step 2: the limit for $\lambda>0$.} Let $0<\lambda\le1$, let $\bM\in\bbR^{k\times k}$ be symmetric with $\norm{\bM}_{\op}\le1$, and let $|t|\le\lambda/4$. We add $\frac\lambda2\norm{\bU}_{\F}^2+t\tr(\bM\bU^\top\bU)$ to the objective in \eqref{eq:mix}. This function is convex and depends only on $\bS(\bU)$. So the proof of Corollary~\ref{cor:limit} shows that the new value $\Phi_\lambda(\bA;t)$ converges in $L^1$ to
\[
 v_\lambda(t)=\min_{\bQ}\Bigl\{\max_{\bR}f_\infty(\bQ,\bR)+\tfrac\lambda2\tr(\bQ)+t\tr(\bM\bQ)\Bigr\}.
\]
Let $\bU_{\lambda,t}$ be the minimizer in the new PO. By strong convexity $\norm{\bU_{\lambda,t}-\bU_\lambda}_{\F}\le C|t|\sqrt d/\lambda$, so
\[
 \frac{|t|}d\bigl|\tr(\bM\bU_{\lambda,t}^\top\bU_{\lambda,t})-\tr(\bM\bU_\lambda^\top\bU_\lambda)\bigr|\le\frac{|t|}d\,\norm{\bU_{\lambda,t}-\bU_\lambda}_{\F}\bigl(\norm{\bU_{\lambda,t}}_{\F}+\norm{\bU_\lambda}_{\F}\bigr)\le\frac{Ct^2}\lambda .
\]
As in the proof of Theorem~\ref{th:statistics}, we use $\bU_\lambda$ in $\Phi_\lambda(\bA;t)$ and $\bU_{\lambda,t}$ in $\Phi_\lambda(\bA;0)$,
\[
 \frac td\tr(\bM\bU_{\lambda,t}^\top\bU_{\lambda,t})\le\Phi_\lambda(\bA;t)-\Phi_\lambda(\bA;0)\le\frac td\tr(\bM\bU_\lambda^\top\bU_\lambda).
\]
We divide by $t$. For both signs of $t$
\[
 \Bigl|\frac1d\tr(\bM\bU_\lambda^\top\bU_\lambda)-\frac{v_\lambda(t)-v_\lambda(0)}t\Bigr|\le\frac{C|t|}\lambda+o(1).
\]
Hence $v_\lambda$ is differentiable at zero, and $\frac1d\tr(\bM\bU_\lambda^\top\bU_\lambda)\to v_\lambda'(0)$ in probability. By Danskin's theorem \citep{danskin}, $v_\lambda'(0)=\tr(\bM\bQ)$ for every minimizer $\bQ$ in $v_\lambda(0)$. Since $\bM$ is arbitrary, there is only one such minimizer. We call it $\bQ_\lambda$. Then
\begin{equation}\label{eq:mselambda}
 \frac1d\bU_\lambda^\top\bU_\lambda\longrightarrow\bQ_\lambda\quad\text{in probability for every }\lambda\in(0,1],\qquad
 \lim_{\lambda\downarrow0}\bQ_\lambda=\bQ .
\end{equation}
The second limit holds because every limit point of $\bQ_\lambda$ is a minimizer in \eqref{eq:limit}, and by part (a) this minimizer is unique. It remains to compare $\bU_\lambda$ with $\bU_0$.

\emph{Step 3: the matrices $\bV_\lambda$.} We have $F(\bU_\lambda)\le F(\bU_0)+\frac\lambda2\norm{\bU_0}_{\F}^2$ and $F(\frac12(\bU_\lambda+\bU_0))\ge F(\bU_0)$. The square in $F$ gives $F(\frac12(\bU_\lambda+\bU_0))\le\frac12F(\bU_\lambda)+\frac12F(\bU_0)-\frac18\norm{\bA(\bU_\lambda-\bU_0)}_{\F}^2$. Hence
\begin{equation}\label{eq:msedual}
 \norm{\bV_\lambda-\bV_0}_{\F}^2=\norm{\bA(\bU_\lambda-\bU_0)}_{\F}^2\le4\bigl(F(\bU_\lambda)-F(\bU_0)\bigr)\le C\lambda d .
\end{equation}
We also need that
\begin{equation}\label{eq:msegamma}
 \frac1d\bV_0^\top\bZ\longrightarrow-\sigma^2\bGamma\qquad\text{in probability}.
\end{equation}
Let $\bM\in\bbR^{k\times k}$, let $|t|$ be small, and replace $\bZ$ in \eqref{eq:mix} by $\bZ(\bI_k-t\bM)$. This adds $t\tr(\bV^\top\bZ\bM)$ to the objective. We can use $\bV_0$ in the maximum, so the new value $\Phi(\bA;t)$ satisfies
\[
 \frac td\tr(\bV_0^\top\bZ\bM)\le\Phi(\bA;t)-\Phi(\bA).
\]
As in Corollary~\ref{cor:limit}, $\Phi(\bA;t)$ converges to \eqref{eq:limit} with $\sigma^2(\bI_k-t\bM)^\top(\bI_k-t\bM)$ in place of $\sigma^2\bI_k$. We use the minimizer $\bQ$ in \eqref{eq:limit}. So the limit of $\Phi(\bA;t)$ is at most
\[
 v(t)=\max_{\bR'}\Bigl\{\sqrt\alpha\,\norm{\bigl(\bQ+\sigma^2(\bI_k-t\bM)^\top(\bI_k-t\bM)\bigr)^{1/2}\bR'^{1/2}}_{\nuc}-\tfrac12\tr(\bR')+w_\infty(\bQ,\bR')\Bigr\}.
\]
The value $v(0)$ is \eqref{eq:limit}, and by \eqref{eq:gupper} the only maximizer for $t=0$ is $\bR$. By Danskin's theorem $v'(0)=-\alpha\sigma^2\tr(\bK\bM)=-\sigma^2\tr(\bGamma\bM)$. For $t>0$ we get
\[
 \frac{v(-t)-v(0)}{-t}-o(1)\le\frac1d\tr(\bV_0^\top\bZ\bM)\le\frac{v(t)-v(0)}t+o(1).
\]
Let first $d\to\infty$ and then $t\downarrow0$. Then $\frac1d\tr(\bV_0^\top\bZ\bM)\to-\sigma^2\tr(\bGamma\bM)$ in probability for every $\bM$, which is \eqref{eq:msegamma}.

\emph{Step 4: one row.} Fix $j\in\{1,\dots,d\}$, and let $\bx\in\bbR^n$ be the $j$-th column of $\bA$. For $\bZ'\in\bbR^{n\times k}$ let
\[
 \calE_\lambda(\bZ')=\min_{\bU\in\bbR^{d\times k},\ \bu_j=0}\Bigl\{\tfrac12\norm{\bA\bU-\bZ'}_{\F}^2+\tau\sum_{i\ne j}\norm{\bw_{*i}+\bu_i}_2+\tfrac\lambda2\norm{\bU}_{\F}^2\Bigr\}.
\]
This function does not depend on $\bx$. The $j$-th row of $\bU_\lambda$ minimizes
\begin{equation}\label{eq:onerow}
 \calE_\lambda(\bZ-\bx\bu^\top)+\tau\norm{\bw_{*j}+\bu}_2+\tfrac\lambda2\norm{\bu}_2^2\qquad\text{over }\bu\in\bbR^k .
\end{equation}
The function $\calE_\lambda(\bZ')$ is the minimum over $\bX'\in\bbR^{n\times k}$ of $\frac12\norm{\bX'-\bZ'}_{\F}^2$ plus a convex function of $\bX'$. So it is convex and differentiable, and its gradient is $-\widetilde{\bV}_\lambda(\bZ')$ with $\widetilde{\bV}_\lambda(\bZ')=\bA\bU-\bZ'$ for the minimizer $\bU$. The map $\widetilde{\bV}_\lambda:\bbR^{n\times k}\to\bbR^{n\times k}$ is Lipschitz with the constant one. Hence
\begin{equation}\label{eq:rowtaylor}
 \calE_\lambda(\bZ-\bx\bu^\top)=\calE_\lambda(\bZ)+\bx^\top\widetilde{\bV}_\lambda(\bZ)\bu+\int_0^1\bx^\top\bigl(\widetilde{\bV}_\lambda(\bZ-s\bx\bu^\top)-\widetilde{\bV}_\lambda(\bZ)\bigr)\bu\,\dif s .
\end{equation}
We show that for every fixed $\bu$
\begin{equation}\label{eq:rowquad}
 \int_0^1\bx^\top\bigl(\widetilde{\bV}_\lambda(\bZ-s\bx\bu^\top)-\widetilde{\bV}_\lambda(\bZ)\bigr)\bu\,\dif s=-\frac1{2d\sigma^2}\,\bu^\top\widetilde{\bV}_\lambda(\bZ)^\top\bZ\bu+o(1).
\end{equation}
Let $\bg\sim\calN(0,s_0^2\bI_p)$, and let $f:\bbR^p\to\bbR^p$ be Lipschitz. Two Gaussian integrations by parts give the second-order Stein formula \citep{secondstein},
\begin{equation}\label{eq:secondstein}
 \bbE\bigl(\bg^\top f(\bg)-s_0^2\operatorname{div}f(\bg)\bigr)^2=s_0^2\,\bbE\norm{f(\bg)}_2^2+s_0^4\,\bbE\tr\bigl((\nabla f(\bg))^2\bigr).
\end{equation}
Let $\bJ(\bZ')\in\bbR^{k\times k}$ have the entries $\bJ_{ab}(\bZ')=-\frac1d\sum_{i=1}^n\partial\widetilde{\bV}_\lambda(\bZ')_{ia}/\partial\bZ'_{ib}$. We use \eqref{eq:secondstein} twice.
\begin{itemize}[itemsep=2pt,parsep=0pt,topsep=3pt,leftmargin=1.5em]
\item Let $f(\bx)=(\widetilde{\bV}_\lambda(\bZ-s\bx\bu^\top)-\widetilde{\bV}_\lambda(\bZ))\bu$ for fixed $\bZ$. Then $\norm{f(\bx)}_2\le\norm{\bx}_2\norm{\bu}_2^2$, $f$ is Lipschitz with the constant $\norm{\bu}_2^2$, and $\frac1d\operatorname{div}f(\bx)=s\,\bu^\top\bJ(\bZ-s\bx\bu^\top)\bu$. With $s_0^2=\frac1d$ we get $\bx^\top f(\bx)=s\,\bu^\top\bJ(\bZ-s\bx\bu^\top)\bu+o(1)$.
\item Let $f$ map the $b$-th column of $\bZ$ to the $a$-th column of $\widetilde{\bV}_\lambda(\bZ)$, where the other columns are fixed. With $s_0^2=\sigma^2$ we get $\bJ(\bZ)=-\frac1{d\sigma^2}\widetilde{\bV}_\lambda(\bZ)^\top\bZ+o(1)$.
\end{itemize}
For fixed $\bx$, the density of the law of $\bZ-s\bx\bu^\top$ with respect to the law of $\bZ$ has the second moment $\exp(s^2\norm{\bx}_2^2\norm{\bu}_2^2/\sigma^2)$, which is bounded. So the second identity also holds with $\bZ-s\bx\bu^\top$ in place of $\bZ$. This changes $\widetilde{\bV}_\lambda(\bZ)^\top\bZ$ by at most $C\sqrt d$, because $\norm{\bx\bu^\top}_{\F}\le C$ and $\widetilde{\bV}_\lambda$ is Lipschitz. Together we get $\bx^\top f(\bx)=-\frac s{d\sigma^2}\bu^\top\widetilde{\bV}_\lambda(\bZ)^\top\bZ\bu+o(1)$, and \eqref{eq:rowquad} follows by integration over $s$.

The minimum $\calE_\lambda(\bZ)$ is the original problem with the additional constraint $\bu_j=0$. One row does not change the limits, so Steps~1 and~3 hold for $\widetilde{\bV}_\lambda(\bZ)$ in place of $\bV_\lambda$. In particular $\norm{\widetilde{\bV}_\lambda(\bZ)-\widetilde{\bV}_0(\bZ)}_{\F}^2\le C\lambda d$, and $-\frac1{d\sigma^2}\widetilde{\bV}_0(\bZ)^\top\bZ\to\bGamma$. Since $\bx$ is independent of $\widetilde{\bV}_\lambda(\bZ)$ and $\widetilde{\bV}_0(\bZ)$, we also have $\norm{\bx^\top(\widetilde{\bV}_\lambda(\bZ)-\widetilde{\bV}_0(\bZ))}_2\le C_\lambda$ for random numbers $C_\lambda$ with $\lim_{\lambda\downarrow0}\limsup_{d\to\infty}\bbP(C_\lambda\ge\varepsilon)=0$ for every $\varepsilon>0$. So by \eqref{eq:rowtaylor} and \eqref{eq:rowquad}
\begin{equation}\label{eq:rowbound}
\begin{aligned}
 &\Bigl|\calE_\lambda(\bZ-\bx\bu^\top)+\tfrac\lambda2\norm{\bu}_2^2-\calE_\lambda(\bZ)-\bx^\top\widetilde{\bV}_0(\bZ)\bu-\tfrac12\bu^\top\bGamma\bu\Bigr|\\
 &\qquad\le(C_\lambda+C\sqrt\lambda)\bigl(\norm{\bu}_2+\norm{\bu}_2^2\bigr)+o(1).
\end{aligned}
\end{equation}
Since $\calE_\lambda(\bZ-\bx\bu^\top)$ is convex in $\bu$, this holds uniformly over bounded sets of $\bu$. Let $\widehat{\bu}$ minimize $\bx^\top\widetilde{\bV}_0(\bZ)\bu+\frac12\bu^\top\bGamma\bu+\tau\norm{\bw_{*j}+\bu}_2$ over $\bu\in\bbR^k$, and let $\gamma>0$ be the smallest eigenvalue of $\bGamma$. The first-order condition gives $\gamma\norm{\widehat{\bu}}_2\le\norm{\widetilde{\bV}_0(\bZ)^\top\bx}_2+\tau$, so $\norm{\widehat{\bu}}_2$ is bounded in probability. For all $\bu\in\bbR^k$
\[
 \bx^\top\widetilde{\bV}_0(\bZ)(\bu-\widehat{\bu})+\tfrac12\bu^\top\bGamma\bu-\tfrac12\widehat{\bu}^\top\bGamma\widehat{\bu}
 +\tau\norm{\bw_{*j}+\bu}_2-\tau\norm{\bw_{*j}+\widehat{\bu}}_2\ge\tfrac\gamma2\norm{\bu-\widehat{\bu}}_2^2 .
\]
Let $\varepsilon>0$, and suppose that the right side of \eqref{eq:rowbound} is less than $\frac\gamma4\varepsilon^2$ for all $\bu$ with $\norm{\bu-\widehat{\bu}}_2\le\varepsilon$. Then \eqref{eq:onerow} is larger for $\norm{\bu-\widehat{\bu}}_2=\varepsilon$ than for $\bu=\widehat{\bu}$. Since \eqref{eq:onerow} is convex, all its minimizers satisfy $\norm{\bu-\widehat{\bu}}_2<\varepsilon$. For $\lambda=0$ the right side of \eqref{eq:rowbound} is $o(1)$. For $\lambda>0$ the probability of this event tends to one as first $d\to\infty$ and then $\lambda\downarrow0$. Since $\widehat{\bu}$ does not depend on $\lambda$, for every $\varepsilon>0$, the $j$-th rows of $\bU_\lambda$ and $\bU_0$ satisfy
\begin{equation}\label{eq:rowclose}
 \lim_{\lambda\downarrow0}\limsup_{d\to\infty}\max_{1\le j\le d}\bbP\bigl(\norm{(\bU_\lambda-\bU_0)^\top\be_j}_2\ge2\varepsilon\bigr)=0 .
\end{equation}
The convergence is uniform in $j$, because the argument applies to every sequence $j=j_d$.

\emph{Step 5: conclusion.} Let $\varepsilon\in(0,1)$. By \eqref{eq:rowclose} and Markov's inequality, for all small $\lambda$ and all large $d$ the following holds with probability at least $1-\varepsilon$. At most $\kappa d$ rows of $\bU_\lambda-\bU_0$ have a norm of at least $\varepsilon$. Let $\bDelta_1$ consist of these rows, and let $\bDelta_2=\bU_\lambda-\bU_0-\bDelta_1$. Then $\norm{\bDelta_2}_{\F}\le\varepsilon\sqrt d$, and \eqref{eq:sparse} and \eqref{eq:msedual} give
\[
 c\,\norm{\bDelta_1}_{\F}\le\norm{\bA\bDelta_1}_{\F}\le\norm{\bA(\bU_\lambda-\bU_0)}_{\F}+\norm{\bA}_{\op}\norm{\bDelta_2}_{\F}\le C(\sqrt\lambda+\varepsilon)\sqrt d .
\]
So $\norm{\bU_\lambda-\bU_0}_{\F}\le C(\sqrt\lambda+\varepsilon)\sqrt d$. Together with \eqref{eq:msesize} and \eqref{eq:mselambda} this shows $\frac1d\bU_0^\top\bU_0\to\bQ$ in probability. The trace of this limit is the second limit in part (b).
\end{proof}

\section{Proof of Corollary~\ref{cor:gmm} (multiclass classification)}\label{app:gmm}
We use the notation of Section~\ref{sec:gmm}. The letter $C$ denotes a constant that does not depend on $d$. We write $o(1)$ for a random variable that tends to zero in probability and does not depend on the variables of the optimizations. We first solve the problem for one column, then the system \eqref{eq:gmmsystem}. Then we replace the rows of $\bW$ by a random vector and prove part (b).

\subsection{One column}
Let $\zeta\sim\calN(0,1)$ be independent of $\rowm$. Let $j\in\{1,\dots,k\}$ and $\varrho\ge0$, and let $u$ be a real random variable with $\bbE[u^2]<\infty$ on a probability space that also carries $(\zeta,\rowm)$. Define
\[
 \nu_j(u)=\sqrt\alpha\,\Bigl(\bbE[u^2]+\bigl\|\bPi^{1/2}(\bbE[\rowm u]-\be_j)\bigr\|_2^2\Bigr)^{1/2},\qquad
 \calL_j(u,\varrho)=\varrho\,\nu_j(u)-\tfrac12\varrho^2+\bbE\bigl[\tau|u|-\varrho\zeta u\bigr].
\]

\begin{lemma}[One column]\label{lem:gmmcolumn}
\resultmark{2}{Lemma \thelemma. One column}
\begin{parts}
\item There are a function $\omega_j=\omega_j(\zeta,\rowm)$ with $\bbE[\omega_j^2]<\infty$ and a number $\varrho_j>0$ such that
\begin{equation}\label{eq:gmmsaddle}
 \calL_j(\omega_j,\varrho)\le\calL_j(\omega_j,\varrho_j)\le\calL_j(u,\varrho_j)\qquad\text{for all $u$ and all }\varrho\ge0 .
\end{equation}
\item Let $\omega_j=\omega_j(\zeta,\rowm)$ with $\bbE[\omega_j^2]<\infty$, let $\varrho_j>0$, and put $\kappa_j=\varrho_j/\nu_j(\omega_j)$. Then \eqref{eq:gmmsaddle} holds if and only if
\begin{equation}\label{eq:gmmone}
 \omega_j=\frac1{\alpha\kappa_j}\,\ST_\tau\Bigl(\varrho_j\zeta+\alpha\kappa_j(\be_j-\bbE[\rowm\omega_j])^\top\bPi\,\rowm\Bigr)\ \text{ almost surely},\qquad
 \kappa_j=1-\frac1\alpha\,\bbP(\omega_j\ne0).
\end{equation}
\item Let $v_j=\calL_j(\omega_j,\varrho_j)$. There is a constant $C$ such that $\bbE(u-\omega_j)^2\le C(\calL_j(u,\varrho_j)-v_j)$ for every $u$ with $\calL_j(u,\varrho_j)\le v_j+1/C$. In particular, the pair $(\omega_j,\varrho_j)$ is unique.
\end{parts}
\end{lemma}
\begin{proof}
(a) The function $\nu_j$ is the norm of an affine function of $u$. So $\calL_j$ is convex in $u$, continuous in $u$ with respect to the norm $(\bbE[u^2])^{1/2}$, and concave in $\varrho$. If $u'=\bbE[u\,|\,\zeta,\rowm]$, then $\calL_j(u',\varrho)\le\calL_j(u,\varrho)$ by Jensen's inequality. So it suffices to consider functions $u=u(\zeta,\rowm)$. Let $c>0$. The set of these functions with $\bbE[u^2]\le c^2$ is weakly compact, and
\[
 \min_u\calL_j(u,\varrho)\le\calL_j(0,\varrho)=\varrho\sqrt{\alpha\pi_j}-\tfrac12\varrho^2\longrightarrow-\infty\qquad(\varrho\to\infty).
\]
By \citet{sion} there is a pair $(\omega_j,\varrho_j)$ that satisfies \eqref{eq:gmmsaddle} for all $u$ with $\bbE[u^2]\le c^2$. Moreover
\[
 \tfrac12\max\{\nu_j(\omega_j)-\bbE[\zeta\omega_j],0\}^2+\tau\,\bbE|\omega_j|=\max_{\varrho\ge0}\calL_j(\omega_j,\varrho)\le\max_{\varrho\ge0}\calL_j(0,\varrho)=\tfrac12\alpha\pi_j\le\tfrac12\alpha .
\]
So $\bbE|\omega_j|\le\alpha/(2\tau)$ and $\nu_j(\omega_j)\le\sqrt\alpha+\bbE[\zeta\omega_j]$. Choose $a>0$ with $\bbE[\zeta^2\bone_{\{|\zeta|>a\}}]\le\alpha/4$. Then
\[
 \sqrt\alpha\,(\bbE[\omega_j^2])^{1/2}\le \nu_j(\omega_j)\le\sqrt\alpha+a\,\bbE|\omega_j|+\tfrac12\sqrt\alpha\,(\bbE[\omega_j^2])^{1/2},
\]
and hence $(\bbE[\omega_j^2])^{1/2}\le2+a\sqrt\alpha/\tau$. For $c>2+a\sqrt\alpha/\tau$, the function $\omega_j$ minimizes $\calL_j(\cdot,\varrho_j)$ in the interior of the ball. By convexity it minimizes $\calL_j(\cdot,\varrho_j)$ over all $u$. If $\varrho_j=0$, then $\omega_j$ minimizes $\calL_j(u,0)=\tau\,\bbE|u|$, so $\omega_j=0$. But $\calL_j(0,\varrho)$ is not maximal at $\varrho=0$. Hence $\varrho_j>0$.

(b) We have $\nu_j(u)>0$ for every $u$, because $u=0$ gives $\bbE[\rowm u]=0\ne\be_j$. So $\nu_j$ is differentiable. The second inequality in \eqref{eq:gmmsaddle} is equivalent to
\begin{equation}\label{eq:gmmvar}
 \bbE\bigl[\bigl(\alpha\kappa_j\omega_j-\alpha\kappa_j(\be_j-\bbE[\rowm\omega_j])^\top\bPi\,\rowm-\varrho_j\zeta\bigr)(u-\omega_j)\bigr]+\tau\,\bbE\bigl[|u|-|\omega_j|\bigr]\ge0\qquad\text{for all }u .
\end{equation}
This holds if and only if $\varrho_j\zeta+\alpha\kappa_j(\be_j-\bbE[\rowm\omega_j])^\top\bPi\,\rowm-\alpha\kappa_j\omega_j\in\tau\,\partial|\omega_j|$ almost surely, which is the first equation in \eqref{eq:gmmone}. For $\varrho_j>0$ the first inequality in \eqref{eq:gmmsaddle} is equivalent to $\nu_j(\omega_j)-\varrho_j-\bbE[\zeta\omega_j]=0$. By Gaussian integration by parts $\bbE[\zeta\omega_j]=\varrho_j\,\bbP(\omega_j\ne0)/(\alpha\kappa_j)$. We divide by $\nu_j(\omega_j)=\varrho_j/\kappa_j$ and obtain the second equation in \eqref{eq:gmmone}.

(c) Write $\nu=\nu_j(u)$ and $\nu'=\nu_j(\omega_j)$. We use \eqref{eq:gmmvar} for the difference of the two expectations in $\calL_j(u,\varrho_j)-v_j$, and $\varrho_j=\kappa_j\nu'$. This gives
\begin{align*}
 \calL_j(u,\varrho_j)-v_j
 &\ge\varrho_j\nu-\frac{\varrho_j\alpha}{\nu'}\Bigl\{\bbE[u\omega_j]+(\bbE[\rowm u]-\be_j)^\top\bPi(\bbE[\rowm\omega_j]-\be_j)\Bigr\}\\
 &=\frac{\varrho_j\alpha \nu}2\Bigl\{\bbE\Bigl(\frac u\nu-\frac{\omega_j}{\nu'}\Bigr)^2+\Bigl\|\bPi^{1/2}\Bigl(\frac{\bbE[\rowm u]-\be_j}\nu-\frac{\bbE[\rowm\omega_j]-\be_j}{\nu'}\Bigr)\Bigr\|_2^2\Bigr\}.
\end{align*}
Since $\norm{\bbE[\rowm u]}_2^2\le\bbE\norm{\rowm}_2^2\,\bbE[u^2]$, the numbers $\nu_j(u)$ are bounded from below by a positive constant. Let $a=\nu'/\nu$ and $\eta=\calL_j(u,\varrho_j)-v_j$. Then
\[
 \bbE(au-\omega_j)^2+\norm{a(\bbE[\rowm u]-\be_j)-(\bbE[\rowm\omega_j]-\be_j)}_2^2\le C\eta .
\]
The first term gives $\norm{a\,\bbE[\rowm u]-\bbE[\rowm\omega_j]}_2\le C\sqrt\eta$. Together with the second term, $|a-1|=\norm{(a-1)\be_j}_2\le C\sqrt\eta$. If $\eta$ is small, then $a\ge1/2$, and $u-\omega_j=\frac1a(au-\omega_j)+(\frac1a-1)\omega_j$ yields $\bbE(u-\omega_j)^2\le C\eta$.

Let $(\omega',\varrho')$ be another pair with \eqref{eq:gmmsaddle}. Then $\calL_j(\omega',\varrho_j)\le\calL_j(\omega',\varrho')\le\calL_j(\omega_j,\varrho')\le v_j$, so $\omega'=\omega_j$. Since $\calL_j(\omega_j,\cdot)$ is strictly concave, $\varrho'=\varrho_j$.
\end{proof}

\noindent
We also need the bound $\varrho_j^2\le\alpha\pi_j$. It holds because $\calL_j(\omega_j,\cdot)$ is a quadratic function with the maximum $\frac12\varrho_j^2+\tau\,\bbE|\omega_j|=v_j\le\frac12\alpha\pi_j$.

\subsection{The system}
\begin{proof}[Proof of Corollary~\ref{cor:gmm}(a)]
Let $\bomega$ and $\kappa_1,\dots,\kappa_k>0$ solve \eqref{eq:gmmsystem}, and put $\varrho_j=\kappa_j\nu_j(\omega_j)>0$. By the last line of \eqref{eq:gmmsystem} with $i=j$, $\bbE[\xi_j^2]=\nu_j(\omega_j)^2/\alpha^2=\varrho_j^2/(\alpha\kappa_j)^2$. So $\zeta=\alpha\kappa_j\xi_j/\varrho_j$ is standard normal, and \eqref{eq:gmmone} holds. By Lemma~\ref{lem:gmmcolumn}, $\kappa_j$ and the function $\omega_j(\zeta,\rowm)$ are uniquely determined, and they solve the equations for the $j$-th column.

It remains to determine $\bbE[\omega_i\omega_j]$ for $i\ne j$. Let $b_{ij}=(\be_i-\bbE[\rowm\omega_i])^\top\bPi(\be_j-\bbE[\rowm\omega_j])$ and $c_j=\nu_j(\omega_j)^2=\alpha(\bbE[\omega_j^2]+b_{jj})$. For $x\in[-1,1]$ let $\zeta,\zeta'$ be standard normal variables with $\bbE[\zeta\zeta']=x$ that are independent of $\rowm$, and define
\[
 \chi_{ij}:[-1,1]\to\bbR,\qquad\chi_{ij}(x)=\bbE\bigl[\omega_i(\zeta,\rowm)\,\omega_j(\zeta',\rowm)\bigr].
\]
The last line of \eqref{eq:gmmsystem} gives the correlation of $\xi_i$ and $\xi_j$. So the remaining equations are
\begin{equation}\label{eq:gmmcross}
 \bbE[\omega_i\omega_j]=\chi_{ij}\biggl(\frac{\alpha(\bbE[\omega_i\omega_j]+b_{ij})}{\sqrt{c_ic_j}}\biggr),\qquad i\ne j .
\end{equation}
We have $\varrho_j=\kappa_j\sqrt{c_j}$ and $\bbP(\omega_j\ne0)=\alpha(1-\kappa_j)$. Gaussian integration by parts and the Cauchy--Schwarz inequality give for $|x|<1$
\begin{equation}\label{eq:gmmslope}
 0\le\chi_{ij}'(x)=\frac{\varrho_i\varrho_j}{\alpha^2\kappa_i\kappa_j}\,\bbP\bigl(\omega_i(\zeta,\rowm)\ne0,\ \omega_j(\zeta',\rowm)\ne0\bigr)
 \le\frac{\sqrt{c_ic_j}}\alpha\,\sqrt{(1-\kappa_i)(1-\kappa_j)} .
\end{equation}
So the right side of \eqref{eq:gmmcross} is a function of $\bbE[\omega_i\omega_j]$ with a slope of at most $\sqrt{(1-\kappa_i)(1-\kappa_j)}<1$. Let $\bB\succeq0$ be a $k\times k$ matrix with the diagonal entries $\bbE[\omega_1^2],\dots,\bbE[\omega_k^2]$. The matrix with the entries $\alpha(\bB_{ij}+b_{ij})$ is positive semidefinite and has the diagonal entries $c_1,\dots,c_k$. So there are jointly Gaussian standard normal variables $\zeta_1,\dots,\zeta_k$ with the correlations $\alpha(\bB_{ij}+b_{ij})/\sqrt{c_ic_j}$, independent of $\rowm$. The matrix with the entries $\bbE[\omega_i(\zeta_i,\rowm)\,\omega_j(\zeta_j,\rowm)]$ is positive semidefinite and has the same diagonal entries as $\bB$. Thus \eqref{eq:gmmcross} defines a map of a compact set of matrices $\bB$ into itself. By \eqref{eq:gmmslope} it is a contraction with respect to $\max_{i,j}|\bB_{ij}|$, so it has exactly one fixed point. Its entries are the numbers $\bbE[\omega_i\omega_j]$.
\end{proof}

\subsection{Random rows}
Let $\bzeta_1^\top,\dots,\bzeta_d^\top$ be the rows of $\sqrt d\,\bH$. They are independent $\calN(0,\bI_k)$ vectors. Let $\bzeta\sim\calN(0,\bI_k)$ be independent of $\rowm$. By the assumption on $\rowm_1,\dots,\rowm_d$ and the law of large numbers,
\[
 \frac1d\sum_{i=1}^df(\bzeta_i,\rowm_i)\longrightarrow\bbE f(\bzeta,\rowm)\qquad\text{in probability}
\]
for every continuous $f$ of at most quadratic growth. So the empirical distribution of the pairs $(\bzeta_i,\rowm_i)$ converges to the law of $(\bzeta,\rowm)$ in the Wasserstein distance of order two \citep[Theorem~6.9]{villani}. This means the following. For given $\bH$ there is a probability space with an index $I$, uniformly distributed on $\{1,\dots,d\}$, and with $(\bzeta,\rowm)$, such that
\[
 \delta_d=\bigl(\bbE\norm{\bzeta_I-\bzeta}_2^2+\bbE\norm{\rowm_I-\rowm}_2^2\bigr)^{1/2}\longrightarrow0\qquad\text{in probability}.
\]
Here and below, $\bbE$ is the expectation on this probability space, for given $\bG$ and $\bH$. For $\bW\in\bbR^{d\times k}$ let $\bu\in\bbR^k$ be the $I$-th row of $\bW$. Then
\begin{equation}\label{eq:gmmrow}
 \bbE[\bu\bu^\top]=\tfrac1d\bW^\top\bW,\qquad\bbE\norm{\bu}_1=\frac1d\sum_{\ell=1}^k\norm{\bw_\ell}_1,\qquad
 \norm{\bbE[\rowm\bu^\top]-\tfrac1{\sqrt d}\bM^\top\bW}_{\F}\le\frac{\delta_d}{\sqrt d}\,\norm{\bW}_{\F}.
\end{equation}
For $\bR\succeq0$ and a random vector $\bu\in\bbR^k$ with $\bbE\norm{\bu}_2^2<\infty$, let
\begin{align*}
 \bC(\bu)&=\alpha\bigl(\bbE[\bu\bu^\top]+(\bI_k-\bbE[\rowm\bu^\top])^\top\bPi(\bI_k-\bbE[\rowm\bu^\top])\bigr),\\
 \calL(\bu,\bR)&=\norm{\bC(\bu)^{1/2}\bR^{1/2}}_{\nuc}-\tfrac12\tr(\bR)+\bbE\bigl[\tau\norm{\bu}_1-\bu^\top\bR^{1/2}\bzeta\bigr].
\end{align*}

\begin{lemma}[Random rows]\label{lem:gmmrow}
\resultmark{2}{Lemma \thelemma. Random rows}
Let $c>0$. With $\bS=(\frac nd\bW^\top\bW)^{1/2}$ and $\bT=\sqrt d\,\bR^{1/2}$,
\[
 \frac1d\Bigl\{\bigl\|\bigl(\bG\bS-\bY(\bI_k-\tfrac1{\sqrt d}\bM^\top\bW)\bigr)\bT\bigr\|_{\nuc}-\tfrac12\norm{\bT}_{\F}^2-\tr(\bT\bH^\top\bW)+\tau\sum_{\ell=1}^k\norm{\bw_\ell}_1\Bigr\}=\calL(\bu,\bR)+o(1)
\]
uniformly over all $\bW$ and $\bR$ with $\norm{\bW}_{\F}\le c\sqrt d$ and $\tr(\bR)\le c^2$.
\end{lemma}
\begin{proof}
We have
\[
 \frac1d\tr(\bT\bH^\top\bW)=\frac1d\sum_{i=1}^d\bomega_i^\top\bR^{1/2}\bzeta_i=\bbE[\bu^\top\bR^{1/2}\bzeta_I],\qquad
 \bigl|\bbE[\bu^\top\bR^{1/2}\bzeta_I]-\bbE[\bu^\top\bR^{1/2}\bzeta]\bigr|\le c^2\delta_d .
\]
Let $\bE=\bI_k-\frac1{\sqrt d}\bM^\top\bW$ and $\bD=\frac1{\sqrt d}(\bG\bS-\bY\bE)$. Then
\[
 \bD^\top\bD=\tfrac1d\bS\bG^\top\bG\bS+\bE^\top\,\tfrac1d\bY^\top\bY\,\bE-\tfrac1d\bigl\{\bS\bG^\top\bY\bE+\bE^\top\bY^\top\bG\bS\bigr\}.
\]
Here $\bG^\top\bG\to\bI_k$ and $\frac{\sqrt n}d\bG^\top\bY\to0$ in probability, $\norm{\bS}_{\F}\le c\sqrt n$, $\frac1d\bS^2=\frac nd\,\bbE[\bu\bu^\top]$, and $\frac1d\bY^\top\bY=\frac1d\diag(n_1,\dots,n_k)\to\alpha\bPi$. With \eqref{eq:gmmrow} this gives $\norm{\bD^\top\bD-\bC(\bu)}_{\F}=o(1)$ uniformly. Since $\frac1d\norm{(\bG\bS-\bY\bE)\bT}_{\nuc}=\norm{(\bD^\top\bD)^{1/2}\bR^{1/2}}_{\nuc}$, the claim follows from Lemma~\ref{lem:roots}(a).
\end{proof}

\noindent
The lemma contains the problem for one column. For $\bW=\bw\be_j^\top$ with $\bw\in\bbR^d$ and $\bR=\varrho^2\be_j\be_j^\top$, the left side is the objective of the AO for the $j$-th column after the maximization over $\bv$, with $\bG\be_j$ and $\bH\be_j$ as the Gaussian vectors. On the right side $\bu=u\,\be_j$, where $u$ is the $I$-th entry of $\bw$, and $\calL(u\,\be_j,\varrho^2\be_j\be_j^\top)=\calL_j(u,\varrho)$ with the $j$-th entry of $\bzeta$ in place of $\zeta$.

\subsection{Limits of the solutions}
\begin{proof}[Proof of Corollary~\ref{cor:gmm}(b)]
Let $\bomega$ and $\kappa_1,\dots,\kappa_k>0$ be the solution of \eqref{eq:gmmsystem}, with the functions $\omega_j(\zeta,\rowm)$ and the numbers $\varrho_j$ from the proof of part (a). Fix $c_U$ and $c_V$ with $c_U^2>1+\max_j\bbE[\omega_j^2]$ and $c_V^2>n/d$ for all $d$. Then $c_V^2\ge\alpha\ge\sum_j\varrho_j^2$. Here $C$ also does not depend on $t_1$, $t_2$ and $\varepsilon$.

\emph{Step 1: one column.} Fix $j$ and $\ell$, and let $\calB=\{\bw\in\bbR^d:\norm{\bw}_2\le c_U\sqrt d\}$. For $t_1,t_2\in\bbR$ let
\[
\begin{aligned}
 \Phi_j(\bA;t_1,t_2)=\frac1d\min_{\bw\in\calB}\max_{\norm{\bv}_2\le c_V\sqrt d}\Bigl\{&\bv^\top\bA\bw-\bv^\top\bY\bigl(\be_j-\tfrac1{\sqrt d}\bM^\top\bw\bigr)-\tfrac12\norm{\bv}_2^2\\
 &+\tau\norm{\bw}_1+t_1\sqrt d\,\bmu_\ell^\top\bw+\frac{t_2}2\norm{\bw}_2^2\Bigr\},
\end{aligned}
\]
and let $\phi_j(\bG,\bH;t_1,t_2)$ be the value of the AO \eqref{eq:ao} for this problem. In this AO we choose $\bT=\sqrt d\,\varrho_j$ for every $\bS$. By Lemma~\ref{lem:gmmrow} and \eqref{eq:gmmrow},
\begin{equation}\label{eq:gmmlowerone}
 \phi_j(\bG,\bH;t_1,t_2)\ge\min_{\bw\in\calB}\Bigl\{\calL_j(u,\varrho_j)+t_1\,\bbE[m_\ell u]+\frac{t_2}2\,\bbE[u^2]\Bigr\}-o(1),
\end{equation}
where $u$ is the $I$-th entry of $\bw$. Let $\eta=\calL_j(u,\varrho_j)-v_j\ge0$. If $\eta\le1/C$ with the constant in Lemma~\ref{lem:gmmcolumn}(c), then
\[
 \bigl|\bbE[m_\ell u]-\bbE[m_\ell\omega_j]\bigr|\le C\sqrt\eta,\qquad\bigl|\bbE[u^2]-\bbE[\omega_j^2]\bigr|\le C\sqrt\eta,
\]
and the expression in braces in \eqref{eq:gmmlowerone} is at least
\[
\begin{aligned}
 &v_j+\eta+t_1\,\bbE[m_\ell\omega_j]+\frac{t_2}2\,\bbE[\omega_j^2]-C(|t_1|+|t_2|)\sqrt\eta\\
 &\qquad\ge v_j+t_1\,\bbE[m_\ell\omega_j]+\frac{t_2}2\,\bbE[\omega_j^2]-C(t_1^2+t_2^2).
\end{aligned}
\]
If $\eta>1/C$, then the last bound also holds for all sufficiently small $|t_1|$ and $|t_2|$. For $t_2<0$ the problem is not convex. But for one column \eqref{eq:kone} holds without convexity. So for both signs of $t_1$ and $t_2$
\begin{equation}\label{eq:gmmlowerphi}
 \Phi_j(\bA;t_1,t_2)\ge v_j+t_1\,\bbE[m_\ell\omega_j]+\frac{t_2}2\,\bbE[\omega_j^2]-C(t_1^2+t_2^2)-o(1).
\end{equation}

For an upper bound let $t_1=t_2=0$, and choose $\bS=(n\,\bbE[\omega_j^2])^{1/2}$ in the outer minimum of the AO. The number $\bbE[\omega_j^2]$ is positive, because $\zeta$ in \eqref{eq:gmmone} is unbounded. Let $\bw$ have the entries $a\,\omega_j((\bzeta_i)_j,\rowm_i)$, $i=1,\dots,d$, where $a>0$ is chosen such that $\norm{\bw}_2^2=d\,\bbE[\omega_j^2]$. The function $\omega_j$ is Lipschitz. So $a\to1$ in probability, and the $I$-th entry $u$ of $\bw$ satisfies $\bbE(u-\omega_j)^2=o(1)$. By Lemma~\ref{lem:gmmrow} and \eqref{eq:gmmsaddle},
\[
 \phi_j(\bG,\bH;0,0)\le\max_{0\le\varrho\le c_V}\calL_j(u,\varrho)+o(1)\le\max_{\varrho\ge0}\calL_j(\omega_j,\varrho)+o(1)=v_j+o(1).
\]
For $t_1=t_2=0$ the problem is convex, so Theorem~\ref{th:main} gives $\Phi_j(\bA;0,0)\le v_j+o(1)$.

Let $F_j(\bw)=\frac12\norm{\bA\bw-\bY(\be_j-\frac1{\sqrt d}\bM^\top\bw)}_2^2+\tau\norm{\bw}_1$. The objective in \eqref{eq:gmmtrain} is $\sum_jF_j(\bw_j)$. We have $F_j(0)=\frac12n_j\le\frac12c_V^2d$, so $\Phi_j(\bA;0,0)=\frac1d\min_{\calB}F_j$ as in \eqref{eq:msesaddle}. Let $\bw$ be any minimizer of $F_j$ over $\calB$. Then
\[
 \Phi_j(\bA;t_1,t_2)\le\frac1dF_j(\bw)+\frac{t_1}{\sqrt d}\bmu_\ell^\top\bw+\frac{t_2}{2d}\norm{\bw}_2^2
 \le v_j+\frac{t_1}{\sqrt d}\bmu_\ell^\top\bw+\frac{t_2}{2d}\norm{\bw}_2^2+o(1).
\]
With \eqref{eq:gmmlowerphi} this gives
\[
 t_1\Bigl(\frac1{\sqrt d}\bmu_\ell^\top\bw-\bbE[m_\ell\omega_j]\Bigr)+\frac{t_2}2\Bigl(\frac1d\norm{\bw}_2^2-\bbE[\omega_j^2]\Bigr)\ge-C(t_1^2+t_2^2)-o(1).
\]
Let $t>0$. We take first $t_2=0$ and $t_1=\pm t$, and then $t_1=0$ and $t_2=\pm t$. We divide by $t$, and let $d\to\infty$ and then $t\downarrow0$. This yields
\begin{equation}\label{eq:gmmcol}
 \frac1{\sqrt d}\bmu_\ell^\top\bw\longrightarrow\bbE[m_\ell\omega_j],\qquad\frac1d\norm{\bw}_2^2\longrightarrow\bbE[\omega_j^2]\qquad\text{in probability},
\end{equation}
uniformly over all minimizers $\bw$ of $F_j$ over $\calB$. By the choice of $c_U$, with probability tending to one all of them lie in the interior of $\calB$. Then all minimizers of $F_j$ over $\bbR^d$ belong to $\calB$. Otherwise the segment between a minimizer over $\calB$ and a minimizer outside of $\calB$ contains a point with $\norm{\bw}_2=c_U\sqrt d$. By convexity this point also minimizes $F_j$ over $\calB$, but it is not in the interior. So \eqref{eq:gmmcol} holds for $\bw=\widehat{\bw}_j$.

\emph{Step 2: two columns.} Let $i\ne j$, $0<\varepsilon\le1/2$ and $t_2>0$. Consider \eqref{eq:gmmpo} for one of the two signs and for $t_1=0$ with the set
\[
 \calC_d=\bigl\{\bW\in\bbR^{d\times k}:\ \norm{\tfrac1{\sqrt d}\bM^\top\bW-\bbE[\rowm\bomega^\top]}_{\F}\le\varepsilon,\ \tfrac1d\norm{\bw_\ell}_2^2\le\bbE[\omega_\ell^2]+\varepsilon\text{ for }\ell=1,\dots,k\bigr\}
\]
and with the ball $\calD_d$ in \eqref{eq:design}. The set $\calC_d$ is convex and compact, and $\widehat{\bW}\in\calC_d$ with probability tending to one by Step~1. On this event
\begin{equation}\label{eq:gmmupper}
 \Phi(\bA;0,t_2)\le\frac1d\sum_{\ell=1}^kF_\ell(\widehat{\bw}_\ell)+\frac{t_2}{2d}\norm{\widehat{\bw}_i\pm\widehat{\bw}_j}_2^2\le\sum_{\ell=1}^kv_\ell+\frac{t_2}{2d}\norm{\widehat{\bw}_i\pm\widehat{\bw}_j}_2^2+o(1).
\end{equation}

We derive a lower bound for the AO \eqref{eq:gmmao}. For $\bS\in\calS_{\calC}$ choose $\bT=\sqrt d\,\bR'^{1/2}$ with $\bR'=\bK'\bC'\bK'$, where
\[
 \bC'=\alpha\bigl(\tfrac1n\bS^2+(\bI_k-\bbE[\rowm\bomega^\top])^\top\bPi(\bI_k-\bbE[\rowm\bomega^\top])\bigr),\qquad\bK'=\diag\Bigl(\frac{\varrho_1}{\sqrt{\bC'_{11}}},\dots,\frac{\varrho_k}{\sqrt{\bC'_{kk}}}\Bigr).
\]
Every $\bW\in\calC_{\bS}$ satisfies $\frac1d\bW^\top\bW=\frac1n\bS^2$. The entries $\bC'_{\ell\ell}$ are bounded from below by a positive constant, because $\frac1d\norm{\bM^\top\bw_\ell}_2^2\le\frac Cd\norm{\bw_\ell}_2^2$ and $\norm{\frac1{\sqrt d}\bM^\top\bw_\ell-\bbE[\rowm\omega_\ell]}_2\le\frac12$ for $\bW\in\calC_{\bS}$. The diagonal entries of $\bR'$ are $\varrho_1^2,\dots,\varrho_k^2$. So $\bT\in\calT_{\calD}$, and
\[
 \norm{\bC'^{1/2}\bR'^{1/2}}_{\nuc}=\tr\bigl((\bC'^{1/2}\bK'\bC'\bK'\bC'^{1/2})^{1/2}\bigr)=\tr(\bC'^{1/2}\bK'\bC'^{1/2})=\sum_{\ell=1}^k\varrho_\ell\sqrt{\bC'_{\ell\ell}} .
\]
Let $\bW\in\calC_{\bS}$, and let $\bu=(u_1,\dots,u_k)^\top$ be its $I$-th row. Then $\bbE[\bu\bu^\top]=\frac1n\bS^2$, and \eqref{eq:gmmrow} gives $\norm{\bC(\bu)-\bC'}_{\F}\le C\varepsilon+o(1)$. The diagonal entries of $\bC(\bu)$ are $\nu_\ell(u_\ell)^2$. With Lemma~\ref{lem:roots}(a) we obtain
\[
 \calL(\bu,\bR')\ge\sum_{\ell=1}^k\Bigl\{\varrho_\ell \nu_\ell(u_\ell)-\tfrac12\varrho_\ell^2+\bbE\bigl[\tau|u_\ell|-\varrho_\ell\zeta'_\ell u_\ell\bigr]\Bigr\}-C\sqrt\varepsilon-o(1),\qquad
 \zeta'_\ell=\frac1{\varrho_\ell}\bigl(\bR'^{1/2}\bzeta\bigr)_\ell .
\]
Each $\zeta'_\ell$ is standard normal and independent of $\rowm$, so the sum is $\sum_\ell\calL_\ell(u_\ell,\varrho_\ell)$ with $\zeta'_\ell$ in place of $\zeta$. We also have $\frac1d\norm{\bw_i\pm\bw_j}_2^2=\bbE(u_i\pm u_j)^2$. By Lemma~\ref{lem:gmmrow},
\begin{equation}\label{eq:gmmlower}
 \phi(\bG,\bH;0,t_2)\ge\min_{\bW\in\calC_d}\Bigl\{\sum_{\ell=1}^k\calL_\ell(u_\ell,\varrho_\ell)+\frac{t_2}2\,\bbE(u_i\pm u_j)^2\Bigr\}-C\sqrt\varepsilon-o(1).
\end{equation}

Let $\eta=\sum_\ell(\calL_\ell(u_\ell,\varrho_\ell)-v_\ell)\ge0$. Suppose that $\eta\le1/C$ with the constant in Lemma~\ref{lem:gmmcolumn}(c). Then $\bbE(u_\ell-\omega_\ell(\zeta'_\ell,\rowm))^2\le C\eta$ for every $\ell$. So $|\bbE[u_\ell^2]-\bbE[\omega_\ell^2]|\le C\sqrt\eta$, and the correlation of $\zeta'_i$ and $\zeta'_j$ is
\[
 \frac{\bC'_{ij}}{\sqrt{\bC'_{ii}\bC'_{jj}}}=\frac{\alpha(\bbE[u_iu_j]+b_{ij})}{\sqrt{c_ic_j}}+O(\sqrt\eta).
\]
By \eqref{eq:gmmcross} and \eqref{eq:gmmslope},
\begin{align*}
 \bigl|\bbE[u_iu_j]-\bbE[\omega_i\omega_j]\bigr|
 &\le\biggl|\chi_{ij}\biggl(\frac{\bC'_{ij}}{\sqrt{\bC'_{ii}\bC'_{jj}}}\biggr)-\bbE[\omega_i\omega_j]\biggr|+C\sqrt\eta\\
 &\le\sqrt{(1-\kappa_i)(1-\kappa_j)}\,\bigl|\bbE[u_iu_j]-\bbE[\omega_i\omega_j]\bigr|+C\sqrt\eta .
\end{align*}
The square root is less than one, so $|\bbE[u_iu_j]-\bbE[\omega_i\omega_j]|\le C\sqrt\eta$. Hence $\bbE(u_i\pm u_j)^2\ge\bbE(\omega_i\pm\omega_j)^2-C\sqrt\eta$, and the expression in braces in \eqref{eq:gmmlower} is at least
\[
 \sum_{\ell=1}^kv_\ell+\eta+\frac{t_2}2\,\bbE(\omega_i\pm\omega_j)^2-Ct_2\sqrt\eta\ge\sum_{\ell=1}^kv_\ell+\frac{t_2}2\,\bbE(\omega_i\pm\omega_j)^2-Ct_2^2 .
\]
If $\eta>1/C$, then the last bound also holds for all sufficiently small $t_2$. By Theorem~\ref{th:main} the lower bound for $\phi(\bG,\bH;0,t_2)$ carries over to $\Phi(\bA;0,t_2)$. With \eqref{eq:gmmupper} this gives
\[
 \frac1d\norm{\widehat{\bw}_i\pm\widehat{\bw}_j}_2^2\ge\bbE(\omega_i\pm\omega_j)^2-Ct_2-\frac{C\sqrt\varepsilon}{t_2}-o(1).
\]
We let first $d\to\infty$, then $\varepsilon\downarrow0$, and then $t_2\downarrow0$. Since $\norm{\widehat{\bw}_i\pm\widehat{\bw}_j}_2^2=\norm{\widehat{\bw}_i}_2^2\pm2\widehat{\bw}_i^\top\widehat{\bw}_j+\norm{\widehat{\bw}_j}_2^2$, Step~1 yields $\pm\frac1d\widehat{\bw}_i^\top\widehat{\bw}_j\ge\pm\bbE[\omega_i\omega_j]-o(1)$. This holds for both signs, so $\frac1d\widehat{\bw}_i^\top\widehat{\bw}_j\to\bbE[\omega_i\omega_j]$ in probability.

\emph{Step 3: the classification error.} Let $\bD_\ell$ and $\mathbf{a}_\ell$ be the matrix and the vector in \eqref{eq:gmmerror} for $\widehat{\bW}$. The probability does not change if we replace them by $\frac1d\bD_\ell$ and $\frac1{\sqrt d}\mathbf{a}_\ell$. By Steps~1 and~2 the entries of $\frac1d\bD_\ell$ converge to $\bbE[(\omega_\ell-\omega_i)(\omega_\ell-\omega_j)]$ and the entries of $\frac1{\sqrt d}\mathbf{a}_\ell$ converge to $\bbE[m_\ell(\omega_j-\omega_\ell)]$ in probability. The limits are constants, so the convergence is joint. The probability \eqref{eq:gmmerror} is a continuous function of $(\bD_\ell,\mathbf{a}_\ell)$ at every point at which the diagonal entries of $\bD_\ell$ are positive. So it suffices to show that $\bbE(\omega_\ell-\omega_j)^2>0$ for all $j\ne\ell$.

Suppose that $\omega_\ell=\omega_j$ almost surely for some $j\ne\ell$. Then $\bbE[\rowm\omega_\ell]=\bbE[\rowm\omega_j]$ and $\kappa_\ell=\kappa_j$ by \eqref{eq:gmmsystem}, and
\[
 \bbE(\xi_\ell-\xi_j)^2=\tfrac1\alpha\bigl\{\bbE(\omega_\ell-\omega_j)^2+(\be_\ell-\be_j)^\top\bPi(\be_\ell-\be_j)\bigr\}=\tfrac1\alpha(\pi_\ell+\pi_j)>0 .
\]
Since $\bxi$ is Gaussian and independent of $\rowm$, the arguments of the two functions $\ST_{\tau/(\alpha\kappa_\ell)}$ and $\ST_{\tau/(\alpha\kappa_j)}$ in \eqref{eq:gmmsystem} are different almost surely. The two functions are the same, and they are injective where they are not zero. So $\bbP(\omega_\ell=\omega_j\ne0)=0$, and hence $\omega_\ell=0$ almost surely. This contradicts $\bbE[\omega_\ell^2]>0$.
\end{proof}

\section{Elementary proof of the weaker fiber estimate}\label{app:fiber}
We prove \eqref{eq:fiber}. This estimate can replace Theorem~\ref{th:waist} in the proof of Theorem~\ref{th:main}, as explained after Lemma~\ref{lem:common}. The rest of the paper does not use this appendix. The proof follows the supplement. Fix $p'\ge1$ and $\varepsilon>0$, and let $\bg,\bg'$ be independent standard Gaussian vectors in $\bbR^p$. By the Poincar\'e inequality, $\bbE|h(\bg)-\bbE h(\bg)|\le1$ for every $1$-Lipschitz function $h$. Also $\bbE\norm{\bg}_2\le\sqrt p$.

\paragraph{Rare sets.}
A set $E\subset\bbR^p$ is \emph{rare at level} $q$ if there is a $1$-Lipschitz function $h$ with $h\le0$ on $E$ and $\bbE h(\bg)\ge q$. If $E$ and $E'$ are rare at level $q$, with functions $h$ and $h'$, then $E\cup E'$ is rare at level $q-2$, because
\[
 \min\{h,h'\}\ge q-|h-\bbE h(\bg)|-|h'-\bbE h'(\bg)| .
\]
So a union of at most $K+1$ sets that are rare at level $q$ is rare at level $q-2K$.

Let $K=3^{p'}$ and $0<\eta\le1$. Choose points $t_1,\dots,t_M\in[0,\pi/2]$ such that every $t\in[0,\pi/2]$ has a $t_r$ with $|\sin t-\sin t_r|\le\eta$ and $|\cos t-\cos t_r|\le\eta$. Here $M$ depends only on $\eta$. For $j\ge0$ let
\[
 B_j=\{\bx\in\bbR^p:\norm{\bx}_2\le(j+1)(\sqrt p+M+3)\},\qquad
 q_j=(j+1)\bigl(2K+2M+10+2\eta\sqrt p\,\bigr).
\]

\paragraph{A contraction that avoids a rare set.}
Let $W\subset\bbR^p$ be a union of at most $K+1$ sets that are rare at level $q_{j+1}$, and let $\kappa>0$. We show that there are a point $\bc\in B_{j+1}\setminus W$, a set $V$ that is rare at level $q_j$, and $1$-Lipschitz maps $a_0,\dots,a_N:\bbR^p\to\bbR^p$ with $a_0\equiv\bc$ and $a_N=\mathrm{id}$, such that for all $\bx\in B_j$ and all $i$
\begin{equation}\label{eq:sweep}
 a_i(\bx)\in B_{j+1},\qquad \norm{a_{i+1}(\bx)-a_i(\bx)}_2\le\kappa,\qquad a_i(\bx)\notin W\ \text{ if }\ \bx\notin V.
\end{equation}
There is a $1$-Lipschitz $h$ with $h\le0$ on $W$ and $\overline h:=\bbE h(\bg)\ge q_{j+1}-2K$. Since $\sin t\,\bg+\cos t\,\bg'$ is a standard Gaussian vector, the mean of
\[
 \bigl|h(\bg')-\overline h\bigr|+\bigl|\norm{\bg'}_2-\bbE\norm{\bg'}_2\bigr|+\sum_{r=1}^M\bigl|h(\sin t_r\,\bg+\cos t_r\,\bg')-\overline h\bigr|
\]
is at most $M+2$. Hence some value $\bc$ of $\bg'$ satisfies, with $a^t(\bx)=\sin t\,\bx+\cos t\,\bc$,
\[
 \norm{\bc}_2\le\sqrt p+M+3,\qquad h(\bc)\ge\overline h-M-3,\qquad \sum_{r=1}^M\bbE\bigl|h(a^{t_r}(\bg))-\overline h\bigr|\le M+3 .
\]
In particular $h(\bc)>0$, so $\bc\notin W$. Put $a_i=a^{s_i}$ for a partition $0=s_0<\dots<s_N=\pi/2$. These maps are $1$-Lipschitz, and $\norm{a^t(\bx)}_2\le\norm{\bx}_2+\norm{\bc}_2$ gives the first property in \eqref{eq:sweep}. The second holds if the partition is fine enough. Let $h_*(\bx)=\min_ih(a_i(\bx))$, which is a $1$-Lipschitz function, and $V=\{h_*\le0\}$. This gives the third property. It remains to bound the mean of $h_*$. Each $s_i$ has a $t_r$ with $\norm{a_i(\bx)-a^{t_r}(\bx)}_2\le\eta(\norm{\bx}_2+\norm{\bc}_2)$, so
\[
 h_*(\bx)\ge\overline h-\sum_{r=1}^M\bigl|h(a^{t_r}(\bx))-\overline h\bigr|-\eta(\norm{\bx}_2+\norm{\bc}_2).
\]
Therefore $\bbE h_*(\bg)\ge\overline h-(M+3)-\eta(2\sqrt p+M+3)\ge q_{j+1}-2K-2(M+3)-2\eta\sqrt p\ge q_j$, for every number $N$ of steps.

\paragraph{Overlapping labels.}
Let $I$ be a finite set of labels with a reflexive and symmetric relation, called neighboring, in which every label has at most $K$ neighbors, itself included. Let $\delta>0$ and let $u:B_{K+1}\to I$ be a function such that $u(\bx)$ and $u(\bx')$ are neighboring if $\norm{\bx-\bx'}_2\le\delta$. We claim that for some label $i$ and some $j\le K+1$ the set $\{\bx\in B_j:u(\bx)=i\}$ is not rare at level $q_j$. Suppose that all these sets are rare.

We compute modulo two with functions $f(\bx_1,\dots,\bx_r)$ of finite tuples of points, $r\ge0$. Let $\partial f(\bx_1,\dots,\bx_r)$ be the sum of $f$ over the $r$ tuples obtained by deleting one entry, so $\partial f(\emptyset)=0$. For a set $C$ of labels let $\pi_C(\bx_1,\dots,\bx_r)=1$ if $u(\bx_1),\dots,u(\bx_r)$ is a list of the elements of $C$ without repetition, and $\pi_C=0$ otherwise. Then, for every function $F$ of sets of labels,
\begin{equation}\label{eq:delete}
 \partial\pi_C=\sum_{i\notin C}\pi_{C\cup\{i\}},\qquad
 \sum_{i\notin C}\ \sum_{l\notin C\cup\{i\}}F(C\cup\{i,l\})=0.
\end{equation}
In the first identity, a tuple whose labels list $C$ with one repetition is counted twice on the left. In the second identity every pair is counted twice. For two maps $a,b$ let
\[
 H_{a,b}f(\bx_1,\dots,\bx_r)=\sum_{s=1}^rf\bigl(a(\bx_1),\dots,a(\bx_s),b(\bx_s),\dots,b(\bx_r)\bigr).
\]
With $(f\circ a)(\bx_1,\dots,\bx_r)=f(a(\bx_1),\dots,a(\bx_r))$, deleting entries gives the prism identity
\begin{equation}\label{eq:prism}
 \partial H_{a,b}f+H_{a,b}\,\partial f=f\circ b-f\circ a .
\end{equation}

For $j=K+1,K,\dots,1$ we construct numbers $\delta_j>0$ and, for each $C$ with $|C|=j$, a function $\chi_C$ and a set $V_C$ that is rare at level $q_j$. Call a tuple $j$-short if its points lie in $B_j$ and have mutual distances at most $\delta_j$. We require that
\begin{equation}\label{eq:descent}
 \partial\chi_C=\pi_C+\sum_{i\notin C}\chi_{C\cup\{i\}}\qquad\text{on all $j$-short tuples},
\end{equation}
that $\chi_C=0$ on all $j$-short tuples without a point in $V_C$, that $\chi_C(\emptyset)=0$, and that $\chi_C$ is identically zero unless the labels in $C$ are pairwise neighboring.

For $j=K+1$ let $\delta_{K+1}=\delta$, $\chi_C=0$ and $V_C=\emptyset$, and let $\chi_C=0$ also if $|C|=K+2$. Then \eqref{eq:descent} holds, since all labels of a $(K+1)$-short tuple are neighbors of the first one and cannot list $K+1$ different labels.

Now let $1\le j\le K$, suppose that the step $j+1$ is done, and let $\delta_j=\delta_{j+1}/2$ and $|C|=j$. If the labels in $C$ are not pairwise neighboring, then the right side of \eqref{eq:descent} vanishes on all $j$-short tuples, and we take $\chi_C=0$ and $V_C=\emptyset$. Otherwise let $f$ be the right side of \eqref{eq:descent}. By \eqref{eq:delete} and \eqref{eq:descent} for $j+1$, $\partial f=0$ on all $(j+1)$-short tuples. Fix $i_0\in C$. If $f\ne0$ at a $(j+1)$-short tuple, then the tuple has a point in $\{\bx\in B_{j+1}:u(\bx)=i_0\}$, or in $V_{C\cup\{i\}}$ for some $i\notin C$ that is a neighbor of $i_0$. The union $W$ of these sets consists of at most $K+1$ sets that are rare at level $q_{j+1}$. Take the maps $a_0,\dots,a_N$ and the set $V$ from \eqref{eq:sweep} with $\kappa=\delta_{j+1}/2$, and let
\[
 \chi_C=\sum_{i=0}^{N-1}H_{a_i,a_{i+1}}f,\qquad V_C=V .
\]
If a tuple is $j$-short, then all tuples that occur in $\chi_C$ are $(j+1)$-short. So \eqref{eq:prism} telescopes to $\partial\chi_C=f-f(\bc,\dots,\bc)$, and the last term is zero because $\bc\notin W$. If the tuple has no point in $V$, then the tuples in $\chi_C$ have no point in $W$, and $\chi_C=0$. This completes the construction.

Finally let $\bx\in B_1$. Evaluate \eqref{eq:descent} for all $C=\{i\}$ at the one-point tuple $(\bx)$ and take the sum over $i$. The left side is $\sum_i\chi_{\{i\}}(\emptyset)=0$. On the right side, $\sum_i\pi_{\{i\}}(\bx)=1$, and the remaining double sum is zero by \eqref{eq:delete}. This contradiction proves the claim.

\paragraph{Proof of \eqref{eq:fiber}.}
Let $f:\bbR^p\to\bbR^{p'}$ be continuous. Put $B=B_{K+1}$, and for $\by\in f(B)$ let $\Delta_{\by}(\bx)=\dist(\bx,f^{-1}(\by))$, which is a $1$-Lipschitz function. The sets $O_{\by}=\bbR^{p'}\setminus f(B\cap\{\Delta_{\by}\ge1\})$ are open and $\by\in O_{\by}$, so they cover the compact set $f(B)$. Hence there is an $r>0$ such that every ball of radius $2r$ in the maximum norm with center in $f(B)$ is contained in one of the sets $O_{\by}$. Divide $\bbR^{p'}$ into half-open cubes of side $r$, and let $u(\bx)$ be the cube that contains $f(\bx)$. Two cubes are neighboring if their closures intersect, so every cube has $3^{p'}=K$ neighbors. Only finitely many cubes meet $f(B)$. Since $f$ is uniformly continuous on $B$, there is a $\delta>0$ such that $\norm{\bx-\bx'}_2\le\delta$ implies that $f(\bx)$ and $f(\bx')$ have distance at most $r$ in the maximum norm, and then $u(\bx)$ and $u(\bx')$ are neighboring.

By the claim, there are a cube $i$ and a $j\le K+1$ such that $\{\bx\in B_j:u(\bx)=i\}$ is not rare at level $q_j$. Choose a point $\bz\in f(B)$ in this cube and then a $\by$ such that $O_{\by}$ contains the ball of radius $2r$ about $\bz$. If $\bx\in B_j$ and $u(\bx)=i$, then $f(\bx)\in O_{\by}$ and hence $\Delta_{\by}(\bx)<1$. So the function $\Delta_{\by}-1$ is not positive on this set. Since the set is not rare at level $q_j$,
\[
 \bbE\Delta_{\by}(\bg)<q_j+1\le q_{K+1}+1=a+b\sqrt p,\qquad a=(K+2)(2K+2M+10)+1,\quad b=2(K+2)\eta .
\]
The variance of $\Delta_{\by}(\bg)$ is at most one, and thus $\bbE\Delta_{\by}(\bg)^2\le1+(a+b\sqrt p)^2\le1+2a^2+2b^2p$. Let $\eta=\min\{1,\sqrt{\varepsilon/2}/(2K+4)\}$. Then $2b^2\le\varepsilon$, and \eqref{eq:fiber} holds with $C_{p',\varepsilon}=1+2a^2$. \qed

\section{Calculations for the examples in Section~\ref{sec:boschpanahi}}\label{app:example}
Let $0<\varepsilon\le1/20$ and $\psi_1(u,v)=\varepsilon(u^2/2+v-v^2/2)$, and let $A,G,H,\gamma$ be independent standard normal variables. We prove that
\[
\begin{aligned}
 \bbE\min_{|u|\le1}\max_{|v|\le1}\bigl\{Auv+\gamma|u||v|+\psi_1(u,v)\bigr\}&\ge\frac{\varepsilon}{2\pi},\\
 \bbE\min_{|u|\le1}\max_{|v|\le1}\bigl\{|u|Gv+|v|Hu+\psi_1(u,v)\bigr\}&\le\varepsilon\Bigl(\frac18+\frac{\varepsilon}{\sqrt\pi}\Bigr).
\end{aligned}
\]
Since $\varepsilon\le1/20$, we have $1/8+\varepsilon/\sqrt\pi\le1/8+1/(20\sqrt\pi)<0.154<0.159<1/(2\pi)$. So the first expectation is strictly larger than the second one.

\paragraph{The lower bound.}
Let $\gamma>0$ and $r=\min\{1,\gamma/|A|\}$. The function $|Au+\varepsilon|+\gamma|u|$ is convex and piecewise linear in $u\in\bbR$, and its slope changes only at $u=0$ and $u=-\varepsilon/A$. So its minimum is attained at one of these two points, and
\[
 |Au+\varepsilon|+\gamma|u|\ge\min\Bigl\{\varepsilon,\frac{\varepsilon\gamma}{|A|}\Bigr\}=\varepsilon r\qquad\text{for all }u\in\bbR .
\]
For every $u\in[-1,1]$, let $|v|=r$ and let $v$ have the sign of $Au+\varepsilon$. Then
\[
 Auv+\gamma|u||v|+\psi_1(u,v)
 =r\bigl(|Au+\varepsilon|+\gamma|u|\bigr)+\frac\varepsilon2(u^2-r^2)
 \ge\varepsilon r^2-\frac{\varepsilon r^2}2=\frac{\varepsilon r^2}2 .
\]
If $\gamma\le0$, then $v=0$ gives the value $\varepsilon u^2/2\ge0$. Both cases together give
\[
 \min_{|u|\le1}\max_{|v|\le1}\bigl\{Auv+\gamma|u||v|+\psi_1(u,v)\bigr\}
 \ge\frac\varepsilon2\min\Bigl\{1,\frac{\max\{\gamma,0\}}{|A|}\Bigr\}^2 .
\]
Since $\arctan(\gamma/|A|)$ is uniformly distributed on $(-\pi/2,\pi/2)$, the expectation of the right side is
\[
 \frac\varepsilon2\cdot\frac1\pi\Bigl(\int_0^{\pi/4}\tan^2t\,\dif t+\int_{\pi/4}^{\pi/2}\dif t\Bigr)
 =\frac\varepsilon{2\pi}\Bigl(1-\frac\pi4+\frac\pi4\Bigr)=\frac\varepsilon{2\pi}.
\]

\paragraph{The upper bound.}
The choice $u=0$ gives
\[
 \min_{|u|\le1}\max_{|v|\le1}\bigl\{|u|Gv+|v|Hu+\psi_1(u,v)\bigr\}
 \le\max_{|v|\le1}\varepsilon\Bigl(v-\frac{v^2}2\Bigr)=\frac\varepsilon2 .
\]
If $|H|-G\ge\varepsilon$, let $|u|=\varepsilon/(|H|-G)\le1$ and $Hu=-|H||u|$. Then $\varepsilon=|u|(|H|-G)$, and every $v\in[-1,1]$ satisfies
\[
\begin{aligned}
 |u|Gv+|v|Hu+\psi_1(u,v)
 &=|u|Gv-|u||H||v|+|u|(|H|-G)v+\frac\varepsilon2(u^2-v^2)\\
 &=|u||H|(v-|v|)+\frac\varepsilon2(u^2-v^2)
 \le\frac{\varepsilon u^2}2=\frac\varepsilon2\cdot\frac{\varepsilon^2}{(|H|-G)^2}.
\end{aligned}
\]
So the value is at most $\frac\varepsilon2\min\{1,\varepsilon^2/(|H|-G)^2\}$ whenever $|H|>G$. Moreover $\bbP(|H|\le G)=1/4$. The variables $H-G$ and $-H-G$ have the law $\calN(0,2)$, whose density is at most $1/(2\sqrt\pi)$. So the density of $|H|-G=\max\{H-G,-H-G\}$ is at most $1/\sqrt\pi$. Hence the expectation is at most
\[
 \frac\varepsilon2\Bigl(\frac14+\frac1{\sqrt\pi}\int_0^\infty\min\Bigl\{1,\frac{\varepsilon^2}{x^2}\Bigr\}\dif x\Bigr)
 =\frac\varepsilon2\Bigl(\frac14+\frac{2\varepsilon}{\sqrt\pi}\Bigr)
 =\varepsilon\Bigl(\frac18+\frac\varepsilon{\sqrt\pi}\Bigr).
\]

\paragraph{Without the term $\gamma|u||v|$.}
Let $u=-\varepsilon/A$ if $|A|\ge\varepsilon$, and $u=0$ otherwise. In the first case $Auv+\psi_1(u,v)=\frac\varepsilon2(u^2-v^2)\le\frac\varepsilon2\cdot\frac{\varepsilon^2}{A^2}$ for every $v$. In the second case $Auv+\psi_1(u,v)=\varepsilon(v-\frac{v^2}2)\le\frac\varepsilon2$. The density of $|A|$ is at most $\sqrt{2/\pi}$. Hence
\[
 \bbE\min_{|u|\le1}\max_{|v|\le1}\bigl\{Auv+\psi_1(u,v)\bigr\}
 \le\frac\varepsilon2\,\bbE\min\Bigl\{1,\frac{\varepsilon^2}{A^2}\Bigr\}
 \le\frac\varepsilon2\sqrt{\frac2\pi}\int_0^\infty\min\Bigl\{1,\frac{\varepsilon^2}{x^2}\Bigr\}\dif x
 =\sqrt{\frac2\pi}\,\varepsilon^2 .
\]
For the problem with $G$ and $H$, the choice $v=0$ gives the value $\varepsilon u^2/2\ge0$ for every $u$. If $G\ge|H|$, then $v=1$ gives the value $|u|G+Hu+\frac\varepsilon2(u^2+1)\ge\frac\varepsilon2$ for every $u$. Since $\bbP(G\ge|H|)=1/4$, the expectation is at least $\varepsilon/8$. For $\varepsilon\le1/20$ we have $\sqrt{2/\pi}\,\varepsilon<0.04<1/8$. So the two expectations are different.

\paragraph{All dimensions.}
For general $n,d,k$, let $\calC_d$ and $\calD_d$ consist of the matrices whose $(1,1)$ entry is in $[-1,1]$ and whose other entries are zero, and let $\psi_d(\bU,\bV)=\varepsilon(\frac12\norm{\bU}_{\F}^2+V_{11}-\frac12\norm{\bV}_{\F}^2)$. This function is strongly convex in $\bU$ and strongly concave in $\bV$. With $u=U_{11}$ and $v=V_{11}$ we have $\psi_d(\bU,\bV)=\psi_1(u,v)$ and
\[
\begin{aligned}
 \tr(\bV^\top\bA\bU)&=A_{11}uv,&\qquad
 \tr\bigl((\bU^\top\bU)^{1/2}\boldsymbol{\gamma}(\bV^\top\bV)^{1/2}\bigr)&=\gamma_{11}|u||v|,\\
 \tr\bigl((\bU^\top\bU)^{1/2}\bG^\top\bV\bigr)&=|u|G_{11}v,&\qquad
 \tr\bigl((\bV^\top\bV)^{1/2}\bH^\top\bU\bigr)&=|v|H_{11}u .
\end{aligned}
\]
So the problems are the ones above. With and without the term that contains $\boldsymbol{\gamma}$, the two expectations differ for all $n,d,k$.

\paragraph{The limit $n,d\to\infty$.}
Let $k\ge2$ and $n=d/2$, and let $\calC_d=\{\bU\in\bbR^{d\times k}:\norm{\bU}_{\F}\le1\}$, $\calD_d=\{\bV\in\bbR^{n\times k}:\norm{\bV}_{\F}\le1\}$ and $\psi_d(\bU,\bV)=\sqrt d\,\varepsilon(\frac12\norm{\bU}_{\F}^2+V_{11}-\frac12\norm{\bV}_{\F}^2)$. We prove that
\[
\begin{aligned}
 \limsup_{d\to\infty}\frac1{\sqrt d}\,\bbE\min_{\bU\in\calC_d}\max_{\bV\in\calD_d}\bigl\{\tr(\bV^\top\bA\bU)+\psi_d(\bU,\bV)\bigr\}&\le\varepsilon^3,\\
 \liminf_{d\to\infty}\frac1{\sqrt d}\,\bbE\min_{\bU\in\calC_d}\max_{\bV\in\calD_d}\bigl\{\tr\bigl((\bU^\top\bU)^{1/2}\bG^\top\bV\bigr)+\tr\bigl((\bV^\top\bV)^{1/2}\bH^\top\bU\bigr)+\psi_d(\bU,\bV)\bigr\}&\ge1.04\,\varepsilon^3 .
\end{aligned}
\]
The term that contains $\boldsymbol{\gamma}$ does not change the first bound, because
\[
 \bigl|\tr\bigl((\bU^\top\bU)^{1/2}\boldsymbol{\gamma}(\bV^\top\bV)^{1/2}\bigr)\bigr|\le\norm{\bU}_{\F}\norm{\boldsymbol{\gamma}}_{\op}\norm{\bV}_{\F}\le\norm{\boldsymbol{\gamma}}_{\op}\qquad\text{and}\qquad\bbE\norm{\boldsymbol{\gamma}}_{\op}\le k .
\]

\emph{The first bound.} Let $\bu=-\varepsilon\sqrt d\,\bA^\top(\bA\bA^\top)^{-1}\be_1$. If $\norm{\bu}_2\le1$, we choose $\bU=[\bu\ \bzero\ \cdots\ \bzero]$. Then $\tr(\bV^\top\bA\bU)=-\sqrt d\,\varepsilon V_{11}$, and for every $\bV\in\calD_d$
\[
 \tr(\bV^\top\bA\bU)+\psi_d(\bU,\bV)=\sqrt d\,\frac\varepsilon2\bigl(\norm{\bu}_2^2-\norm{\bV}_{\F}^2\bigr)\le\sqrt d\,\frac\varepsilon2\norm{\bu}_2^2 .
\]
If $\norm{\bu}_2>1$, we choose $\bU=\bzero$, and $\psi_d(\bzero,\bV)\le\sqrt d\,\varepsilon/2<\sqrt d\,\frac\varepsilon2\norm{\bu}_2^2$. We have
\[
 \norm{\bu}_2^2=\varepsilon^2d\,\be_1^\top(\bA\bA^\top)^{-1}\be_1\qquad\text{and}\qquad\bbE(\bA\bA^\top)^{-1}=\frac1{d-n-1}\,\bI_n .
\]
So the first expectation divided by $\sqrt d$ is at most $\frac{\varepsilon^3}2\cdot\frac d{d-n-1}$, which converges to $\varepsilon^3$.

\emph{The second bound.} Let $\bU\in\calC_d$ have the columns $\bu_1,\dots,\bu_k$, let $x=\norm{\bu_1}_2$ and $y=\norm{\bu_2}_2$, and let $\bh_1,\dots,\bh_k$ be the columns of $\bH$. For $c\in[0,1]$ and $\sigma\in\{-1,1\}$ let $\bw=c\,\be_1+\sigma\sqrt{1-c^2}\,\be_2\in\bbR^k$. We choose $\bV=\bv\bw^\top$ with $\norm{\bv}_2=t\le1$. Then $\norm{\bV}_{\F}=t$, $(\bV^\top\bV)^{1/2}=t\,\bw\bw^\top$ and $V_{11}=c\,\bv^\top\be_1$. For the best direction of $\bv$, the objective divided by $\sqrt d$ is
\[
 t\,\biggl(\Bigl\|\frac1{\sqrt d}\bG(\bU^\top\bU)^{1/2}\bw+\varepsilon c\,\be_1\Bigr\|_2+\frac1{\sqrt d}\bw^\top\bH^\top\bU\bw\biggr)+\frac\varepsilon2\bigl(\norm{\bU}_{\F}^2-t^2\bigr).
\]
We have $\norm{(\bU^\top\bU)^{1/2}\bw}_2=\norm{\bU\bw}_2\le1$. As $d\to\infty$, the matrix $\frac1d\bG^\top\bG$ converges to $\frac12\bI_k$, $\frac1{\sqrt d}\bG^\top\be_1$ converges to zero, and $\frac1{\sqrt d}\norm{\bh_j}_2$ converges to one, all in $L^1$. So there are random variables $\delta_d\ge0$ that do not depend on $\bU$, $c$ and $\sigma$, such that $\bbE\,\delta_d\to0$ and
\[
\begin{aligned}
 \Bigl\|\frac1{\sqrt d}\bG(\bU^\top\bU)^{1/2}\bw+\varepsilon c\,\be_1\Bigr\|_2&\ge\Bigl(\tfrac12\bigl\|c\,\bu_1+\sigma\sqrt{1-c^2}\,\bu_2\bigr\|_2^2+\varepsilon^2c^2\Bigr)^{1/2}-\delta_d,\\
 \frac1{\sqrt d}\bh_j^\top\bu_j&\ge-\norm{\bu_j}_2-\delta_d,\qquad j=1,2 .
\end{aligned}
\]
We take the average over $\sigma=1$ and $\sigma=-1$. By convexity, the average of the square root is at least its value for $\bu_2=\bzero$. In the average of
\[
 \bw^\top\bH^\top\bU\bw=c^2\,\bh_1^\top\bu_1+(1-c^2)\,\bh_2^\top\bu_2+\sigma c\sqrt{1-c^2}\,(\bh_1^\top\bu_2+\bh_2^\top\bu_1)
\]
the last term cancels. So for one of the two signs, the expression in the large parentheses is at least
\[
 c\Bigl(\frac{x^2}2+\varepsilon^2\Bigr)^{1/2}-c^2x-(1-c^2)y-2\delta_d\ge c\Bigl(\frac x2+\frac\varepsilon{\sqrt2}\Bigr)-c^2x-(1-c^2)y-2\delta_d ,
\]
where we used the Cauchy--Schwarz inequality. Hence the maximum over $\bV$, divided by $\sqrt d$, is at least
\[
 \frac\varepsilon2(x^2+y^2)+t\,b-\frac\varepsilon2t^2-2\delta_d\qquad\text{for all }t\in[0,1],
\]
both for $b=\frac\varepsilon{\sqrt2}-\frac x2$, which is the case $c=1$, and for $b=\frac\varepsilon{2\sqrt2}-\frac34y$, which is the case $c=\frac12$.

Let $y\ge\varepsilon/3$. We use $c=1$, and $t=b/\varepsilon$ if $b\ge0$. Then
\[
 \frac\varepsilon2(x^2+y^2)+t\,b-\frac\varepsilon2t^2=\frac\varepsilon2x^2+\frac1{8\varepsilon}(\sqrt2\,\varepsilon-x)^2+\frac\varepsilon2y^2\ge\frac{\varepsilon^3}{1+4\varepsilon^2}+\frac{\varepsilon^3}{18}\ge1.04\,\varepsilon^3 .
\]
If $b<0$, then $x>\sqrt2\,\varepsilon$, and $t=0$ gives at least $\varepsilon^3+\varepsilon^3/18$. Let $y<\varepsilon/3$. We use $c=\frac12$ and $t=\frac1{10}$. Then $b\ge\varepsilon\bigl(\frac1{2\sqrt2}-\frac14\bigr)\ge\frac\varepsilon{10}$, and
\[
 t\,b-\frac\varepsilon2t^2\ge\frac\varepsilon{100}-\frac\varepsilon{200}=\frac\varepsilon{200}\ge2\varepsilon^3 .
\]
So for every $\bU\in\calC_d$ the maximum over $\bV$, divided by $\sqrt d$, is at least $1.04\,\varepsilon^3-2\delta_d$. This proves the second bound.

If $\calC_d$ contains only the matrices $[\bu\ \bzero\ \cdots\ \bzero]$ with $\norm{\bu}_2\le1$, then the first bound holds with the same proof. In the second bound we have $y=0$, and $c=\frac12$ and $t=\frac{\sqrt2}4$ give the lower bound $\varepsilon/16$. So the ratio of the two limits is at least $1/(16\varepsilon^2)$, which is not bounded as $\varepsilon\to0$.

If we replace $\bU$ by $\bU/\sqrt d$ and $\bV$ by $\bV/\sqrt d$, then the first problem divided by $\sqrt d$ has the form \eqref{eq:po} with $\frac1{\sqrt d}\bA$ in place of $\bA$, and Assumption~\ref{as:main} holds. So Theorem~\ref{th:main} applies to it, and the AO \eqref{eq:ao} has the same limit.

The two numbers for $\varepsilon=1/20$ and $k=2$ in Section~\ref{sec:boschpanahi} are numerical solutions of the limiting problems. After the maximization over $\bV$ with a fixed root $(\bV^\top\bV)^{1/2}$, these are optimizations over the $2\times2$ matrices $\bU^\top\bU$, $\frac1{\sqrt d}\bH^\top\bU$ and $(\bV^\top\bV)^{1/2}$.
\end{document}

%% file: symbols.tex
\newcommand{\bGamma}{\bm{\Gamma}}
\newcommand{\bDelta}{\bm{\Delta}}
\newcommand{\bLambda}{\bm{\Lambda}}
\newcommand{\bSigma}{\bm{\Sigma}}

\newcommand{\bomega}{\bm{\omega}}

\newcommand{\bzeta}{\bm{\zeta}}
\newcommand{\bmu}{\bm{\mu}}

\newcommand{\bA}{\mathbf{A}}
\newcommand{\bB}{\mathbf{B}}
\newcommand{\bC}{\mathbf{C}}
\newcommand{\bD}{\mathbf{D}}
\newcommand{\bE}{\mathbf{E}}
\newcommand{\bF}{\mathbf{F}}
\newcommand{\bG}{\mathbf{G}}
\newcommand{\bH}{\mathbf{H}}
\newcommand{\bI}{\mathbf{I}}
\newcommand{\bJ}{\mathbf{J}}

\newcommand{\bM}{\mathbf{M}}

\newcommand{\bP}{\mathbf{P}}
\newcommand{\bQ}{\mathbf{Q}}
\newcommand{\bR}{\mathbf{R}}
\newcommand{\bS}{\mathbf{S}}
\newcommand{\bT}{\mathbf{T}}
\newcommand{\bU}{\mathbf{U}}
\newcommand{\bV}{\mathbf{V}}
\newcommand{\bW}{\mathbf{W}}
\newcommand{\bX}{\mathbf{X}}
\newcommand{\bY}{\mathbf{Y}}
\newcommand{\bZ}{\mathbf{Z}}

\newcommand{\bc}{\mathbf{c}}

\newcommand{\be}{\mathbf{e}}

\newcommand{\bg}{\mathbf{g}}
\newcommand{\bh}{\mathbf{h}}

\newcommand{\bq}{\mathbf{q}}
\newcommand{\br}{\mathbf{r}}

\newcommand{\bu}{\mathbf{u}}
\newcommand{\bv}{\mathbf{v}}
\newcommand{\bw}{\mathbf{w}}
\newcommand{\bx}{\mathbf{x}}
\newcommand{\by}{\mathbf{y}}
\newcommand{\bz}{\mathbf{z}}

\newcommand{\bxi}{\bm{\xi}}

\newcommand{\dif}{\text{d}}

\newcommand{\bbE}{\mathbb{E}}
\newcommand{\bbR}{\mathbb{R}}

\newcommand{\bbP}{\mathbb{P}}

\newcommand{\calA}{\mathcal{A}}
\newcommand{\calB}{\mathcal{B}}
\newcommand{\calC}{\mathcal{C}}
\newcommand{\calD}{\mathcal{D}}
\newcommand{\calE}{\mathcal{E}}
\newcommand{\calF}{\mathcal{F}}

\newcommand{\calL}{\mathcal{L}}
\newcommand{\calN}{\mathcal{N}}
\newcommand{\calM}{\mathcal{M}}

\newcommand{\calS}{\mathcal{S}}
\newcommand{\calT}{\mathcal{T}}
\newcommand{\calV}{\mathcal{V}}

\newcommand{\bzero}{\mathbf{0}}
\newcommand{\bone}{\mathbf{1}}

\newcommand{\tr}{\text{Tr}}
\newcommand{\diag}{\text{diag}}
\newcommand{\var}{\text{Var}}

\newcommand{\norm}[1]{\left\|#1\right\|}

\theoremstyle{plain}
\newtheorem{theorem}{Theorem}
\newtheorem{remark}{Remark}
\newtheorem{lemma}{Lemma}
\newtheorem{corollary}{Corollary}

\newtheorem{proposition}{Proposition}